\documentclass[british,a4paper,12pt]{phdthesis}

\usepackage{graphicx}
\usepackage{xcolor}
\usepackage{tabularx}
\usepackage[table]{xcolor}
\usepackage{adjustbox}
\usepackage{listings}
\usepackage{color}
\usepackage{rotating}
\usepackage{amsmath,amssymb,amsfonts}
\usepackage{algorithmic}
\usepackage{graphicx}
\usepackage[none]{hyphenat}
\usepackage{pdflscape}
\usepackage{tabularx}
\usepackage{lipsum}
\usepackage[table]{xcolor}
\usepackage{textcomp}
\usepackage[british]{babel}

\usepackage{algorithm2e}
\usepackage{amssymb} 
\usepackage{amsmath}
\usepackage{mathtools}
\usepackage[round,sort,authoryear]{natbib} 
\usepackage{rotating}
\usepackage{caption}
\usepackage{subcaption}
\usepackage{wrapfig} 
\usepackage[table]{xcolor} 
\usepackage{dirtytalk}

\usepackage{longtable} 
\usepackage[normalem]{ulem} 
\usepackage{longtable} 

\usepackage{soul} 
\renewcommand\hl[1]{#1} 

\usepackage[hyphens]{url}
\usepackage{latexsym}

\usepackage[utf8]{inputenc} 

\usepackage{numprint}
\npthousandsep{,}\npthousandthpartsep{}\npdecimalsign{.}

\usepackage[toc, nonumberlist]{glossaries} 
\usepackage{hyperref}
\hypersetup{breaklinks=true}

\usepackage{multirow} 

\usepackage[draft]{varioref}
\usepackage[english,vario]{fancyref}
\usepackage{setspace}

\usepackage{booktabs} 

\usepackage{color}
\usepackage{multirow}

\usepackage{epstopdf}

\renewcommand{\secondsupervisor}[1]{\hl{Co-supervisor:} {#1}}

\def\@firstoftwo@second#1#2{%
  \def\temp##1.##2\@nil{##2}%
   \temp#1\@nil}
\newcommand\sref[1]{%
   \expandafter\@setref\csname r@#1\endcsname\@firstoftwo@second{#1}%
}

\definecolor{notes}{rgb}{0,0,1}
\definecolor{comments}{rgb}{1,0,0}

\title{\hl{Mapping Slums from Satellite Imagery using Machine Learning}}

\author{Agatha Hennigen de Mattos}

\authoraddress{
        School of Computer Science\\
        University College Dublin \\
        Belfield, Dublin 4, Ireland}

\date{\today}

\submission{This thesis is submitted to University College Dublin in fulfilment of the requirements for the degree of Doctor of Philosophy}

\department{School of Computer Science and Informatics}

\hod{Prof. Neil Hurley}

\supervision{Prof. Gavin McArdle

\secondsupervisor{Prof. Michela Bertolotto}

}

\submissionmonth{January}
\submissionyear{2024}

\renewcommand{\glossarypreamble}{
This glossary draws together a collection of definitions which will be introduced and discussed later in the text. This list acts as a reference, for the convenience of the reader. 
}

\newglossaryentry{a glossary entry}
{
  name=The Entry,
  description={A description of the entry}
}

\begin{document}

\maketitle

\tableofcontents
\listoftables
\listoffigures


\doublespacing
\begin{abstract}\label{abstract}

The United Nations Habitat estimates that over a billion people live in slums; however, determining the location of these communities and keeping up-to-date records of them is still a challenge. Knowing the location of slums is critical for improving access to public services, housing, and, ultimately, the living conditions in these communities. Also, to keep track of Goal 11.1 of the Sustainable Development Goals, which states that slums should be upgraded by 2030. \par
Currently, most of the information about slums comes from census data, which is only available at aggregated levels and updated at lengthy intervals, and thus not suitable to capture the dynamism of slums. Consequently, researchers have developed alternative technical approaches to mapping these areas, such as processing satellite imagery to detect and estimate the population living in slums across the globe.\par
Yet, most approaches to date rely on high-resolution satellite imagery, which is expensive to acquire and process. \hl{Imagery of this resolution is not commonly available for free, and the cost of acquisition can be over hundreds of dollars for a single city, depending on its size}. As a result, studies tend to be limited to small areas. Moreover, most models developed require large amounts of labelled data, which is presently not available. Additionally, data and models are not publicly available, making it challenging for the scientific community to integrate new findings and convert ideas into practice. \par
This thesis aims to contribute to the development of a technical solution to develop a global slum inventory that can be used to understand and promote sustainable development. \par
In our work, \hl{we show} that freely available Sentinel-2 imagery can be used to accurately detect slums in locations in Colombia, Sudan and Nigeria. We employ multispectral data classification and feature extraction with grey-level co-occurrence matrix, both paired with canonical correlation forests and obtain accuracies in the range of 0.73 to 0.97. \par
\hl{We propose} a novel pipeline for identifying slums using feature extraction with deep learning convolutional neural networks and clustering, an unsupervised learning method. Freely available Sentinel-2 imagery of locations in South Africa and India are used in these experiments. Our proposed method achieves accuracies between 0.53 and 0.61 in the studied locations. While it performs less favourably than a baseline model trained with supervised learning for the same locations, it has the advantage of not requiring any labels or visual inspection. \par
\hl{We introduce} SlumMapVisionBR, a novel dataset for mapping slums with Landsat imagery with a thirty-metre resolution that consists of data from over a hundred municipalities in Brazil that contain slums. We show that accuracies as high as 0.90 can be achieved for this dataset using multispectral data classification paired with random forest and convolutional neural networks.\par 
\hl{We demonstrate} that gridded population datasets can be a valuable tool to estimate the population living in slums at the city-scale level. \hl{WorldPop is an example of such a gridded population dataset, and our experiments show that} population estimates obtained with our proposed pipeline are only 5.9\% less than the reference values obtained through census field surveys. Our study area in this experiment is the metropolitan region of São Paulo in Brazil.\par
The experiments conducted in this thesis demonstrate that freely available medium-resolution satellite imagery can be used to accurately detect slums. This allows for the study of larger areas. Furthermore, unsupervised learning can be used to expand the slum inventory to cover areas where there is no labelled data to train models to detect slums. This is the case in most locations around the world that have slums. Additionally, estimating the population living in slum areas at a city-level scale with gridded population data is valuable for many stakeholders involved in promoting sustainable development. Our dataset, SlumMapVisionBR, is currently the largest publicly available dataset for training machine-learning models to detect slums in cities, and it represents an important step towards making slum mapping research more openly accessible. The code for our experiments is available online. \par
The research presented in this thesis can lead to a cost-effective and scalable end-to-end process to detect and quantify the population living in slums, important requirements for the development of a global slum inventory that can be used to keep track of Goal 11.1 of the Sustainable Development Goals. \par

\end{abstract}

\begin{dedication}

\begin{center}
   \textbf{Statement of Authorship}
\end{center}

I hereby certify that the submitted work is my own work, was completed while registered as a candidate for the degree stated on the Title Page, and I have not obtained a degree elsewhere on the basis of the research presented in this submitted work. 
\vspace{5 cm}

Signature\hspace{0.5cm} \makebox[2in]{\hrulefill}

\end{dedication}





\begin{acknowledgements}

I would like to express my gratitude to everyone who contributed to the successful completion of my PhD. I am immensely thankful to Gavin McArdle, Michela Bertolotto, and Kevin McGuinness for their support on this journey. I am also indebted to Science Foundation Ireland (SFI), ML-Labs - Centre for Research Training in Machine Learning (18/CRT/6183), and the School of Computer Science for funding my research. \par

I am grateful to the Insight Centre of Data Analytics for providing a productive environment, and to Anthony Ventresque and Bianca Schoen Phelan for being members of my Research Studies Panel. I would also like to express my appreciation to Bahram Salehi, Soumyabrata Dev, and Mark Matthew for being on my thesis committee, and to the reviewers of my papers.\par

During my PhD, I had the privilege of working with many employers, including the Computer Science Support Centre (CSSC), the Royal College of Surgeons in Ireland (RCSI), the School of Information and Communication Studies (ICS), and the Dublin Business School (DBS). I am thankful for all the opportunities that helped me improve my skills.\par

My colleagues from ML-Labs, Insight, and the School of Computer Science helped make my PhD journey smoother, thank you for that. I spent countless hours at UCD in the last few years, and I am grateful for the university's infrastructure, services, and welcoming atmosphere. It made a world of difference. Many thanks to my family and friends from Ireland and beyond. I am incredibly fortunate to have you in my life.

\end{acknowledgements}


\newpage

\chapter*{Publications}
\label{chap:publications}

The chapters of this dissertation include content from the following peer-reviewed publications.

\begin{itemize}




\item Agatha H. Mattos, Michela Bertolotto, Gavin McArdle: \textit{Mapping Slums with Deep Learning Feature Extraction}. International Joint Conference on Artificial Intelligence (IJCAI). 2nd Workshop on Complex Data Challenges in Earth Observation (CDCEO). 2022. \cite{mattosMappingSlumsDeep2022}.

\item Agatha H. Mattos, Gavin McArdle, Michela Bertolotto \textit{Mapping Slums Using Satellite Imagery: A Comparison of Image Processing Techniques}. 41st European Association of Remote Sensing Laboratories Symposium (EARSeL). 6th EARSeL Workshop on Developing Countries. 2022. \cite{mattosMappingSlumsUsing2022}.

\item Agatha H. Mattos, Gavin McArdle, Michela Bertolotto: \textit{Mapping Slums with Medium Resolution Satellite Imagery: a Comparative Analysis of Techniques using Multi-Spectral Data and Grey-Level Co-occurrence Matrix}. International Joint Conference on Artificial Intelligence (IJCAI). 3rd Workshop on Artificial Intelligence for Social Good. 2021. \cite{demattosMappingSlumsMedium2021}.
  
\item Agatha H. Mattos, Gavin McArdle, Michela Bertolotto: \textit{Assessing the Quality of Gridded Population Data for Quantifying the Population Living in Deprived Communities}. Conference on Neural Information Processing Systems (NeurIPS). Workshop on Machine Learning for Developing World (ML4D). 2020. \cite{demattosAssessingQualityGridded2020}.\par


\end{itemize}

\addcontentsline{toc}{chapter}{Publications}

 \pagenumbering{arabic}

\onehalfspacing

 
\doublespacing
\chapter{Introduction}
\label{chap:intro}

The United Nations Habitat estimates that over one billion people worldwide live in slums \cite{habitatTrackingProgressInclusive2018}. Knowing the location of slums and the population in these communities is essential to keep track of the progress towards the United Nations Sustainable Development Goals, promote disaster preparedness and provide access to basic public services \cite{habitatTrackingProgressInclusive2018}.
However, keeping up-to-date records of the slum areas is challenging as the primary source of information about the percentage of the world’s urban population living in slums comes from housing census surveys, which are labour-intensive, time-consuming and require substantial financial resources \cite{mahabirCriticalReviewHigh2018}. An additional challenge comes with the reluctance of some governments to recognise slums, so they are often excluded from official statistics \cite{habitatTrackingProgressInclusive2018, thomsonHowAccurateAre2022}.
In this scenario, passive forms of data collection could be beneficial as they could potentially help to tackle under-reporting and quality issues that may arise in the census collection process and allow more frequent and affordable updates \cite{mahabirCriticalReviewHigh2018,leonitaMachineLearningBasedSlum2018}.

\section{Existing Solutions} 
Given the physical nature of slums, researchers have investigated approaches leveraging satellite imagery and image processing techniques to map these communities \cite{kufferSlumsSpace152016,mahabirCriticalReviewHigh2018}. Satellite imagery has a lot of potential to provide estimates of development progress, as satellites have worldwide coverage and images are constantly being captured \cite{burkeUsingSatelliteImagery2020}. However, a global slum inventory is still non-existent as there are barriers to using current techniques at a global scale, as we discuss below.

\section{Problem Statement}

Notwithstanding the amount of research that has been dedicated to mapping slums, the majority of models developed to date employ expensive very-high-resolution satellite imagery, that is, \hl{images with a sub-meter resolution. Hence, models were developed and tested in small regions}, commonly a subset of a city \cite{kufferSlumsSpace152016,mahabirCriticalReviewHigh2018}. Furthermore, techniques developed to date require labelled data, which is not available in most parts of the world \cite{kufferSpatialInformationGaps2021}. Moreover, data and models are not publicly available, making it challenging to compare models and gauge best practices \cite{burkeUsingSatelliteImagery2020}. 

Additionally, the output of these models is not directly useful to the wider community as the population living in the areas detected as slums is often not quantified \cite{kufferDigitalizationUrbanDevelopment2020,kufferWeUnderestimateGlobal2019}. In this thesis, we conducted research that addresses these challenges. Concretely, we develop methods that work with freely available medium-resolution imagery (Chapter \ref{chap:med_res} and \ref{chap:dataset}), require no labels (Chapter \ref{chap:unsupervised}) and can be used to estimate the population living in deprived areas (Chapter \ref{chap:population}). We also release a dataset with slum locations (Chapter \ref{chap:dataset}). We further detail our thesis objective in the following section.

\section{Objective}

This research aims to advance the development of a global slum inventory using a passive form of data collection, satellite imagery, and machine learning. To achieve this goal, extensive research was conducted to develop computational methods that would allow accurate detection of slums and quantification of the population living in these areas. We also engage in Open Science by ensuring our work output is open and freely available. We designed experiments to answer three research questions. \par
Our first research question investigates the potential of employing freely available medium-resolution satellite imagery to map slums. Since imagery with this resolution is free to obtain and less computationally intensive to process, such imagery, paired with machine learning methods, would allow the study of large areas. Applying models at scale and to vast regions is essential to developing a global slum inventory and represents a significant gap in the literature. In this thesis, we investigate and propose methodologies to map slums using \hl{multispectral data classification, grey-level co-occurrence matrix feature extraction paired with a random forests classifier and convolutional neural networks. These techniques have shown good performance in very high-resolution datasets, as discussed in Chapter} \ref{chap:lit_review}. \par
In our second research question, we investigate and propose a method to detect slums with freely available medium-resolution imagery that does not require labelled data. Data to train machine learning models to detect slums is scarce, and our method of extracting features using pre-trained convolutional neural networks, clustering and auxiliary data derived from OpenStreetMap represents an alternative to techniques currently in use in the literature that require labelled data. \par
Due to the scarcity of labelled data in slum mapping, more datasets to train models and assess methods to map slums are needed. We contribute to this gap in the current knowledge by introducing SlumMapVisionBR, an open-source dataset for mapping slums with freely available Landsat medium-resolution satellite imagery. Lastly, in our third research question, we investigate the possibility of using gridded population data, WorldPop and LandScan, to cost-effectively estimate the population living in slums. \par
Experiments designed to answer our research questions can lead to a cost-effective end-to-end process for identifying slums and estimating their population. Moreover, answering these questions advances the research on the applicability of machine learning research to real-world sustainable development challenges and, hence, constitutes a contribution to the computer science community and society. 
We formulate our research questions and hypotheses in the next section. 

\section{Research Questions}
\label{research-questions}
To achieve the objective of advancing the development of a global slum inventory employing satellite imagery, the following technical research questions and hypotheses are formalised.

\label{sec:research-questions}

\textbf{Research Question 1}\par
\textbf{To what extent can medium resolution satellite imagery and machine learning models be used to accurately detect slums?}\par
Most models to detect slums were developed using very-high-resolution imagery, which is expensive to acquire and process \cite{cornebiseOpenHighResolutionSatellite2022}, and consequently, these models were only tested in small areas \cite{mahabirCriticalReviewHigh2018,kufferDigitalizationUrbanDevelopment2020}. Medium-resolution imagery, which is freely available, can be combined with machine learning approaches, such as random forest and convolutional neural networks, to provide a cost-effective alternative to mapping slums. Investigating how medium-resolution imagery performs for detecting slums addresses an important gap in the slum mapping literature \cite{matariraTextureAnalysisApproaches2022}.

\textbf{Hypothesis:} Medium-resolution satellite imagery has historically been successfully used in environmental applications such as wetland \cite{mahdaviRemoteSensingWetland2018} and land cover classification \cite{phiriSentinel2DataLand2020}. In 2019, medium-resolution imagery was shown to be accurate for estimating poverty in rural areas \cite{huMappingMissingPopulation2019}, but its applicability to other development goals is still largely unexplored. While very-high resolution and high-resolution imagery have been the imagery of choice to the majority of researchers working in the field of slum mapping, the few papers that investigate the usefulness of medium-resolution imagery suggest that it has potential \cite{gram-hansenMappingInformalSettlements2019,wurmExploitationTexturalMorphological2017,vermaTransferLearningApproach2019}. 

\textbf{Research Question 2}\par

\textbf{To what extent can feature extraction of medium-resolution satellite imagery using convolutional neural networks and subsequent clustering, an unsupervised method that does not require labelled data, be used to effectively detect slums in cities?}\par

Methods to detect slums rely heavily on supervised learning, but most of the information available on slums tends to be aggregated at the national level and cannot be used to train models. Hence, solutions that require less or no training data would be welcome. 

\textbf{Hypothesis:} Texture analysis approaches have been shown to work well in segmenting slums in urban areas \cite{matariraTextureAnalysisApproaches2022}. Also, convolutional neural networks are known for taking advantage of spatial structure in images by applying a set of filters that scan the image in a sliding window fashion, detecting local patterns and features. Given the lack of labels and the ability of convolutional neural networks to detect local patterns and features, feature extraction employing convolutional neural networks and subsequent clustering is a promising approach to developing models that do not require large amounts of labels and can be deployed in different areas across the globe for determining slum locations. 

\textbf{Research Question 3:}\par

\textbf{Can gridded population data be used to accurately estimate the population living in slums?}

While the detection of deprived areas utilising satellite imagery represents progress towards generating indicators of development, a review of the literature on the topic shows that estimating the population living in the areas detected as deprived is essential for this information to be helpful to the broader community \cite{kufferDigitalizationUrbanDevelopment2020,kufferWeUnderestimateGlobal2019}. However, slum population estimation has received scarce attention from the computer science community. To date, approaches rely on very-high-resolution imagery and, as a result, can not be employed on a large scale. \par

\textbf{Hypothesis:} Gridded population datasets are generated using satellite images and other covariates, such as land cover, and are widely used in academia and industry \cite{burkeUsingSatelliteImagery2021}. We hypothesise that these datasets can be used to accurately estimate the population living in slums in a location in Brazil.

\section{Contribution}

In this thesis, we develop new methods and datasets using freely available medium-resolution satellite imagery to detect slums in cities and to estimate the population living in slums. These methods and datasets are cost-effective and scalable and contribute to the efforts towards developing a global slum inventory that can be used to keep track of goal 11.1 of the Sustainable Development Goals. \par
In particular, we show that medium-resolution imagery can be used to accurately detect slums using supervised learning (Chapter \ref{chap:med_res} and \ref{chap:dataset}) and that our proposed unsupervised learning approach can outperform supervised learning results (Chapters \ref{chap:unsupervised}) with the advantage of not requiring labelled data. We introduce SlumMapVisionBR (Chapter \ref{chap:dataset}), a new open-source dataset for slum detection using freely available medium-resolution satellite imagery. 
We also show that gridded population data can be a valuable and cost-effective tool to estimate the population living in slums (Chapter \ref{chap:population}). \par
As mentioned previously, papers, datasets and code for all experiments are made freely and openly available, something unprecedented in this field of research. From a computer science point of view, this thesis advances the research on the applicability of machine learning models in real-world applications related to sustainable development, a current active topic of research \cite{burkeUsingSatelliteImagery2021,yehSustainBenchBenchmarksMonitoring2021}. \par
Next, to provide context, we present a formal definition of slums followed by a section on the importance of the research on mapping slums, the importance of reproducibility in machine learning research and the outline of this thesis.
 
\section{What are Slums?}
\label{sec:definition_slums}
A slum, according to United Nations Habitat, is a household where residents lack at least one of the following: water, sanitation, housing durability, security of tenure or sufficient living area \cite{habitatTrackingProgressInclusive2018}. The United Nations Habitat, in particular, makes a distinction between slums, informal settlements and inadequate housing (See Table \ref{tab:un-slum-definition}). Informal settlements and slums have a similar definition, with the only difference being that slums residents also suffer from insufficient living area (overcrowding). Inadequate housing encompasses all of the characteristics of slums, plus a lack of affordability, accessibility and cultural adequacy. 

\begin{table}
\centering
\begin{tabular}{lcccc}
Evaluation criteria & Slums & \begin{tabular}[c]{@{}c@{}}Informal \\ Settlements\end{tabular} & \begin{tabular}[c]{@{}c@{}}Inadequate\\ Housing\end{tabular} &  \\
\hline
Access to water & \hl{(X)} & \hl{(X)} & \hl{(X)} &  \\
Access to sanitation & \hl{(X)} & \hl{(X)} & \hl{(X)} &  \\
Housing structural quality \hl{and} durability & \hl{(X)} & \hl{(X)} & \hl{(X)} &  \\
Sufficient living area, overcrowding & X &  & X &  \\
Security of tenure & \hl{(X)} & \hl{(X)} & \hl{(X)} &  \\
Affordability &  &  & X &  \\
Accessibility &  &  & X &  \\
Cultural adequacy &  &  & X & \\
\hline
\end{tabular}
\caption{Criteria for defining slums, informal settlements, and inadequate housing according to the United Nations Habitat \cite{habitatTrackingProgressInclusive2018}. 
\hl{X denotes that the characteristic is present}. \hl{(X) denotes that at least one of the characteristics marked with (X) must be present for the definition criteria to apply.}
}. 
\label{tab:un-slum-definition}
\end{table}

\begin{figure}
  \centering
  \includegraphics[width=0.8\linewidth]{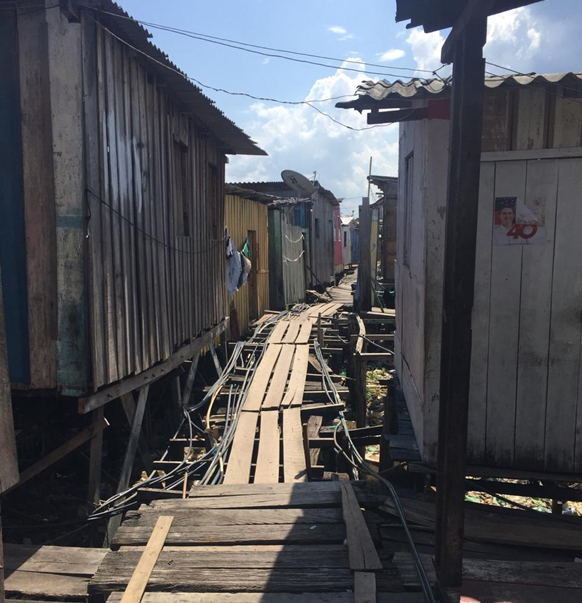}
  \caption{A slum in Manaus, Brazil. For an area to be considered a slum in the Brazilian census, over half of the households must lack tenure of the land (either presently or until recently) and suffer from at least one of the following conditions: nonstandard housing or nonstandard access to the dwelling; lack of access to public services such as water, sanitation, waste collection or electricity. Personal Archive. 2019.}
\label{fig:brazilian_slum}
\end{figure}

However, other definitions of what constitutes a slum exist, which adds to the complexity of detecting slums.
In Brazil, one of the areas investigated in this thesis, the definition of slums used during the census also considers the status of neighbouring households. It states that for an area to be considered a slum, at least over half of dwellings in that area should meet the following criteria: lack of tenure of the land, either presently or until recently, and have at least one of the following other conditions: nonstandard housing or nonstandard access to the dwelling; lack of access to these public services: water, sanitation, waste collection or electricity \cite{ibgeAglomeradosSubnormais2010}. Figure \ref{fig:brazilian_slum} shows an area in Brazil that meets the slum criteria. \par

The lack of a worldwide accepted definition of what constitutes a slum creates problems when using data collected in different countries to train machine learning models, particularly when transferring models to different geographical or political locations. Additionally, some characteristics in the criteria to define a slum are not physical features, such as security of tenure, so there is an intrinsic limitation when employing imagery to map slums. \par

\citet{lilfordBecauseSpaceMatters2019} observe that features that characterise slums tend to be grouped into four categories: built environment (layout of lanes/roads, for example), services available to residents (such as water and sanitation, schools, etc.), ecology (floodplains, green spaces) and socioeconomic (poverty level, security of tenure, etc). 

Importantly, some scholars argue that a better definition would remove the lack of security of tenure or sufficient living area, as these conditions are not exclusive to slums \cite{doveyViewpointInformalSettlement2020}, and focus only on the material conditions of poverty, such as lack of access to water, sanitation, housing durability or what they call “overdevelopment”, which can be characterised by, for example, building densities that result in poor ventilation, reduced public open space or lack of natural light \cite{doveyViewpointInformalSettlement2020}. This understanding of slums is more compatible with detecting slums and estimating the population living in slums using imagery, as the material conditions of poverty are more likely to be observed in images. In this thesis, our understanding of slums is in line with \citet{doveyViewpointInformalSettlement2020}'s and is only concerned with the physical properties of the locations: houses, streets and surrounding areas. These characteristics can be seen in images and form patterns in freely available satellite imagery with medium resolution. \par

In addition to having different definitions, slums are also referred to using different words across the globe. These terms range from shanty towns, informal settlements, deprived areas, etc. and come with specific political and social history \cite{thomsonNeedIntegratedDeprived2020}. In this thesis, the terms informal settlements, deprived communities, and slums are used interchangeably. While “slums” can be considered a derogatory term, it is the word used in the Sustainable Development Goals \cite{unitednationsTransformingOurWorld2015}, and its use is supported by scholars in the field, such as \citet{mayne2017slums}. A complete discussion on the pitfalls of the different terminologies used to refer to slums is provided by \citet{mayne2017slums} and \citet{doveyViewpointInformalSettlement2020}. \par
Next, the motivation for the research on slum mapping is presented. \par

\section{Importance of Mapping Slums}
\label{sec:SDGs}
\bigskip
\bigskip
\hfill
\begin{minipage}{1\textwidth}
\raggedleft
\small
\textit{“Without good data, we’re flying blind. If you can’t see it, you can’t solve it”}
\cite{annanDataCanHelp2018}\par
Kofi Annan, UN Secretary-General 1997-2006
\end{minipage}
\bigskip \par
The Sustainable Development Goals (SDG) are 17 goals with 169 targets that the 191 United Nations member states have agreed to try to achieve by 2030. The goals are interlinked objectives designed to serve as a shared blueprint for peace and prosperity for people and the planet, now and into the future. \par
Goal 11.1 of the Sustainable Development Goals states that adequate, safe and affordable housing should be accessible for all and that slums should be upgraded by 2030 \cite{unitednationsTransformingOurWorld2015}. Therefore, countries are expected to ensure that high-quality, accessible, timely and reliable disaggregated data on the location and population living in slums is made available at national and sub-national levels \cite{habitatTrackingProgressInclusive2018}. In particular, data disaggregation is essential to ensure no one is left behind. \par
Yet, information about the percentage of the population living in slum conditions comes mostly from census household surveys and is often only available at the country level and often not up to date \cite{unitednationsSDGIndicators2019}. The lack of updated information makes it impossible to effectively monitor the progress towards the Sustainable Development Goals. 
In addition to monitoring progress towards Sustainable Development Goals, having up-to-date information on the location of slums is needed to inform policy, promote public and government action, and ensure the accountability of all stakeholders \cite{unitednationsHomeSDGIndicators2023}. \par

\begin{figure}
\centering
\includegraphics[width=0.8\columnwidth]{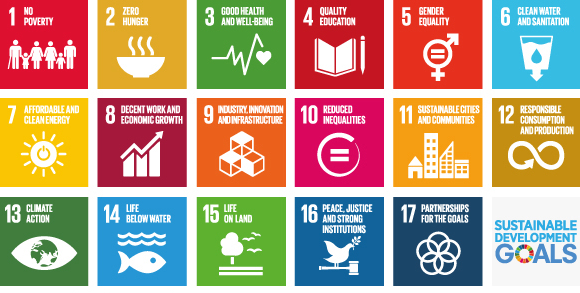} 
\caption{The United Nations Sustainable Development Goals. Goal 11.1 states that adequate, safe and affordable housing should be accessible for all and that slums should be upgraded by 2030.}.
\label{fig:sgds}
\end{figure}

Slums are often located in ecologically sensitive areas critical for biodiversity, close to water bodies, or important for flood protection. Therefore, slum dwellers are likelier to suffer from landslides, high temperatures and extreme weather events \cite{satterthwaiteBuildingResilienceClimate2020}. In the aftermath of a disaster, uncertainty over population figures and demographic information constitutes one of the main barriers to accurate needs assessment \cite{nojiEstimatingPopulationSize2005}, and the absence of such data makes it impossible to measure the impact of a disaster adequately. \par
During the outbreak of the COVID-19 pandemic, researchers found slums to be especially vulnerable to the disease \cite{corburnSlumHealthArresting2020} and, indeed, incapable of meeting social distancing policies \cite{wasdaniImpossibilitySocialDistancing2020}. Slum inhabitants are also more likely to have their human rights abused and be exposed to higher levels of criminality \cite{satterthwaiteBuildingResilienceClimate2020}. \par
All these factors add to the general perception that slums are unhealthy places where residents are at high risk of infection and injury \cite{ezehHistoryGeographySociology2017}. As a result, a city’s risks and vulnerability are highly concentrated in slums and mapping these communities and improving the living conditions of slum dwellers is essential to building resilient communities \cite{satterthwaiteBuildingResilienceClimate2020}, something that is of interest to many stakeholders: slum dwellers, local government, international organisations, private companies, transgovernmental institutions and the general public.\par
In this thesis, we present novel methods and a new dataset that advances the development of a global slum inventory that can be used by a diverse set of stakeholders to understand and promote sustainable development. We aim to make our work more accessible to the scientific community by following the current practices in reproducibility in machine learning research, which we will review in the next section.

\section{Reproducibility in Machine Learning Research}
\label{sec:reproducibility_ML}

The foundation of the scientific process is the premise that experimental processes should be repeatable and yield consistent
results and conclusions. In this regard, Open Science makes research transparent and knowledge accessible. Reproducibility is essential to
promote open and accessible research and allow the scientific community to integrate new findings and convert ideas into practice. Reproducibility also promotes the use
of robust experimental workflows, which potentially reduce unintentional errors \cite{pineauImprovingReproducibilityMachine2021a}.\par
In the context of machine learning research, many issues can hinder the reproducibility of research, such as lack of access to the same training data, misspecification or under-specification of the model or training procedure, lack of availability of the code necessary to run the experiments, errors in the code, under-specification of the metrics used to report results and selective reporting of results \cite{pineauImprovingReproducibilityMachine2021a}. These issues are particularly relevant in slum mapping with satellite imagery as most studies do not share data nor code. These challenges hinder the advancement of the field
and progress towards sustainable development. \par
In this thesis, we aim to contribute to the development of a global slum inventory that can be used to inform policy, ensure accountability and promote public and government action. Hence, the output of our research is openly and freely available. The papers can be accessed using the links provided in the Bibliography. The code for our experiments can be found in the following links:

Chapter 3: \href{https://github.com/ml-labs-crt/slums-med-res}{https://github.com/ml-labs-crt/slums-med-res}.\par
Chapter 4: \href{https://github.com/ml-labs-crt/slums-unsupervised}{https://github.com/ml-labs-crt/slums-unsupervised}. \par
Chapter 5: \href{https://github.com/ml-labs-crt/SlumMapVisionBR/}{https://github.com/ml-labs-crt/SlumMapVisionBR/}.\par 
 \par
Chapter 6: \href{https://github.com/ml-labs-crt/popgrids}{https://github.com/ml-labs-crt/popgrids}.\par

The SlumMapVisionBR dataset: \href{https://zenodo.org/records/10073355}{https://zenodo.org/records/10073355}.\par

Next, we present the outline of this thesis.

\section{Outline of the Thesis}

In this thesis, we develop novel methods and a dataset to map slums at scale using machine learning. The outline is given below.

\begin{itemize}

  \item \textbf{Chapter \ref{chap:lit_review}:} Reviews the most relevant research related to mapping slums using passive forms of data collection and exposes the main gaps in the field. These gaps are the extensive use of (very)-high-resolution imagery, heavy reliance on supervised learning, lack of datasets to develop and assess techniques and no estimation of the population living in the areas identified as slums. Further, the absence of common methodologies and metrics to measure results makes it challenging to gauge the current best practices. This chapter also motivates our research and how the experiments in the thesis address the gaps in the literature. 
  

  \item \textbf{Chapter \ref{chap:med_res}:} We propose an experiment setting that allows us to compare the two most common approaches for mapping slums using freely available medium-resolution imagery: multispectral data classification and grey-level co-occurrence matrix. Our results demonstrate that medium-resolution imagery can be used to accurately detect slums in cities using supervised machine learning. This experiment addresses Research Question 1 of this thesis. 

  \item \textbf{Chapter \ref{chap:unsupervised}:} We introduce a novel method to detect slums in cities that employs freely available medium-resolution satellite imagery and does not require any labels or visual inspection. We demonstrate that deep learning feature extraction applied to medium-resolution imagery and posterior clustering, an unsupervised machine learning method, can outperform traditional supervised methods to detect slums. This experiment addresses Research Question 2 and is the first experiment, to the best of our knowledge, to develop a  pipeline to map slums employing medium-resolution imagery and without the use of field surveys or visual inspection. 
  

  \item \textbf{Chapter \ref{chap:dataset}:} We introduce SlumMapVisionBR, a novel dataset for mapping slums with medium-resolution satellite imagery. This dataset is sixty-five times larger than the main dataset that was previously available to researchers and practitioners in the field. We benchmark this dataset with commonly used machine learning algorithms and show that deep learning performs better than traditional pixel-level classifiers but requires more labelled data. This dataset addresses one of the main gaps identified in our literature review, that the lack of large-scale publicly available datasets is hindering the development of the field. This chapter’s results are related to Research Question 1 as they further demonstrate that freely available medium-resolution imagery can be used to accurately detect slums in cities.
 
  \item \textbf{Chapter \ref{chap:population}:} We develop a novel algorithm to estimate the population living in slums using gridded population data. We also demonstrate that gridded population data can be a cost-effective tool to estimate the population living in slums at city scale. This experiment addresses Research Question 3.

\item \textbf{Chapter \ref{chap:conclusions}:} Summarises the main findings of this thesis and suggests paths for future work.
    
\end{itemize}

In this chapter, we have introduced the topic of slum mapping using machine learning and satellite imagery, the overall contribution and outline of this thesis. We provide a formal definition of slums and how they fit in the frame of the United Nations Sustainable Development Goals. In Chapter \ref{chap:lit_review}, a detailed literature review on the approaches to mapping slums is presented.
\doublespacing
\chapter{Literature Review}
\label{chap:lit_review}

In this chapter, we review the most relevant research on mapping slums with satellite imagery and expose the main gaps in the literature and how they are addressed in this thesis. We start by introducing the efforts to map slums over the years (Section \ref{sec:lit_efforts_slum_mapping}) and discussing the role of passive forms of data collection (Section \ref{sec:lit_role_passive}). We then present the most relevant research using satellite imagery (Sections \ref{sec:lit_techniques_high_res} and \ref{sec:lit_lit_review_med_res}) and the motivation for working with freely available medium-resolution imagery (Section \ref{sec:lit_why_med_res}). Our review shows that studies to date rely heavily on high-resolution imagery and supervised learning. Also, most research is restricted to small areas and models and data are not openly shared with the scientific community. The lack of common datasets, methodologies and metrics makes study comparison challenging, as we discuss in Sections \ref{sec:lit_lack_dataset} and \ref{sec:lit_lack_metrics}. Also, studies do not quantify the population living in slums (Section \ref{sec:lit_estimating_pop}). 
Lastly, in Section \ref{sec:lit_summary}, we discuss how this thesis's contributions relate to the literature's gaps. Details of previous work related to our experiments are discussed in each chapter's “Related Work” section. 

\section{Efforts to Map Slums}
\label{sec:lit_efforts_slum_mapping}
\begin{figure}
\centering
\includegraphics[width=0.9\columnwidth]{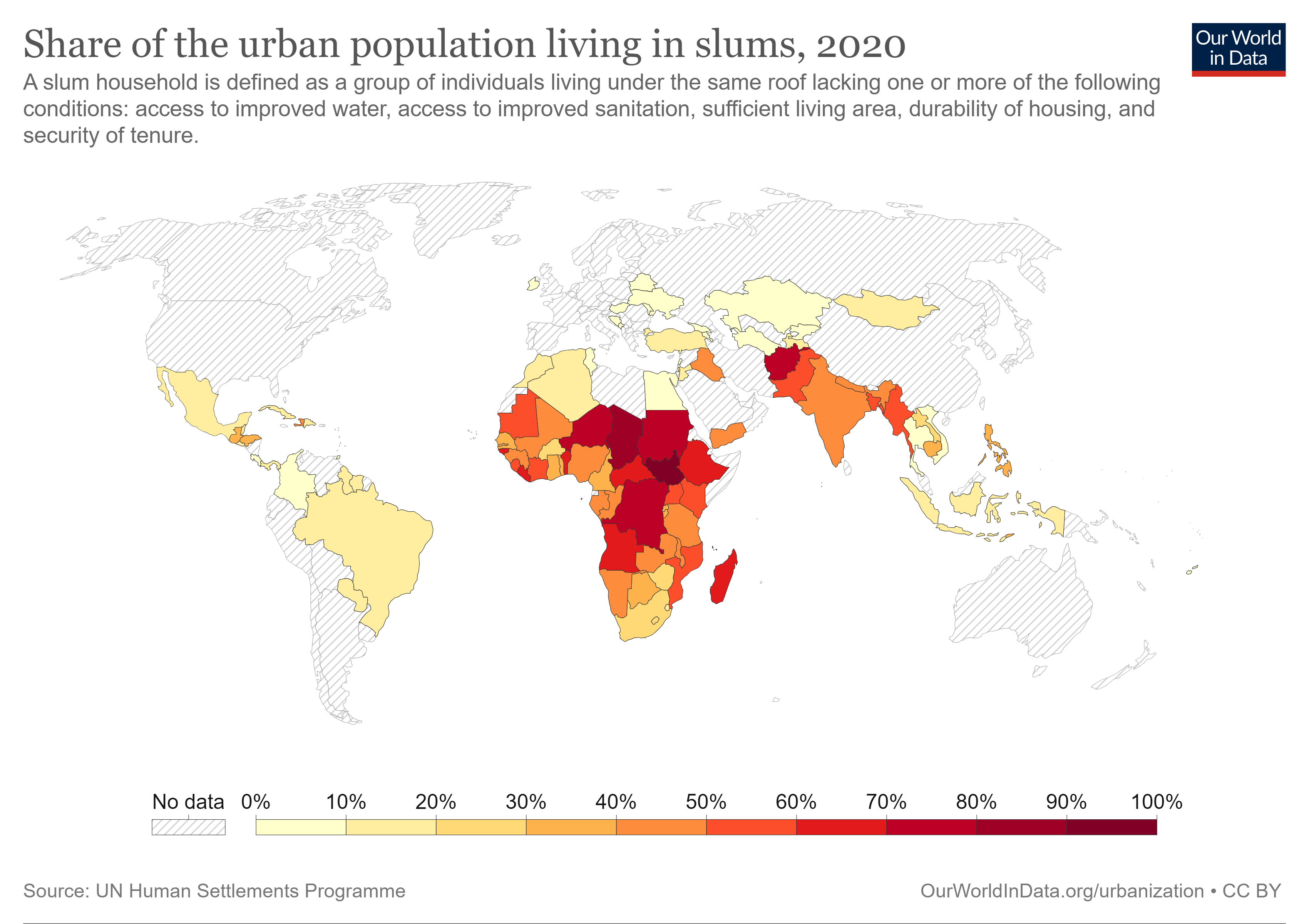} 
\caption{Percentage of the urban population living in slums. \cite{ourworldindataMeasuringProgressSustainable2023}. Information on the percentage of the population living in slums is only widely available at the country level and updated at lengthy intervals.}
\label{fig:proportion_slums}
\end{figure}

\begin{figure}
\centering
\includegraphics[width=0.8\columnwidth]{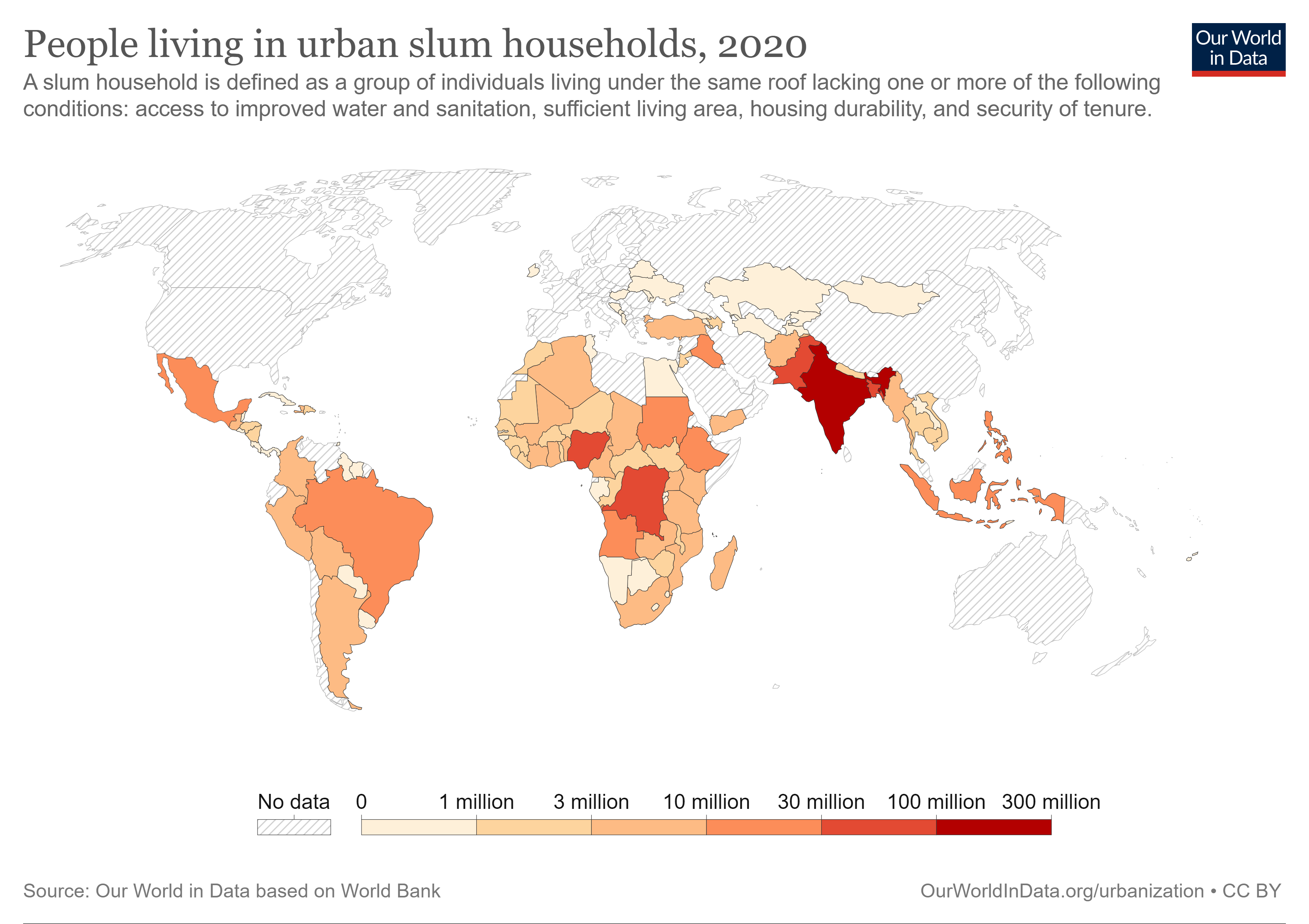} 
\caption{People living in urban slum households. \cite{ourworldindataMeasuringProgressSustainable2023}. Information on the population living in slums is not available for all countries.}
\label{fig:population_slums}
\end{figure}

Over the years, many institutions have tried to keep track of the population living in slums. Between 1996 and 2006, the UN-Habitat and the World Bank collected this data through the Urban Indicators Programme. More recently, these indicators can be accessed through the World Bank Open Data website \cite{worldbankWorldBankOpen2023}, the Sustainable Development Goals Tracker platform \cite{ourworldindataMeasuringProgressSustainable2023}, and the UN-Habitat Urban Indicators Database \cite{un-habitatHousingSlumsInformal2023}. Figure \ref{fig:proportion_slums} and \ref{fig:population_slums} show the data available on the Our World In Data as of 2023, which is dated from 2020. Countries with a very high percentage of the urban population living in slums are concentrated in the African continent (Figure \ref{fig:proportion_slums}), whereas the greatest share of the urban population living in slum households is in Asia (Figure \ref{fig:population_slums}). \par
Most of the information about slums worldwide comes from national census surveys and hence is only available to the public at lengthy intervals and aggregate levels. As a result, most sources only have the percentage of the population living in slums at the country level, which is not ideal, as data in such a coarse format cannot be used to effectively monitor the development and upgrade of slums \cite{kufferSpatialInformationGaps2021}. 

There are initiatives to collect this information at the city level, but they only report a small fraction of the cities in the world. The UN-Habitat City Prosperity Initiative has information on 400 cities \cite{un-habitatCityProsperityInitiative2023}, and the Slum Dwellers International has data on 7,712 slums in 224 cities \cite{slumdwellersinternationalDataPortalSlum2022} as of 2023. However, these initiatives do not provide geographical data associated with the statistics of the locations, nor do they inform us when the data was collected. As a result, there is still a lot of uncertainty about the numbers and location of the slums worldwide.  \par
As we approach the year 2030, the deadline for the Sustainable Development Goals, a robust follow-up and review mechanism for the implementation of the Agenda for Sustainable Development requires a solid framework of indicators and statistical data \cite{unitednationsHomeSDGIndicators2023} that is currently not available for many goals of the Sustainable Development Goals, including Goal 11.1 (Section \ref{sec:SDGs}) related to quantifying the population living in slums. Passive data collection forms, such as satellite imagery and machine learning, may play an important role in providing this framework, as we shall see in the next section. \par

\section{The Role of Passive Forms of Data Collection}
\label{sec:lit_role_passive}
Keeping up-to-date records of the slum areas can be challenging. As mentioned previously, currently, the main source of information about the percentage of the world’s urban population living in the slums comes from housing census surveys, which are labour-intensive, time-consuming and require substantial financial resources \cite{mahabirCriticalReviewHigh2018, burkeUsingSatelliteImagery2021}. Census data are only reported at lengthy intervals that can go from five to ten or more years, causing the information to become obsolete and not suitable to capture the dynamism of slums \cite{mahabirCriticalReviewHigh2018}. For instance, while the average annual urban population change was 2.2\% around the world between 1990 and 2015, the growth experienced in slums was 3.0\% in South-East Asia and 3.9\% in sub-Saharan Africa during the same period \cite{habitatTrackingProgressInclusive2018}. Moreover, the census raw data acquired in field surveys is usually compiled in information products before it is made available to the public, which can reduce the granularity of the data and take extra time \cite{mahabirCriticalReviewHigh2018}. In some countries, information on slums is not available (see Figure \ref{fig:population_slums} for an example of the data available in Our World in Data \cite{ourworldindataMeasuringProgressSustainable2023}).\par
An additional challenge comes with the reluctance of some governments to recognise slums, so they are often excluded from official statistics \cite{habitatTrackingProgressInclusive2018, kufferDigitalizationUrbanDevelopment2020, thomsonHowAccurateAre2022}. As an example, \citet{kufferWeUnderestimateGlobal2019} found that while estimates based on the census data indicate that around three million are living in slum-like conditions in the city of Dar es Salaam in Tanzania, estimates obtained from unmanned aerial vehicle images, household surveys and settlement-level data estimate that five million would be a more correct figure. 

\begin{figure}
\centering
\includegraphics[width=0.90\columnwidth]{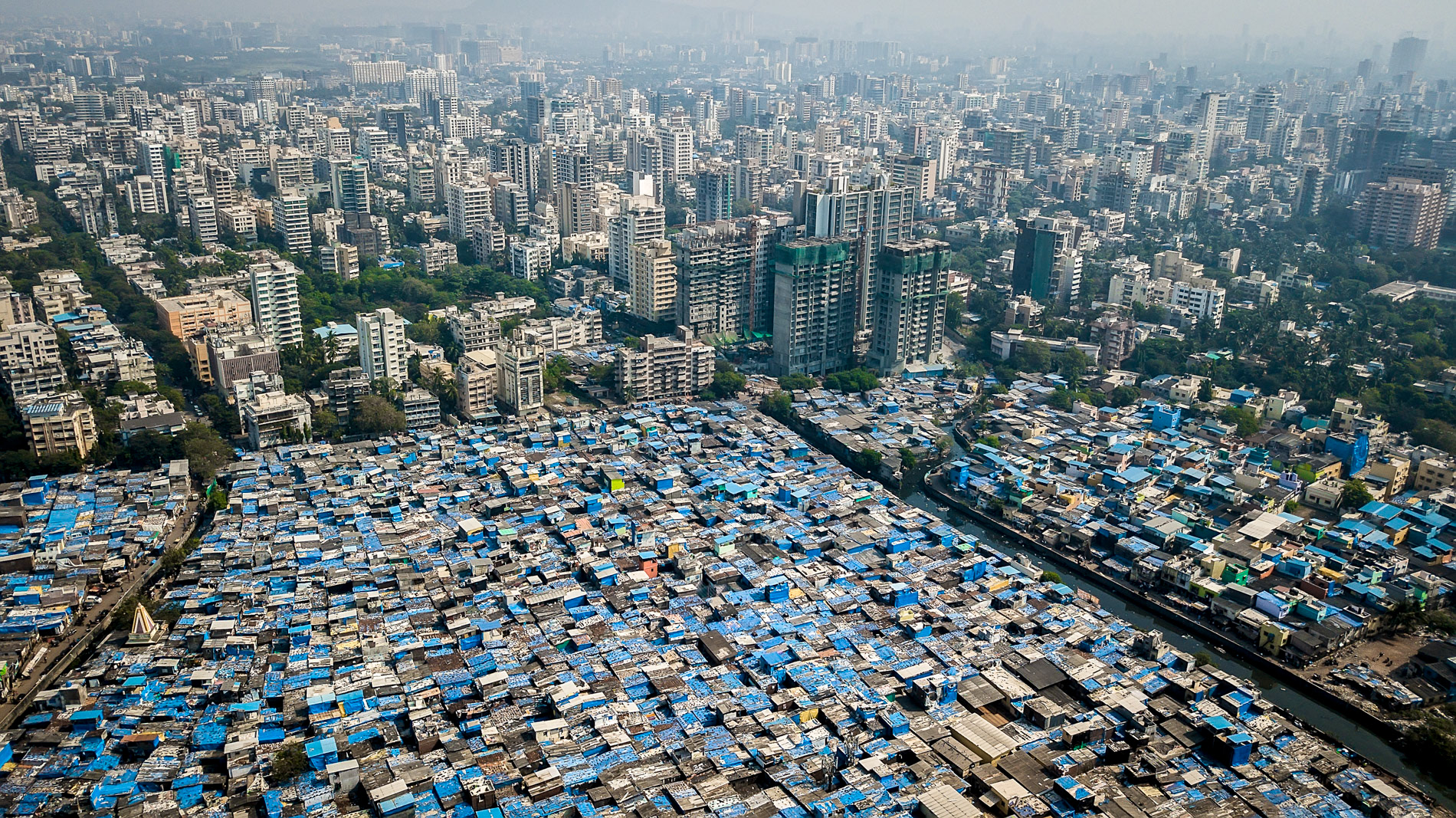} 
\caption{Slums in Mumbai, India. \cite{millerUnequalScenesMumbai2023}. Slums can be aesthetically very different from neighbouring areas; hence, methods that rely on passive visual forms of data collection, such as satellite imagery, can be promising for detecting slums at scale.}
\label{fig:mumbai_from_above}
\end{figure}

Due to the challenges of obtaining up-to-date granular data on the slum population and census under-reporting issues, there is an interest of many stakeholders to reduce or combine the use of field surveys with other forms of data collection \cite{mahabirCriticalReviewHigh2018,gram-hansenMappingInformalSettlements2019}. Given the physical nature of slums and that they often differ substantially from neighbouring areas (see the example of Mumbai in Figure \ref{fig:mumbai_from_above}), researchers have investigated approaches leveraging image processing techniques and satellite imagery to map these settlements \cite{kufferSlumsSpace152016,mahabirCriticalReviewHigh2018}. 

Though the bulk of the work focuses on using satellite imagery, other researchers have investigated alternative methods for mapping slums such as street intersections \cite{cutiniInformalSettlementsSpatial2019}, social media \cite{taubenbockArePoorDigitally2018}, urban street images \cite{ibrahimURBANiUrbanScenes2019}, open-data \cite{mahabirDetectingMappingSlums2020} and volunteered geographic information \cite{taubenbockArePoorDigitally2018}. However, these methods are impaired by the lack of documented information about slums \cite{mahabirDetectingMappingSlums2020}, reduced engagement of the slum population with digital technology \cite{taubenbockArePoorDigitally2018} and data bias, as sources of data, like Open Street Map, are rich in regions in the Global North, but poor in the Global South \cite{kochupillaiEarthObservationArtificial2022}. \par

\begin{figure}
\centering
\includegraphics[width=0.60\columnwidth]{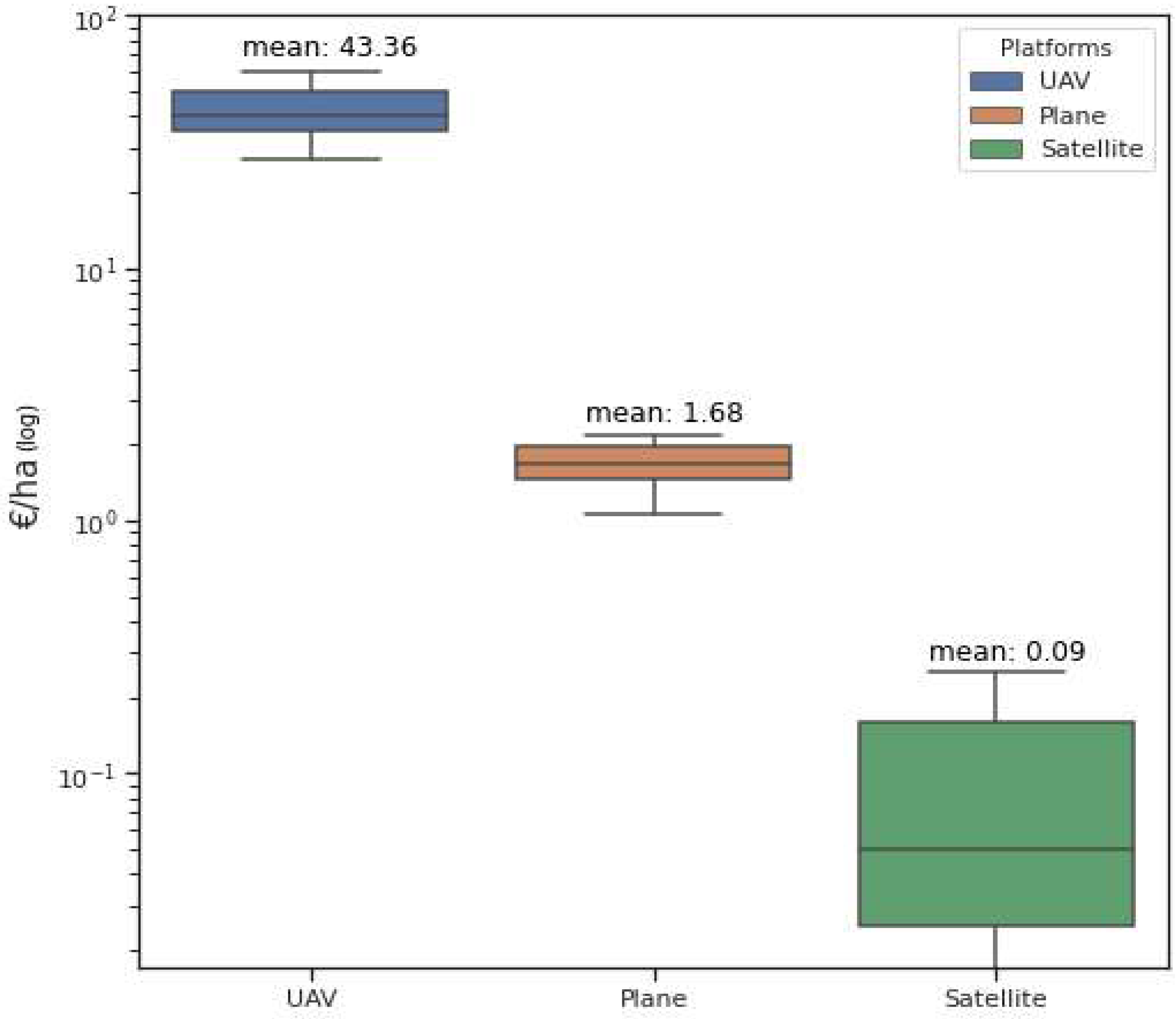} 
\caption{Comparison of the image acquisition cost (Euro per hectare) for unmanned aerial vehicle (UAV), plane and satellite imagery 
\cite{sozziEconomicComparisonSatellite2021}.}
\label{fig:price_imagery}
\end{figure}

On the other hand, satellite imagery has a lot of potential to provide estimates of development progress, as satellites have worldwide coverage and images are constantly being captured \cite{burkeUsingSatelliteImagery2020}. Also, satellite imagery is substantially cheaper than other forms of imagery collection, as it can be seen in Figure \ref{fig:price_imagery}, which has a comparison of the cost in euros per hectare of unmanned aerial vehicle (UAV), plane and satellite imagery \cite{sozziEconomicComparisonSatellite2021}. Medium resolution imagery, that is, imagery with a resolution between four and thirty metres, can even be obtained free of charge through the Sentinel Satellite Missions, sponsored by the European Space Agency (ESA), and the Landsat Missions, provided by the United States Geological Survey (USGS). \par
Moreover, recent advances in computer vision techniques, such as approaches based on deep learning, made it possible to classify images with high accuracy and speed. These factors make the identification of slums using machine learning and satellite imagery promising. Such automated techniques also have the advantage of reducing costs, increasing the frequency of updates and potentially tackling under-reporting and quality issues that may arise in the census collection process \cite{mahabirCriticalReviewHigh2018,leonitaMachineLearningBasedSlum2018}. \par

Still, it is unlikely that passive forms of data collection will completely obviate traditional forms of data collection. Satellite-based approaches will, in all likelihood, amplify rather than replace existing ground-based data collection efforts in most settings \cite{burkeUsingSatelliteImagery2021,jointresearchcentreeuropeancommissionMonitoringSlumsInformal2023} and may be refined with community ground-truthing, local observation \cite{habitatTrackingProgressInclusive2018} and participatory slum mapping \cite{mahabirCriticalReviewHigh2018}. \par
In the next section, we review the approaches used to map slums with satellite imagery. 

\section{Techniques Employed to Map Slums with (Very)-High-Resolution Satellite Imagery} 
\label{sec:lit_techniques_high_res}

\begin{figure}[!b]
\centering
\includegraphics[width=0.95\columnwidth]{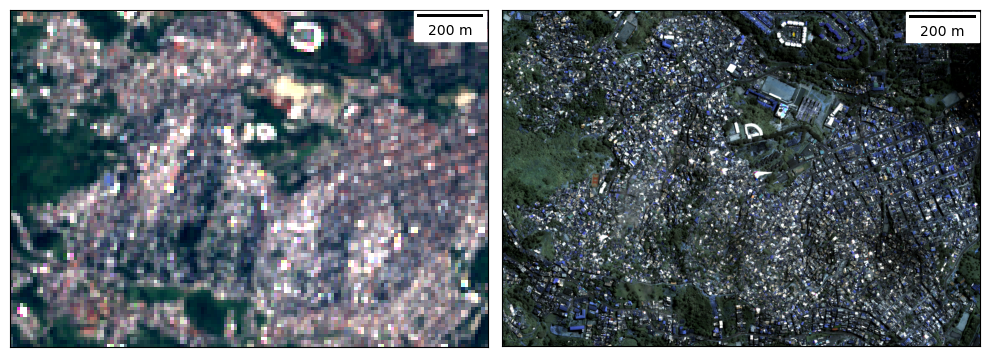} 
\caption{Satellite imagery of the same slum area in Medellín, Colombia, with different spatial resolutions \cite{gram-hansenMappingInformalSettlements2019}. \textbf{Left:} Sentinel-2 image with a ten-metre resolution. \textbf{Right:} \hl{DigitalGlobe (Maxar Technologies) panchromatic image (false colour composite) with a 0.4-metre resolution}.}
\label{fig: comparison_med_res_hi_res}
\end{figure}

For images with (very)-high resolution, a great diversity of techniques have been tested for slum detection, and the reviews made by \citet{kufferSlumsSpace152016} and \citet{mahabirCriticalReviewHigh2018} present an overview of the field until 2015 and 2016, respectively. In this context, very high resolution (also called ground resolution or ground sample distance) refers to images with a spatial resolution of less than four metres, often below one metre, high resolution to resolutions between four and ten metres, medium resolution between ten and thirty metres and low resolution to values above thirty metres per pixel. Freely available medium-resolution imagery is available worldwide through the European Space Agency’s Sentinel missions, imagery with ten metres resolution, and the United States Geological Survey through the Landsat missions, imagery with resolution between fifteen to thirty metres resolution. Figure \ref{fig: comparison_med_res_hi_res} shows the same area in freely available resolution images and very-high-resolution.\par

\hl{A study conducted by} \citet{kufferSlumsSpace152016} \hl{analysed 87 research papers published between 2000 and 2015 on slum mapping. The study revealed that one-third of the papers employed object-based image analysis and that for this technique to work well in high-density slums, a resolution of at least two metres is recommended. The study also compared the accuracy of different methods and found that texture-based techniques were more robust for mapping slums across cities, while pixel-based approaches should be avoided. However, a review by }\citet{mahabirCriticalReviewHigh2018}\hl{ disputes this observation, stating that pixel-based approaches have low variability across studies, making them a recommended method for mapping slums}. \par

\begin{figure}[!b]
\centering
\includegraphics[width=1\columnwidth]{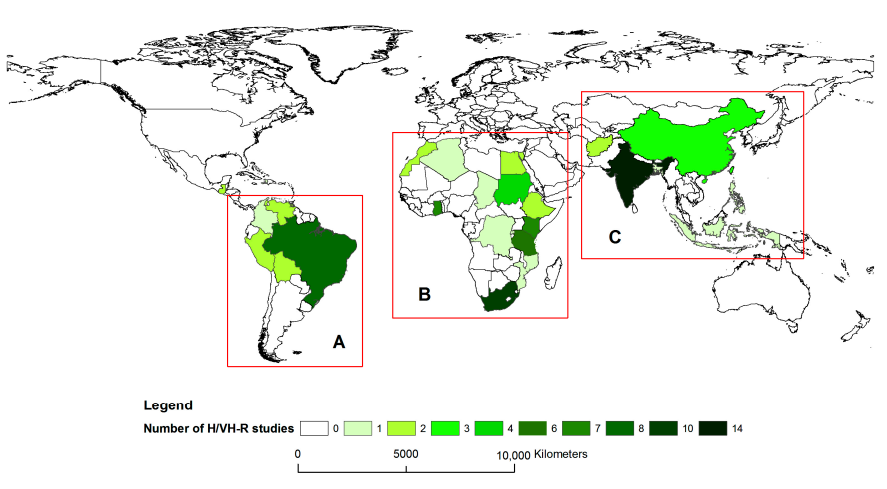} 
\caption{Country-level distribution of studies on slum mapping employing (very)-high-resolution imagery \cite{mahabirCriticalReviewHigh2018}.}.
\label{fig:studies_location_mahabir}
\end{figure}

\citet{mahabirCriticalReviewHigh2018} analysed 72 studies published between 1997, the earliest published study they could find, and 2016. Their work seeks to make a critical review of methods employed as they believe slums are easier to detect in some locations than others, so it would not be fair to compare the accuracy of methods that were applied to different regions. The authors find that the number of studies is highly concentrated in India, Brazil and South Africa (Figure \ref{fig:studies_location_mahabir}). \par

As seen in Figure \ref{fig:population_slums}, India has over 200 million people living in slums, so it makes sense to study that region. However, studies tend to focus on only a few cities, as observed by \citet{matariraTextureAnalysisApproaches2022} in a review of texture analysis approaches for mapping slums. This is partially caused by the lack of labelled data to train models, a topic we will discuss in more detail in Section \ref{sec:lit_lack_dataset} and which we address in Chapter \ref{chap:dataset} of this thesis, where we introduce SlumMapVisionBR, a new benchmark dataset for slum mapping with freely available satellite imagery. Our novel dataset is publicly available and contains data from 116 municipalities in Brazil. It contributes to the efforts to increase the diversity of locations for which techniques for mapping slums can be developed and assessed.

As can be observed in \citet{kufferSlumsSpace152016} and \citet{mahabirCriticalReviewHigh2018}'s reviews, methods to map slums largely fall under the supervised learning umbrella. In machine learning, supervised learning refers to models that are trained with input objects and a desired output value (labels). The training data is processed, building a function that maps new data on expected output values. In the context of slum mapping, \citet{mahabirCriticalReviewHigh2018} distinguishes methods that only use labelled imagery and ones where other sources of data are used (multi-modal methods). \par

For models that only use images, methods can be understood as belonging to one of two groups. In the first one, the analysis is performed at the pixel level and in the second, the classification is done at the tile (also called patch or grid in some studies) level. When the classification is done utilising the direct values of the pixels, it is referred to as “multispectral data” classification. Satellite imagery has many channels that, in the context of remote sensing, are usually referred to as bands. Each band of data provides a record of the amount of energy reflected in a specific portion of the electromagnetic spectrum recorded by the satellite’s sensors. This information is stored and converted to picture format and constitutes what is called “multispectral data”. In multispectral data classification, it is common to stack the values for all bands for each pixel and perform classification using machine learning classifiers such as random forests or support vector machines. For clarity, information about neighbouring pixels is not used in this method. \par
Another common approach is to extract features from the image, both at pixel or tile level. Some of the texture features that have been investigated are local binary pattern, grey-level co-occurrence matrix and lacunarity \cite{ellaComparisonTextureFeature2008a}. Researchers have also analysed the most appropriate choice of parameters when extracting features \cite{kufferExtractionSlumAreas2016,leonitaMachineLearningBasedSlum2018} and the impact of the choice of the classifier that is paired with extracted features \cite{duqueExploringPotentialMachine2017,leonitaMachineLearningBasedSlum2018,gadirajuMachineLearningApproaches2018}. One texture feature extraction approach that stands out is grey level co-occurrence matrix (GLCM) \cite{kufferSlumsSpace152016, mahabirCriticalReviewHigh2018,matariraTextureAnalysisApproaches2022}. This method can be used to analyse the texture of an image by creating a grey-level co-occurrence matrix that calculates how often pairs of pixels with specific values and in a specified spatial relationship occur in an image. Statistics can be derived from the GLCMs and used to classify the pixels in the image.\par
\citet{matariraTextureAnalysisApproaches2022}
analysed 97 papers on slum mapping published between 2000 and 2021 and found that 73\% of them employ grey level co-occurrence matrix, followed by local binary pattern with 14\%, lacunarity (13\%), morphological profiles 8\% and contourlets and gabor filters, both with 5\%. When it comes to the imagery used in studies, they find that Quickbird and Worldview-2 are the most commonly used sources of imagery, the first providing images with high resolution and the second very high resolution (below one meter per pixel). In Table \ref{tab:cost_imagery}, different satellites and their spatial resolution are given. \par

Importantly, \citet{matariraTextureAnalysisApproaches2022} points out that the potential of freely available satellite imagery to map slums has not been largely exploited in the literature. In Chapter \ref{chap:med_res} of this thesis, we address this gap by fairly comparing multispectral data pixel-level classification and texture feature extraction using grey-level co-occurrence matrix on a publicly available dataset of medium-resolution imagery. 
This experiment also allows us to fairly compare the two techniques, something that is relevant to the field as models tend to be employed in different locations and, consequently, results are not comparable \cite{mahabirCriticalReviewHigh2018, burkeUsingSatelliteImagery2020}. \par

Since 2017, similar to what happened in the related task of remote sensing image scene classification \cite{chengRemoteSensingImage2020}, the research on slum mapping using satellite images also started investigating the potential of using supervised learning using deep learning.  
Different architectures have been experimented with, most notably convolutional neural networks for image classification (classification at the patch-level) \cite{bellLocatingInformalUrban2020,mbogaDetectionInformalSettlements2017,gadirajuMachineLearningApproaches2018,starkDetectingChallengingUrban2023} and U-Net convolutional neural networks for image segmentation (classification at the pixel level) \cite{wangDeprivationPocketsLens2019,ansariIdentifyingInformalSettlements2020,starkSatelliteBasedMappingUrban2020, dufitimanaLeveragingPotentialConvolutional2023}. \par
\hl{For context,} convolutional neural networks can be defined as a type of neural network that takes advantage of the spatial structure in images by applying a set of filters that scan the image in a sliding window fashion, detecting local patterns and features. Each filter responds to a specific pattern or feature, such as edges, corners, or shapes, and produces an output signal that is used to create a feature map. The feature maps from multiple filters are then combined using a nonlinear activation function, pooling, or normalisation to produce the final output. The configuration of the number of filters, activation function, pooling and other details of the neural network is referred to as the network architecture. In the case of U-Net, the filters are layered in such a fashion that there is a process of downsampling the feature maps and upsampling them so that the final output has the same dimensions as the original image, allowing for a pixel-level classification. Convolutional neural networks can be used for image classification (tile-level) and image segmentation (pixel-level), and the choice depends on the computing capacity, technical expertise, and granularity of the data available for training the models. \par

However, no single architecture has emerged as a favourite as researchers working on slum mapping do not tend to share their data, models or code, which makes integration of new findings and reproducibility of results challenging. In fact, deep learning has not obviated other traditional methods of image classification in slum mapping, as becomes apparent in recent reviews on techniques for slum mapping using satellite imagery \cite{ambugaduIdentifyingInformalSettlements2022} and more specific reviews on feature extraction methods \cite{matariraTextureAnalysisApproaches2022} and object-based methods \cite{mudauMappingAssessmentHousing2023} for mapping slums with satellite imagery.\par
As mentioned, the majority of research on slum mapping is focused on supervised learning, which requires labels for model training. On the other hand, unsupervised learning is a type of machine learning where the algorithm is not provided with labelled data, and its objective is to discover the underlying patterns or structures within the given dataset. Due to the lack of labelled data to train slums, it would be desirable to explore such methods for slum mapping; however, the literature lacks research that investigates that. An exception is the study by \citet{blockUnsupervisedDeepLearning2017}, who extracted features from very-high-resolution satellite imagery using deep learning and subsequently clustered them, an unsupervised approach, for identifying socio-economic deprived areas. Even though \citet{blockUnsupervisedDeepLearning2017}’ work is restricted to only one city, Mumbai, it suggests that unsupervised methods may be useful in identifying deprived areas. In Chapter \ref{chap:unsupervised}, we further investigate the potential of unsupervised learning by proposing a novel method to detect slums in cities that employ
freely available medium-resolution satellite imagery and does not require any labels or visual inspection.\par
Regarding the satellite imagery used in studies, \citet{ambugaduIdentifyingInformalSettlements2022} analysed 21 papers published between 2010 and 2021 on slum mapping with satellite imagery and found that only three employed freely available medium-resolution (either Sentinel or Landsat data). The lack of studies using this data with this spatial resolution had already been noted by \cite{matariraTextureAnalysisApproaches2022}. In fact, all studies mentioned above employed high or very-high-resolution imagery. The focus of this thesis is to investigate the potential of freely available medium-resolution imagery for slum mapping, and in the next section, we discuss current research using imagery with medium resolution. \par

\section{Research using Medium Resolution Imagery}
\label{sec:lit_lit_review_med_res}

Medium-resolution satellite imagery has been successfully used in many environmental applications \cite{mahdaviRemoteSensingWetland2018, phiriSentinel2DataLand2020}, yet, its applicability to mapping slums is still largely unexplored \cite{matariraTextureAnalysisApproaches2022}. \hl{As mentioned in the previous section, until 2015, most researchers employed imagery with very-high-resolution in their studies} \cite{kufferSlumsSpace152016, mahabirCriticalReviewHigh2018}. Nevertheless, since 2017, some researchers have started studies to map deprived communities using freely available medium-resolution imagery, that is, imagery with a resolution of ten meters or less.  \par

Regarding studies using freely available medium-resolution imagery,  \citet{wurmExploitationTexturalMorphological2017} investigated the impact of the choice of hyper-parameters in feature extraction paired with a random forest classifier and \citet{vermaTransferLearningApproach2019}  trained a deep learning model with Sentinel-2A images with ten metres resolution.  
However, both \citet{wurmExploitationTexturalMorphological2017} and \citet{vermaTransferLearningApproach2019} performed their experiments with data from Mumbai in India, which is still a minimal sample considering the number of cities around the world where inhabitants live in slums. Moreover, data and code were either not openly shared or were only partially shared, and, as a result, studies are not reproducible. \citet{wurmSemanticSegmentationSlums2019} investigated the potential of transferring models trained with very-high-resolution imagery to medium-resolution and found that models trained with that approach tend to outperform models trained with medium-resolution imagery directly. However, imagery with very high resolution is cost-prohibitive for non-governmental organisations or governments in the developing world, as will be discussed in the next section. \par
\citet{gram-hansenMappingInformalSettlements2019} released a dataset of high-resolution and medium-resolution data and evaluated the performance of multispectral data classification on medium-resolution data and deep learning neural networks on the very-high-resolution imagery. Their experiments are a landmark in the field, as they are the first authors, to the best of our knowledge, to release a dataset for the task of slum mapping. However, their experiments were conducted on MATLAB, which is not ideal, as it is proprietary software that requires licenses. Also, it can not easily be scaled to larger areas. Moreover, the authors only evaluated the performance of one technique on the dataset. It would have been desirable to evaluate the performance of texture feature extraction, such as of grey-level co-occurrence matrix, which has been found to work particularly well for mapping slums in very-high-resolution data but which had never been studied on medium-resolution data \cite{matariraTextureAnalysisApproaches2022}. As mentioned in the previous section, we address this gap in the literature in Chapter \ref{chap:med_res}. \par
As pointed out by \cite{pengMappingSlumsMumbai2023}, given the minimal studies on mapping slums with freely available satellite imagery, there is space for research on accurate and efficient slum mapping
using medium-resolution imagery at a city-wide scale. The development of machine learning methodologies that can be used with freely available medium-resolution to detect slums and estimate the population living in them is the focus of this thesis.\par
In the next section, we further expand on the reasons why medium-resolution is important for allowing larger-scale studies. 

\section{Why Freely Available Medium-Resolution Imagery?}
\label{sec:lit_why_med_res}

Most of the research in slum mapping to date employs remote sensing, especially high-resolution and very high-resolution satellite imagery. High-resolution images provide more detailed information about the areas (see Figure \ref{fig: comparison_med_res_hi_res} for a comparison of an area in Medellín, in Colombia), but it is also associated with a higher acquisition and associated computation costs \cite{kufferSlumsSpace152016, cornebiseOpenHighResolutionSatellite2022}. In Table \ref{tab:cost_imagery}, we show different satellites and the cost per hectare. As an example, the area of Mumbai in India is 603 km\(^2\) (60,300 hectares). Even if using medium-resolution imagery, for instance, Dove (Planet) with three metres resolution and a cost per hectare of 0.012 dollars, the total cost would be over 700 dollars for Mumbai only. The cost for an entire region, country or continent is therefore prohibitive, especially for non-governmental organisations and developing countries \cite{gram-hansenMappingInformalSettlements2019}. \par

\begin{table}[!b]
\centering
\begin{tabular}{ccccccc}
\multirow{2}{*}{} &
  \begin{tabular}[c]{@{}c@{}}Spatial \\ resolution\end{tabular} &
  \begin{tabular}[c]{@{}c@{}}Revisit \\ time\end{tabular} &
  \begin{tabular}[c]{@{}c@{}}Minimum \\ order area\end{tabular} &
  \begin{tabular}[c]{@{}c@{}}Price \\ per unit\end{tabular} &
  \begin{tabular}[c]{@{}c@{}}Data \\Volume\end{tabular} \\
                         & \textit{m}  & \textit{days} & \textit{ha}                                                               & \textit{\$ ha-1} & \textit{KB ha-1} \\

\hline
                         
\textbf{Landsat-7/8}     & \textbf{15} & \textbf{8}  & \textbf{\begin{tabular}[c]{@{}c@{}}3 700 000 \\ (one scene)\end{tabular}} & \textbf{0}       & \textbf{0.5}     \\
\textbf{Sentinel-2}      & \textbf{10} & \textbf{5}  & \textbf{\begin{tabular}[c]{@{}c@{}}1 200 000 \\ (one scene)\end{tabular}} & \textbf{0}       & \textbf{0.63}    \\
\textbf{Dove   (Planet)} & 3           & 1           & 10 000                                                                    & 0.012            & 8                \\
\textbf{RapidEye}        & 5           & 5.5         & 10 000                                                                    & 0.012            & 4                \\
\textbf{Spot-6/7}        & 1.5         & 1           & 10 000                                                                    & 0.045            & 8                \\
\textbf{Kompsat-2}       & 1           & 6           & 2 500                                                                     & 0.055            & 20               \\
\textbf{Deimos-2}        & 0.75        & 2           & 10 000                                                                    & 0.06             & 50               \\
\textbf{Kompsat-3}       & 0.7         & 3           & 2 500                                                                     & 0.11             & 50               \\
\textbf{Kompsat-3A}      & 0.55        & 3           & 2 500                                                                     & 0.16             & 100              \\
\textbf{Pleiades-1A/1B}  & 0.5         & 1           & 10 000                                                                    & 0.213            & 100              \\
\textbf{GeoEye-1}        & 0.5         & 3           & 10 000                                                                    & 0.275            & 100              \\
\textbf{WorldView-2/3/4} & 0.3-0.5     & 1           & 10 000                                                                    & 0.275            & 130           \\
\hline
\end{tabular}

\caption{Spatial resolution, revisit time and cost of imagery acquisition for different satellites. \cite{sozziBenchmarkSatellitesImage2018}.}
\label{tab:cost_imagery}
\end{table}

\begin{figure}
\centering
\includegraphics[width=0.80\columnwidth]{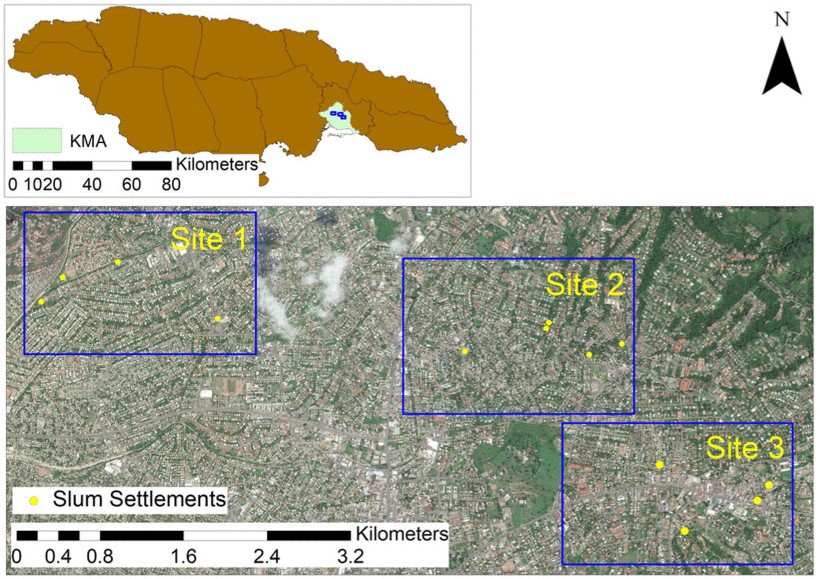} 
\caption{Tiles analysed by \citet{williamsMappingUrbanSlum2020}. The tiles are from Kingston, Jamaica (0.5m resolution). Site 1 was used for training, and Sites 2 and 3 for testing.}
\label{paper_area_2}
\end{figure}

\begin{figure}
\centering
\includegraphics[width=1\columnwidth]{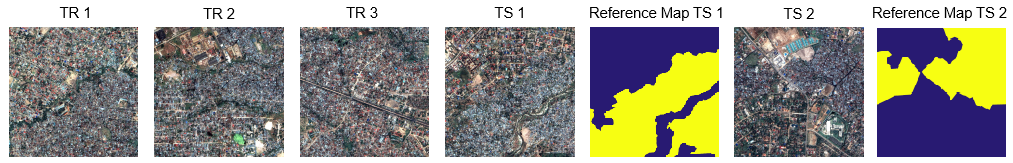} 
\caption{Tiles analysed by \citet{perselloDeepFullyConvolutional2017}. The tiles were obtained from the Quickbird image (0.6m resolution) of Dar es Salaam, Tanzania. TRs 1–3 are used for training and TS1-2 for testing.}
\label{paper_area_3}
\end{figure}

\begin{figure}
\centering
\includegraphics[width=0.90\columnwidth]{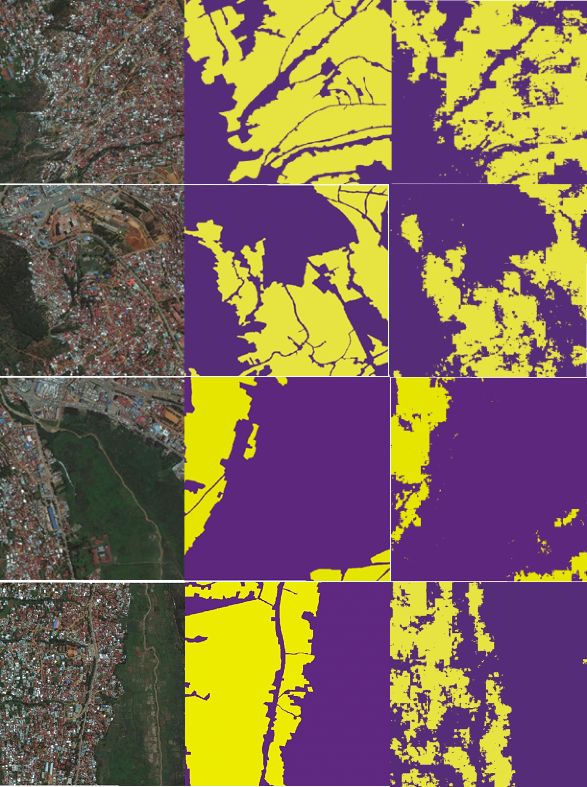} 
\caption{\textbf{Left:} Tiles analysed by \citet{dufitimanaLeveragingPotentialConvolutional2023}. The tiles were obtained from Kigali, Rwanda's imagery (0.65-metre resolution). \textbf{Middle:} Ground-Truth/Reference Map obtained with local authorities. \textbf{Right:} Model prediction. Areas in purple denote non-slum areas and in yellow, slum areas.}
\label{paper_area_4}
\end{figure}

Most academic work in the area of slum mapping has limited funding for purchasing high-resolution imagery and so when (very)-high-resolution imagery is employed, projects tend to be very limited in the area that they cover  \cite{mahabirCriticalReviewHigh2018,kufferDigitalizationUrbanDevelopment2020, kufferSlumsSpace152016}. 
In the review conducted by \cite{kufferSlumsSpace152016}, they found that 94\% of studies covered only a city or an even smaller area (24\% of the papers only analysed one settlement, 8\% a district, 34\% only a fraction of a city and 28\% a city). Not all papers clearly demonstrate the areas where methods were applied. Figures \ref{paper_area_2}, \ref{paper_area_3}, and \ref{paper_area_4} show examples of the areas covered in different studies.


The limited area covered in studies also means that researchers need to resort to training and testing their models in the same location and only in a fraction of these already small areas. Also, due to the imbalance of this problem, that is, due to slums only being present in a fraction of the total urban area, researchers tend to carefully select the areas where they will test their models to be areas that contain a significant number of slums (Figure \ref{paper_area_3} shows the reference map for the tiles used for testing in \cite{perselloDeepFullyConvolutional2017}).

Another issue with processing imagery with high resolution is the computing resources needed for processing this kind of data \cite{kufferScopeEarthObservationImprove2018}. As it can be observed in Table \ref{tab:cost_imagery}, the data volume grows substantially and can be sixteen times larger when moving from, for example, Landsat, which has a resolution of fifteen meters and a data volume of 0.5 KB per hectare, to Dove (Planet) with three metres resolution and with a data volume of 8 KB per hectare. 

The city and urban regional scale are important stepping stones for building a global slum inventory \cite{kufferSlumsSpace152016, kufferSpatialInformationGaps2021} and due to the costs of acquiring and processing satellite imagery, freely available medium-resolution, such as the one made available by the European Space Agency (Sentinel Missions) and the United States Geological Survey (Landsat Missions) are the most viable option. Freely available imagery also has the advantage of being publicly available, which could help address the lack of datasets to develop and assess techniques for mapping slums with satellite imagery. We discuss this topic in the next section.

\section{Lack of Standard Data for Mapping Slums}
\label{sec:lit_lack_dataset}

As mentioned in Section \ref{sec:lit_efforts_slum_mapping}, most of the information on slums comes from official census data and is only available at aggregated national levels, so the data cannot be used to train machine learning models directly \cite{kufferSpatialInformationGaps2021}. Consequently, most researchers operating in this field opt for generating their own ground-truth labels, as in \cite{vermaTransferLearningApproach2019}, engaging in field surveys \cite{kufferExtractionSlumAreas2016} or partnering with institutions, such as nongovernmental organisations that work on improving slum dwellers, and that have labelled data \cite{gram-hansenMappingInformalSettlements2019,leonitaMachineLearningBasedSlum2018,kufferExtractionSlumAreas2016}. \par
Labelling data is very time and resource-consuming, and many researchers can feel protective of their data. Moreover, slum mapping has historically been done, for the most part, using object-based methods, and these methods require imagery with at least a two-metre resolution. As a result, most researchers employed imagery with at least that resolution. This imagery is not available for free (Table \ref{tab:cost_imagery}) and, therefore, cannot be openly and freely shared with the research community without explicit agreement due to legal constraints.\par
These factors contribute to a situation where no standard dataset exists for mapping slums with satellite imagery. Standard datasets such as the MNIST, ImageNet and CIFAR-10 play a very important role in the calibration and testing of computer vision techniques \cite{yehSustainBenchBenchmarksMonitoring2021}, but the same standardised data is not available for mapping slums \cite{starkSatelliteBasedMappingUrban2020,kochupillaiEarthObservationArtificial2022}. The lack of a standardised dataset for mapping slums has been detrimental to the field. Due to datasets having imagery captured by different satellites, with different resolutions, for distinct locations, no common methodology for splitting the data and assessing results has emerged, making study comparison challenging \cite{mahabirCriticalReviewHigh2018, burkeUsingSatelliteImagery2020} and impossible to gauge current best practices in the field.  \par
With regards to publicly available data, the IDEAMAPS Network is an effort to develop and maintain an “Integrated DEprived Area MAPping System” and while it aims at leveraging the strengths of existing silo-ed approaches to slum area mapping, it is yet to create a public repository of data on slums \cite{ideamapsData2023}. \citet{kufferSpatialInformationGaps2021} compiled a list of open datasets that provide the location and characteristics of deprived areas, but none of them include satellite imagery and have persistent links. To the best of our knowledge, only \citet{gram-hansenMappingInformalSettlements2019}, \citet{bayleCaseStudyMapping2020}, and \citet{vermaTransferLearningApproach2019} have done work on mapping slums with satellite imagery and made their data publicly available. 
In the case of \citet{bayleCaseStudyMapping2020} and \citet{vermaTransferLearningApproach2019}, only one location was analysed (Mumbai), and the data shared does not include the imagery, just polygons with slum locations, in the case of \citet{bayleCaseStudyMapping2020}, and a script on GitHub, in the case of \citet{vermaTransferLearningApproach2019}. The dataset shared by \citet{gram-hansenMappingInformalSettlements2019} is larger in its coverage and was used in some of our experiments (Chapters \ref{chap:med_res} and \ref{chap:unsupervised}) before we introduced SlumMapVisionBR (Chapter \ref{chap:dataset}). \par
However, none of these datasets became a standard, perhaps because of the limitations in the areas they cover (case of \citet{bayleCaseStudyMapping2020} and \citet{vermaTransferLearningApproach2019} ’s data) or due to being shared in a sub-optimal format, such as a Google Drive folder, as opposed to through persistent links. As a result, there is virtually no dataset for the task of mapping slums with satellite imagery \cite{kochupillaiEarthObservationArtificial2022, kufferSpatialInformationGaps2021}. In this thesis, we sought to contribute to filling this gap in the literature by making our SlumMapVisionBR dataset publicly available. \par
Studies in slum mapping are not comparable due to the lack of a standard dataset and different metrics used to report results. The next section discusses the metrics used in the literature on slum mapping with machine learning and satellite imagery.

\section{Metrics used to Report Results}
\label{sec:lit_lack_metrics}

The most common metric used to evaluate results so far has been accuracy, \hl{also known as overall or total accuracy}. In a multi-class problem, it can be defined with the Equation \ref{exp:accuracy_multiclass}, where \(n_{ii}\) is the number of pixels/patches of class\(_{i}\) predicted to belong to class\(_{i}\), \(n_{classes}\) is the number of different classes and \(t_{i}\) is the total number of pixels/patches of class\(_{i}\) in the ground-truth data.

\begin{equation} 
\label{exp:accuracy_multiclass}
Accuracy_{multi-class} = \frac{\sum_{i} n_{ii}}{\sum_{i} t_{i}}\end{equation}

When treating the problem of slum mapping as a binary problem, that is, assigning all other possible classes (vegetation, water, formal buildings) as non-slums, accuracy can be expressed as in Equation \ref{exp:accuracy}. \(TP\), \(FP\), \(TN\) and \(FN\) stand for true positive, false positive, true negative and false negative, respectively. For clarity, in this scenario, \(TP\) means a pixel/patch labelled as a slum in the ground-truth data and correctly classified as a slum by the model.

   \begin{equation} 
   \label{exp:accuracy}
   Accuracy_{binary}= \frac{TP+TN}{TP+TN+FP+FN}
   \end{equation}

\begin{figure}
\centering
\includegraphics[width=0.70\columnwidth]{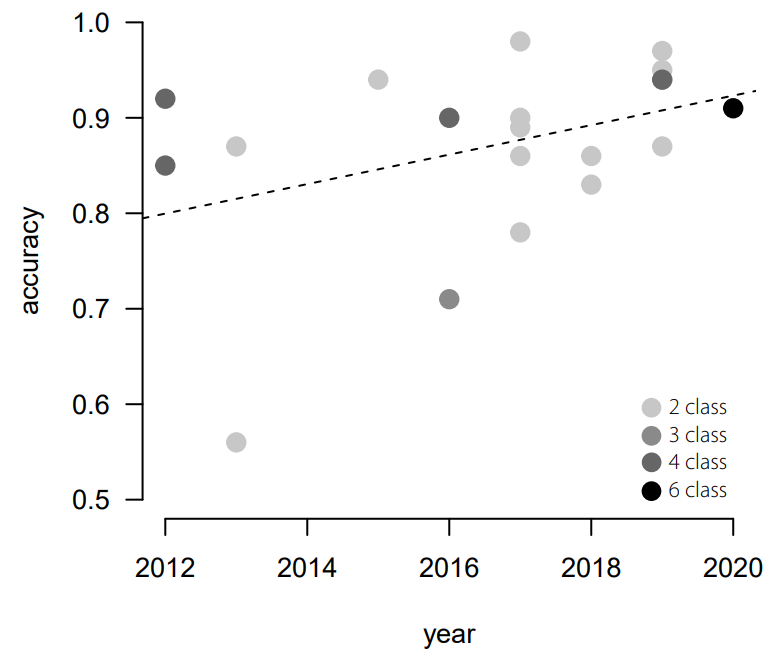} 
\caption{Performance of satellite-based approaches to measuring informal settlements \cite{burkeUsingSatelliteImagery2020}.}
\label{fig:accuracy_evolution_burke}
\end{figure}

Figure \ref{fig:accuracy_evolution_burke} presents the accuracy of different studies on slum mapping until 2020 \cite{burkeUsingSatelliteImagery2020}. \par
As can be observed in these figures, the accuracy for the task has been high, above 0.80. However, without knowing the percentage of slums in the imagery, it can be hard to make sense of what this number actually means in terms of the model’s ability to detect slums correctly. The problem lies in the fact that accuracy gives equal importance to all classes. For example, if 80\% of pixels in an image are non-slum and a classifier identifies all pixels as non-slum (completely failing to detect slums), the accuracy would still be 80\%. As observed by \cite{flachPrecisionRecallGainCurvesPR2015}, an overabundance of negative examples is a common phenomenon in many fields of machine learning, and accuracy may not be a sensible evaluation measure in such situations. \par
An alternative is to report the results using metrics that do not consider true negative (\(TN\)) results, such as precision (Equation \ref{exp:precision}), \hl{known in the remote sensing literature as user's accuracy or commission errors}, and recall (Equation \ref{exp:sensitivity_recall}), \hl{commonly known as producer's accuracy or commission error.}

   \begin{equation} 
   \label{exp:precision}
   Precision= \frac{TP}{TP+FP}
   \end{equation}

\begin{equation} 
   \label{exp:sensitivity_recall}
   Sensitivity/Recall= \frac{TP}{TP+FN}
   \end{equation}

Researchers have also employed the F1-score (Equation \ref{exp:f1score}) and \hl{Cohen's Kappa to assess the quality of results} (Equation \ref{exp:kappa}).

\begin{equation} 
   \label{exp:f1score}
   F1_{score}= \frac{2 TP}{(2 TP+FP+FN)}
   \end{equation}

\begin{equation} 
   \label{exp:kappa}
   Kappa = \frac{(2*(TP*TN-FN*FP))}{((TP+FP)*(FP+TN)+(TP+FN)*(FN+TN))}
   \end{equation}


When performing pixel-level classification, researchers also used intersection over union (IoU) and mean Intersection over Union (mean IoU) to assess results \cite{longFullyConvolutionalNetworks2015}. Equation \ref{exp:IOU_multiclass} shows the expression for calculating the intersection over union for a multi-class problem and Equation \ref{exp:IOU_binary} for a binary problem. From Equations \ref{exp:f1score} and \ref{exp:IOU_binary}, it is possible to see that F1\(_{score}\) and Intersection over Union are different, but that they are correlated.

   \begin{equation} 
   \label{exp:IOU_multiclass}
   Intersection~over~Union_{multiclass}= \frac{\sum_{i} n_{ii}}{(t_{i}+\sum_{j}n_{ji}-n_{ii})}
   \end{equation}

   \begin{equation} 
   \label{exp:IOU_binary}
   Intersection~over~Union_{binary}= \frac{TP}{(TP+FP+FN)}
   \end{equation}

The mean Intersection over Union (mIoU) takes the average of all classes present in the imagery:

   \begin{equation} 
   \label{exp:mIOU}
   Mean~Intersection~over~Union= \frac{1}{n_{classes}}\frac{\sum_{i} n_{ii}}{(t_{i}+\sum_{j}n_{ji}-n_{ii})}
   \end{equation}


 \par

Yet, introducing new metrics to evaluate results did not completely solve the problem of truly assessing the ability of models to detect slums, as the percentage of slums in an image can impact metrics, as observed by \cite{starkSlumMappingImbalanced2019}. That means that depending on the percentage of slums in the training and testing data, the metrics can change substantially \cite{flachPrecisionRecallGainCurvesPR2015}. We believe one possible solution to this is sharing data and code openly and, whenever possible, confusion matrices and visualisations of predictions.\par
While the detection of deprived areas utilising satellite imagery represents progress towards generating indicators of development, a review of the literature on the topic shows that estimating the population living in the areas detected as deprived is essential for this information to be useful to the wider community \cite{kufferDigitalizationUrbanDevelopment2020,kufferWeUnderestimateGlobal2019}. This is the topic of our next section.

\section{Estimating the Population Living in Slums}
\label{sec:lit_estimating_pop}

From the literature on mapping deprived communities, it becomes clear that the challenge goes beyond detecting the location of these communities. For the information to be useful for the variety of stakeholders involved in slum upgrading and provision of services, estimates of the population living in the areas identified as deprived need to be provided \cite{sliuzasAssessingQualityGlobal2017,kufferWeUnderestimateGlobal2019,kufferDigitalizationUrbanDevelopment2020, kufferSpatialInformationGaps2021}.\par
Though slum population estimation is important for society, it has received limited attention from the computer science community. In 2012, \citet{veljanovskiObjectBasedImageAnalysis2012} employed traditional object-based image analysis of very-high-resolution imagery for estimating the population living in Kibera, a very well-studied slum in Nairobi, Kenya. In 2013, \citet{kitDefiningBullEye2013} adopted automatic line detection and lacunarity algorithms and very high resolution for estimating the population in Hyderabad, India. Between 2014 and 2018, The “Modelling and forecasting African Urban Population Patterns for vulnerability and health assessents” (MAUPP) project produced population maps of 48 cities in Africa using as an input very-high-resolution satellite imagery and OpenStreetMap \cite{grippaImprovingUrbanPopulation2019}. In 2020, researchers explored the potential of convolutional neural networks to classify very-high-resolution satellite imagery of slums per level of occupancy \cite{klemmerPopulationMappingInformal2020}. \par
However, similar to slum detection, research is limited in the areas they cover due to the use of expensive, very high-resolution imagery. Also, interaction with the local community, as seen in \cite{kufferWeUnderestimateGlobal2019,klemmerPopulationMappingInformal2020}, is desirable, but models that require the collection of field survey data as input are bound to be limited in scope due to the costs involved. A cost-effective alternative would be to use gridded population data to estimate the population living in slums. \par
\begin{figure}
\centering
\includegraphics[width=0.90\columnwidth]
{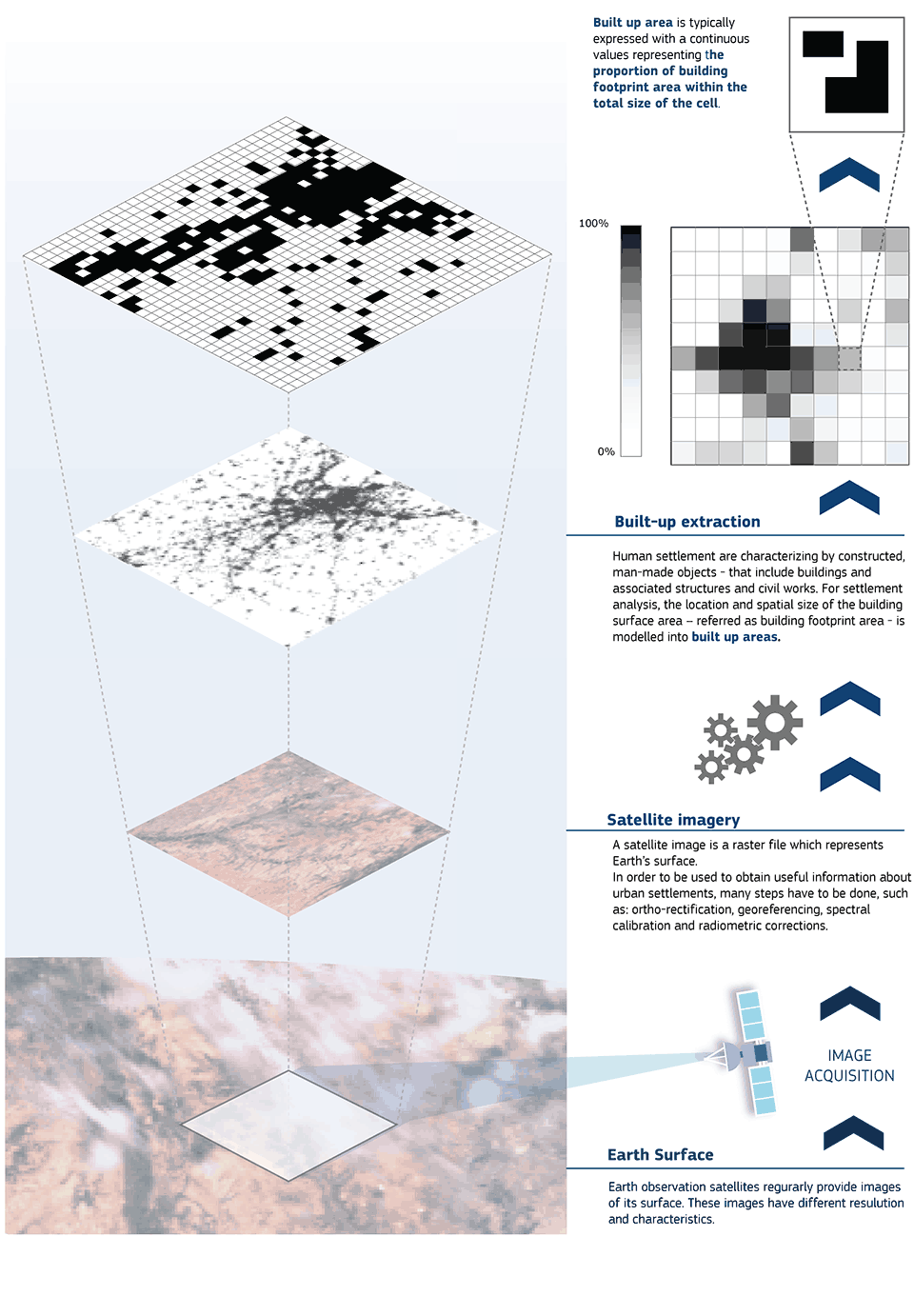} 
\caption{General methodology behind Global Human Settlement Layer Data \cite{europeancommissionGlobalHumanSettlement2023}.}
\label{fig:ghl_methodology}
\end{figure}

Gridded population data are freely available and consist of a raster file with values that represent the number of people living in a small square area, also called a grid, with a resolution that can go from a 3 arc-second (100 m) to 30 arc-second (1 km) depending on the gridded population data of choice. Gridded population data are generated by complex models that employ many parameters such as information on roads, land cover, built structures, cities or urban areas, infrastructure, environmental data, protected areas, water bodies and, in some cases, night-time lights \cite{trendsLeavingNoOne2020} to disaggregate population projections and census data in a top-down approach. Examples of gridded population data are the WorldPop and LandScan datasets. The Global Human Settlement Layer is generated similarly to gridded population data, but instead of population, the values in the data represent the total built-up area (see Figure \ref{fig:ghl_methodology} for an illustration of the methodology involved in generating the Global Human Settlement Layer). \par

Until 2019, to the best of our knowledge, no one had attempted to use Gridded Population Data to estimate the population living in slums. However, some researchers investigated the possibility of using a Global Human Settlement Layer to estimate the built-up area in slums. \citet{kemperCountrywideMappingMonitoring2015} investigated the agreement between the built-up area in the Global Human Settlement Layer and reference data obtained by processing very-high-resolution imagery in five locations in South Africa that contain slums. The researchers found overall accuracies range from 80\% to 94\% with Durban, Pretoria and Johannesburg in a group around 80\% and Rustenburg and 
Thohoyandou above 90\%. 
\citet{sliuzasAssessingQualityGlobal2017} conducted a follow-up study that sought to check the agreement between the percentage of the built-up area found using very-high-resolution imagery and the Global Human Settlement Layer. The researchers investigated that in seven sample areas in Kampala (Uganda) with a dimension from 0.37 to 1.94 km2. The authors found 61\% agreement when only looking at the presence or absence of buildings, an approach similar to \citet{kemperCountrywideMappingMonitoring2015}, but when it comes to percentage built-up area the authors use a qualitative method and find some disagreement between the two sources of data. In the case of Bwaise, an area of 0.37 with high-density slums, researchers found that the Global Human Settlement Layer tended to underestimate the proportion of un-built or low-density cells. Yet, the sample area investigated is small and no attempt was made to quantify the total difference in built-up area for the investigated areas. These are encouraging results as they suggest that there is an agreement between the Global Human Settlement Layer and the reference data generated using very-high-resolution imagery. \par
Motivated by the work of \citet{kemperCountrywideMappingMonitoring2015} and \citet{sliuzasAssessingQualityGlobal2017} with the Global Human Settlement Layer, we set up to investigate the potential of using gridded population data to estimate the population living in slums. We describe our experiments with the WorldPop and LandSat gridded population data to estimate the population living in metropolitan São Paulo in Chapter \ref{chap:population}.\par 
Next, we summarise the literature gaps identified in this chapter.

\section{Summary of Gaps in the Literature and Research Questions}
\label{sec:lit_summary}

This thesis aims to advance the development of a global slum inventory using satellite imagery, a passive form of data collection, and machine learning. From the literature on the topic, it was possible to identify that:
\begin{itemize}
    \item Research is limited to small areas due to financial and computational constraints of working with high and (very)-high-resolution imagery. We hypothesise that freely available medium-resolution imagery (from the Sentinel or Landsat missions) and machine learning can be used to accurately map slums. This is our Research Question 1 and one we investigate directly in Chapter \ref{chap:med_res} - in which we compare the performance of multispectral data classification and grey-level co-occurrence matrix in multiple locations - but also throughout this thesis as all of our work employ freely available satellite imagery. 
    \item Research to date relies heavily on supervised learning techniques despite the lack of labelled data and publicly available datasets. Our hypothesis is that feature extraction using convolutional neural networks and clustering, an unsupervised learning technique, can be used to identify deprived areas in cities. This is our Research Question 2 and the focus of Chapter \ref{chap:unsupervised}. 
.
    \item There is a lack of publicly available datasets for mapping slums, and studies to date are not transparent about the areas used for training and testing the data. In Chapter \ref{chap:dataset}, we present SlumMapVisionBR, a new dataset for mapping slums with medium-resolution imagery, along with the benchmark performance of multispectral data classification and convolutional neural networks in this new dataset. This chapter also makes a contribution towards answering Research Question 1.

    \item  Studies are limited to identifying slum areas and do not estimate the population living in slums as required in Goal 11.1 of the Sustainable Development Goals or when they do, analysis is limited to small areas due to the use of very-high-resolution imagery. Our hypothesis is that gridded population data can be used for estimating the population living in slums. This is our Research Question 3 and one we examine in Chapter \ref{chap:population}. 
\end{itemize}

In this chapter, we have presented an overview of the research on slum mapping using satellite imagery. We have discussed the methods, datasets, and metrics used in the research. We have also summarised the main gaps in the literature and explained how they are addressed in this thesis. In the next chapters, we will provide the details and results of our experiments.

\doublespacing
\chapter{Mapping Slums with Medium-Resolution Imagery}
\label{chap:med_res}

This chapter investigates the potential of freely available imagery to detect slums. We compare three common approaches for mapping slums: classification using multispectral data only (MS), grey-level co-occurrence matrix (GLCM) features only, and a combination of MS data and GLCM features. 
The work presented in this chapter includes content from the following peer-reviewed publications:

\begin{itemize}
    
\item Agatha H. Mattos, Gavin McArdle, Michela Bertolotto: \textit{Mapping Slums with Medium Resolution Satellite Imagery: a Comparative Analysis of Techniques using Multispectral Data and Grey-Level Co-occurrence Matrix}. International Joint Conference on Artificial Intelligence (IJCAI). 3rd Workshop on Artificial Intelligence for Social Good. 2021. \cite{demattosMappingSlumsMedium2021}.
 
    
\end{itemize}

The code developed for the experiment described in this chapter can be accessed at \href{https://github.com/ml-labs-crt/slums-med-res}{https://github.com/ml-labs-crt/slums-med-res}. 
 
\section{Introduction \& Research Questions}

As discussed in Chapter \ref{chap:lit_review}, knowing the location and population living in slums worldwide is essential to keeping track of Goal 11.1 of the Sustainable Development Goals. However, most studies to date employ (very)-high-resolution imagery, that is costly to obtain and process. As a result, researchers have started to look at utilising free and open-access satellite imagery.  \par
In this chapter, we investigate the performance of image processing techniques on an open-access dataset consisting of labelled Sentinel-2A images with a spatial resolution of ten metres. Three approaches are investigated and compared in terms of pre-processing, computing time, and the number of hyper-parameters that need to be set. \par

The experiment in this chapter addresses Research Question 1: 
\begin{itemize}
\item\textbf{To what extent can freely available medium-resolution satellite imagery and machine learning models be used to accurately detect slums?}\par
\end{itemize}

Through our experiment, we are also able to answer the following derived question:
   \begin{itemize}

     \item What improvement in accuracy can be obtained when including features extracted using grey-level co-occurrence matrix?

\end{itemize}

We hypothesise that in the same way freely available medium-resolution satellite imagery has historically been successfully useful in land cover classification \cite{phiriSentinel2DataLand2020} and in estimating poverty in rural areas \cite{huMappingMissingPopulation2019}, it might be useful for detecting slums in urban areas. \par



Our contributions include a methodology to compare different approaches to mapping slums using freely available medium-resolution imagery. Moreover, our experiments are conducted in an open-source programming language and our code is made publicly available, something unprecedented in this field of work, making it easier for other researchers to replicate our work, apply it to other regions and, consequently, advance the development of a global slum inventory. \par
Also, our experiments are conducted for large areas, two entire cities, and parts of other locations and, hence, on a much larger scale than other similar comparisons performed using high-resolution imagery. Comparisons in such a scale, with freely available medium-resolution imagery and code publicly available, are absent from the literature \cite{matariraTextureAnalysisApproaches2022}. \par
In the following section, we discuss this chapter’s relevant related work.

\section{Related Work}

As mentioned in Chapter \ref{chap:lit_review}, detecting the location of slum areas across the globe is still an open problem as state-of-the-art techniques employ supervised machine learning with (very)-high-resolution satellite imagery \cite{kufferSlumsSpace152016, mahabirCriticalReviewHigh2018, matariraTextureAnalysisApproaches2022}. Though many techniques have been developed over the years, especially for (very)-high-resolution imagery, it is not possible to compare results since techniques were applied to different locations \cite{mahabirCriticalReviewHigh2018}, using different methodologies and metrics \cite{burkeUsingSatelliteImagery2020}. In this regard, \citet{ellaComparisonTextureFeature2008a} conducted experiments to compare different techniques employed to map slums; however, their work has the limitations of being restricted to Soweto, South Africa, not sharing data/code and employing high-resolution imagery (0.6 metres per pixel). \par
To advance the development of a global slum inventory, it would be desirable to develop methods and assess them at the city and urban scale, something that could be more easily achieved if freely available medium-resolution imagery could be used to accurately detect slums. Freely available satellite imagery also has the advantage of being constantly updated (Table \ref{tab:cost_imagery} mentions revisit times of different satellites). Indeed, in a review on image processing techniques to map slums,~\citet{matariraTextureAnalysisApproaches2022} found that comparisons of techniques employing medium-resolution imagery are absent in the literature. In this chapter, we address this gap by comparing the performance of different techniques/approaches on a dataset composed of Sentinel-2 images with ten metres resolution. \par

In the next section, the methodology used in this chapter is described.\par

\section{Experiments}
\label{sec: chapter_3_experiments}

This experiment provides an objective comparison of techniques for mapping slums on an open-source dataset. In our processing pipeline, we employ medium-resolution satellite imagery, extract features using grey-level co-occurrence matrix (GLCM) and classify areas at the pixel level using random forests. We compare our results with the ones obtained by~\citet{gram-hansenMappingInformalSettlements2019} for the same dataset. Details of the studied locations, pre-processing of the data, methods employed, hyperparameters selected, and evaluation criteria are presented below.\par

\subsection{Data}

The data chosen for this experiment was curated by ~\citet{gram-hansenMappingInformalSettlements2019} and is composed of satellite images and ground-truth data of locations in three different countries. These localities are El Daein and Al Geneina in Sudan, Makoko in Nigeria and part of the city of Medellín in Colombia. The images were obtained by the European Space Agency through the Sentinel-2 mission and were recorded using thirteen bands. 
As described in their work, ~\citet{gram-hansenMappingInformalSettlements2019} removed bands 1, 9 and 10 from the data as these bands are provided at lower resolutions and, as a consequence, interact more heavily with the atmosphere. The remaining ten bands - 2 (Blue), 3 (Green), 4 (Red), 5, 6,7, 8 (Near Infra-Red), 8A, 11, 12 - were kept as they are provided at either 10m or 20m spatial resolution and hence are less affected by the atmospheric distortions \cite{gram-hansenMappingInformalSettlements2019}. \par

The ground truth is composed of images of the same size as the images described above but that have been annotated at pixel level with one and zero labels, representing the binary classification of slum and non-slum. According to the creators of the dataset, the ground truth was partially obtained in partnership with other organisations and partially annotated by the researchers themselves.~\citet{gram-hansenMappingInformalSettlements2019} tried to ensure that the images and annotations were aligned in space, but as it can be seen in Table \ref{tab: med_res_locations} (column resolution), there are still some small differences. 

\begin{table}[!h]
\centering
\resizebox{\textwidth}{!}{%

\begin{tabular}{ccccccccccccccc}
\multicolumn{1}{c}{Country} &
  \multicolumn{1}{c}{Location} &
  \multicolumn{1}{c}{Height} &
  \multicolumn{1}{c}{Width} &
  \multicolumn{1}{c}{\begin{tabular}[c]{@{}c@{}}Number \\ of Pixels\end{tabular}} &
  \multicolumn{1}{c}{\begin{tabular}[c]{@{}c@{}}Pixels \\ Non-slum (\%)\end{tabular}} &
  \multicolumn{1}{c}{\begin{tabular}[c]{@{}c@{}}Pixels \\ Slum (\%)\end{tabular}} &
  \multicolumn{1}{c}{Resolution} \\
\hline
Colombia & Medellín & 101 & 143 & 14,443 & 57\% & 43\% & 10.000, 10.000 \\
Nigeria & Makoko & 149 & 269 & 40,081 & 65\% & 35\% & 9.991, 10.000 \\
Sudan & Al Geneina & 882 & 899 & 792,918 & 78\% & 22\% & 10.005, 10.004 \\
Sudan & El Daein & 1,111 & 943 & 1,047,673 & 69\% & 31\% & 9.998, 9.996 \\
\hline
\end{tabular}
}
\caption{Data used in the experiments described in Chapter \ref{chap:med_res}.}
\label{tab: med_res_locations}
\end{table}

\begin{figure}[!h]
\centering
\includegraphics[width=0.9\textwidth]{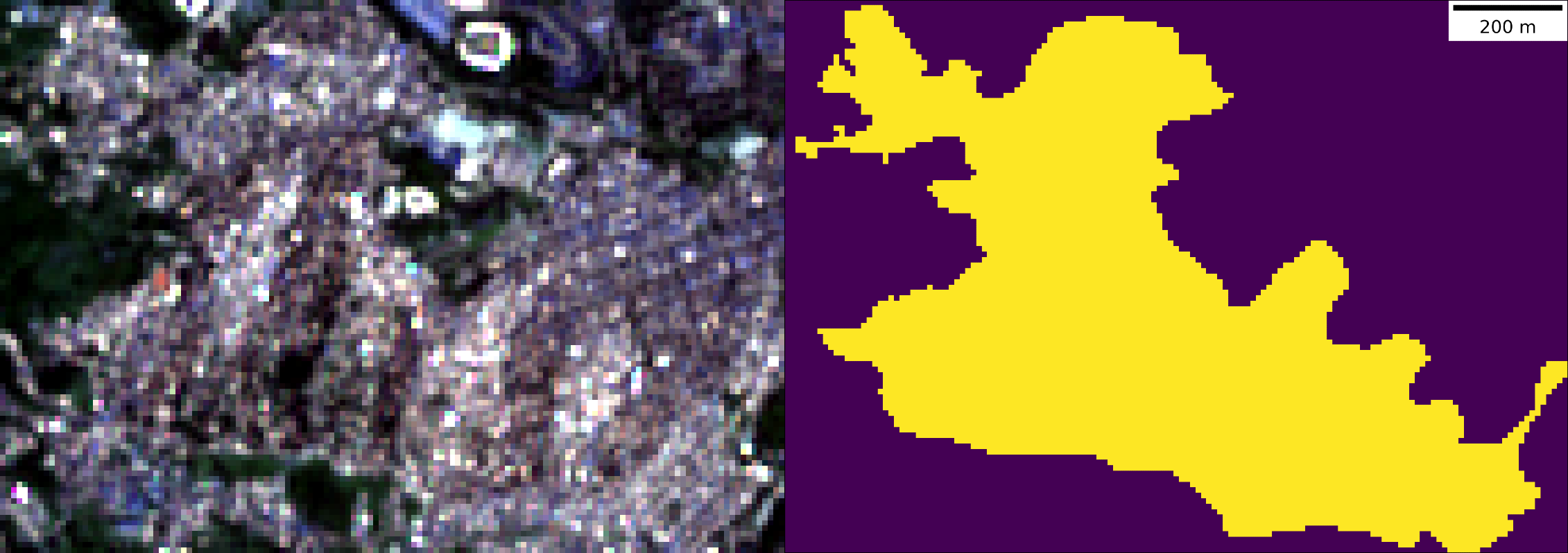} 
\caption{\textbf{Left:} Sentinel-2 image with 10 meters resolution for a location in the city of Medellín, Colombia. \textbf{Right:} Ground-truth data for the same location. In yellow, slum areas.}
\label{figureA}
\end{figure}

\begin{figure}[!h]
\centering
\includegraphics[width=0.9\textwidth]{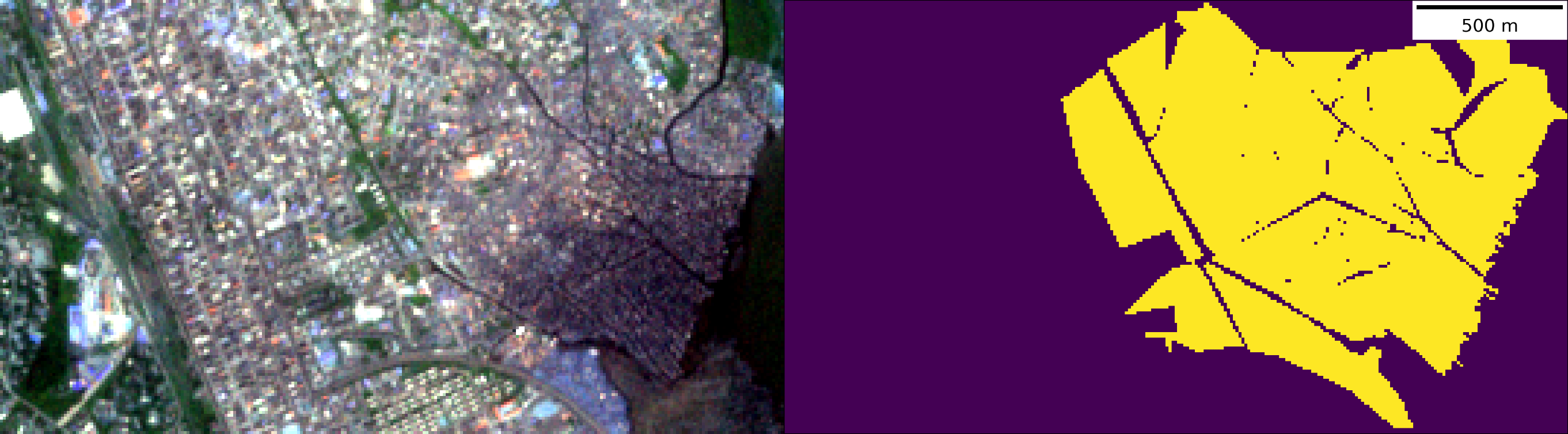} 
\caption{\textbf{Left:} Sentinel-2 image with 10 meters resolution for Makoko in Nigeria. \textbf{Right:} Ground-truth data for the same location.}
\label{figureB}
\end{figure}

\begin{figure}[!h]
\centering
\includegraphics[width=0.9\textwidth]{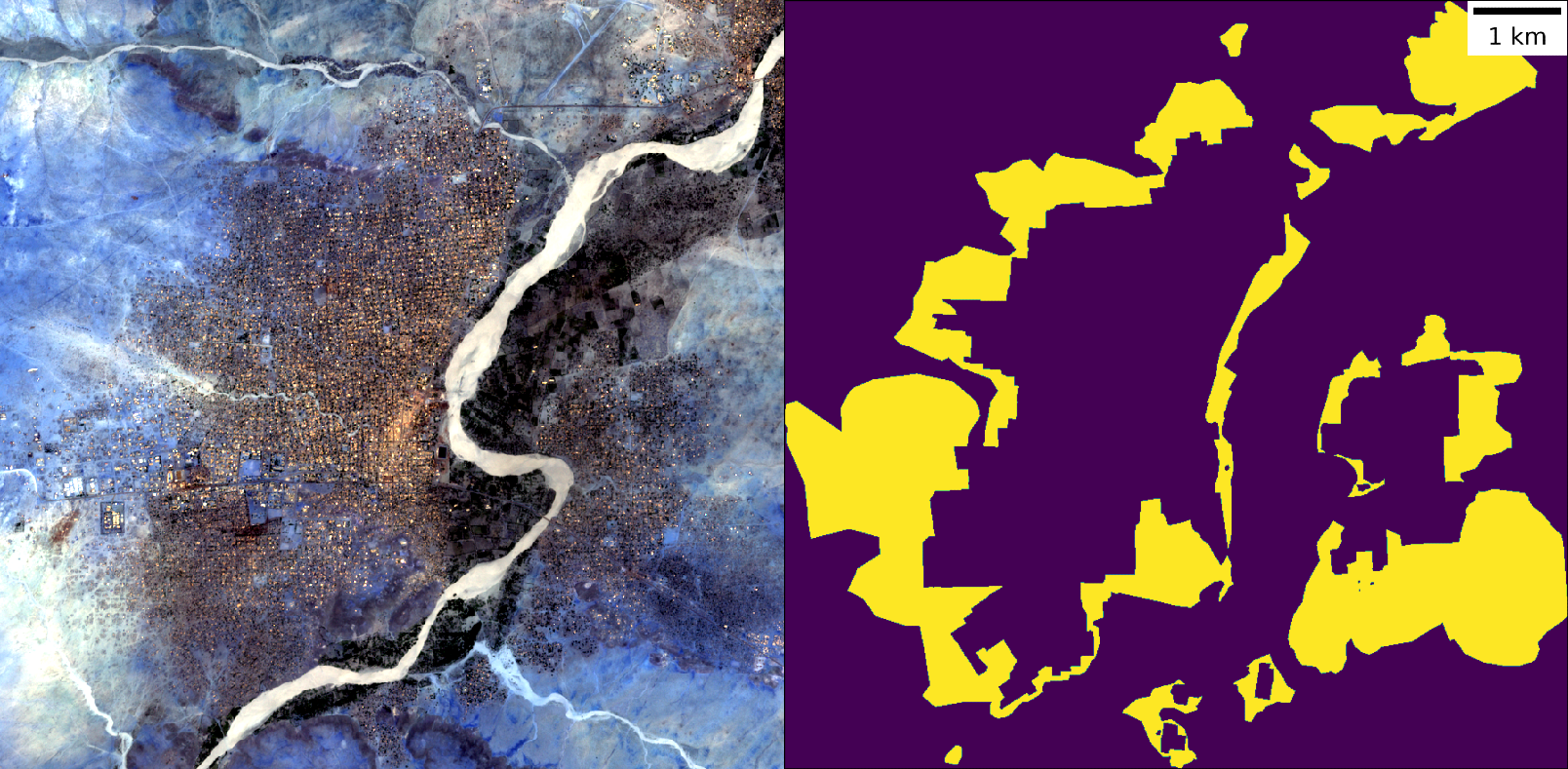}
\caption{\textbf{Left:} Sentinel-2 image with 10 meters resolution for the city of Al Geneina, Sudan. \textbf{Right:} Ground-truth data for the same city. }
\label{figureC}
\end{figure}

\begin{figure}[!h]
\centering
\includegraphics[width=0.9\textwidth]{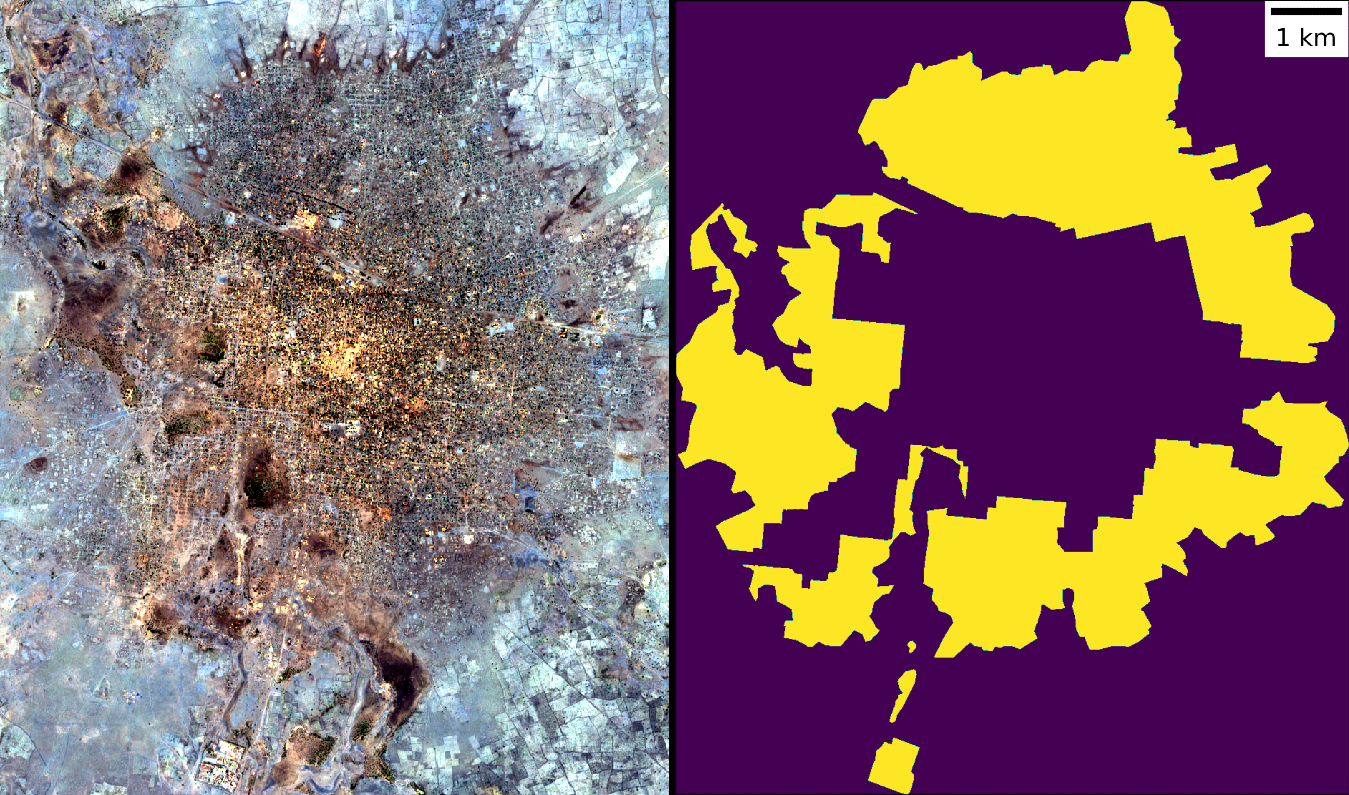} 
\caption{\textbf{Left:} Sentinel-2 image with 10 meters resolution for the city of El Daein, Sudan. \textbf{Right:} Ground-truth data for the same city. }
\label{figureD}
\end{figure}

The dataset curated by \cite{gram-hansenMappingInformalSettlements2019} contains images of eight locations, but data for some locations was either incomplete (containing null values) or the legend/code assigned to labels was not clear, so only four locations were used in this analysis. Table \ref{tab: med_res_locations} presents a summary of the data used that includes the size of the images and the number of pixels labelled as slum and non-slum.
Figures \ref{figureA}, \ref{figureB}, \ref{figureC}, and \ref{figureD} show the RGB bands and ground-truth data for each location studied in this experiment. \par

\subsection{Data Pre-Processing and Modelling}

\begin{figure}
\centering
\includegraphics[width=0.85\columnwidth]{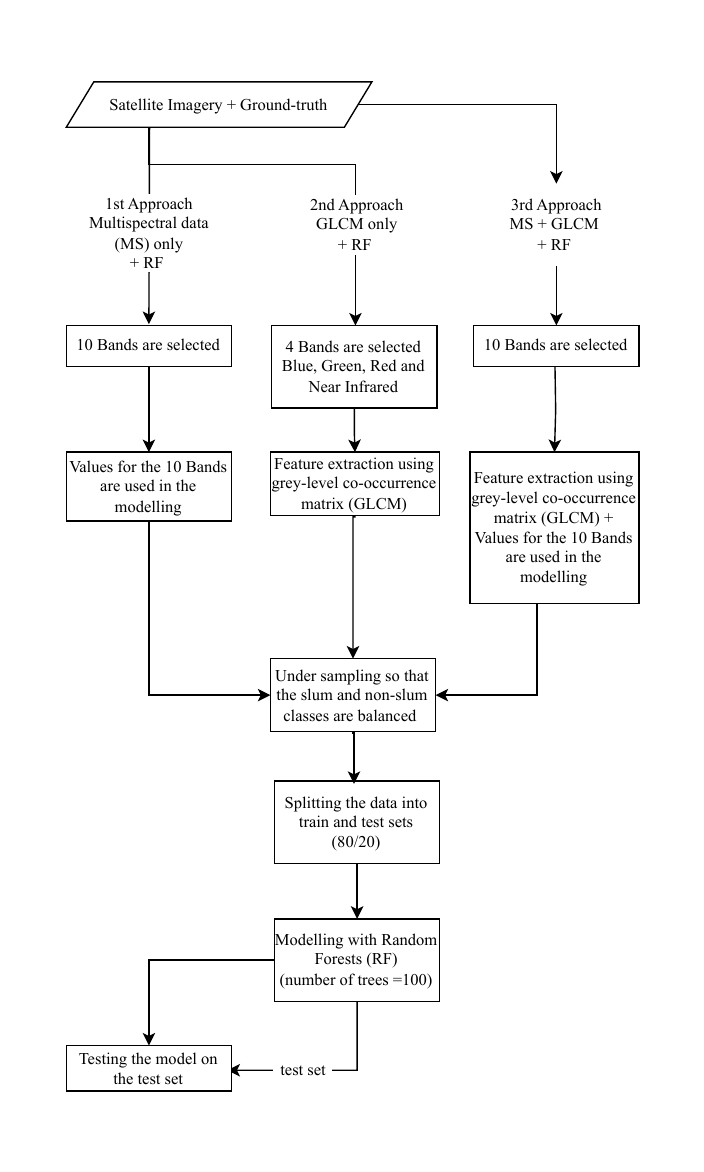} 
\caption{Methodology used in the experiments described in this chapter.}
\label{fig:diagram_med_res}
\end{figure}

The methodology proposed in this experiment is shown in \ref{fig:diagram_med_res}. Firstly, bands were selected depending on the approach being evaluated. Secondly, features are extracted. Thirdly, data is undersampled and split into train and test data. Lastly, models are trained using random forests and results are assessed on the test data.

\textbf{Undersampling and split of the data:} As can be seen in Table \ref{tab: med_res_locations}, the datasets are imbalanced, and the percentage of pixels classified as slums can range from 22\% to 43\%. Following from ~\citet{gram-hansenMappingInformalSettlements2019}, the train and test sets were balanced by undersampling the majority class, 80\% of the data was used for training, and 20\% for testing and the data was scaled. Also, following from \citet{gram-hansenMappingInformalSettlements2019}, pixels were randomly selected from the whole image for training and testing. \par

\textbf{Multispectral Data Classification:} involves using the direct values of the pixels for each band in the classification as explained in Section \ref{sec:lit_techniques_high_res}. The choice of using this method followed from the observation by \citet{mahabirCriticalReviewHigh2018} that pixel-level approaches present low variability across slum mapping studies \cite{kufferSlumsSpace152016}.\par

\textbf{Grey-Level Co-occurrence Matrix (GLCM):} was described by~\citet{haralickTexturalFeaturesImage1973}, and it is a well-known technique used in image processing to extract texture features from an image.
As with other image processing techniques, many hyper-parameters need to be set with grey-level co-occurrence matrix. Whenever possible, these hyper-parameters were set based on previous studies on slum mapping with medium-resolution imagery. In particular, most hyper-parameters were then set following the work of~\citet{wurmExploitationTexturalMorphological2017}, who researched the best hyperparameters that should be set with grey-level co-occurrence matrix for slum detection in Mumbai with freely available Sentinel-2 ten-metres imagery (same resolution as our experiment).\par
These hyperparameters are the following: size of the window for which the grey-level co-occurrence matrix was calculated, set to 19 by 19 pixels; the spatial relationships between pixels, which were set to 0°, 45°, 90° and 135°; the bands for which features were extracted, which were bands 2 (Blue), 3 (Green), 4 (Red) and 8 (near Infra-Red); and the seven feature measures, namely second moment, contrast, correlation, homogeneity, entropy and mean as well as variance. One parameter that was not set following from~\citet{wurmExploitationTexturalMorphological2017} is the number of grey levels, as this was not mentioned in their paper. The number of grey levels was set to 32, as grey levels greater than 24 are advocated and greater than 64 are deemed unnecessary as they do not improve classification accuracy \cite{clausiAnalysisCooccurrenceTexture2002}. 
The grey-level co-occurrence matrix features were extracted using R package GLCM 1.6.5 \cite{zvoleffCalculateTexturesGreyLevel2020}.\par


\textbf{Random Forests (RFs)} is a tree ensemble classifier that has been found to perform well in many tasks, including slum classification \cite{matariraTextureAnalysisApproaches2022}. The number of forests was set to 100, following from \citet{gram-hansenMappingInformalSettlements2019}'s work. \par

\subsection{Evaluation Metrics}

The results were compared using accuracy, the most common metric used to measure results in slum classification, and intersection over union. 
We also present the confusion matrices obtained in the classification to allow future readers to compare our results to theirs even if they choose to report results using distinct metrics from ours. The mathematical expression for calculating the metrics used in this chapter can be seen in Section \ref{sec:lit_lack_metrics}. \par

\section{Results}

The comparative analysis of approaches described in this chapter shows that including grey-level co-occurrence matrix features provides a substantial improvement in the classification results (Table \ref{tab: med_res_results}), but that including MS data in addition to GLCM features does not change results signicantly. The accuracy ranged from 0.91 to 0.94 and mean IoU (mIoU) from 0.83 to 0.85 for the best-performing method (MS + GLCM features) and from 0.77 to 0.84 (accuracy) and 0.59 to 0.63 (mIoU) for model trained only with MS data. \par

\begin{table}[ht]
\centering
\resizebox{\textwidth}{!}{%
\begin{tabular}{ccccc|cccc|cccc}
                                & \multicolumn{4}{c|}{MS}   & \multicolumn{4}{c|}{GLCM} & \multicolumn{4}{c}{MS + GLCM} \\
\multicolumn{1}{l|}{Location} &
  Accuracy &
  \multicolumn{1}{l}{IoU nonSlum} &
  \multicolumn{1}{l}{IoU Slum} &
  \multicolumn{1}{l|}{mIoU} &
  \multicolumn{1}{l}{Accuracy} &
  \multicolumn{1}{l}{IoU nonSlum} &
  \multicolumn{1}{l}{IoU Slum} &
  \multicolumn{1}{l|}{mIoU} &
  \multicolumn{1}{l}{Accuracy} &
  \multicolumn{1}{l}{IoU nonSlum} &
  \multicolumn{1}{l}{IoU Slum} &
  \multicolumn{1}{l}{mIoU} \\ \hline
\multicolumn{1}{c|}{Medellín}   & 0.77 & 0.56 & 0.68 & 0.62 & 0.92 & 0.83 & 0.86 & 0.84 & 0.93  & 0.85  & 0.88  & 0.87  \\
\multicolumn{1}{c|}{Makoko}     & 0.76 & 0.68 & 0.50 & 0.59 & 0.92 & 0.87 & 0.83 & 0.85 & 0.92  & 0.87  & 0.83  & 0.85  \\
\multicolumn{1}{c|}{Al Geneina} & 0.84 & 0.82 & 0.39 & 0.61 & 0.94 & 0.93 & 0.77 & 0.85 & 0.94  & 0.93  & 0.76  & 0.84  \\
\multicolumn{1}{c|}{El Daein}   & 0.80 & 0.74 & 0.52 & 0.63 & 0.92 & 0.88 & 0.77 & 0.83 & 0.91  & 0.87  & 0.75  & 0.81 \\
\hline
\end{tabular}%
}
\caption{Results of the comparison of approaches using multispectral data (MS) and grey-level co-occurrence matrix (GLCM) features paired with random forests (RF). Accuracy, Intersection over Union (IoU), and mean Intersection over Union (mIoU) are shown.}
\label{tab: med_res_results}
\end{table}

The confusion matrices are provided (Tables \ref{tableA}, \ref{tableB} and \ref{tableC}) to help assess the results of the models. 


\begin{table}[!h]
\centering
\resizebox{\textwidth}{!}{%
\begin{tabular}{cccc|cc|cc|cc}
\multicolumn{2}{c}{\multirow{3}{*}{}} & \multicolumn{2}{c}{Medellín} & \multicolumn{2}{c}{Makoko} & \multicolumn{2}{c}{Al Geneina} & \multicolumn{2}{c}{El Daein} \\
\multicolumn{2}{c}{} & \multicolumn{2}{c}{Predicted} & \multicolumn{2}{c}{Predicted} & \multicolumn{2}{c}{Predicted} & \multicolumn{2}{c}{Predicted} \\
\multicolumn{2}{c}{} & Non-slum & Slum & Non-slum & Slum & Non-slum & Slum & Non-slum & Slum \\ \hline
\multirow{2}{*}{\begin{tabular}[c]{@{}c@{}}Ground \\ truth\end{tabular}} &
Non-slum & 576      & 341  & 3,299    & 289   & 106,561  & 5,213  & 111,933  & 17,746 \\
& Slum     & 116      & 985  & 1,255    & 1,531 & 18,787   & 15,593 & 21,802   & 42,451 \\
 \hline
\end{tabular}%
}
\caption{Confusion Matrix for Multispectral (MS) data paired with Random Forests.}
\label{tableA}
\end{table}

\begin{table}[!h]
\centering
\resizebox{\textwidth}{!}{%
\begin{tabular}{cccc|cc|cc|cc}
\multicolumn{2}{c}{\multirow{3}{*}{}} & \multicolumn{2}{c}{Medellín} & \multicolumn{2}{c}{Makoko} & \multicolumn{2}{c}{Al Geneina} & \multicolumn{2}{c}{El Daein} \\
\multicolumn{2}{c}{} & \multicolumn{2}{c}{Predicted} & \multicolumn{2}{c}{Predicted} & \multicolumn{2}{c}{Predicted} & \multicolumn{2}{c}{Predicted} \\
\multicolumn{2}{c}{} & Non-slum & Slum & Non-slum & Slum & Non-slum & Slum & Non-slum & Slum \\ \hline
\multirow{2}{*}{\begin{tabular}[c]{@{}c@{}}Ground \\ truth\end{tabular}} &
Non-slum & 817 & 100   & 3,420 & 268   & 109,599 & 2,175  & 121,999 & 7,680  \\

& Slum     & 70  & 1,031 & 257   & 2,529 & 6,185   & 28,195 & 8,702   & 55,551 \\

\hline
\end{tabular}%
}
\caption{Confusion Matrix for Grey-Level Co-occurrence Matrix (GLCM) features paired with Random Forests.}
\label{tableB}
\end{table}

\begin{table}[!h]
\centering
\resizebox{\textwidth}{!}{%
\begin{tabular}{cccc|cc|cc|cc}
\multicolumn{2}{c}{\multirow{3}{*}{}} & \multicolumn{2}{c}{Medellín} & \multicolumn{2}{c}{Makoko} & \multicolumn{2}{c}{Al Geneina} & \multicolumn{2}{c}{El Daein} \\
\multicolumn{2}{c}{} & \multicolumn{2}{c}{Predicted} & \multicolumn{2}{c}{Predicted} & \multicolumn{2}{c}{Predicted} & \multicolumn{2}{c}{Predicted} \\
\multicolumn{2}{c}{} & Non-slum & Slum & Non-slum & Slum & Non-slum & Slum & Non-slum & Slum \\ \hline
\multirow{2}{*}{\begin{tabular}[c]{@{}c@{}}Ground \\ truth\end{tabular}} &

Non-slum & 833 & 84    & 3,424 & 264   & 109,497 & 2,277  & 120,935 & 8,744  \\
                             & Slum     & 58  & 1,043 & 265   & 2,521 & 6,483   & 27,897 & 9,385   & 54,868 \\

\hline
\end{tabular}%
}
\caption{Confusion Matrix for Multispectral data (MS) and Grey-Level Co-occurrence Matrix (GLCM) features paired with Random Forests.}
\label{tableC}
\end{table}

Table \ref{tableTime} shows the number of observations used during training and computation times. As can be seen, the biggest differences in computing time were related to the different sizes of the datasets. When it comes to the computing time of the GLCM, it is greatly influenced by the number of grey levels chosen for the analysis \cite{wurmSlumMappingPolarimetric2017}. While the image initially had 2$^{16}$ levels (Sentinel-2 images are recorded using 16 bits), the reduction to 32 levels significantly reduces the size of the grey-level co-occurrence matrices, which influences computation time. Another factor to consider is the number of bands for which features were extracted. As mentioned earlier, in these experiments, we extracted features for four bands following from the work of~\citet{wurmExploitationTexturalMorphological2017}.\par

\begin{table}[!h]
\centering
\resizebox{\textwidth}{!}{%
\begin{tabular}{ccc|cccccc}
 &
  \multicolumn{2}{c|}{Multispectral data (MS)} &
  \multicolumn{6}{c}{Feature Extraction with Grey-Level   Co-occurrence Matrix (GLCM)} \\
\multicolumn{1}{c|}{Location} &
  RF time &
  \begin{tabular}[c]{@{}c@{}}Observations \\ (training)\end{tabular} &
  \multicolumn{1}{c|}{GLCM time} &
  \begin{tabular}[c]{@{}c@{}}RF time\\ (GLCM)\end{tabular} &
  \multicolumn{1}{c|}{\begin{tabular}[c]{@{}c@{}}RF time\\ (MS + GLCM)\end{tabular}} &
  \begin{tabular}[c]{@{}c@{}}Total time \\ (GLCM)\end{tabular} &
  \multicolumn{1}{c|}{\begin{tabular}[c]{@{}c@{}}Total time \\ (MS +   GLCM)\end{tabular}} &
  \begin{tabular}[c]{@{}c@{}}Observations  \\ (training)\end{tabular} \\

\hline

\multicolumn{1}{c|}{Medellin} &
  1.5 sec &
  9,926 &
  \multicolumn{1}{c|}{11.1 sec} &
  5.6 &
  \multicolumn{1}{c|}{4.35} &
  16.7 sec &
  \multicolumn{1}{c|}{15.45 sec} &
  7,330 \\
\multicolumn{1}{c|}{Makoko} &
  3.6 sec &
  22,744 &
  \multicolumn{1}{c|}{11.1 sec} &
  18 &
  \multicolumn{1}{c|}{16.5} &
  29.1 sec &
  \multicolumn{1}{c|}{27.6 sec} &
  22,290 \\
\multicolumn{1}{c|}{Al Geneina} &
  2.9 min &
  278,014 &
  \multicolumn{1}{c|}{3.5 min} &
  11.250 &
  \multicolumn{1}{c|}{11.733} &
  14.8 min &
  \multicolumn{1}{c|}{15.2 min} &
  275,044 \\
\multicolumn{1}{c|}{El Daein} &
  4.5 min &
  519,260 &
  \multicolumn{1}{c|}{4.8 min} &
  17.467 &
  \multicolumn{1}{c|}{18.597} &
  22.3 min &
  \multicolumn{1}{c|}{23.4 min} &
  514,028 \\
\hline
\end{tabular}%
}
\caption{Computing Time of feature extraction and model training.}
\label{tableTime}
\end{table}

We also present a comparison of results obtained by \cite{gram-hansenMappingInformalSettlements2019} with multispectral data classification and ours (Table \ref{tab:comparison_multi_gram_and_us}). Accuracies ranged from 0.76 to 0.84 in their experiments, and 0.76 and 0.84 in ours, and the mean intersection over union ranged from 0.36 to 0.74 (theirs) and 0.59 to 0.63 (ours). The only point that diverges is the intersection over union for Al Geneina. However, the accuracy results are similar, which leads us to believe that the difference could be due to an error in their reporting. Apart from that instance, their results are very close to the ones found in our experiments, and differences might be attributed to the different programming language/packages and sampling used in our experiment.

\begin{table}[!h]
\resizebox{\textwidth}{!}{%
\begin{tabular}{ccccc|cccc}
           & \multicolumn{4}{c}{ \citet{gram-hansenMappingInformalSettlements2019}'s}                   & \multicolumn{4}{c}{Ours}                     \\
Location   & Accuracy & IoU Non-slum & IoU Slum & Mean IoU & Accuracy & IoU Non-slum & IoU Slum & Mean IoU \\
\hline
Medellín                  & 0.84     & 0.75     & 0.73       & 0.74     & 0.77     & 0.56     & 0.68        & 0.62     \\
Makoko                    & 0.76     & 0.64     & 0.56       & 0.60     & 0.76     & 0.68     & 0.50        & 0.59     \\
Al Geneina                & 0.83     & 0.41     & 0.30       & 0.36     & 0.84     & 0.82     & 0.39        & 0.61     \\
El Daein                  & 0.78     & 0.68     & 0.55       & 0.61     & 0.80     & 0.74     & 0.52        & 0.63       \\
\hline
\end{tabular}%
}
\caption{Comparison between multispectral data classification results found by \citet{gram-hansenMappingInformalSettlements2019} and our results. Both accuracy and intersection over union (IoU) are presented.}
\label{tab:comparison_multi_gram_and_us}
\end{table}

In the next section, there is an expanded discussion about the results obtained. \par

\section{Discussion}

In this experiment, we evaluated the potential of using freely available medium-resolution imagery (Sentinel-2) to detect slums. Our results show that accuracies above 0.76 could be found with multispectral data classification and above 0.91 when including features extracted with grey-level co-occurrence matrix. These results are in the same range as the ones obtained by researchers working with very-high-resolution imagery (see Figure \ref{fig:accuracy_evolution_burke}) and suggest that freely available medium-resolution imagery can accurately detect slums in cities. \par
Our results show that adding features extracted with grey-level co-occurrence matrix improves the results substantially, the accuracy goes from 0.79 to 0.92 (average of all locations). We also observe that including multispectral data does not produce a substantial improvement in accuracy, this is probably due to small number of pixels used for testing (20\% of a dataset balanced with undersampling). \par
Perhaps the main disadvantage of GLCM is that it requires several parameters to be set: number of grey levels, direction of pixel computation, size of the window and feature measures. These parameters can either be set by trial and error or by using guidelines, such as those described by~\citet{clausiAnalysisCooccurrenceTexture2002}. This is a disadvantage of the method because the researcher/user does not know at the time of extraction of the parameters how they are going to perform later in the classification \cite{mbogaDetectionInformalSettlements2017}. Another disadvantage is the time/computational resources required when extracting features using GLCM.\par

Though the accuracy of our experiments was high, that may be related to pixels being randomly sampled from the imagery~\citet{wangWeaklySupervisedDeep2020} and also to the train/test set proportions. In this regard, \citet{leonitaMachineLearningBasedSlum2018} points out that in slum mapping problems, it would be desirable to assign a higher proportion of the data as test data and train the model with 20\% or 30\% of the data only as this situation would be closer to a real-world scenario where there may be lack of information about the presence of slums for most of the city. \par

Regarding possible biases in the ground-truth dataset, the lack of a universally accepted definition of slums makes it challenging to guarantee that the labelled data are free of biases. In fact, it is not known what criteria were adopted for labelling areas as slums. Also, the dataset lacks data provenance, and it is not clear when the images were collected or the unique identifier of the Sentinel images. \par
A limitation of this work is that pixels used for training and testing were randomly sampled from the images. Though impractical in this experiment due to the small size of some areas, we believe future work could focus on training with one part of the imagery so that results could be more easily visualised.\par
Another limitation is that the studied areas only represent a small fraction of the locations where slums are present worldwide. It would be desirable to expand the areas of research to larger areas. El Daein and Al Geneina in Sudan are entire cities, but the other areas are just part of a larger municipality. Ideally, a greater area should be included, in particular, to assess the impact of false positives on the overall results. That said, the proportion of slums in the selected images is adequate, considering the proportion of the urban population living in slums in Nigeria and Sudan. The proportion of slums in the dataset for the location in Nigeria (Makoko) is 35\% and for Sudan is 22\% (Al Geneina) and 31\% (El Daein), and the percentage of the urban population living in slums in these countries is 49\% and 74\% as of 2020 (see Figure \ref{fig:proportion_slums} for the percentage of the urban population living in slums in different parts of the world). In the case of Medellín, though, it would be desirable to study a larger area given that the proportion of the urban population living in slums in that continent is probably less than 43\% (data on the proportion of the urban population living in slums is not available for Colombia in Figure \ref{fig:proportion_slums}). For this reason, we believe future work should expand the areas covered in this study, something we do to a certain extent, though still limited to one country, in Chapter \ref{chap:dataset}. \par

Since the publication of our paper, other researchers investigated the potential of using freely available medium-resolution imagery. 
\citet{matariraGoogleEarthEngine2022} also performed a comparison of multispectral data and extraction of features using grey-level co-occurrence matrix and found that the latter performed better in Durban, South Africa. The same group of researchers checked the potential of object-based methods in the same location \cite{matariraObjectBasedInformalSettlement2023}. Their results are positive and further indicate that freely available medium-resolution may produce satisfactory results in detecting slums.

\section{Conclusions}

In this chapter, we compare different approaches for mapping slums in a dataset of Sentinel-2 images, which have a ten-metre resolution. Our results demonstrate that we can achieve accuracies as high as 0.93, which is comparable to the results obtained in studies using very high-resolution satellite imagery. These results address the first research question of this thesis. Regarding the second research question of this chapter, we have found that including grey-level co-occurrence matrix features can enhance the accuracy results by 0.13. The average accuracy in all four studied locations has increased from 0.79 to 0.92. However, this improvement came at the cost of higher computational time. \par

We have developed our code in an open-source platform, enabling the expansion of our approach to other regions. By utilising the same experiment setting, we have been able to compare the outcomes of different approaches. Such controlled comparisons are absent from the literature, particularly using medium-resolution imagery. Our results indicate that we can use freely available medium-resolution imagery to cost-effectively detect slums in cities using supervised learning. This is a positive development since freely available imagery is cheaper to process and could allow the study of larger areas. This is a crucial step in the development of a global slum inventory. However, there is a lack of labelled datasets for mapping slums, and hence it would be desirable to develop approaches that can work with less or no labelled data. This is the focus of the next chapter of this thesis.
\doublespacing
\chapter {Unsupervised Learning: Feature Extraction using Deep Learning}
\label{chap:unsupervised}

In this chapter, we present a new method for detecting slums in cities using freely available medium-resolution satellite imagery, without the need for labels or visual inspection. Our results demonstrate that our proposed method achieves an average mean intersection over union (mean IoU) of 0.29 in the studied locations, outperforming the results obtained with multispectral data classification.
The work presented in this chapter includes content from the following peer-reviewed publication:

\begin{itemize}
    
\item Agatha H. Mattos, Michela Bertolotto, Gavin McArdle: \textit{Mapping Slums with Deep Learning Feature Extraction}. International Joint Conference on Artificial Intelligence (IJCAI). 2nd Workshop on Complex Data Challenges in Earth Observation (CDCEO). 2022. \cite{mattosMappingSlumsDeep2022}.
    
\end{itemize}

The code developed for the experiment described in this chapter can be accessed at \href{https://github.com/ml-labs-crt/slums-unsupervised}{https://github.com/ml-labs-crt/slums-unsupervised}. 

\section{Introduction \& Research Questions}

As discussed in Chapter \ref{chap:lit_review}, most research on slum mapping relies on supervised learning, which requires labelled datasets for training. Such data are not available for most locations across the globe as information about slums usually comes from census surveys and is only publicly available at the country level (Figure \ref{fig:population_slums}). Moreover, most approaches rely on very high-resolution satellite imagery, which is expensive to acquire and process. 
Hence, it would be desirable to develop methods that employ freely available medium-resolution imagery and require fewer labels or no labels for mapping slums. \par
In this chapter, we investigate the potential of using deep learning feature extraction followed by clustering, an unsupervised method, to map slums. We also experiment with a supervised learning baseline that uses convolutional neural networks to classify urban areas as slums or non-slums. 

The experiments in this chapter address Research Question 2: 
\begin{itemize}
\item\textbf{To what extent can feature extraction of medium-resolution satellite imagery using convolutional neural networks and subsequent clustering, an unsupervised method that does not require labelled data, be used to effectively detect slums in cities?}
\end{itemize}
Through our experiment, we are also able to answer the following derived question:
   \begin{itemize}
     \item How does our novel approach compare to a baseline supervised learning approach using convolutional neural networks in the studied locations?
\end{itemize}

Our results show that the method can outperform results found by~\citet{gram-hansenMappingInformalSettlements2019} using multispectral data classification in some of the studied locations but performs less well than a supervised learning method employing convolutional neural networks. The average mean intersection over union for the analysed locations was 0.49 with the supervised approach and 0.29 with the unsupervised approach. Yet, the proposed method has the advantage of requiring no labels. \par

Our contributions include a novel and first data pipeline to detect slums in cities that requires no labels and employs freely available medium-resolution imagery. Also, the data and code used in our experiments are made publicly available. In the following section, we discuss this chapter's relevant related work.

\section{Related Work}
\label{sec:unsuper_related_work}

As previously mentioned, most efforts to map slums using satellite imagery rely on supervised learning to detect slums. However, there is a lack of datasets with the level of detail required to train models. Furthermore, researchers have observed that a model developed for one city does not generalise well to other areas \cite{gaoAssessingSpatialTransferability2020a,starkSatelliteBasedMappingUrban2020,gram-hansenMappingInformalSettlements2019}. This suggests that if supervised learning is used, labelled data for each specific location is necessary. Due to the scarcity of data for mapping slums, approaches that require less labelled data or no labels would be highly beneficial.\par
We drew inspiration from existing literature to develop our data processing pipeline. firstly, reviews on methods used in remote sensing scene classification indicate that deep learning supervised methods have become predominant in classifying large-scale remote sensing image scene benchmarks, but that significant progress has also been made in unsupervised learning approaches to classify satellite images \cite{chengRemoteSensingImage2020}. Since there is limited data available to train slums, unsupervised methods may be an alternative even if they perform less favourably than supervised methods.\par
Secondly, our choice of convolutional neural networks to extract features relies on other researchers' successful results using texture analysis and deep learning networks for mapping slums \cite{kufferSlumsSpace152016, mbogaDetectionInformalSettlements2017, perselloDeepFullyConvolutional2017,pengMappingSlumsMumbai2023}. \par
Additionally, experiments conducted by ~\citet{blockUnsupervisedDeepLearning2017} suggest that features from a pre-trained neural network may be sufficient for socio-economic applications. The authors extracted features from very high-resolution satellite imagery with a resolution of 0.5 meters containing approximately 30,000 tiles of the city of Mumbai using a ResNet-152 architecture. \hl{These features were then further processed using principal component analysis and reduced to 1-dimensional manifolds, which were subsequently clustered using k-means and mapped against the prevalence of deprived areas in each cluster}. Although their experiments did not attempt to detect deprived areas directly, they found a correlation between clusters and socio-economic indicators. This suggests that unsupervised feature extraction and clustering may have potential for urban tasks such as slum detection. Further research reinforces this by demonstrating that cities may follow common formation patterns \cite{taubenbockSevenCityTypes2020}. Inspired by these works, we employ deep learning feature extraction with pre-trained neural networks and clustering in our processing pipeline in this experiment.\par 

To assign clusters as slum and non-slum, we leverage the dataset on worldwide complexity scores made available by~\citet{somanWorldwideDetectionInformal2020}. The authors proposed an approach to map slums that uses geometric and topological patterns of the roads and buildings available on OpenStreetMap to detect slums. Their approach uses general mathematical properties of graphs and street block geometry to determine building access. The output of their model is a vector file per country that contains polygons with a complexity score. Higher complexity scores denote more developed areas, and lower complexity scores indicate less developed. 
The authors argue that focusing on the topologically invariant properties of maps allows greater generalisability as it does not depend on complex morphology or visual clues, which are all context and history-dependent~\citet{somanWorldwideDetectionInformal2020}. Yet, as the authors point out in their paper, topological (their approach) and computer-vision approaches are not mutually exclusive. In this chapter, we incorporate the complexity scores developed by~\citet{somanWorldwideDetectionInformal2020} and use them in conjunction with satellite imagery obtained for the areas in a completely novel data pipeline that does not require any labelled data on slum locations. \par
Regarding the imagery used in our experiments, we employ the dataset made available by~\citet{gram-hansenMappingInformalSettlements2019}, the first publicly available dataset on slum mapping. We compare our baseline and unsupervised method with the results found by the authors for the locations using multispectral data classification. \par
In the next section, the experiments and methodology are described.

\section{Experiments}
\label{subsec:unsup-experiments}

This experiment evaluates the performance of a novel data processing pipeline that can identify slums in an urban area without visual inspection or labelled data. In our pipeline, we employ medium-resolution satellite imagery from the Sentinel-2 mission with ten metres resolution curated by~\citet{gram-hansenMappingInformalSettlements2019}, feature extraction using convolutional neural networks, clustering and complexity scores developed by~\citet{somanWorldwideDetectionInformal2020}. We compare our results with a supervised learning baseline model based on convolutional neural networks and results found by~\citet{gram-hansenMappingInformalSettlements2019} for this dataset. Details of the data, pre-processing, baseline model, feature extraction, clustering, complexity scores and evaluation metrics are given below.\par

\subsection{Data}

\begin{figure}
  \centering
  \includegraphics[width=\linewidth]{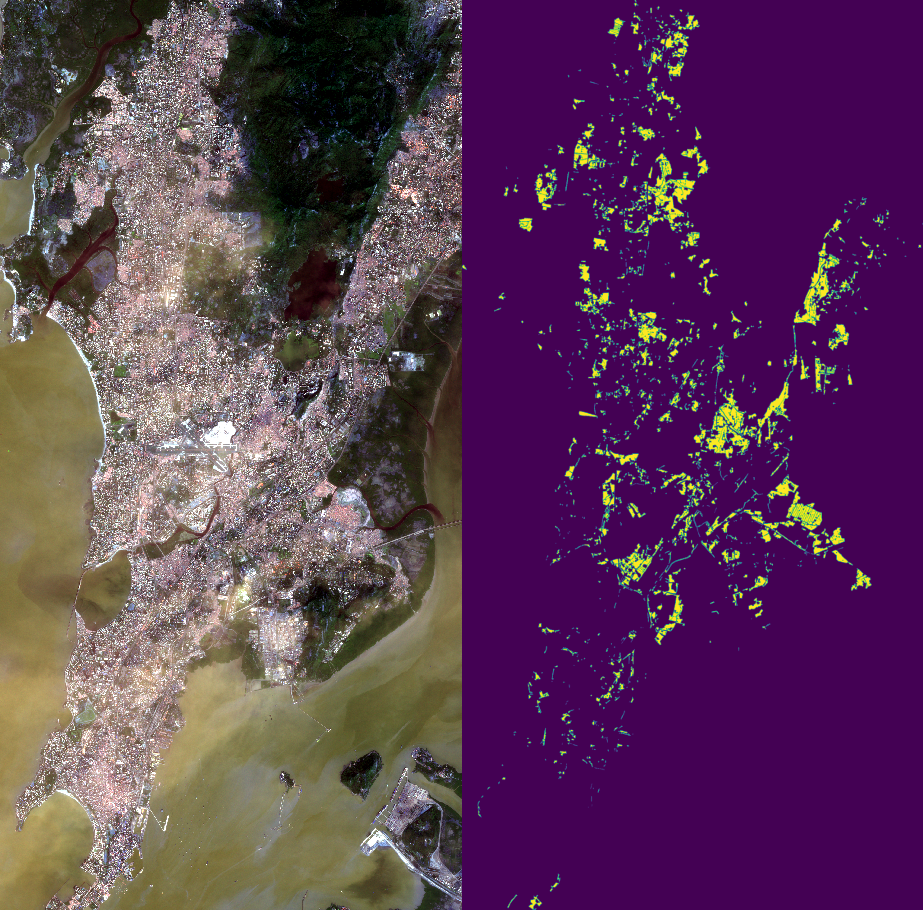}
  \caption{\textbf{Left:} Sentinel-2 image with ten metres resolution of Mumbai, India. \textbf{Right:} Ground-truth/Reference Map. The yellow polygons were annotated as slum areas and were used as ground truth in the supervised model.}
\label{fig:mumbai_merged}
\end{figure}

\begin{figure}
  \centering
  \includegraphics[width=1\linewidth]{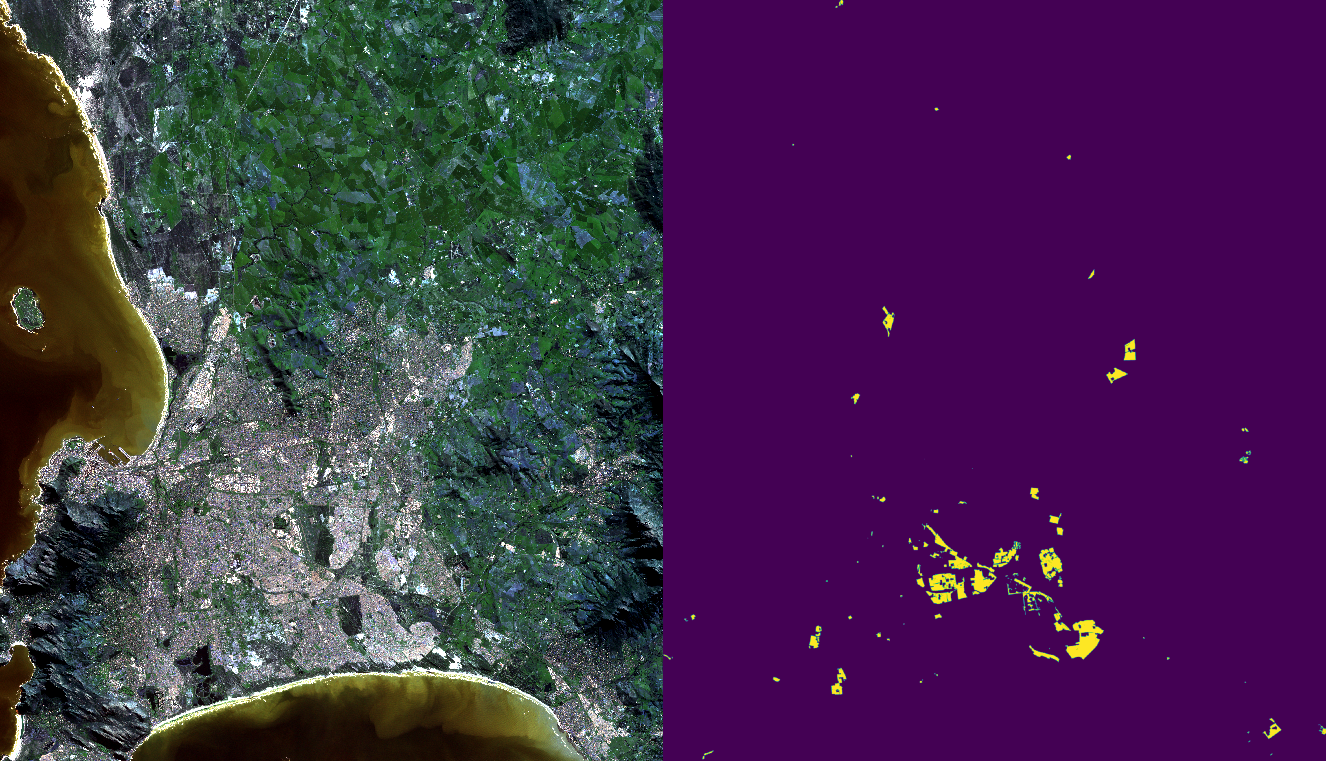}
  \caption{\textbf{Left:} Sentinel-2 image with ten metres resolution of Cape Town, South Africa. \textbf{Right:} Ground-truth/Reference Map for the same location.}
\label{fig:capetown_merged}
\end{figure}

Two locations are employed to investigate the potential of unsupervised learning for detecting slums: Mumbai in India and Cape Town in South Africa. The satellite imagery was collected and labelled by~\citet{gram-hansenMappingInformalSettlements2019} and consists of Sentinel-2 images with ten metres resolution. Though the dataset contains other locations, our focus in this chapter is on large urban areas; hence, only Mumbai and Cape Town, the most extensive areas, were selected for this experiment. The other areas available in the dataset are only part of larger locations and, therefore, would not be suitable for training a supervised learning model with convolutional neural networks or have the land uses found in~\citet{taubenbockSevenCityTypes2020}, our reference for setting the number of clusters. \hl{Also, the technique used in this chapter, convolutional neural networks, expects tiles as input and for that reason, larger areas are better suited.} As mentioned in Chapter \ref{chap:med_res}, the data for our selected locations contained null values or legend/code assigned to labels was not clear. Concretely, some locations contained labels 0, 1 and 2, which did not reflect the binary labels described in~\citet{gram-hansenMappingInformalSettlements2019}'s paper. After visually inspecting the areas, we re-assigned the areas labelled 2 as non-slums. The null values could be eliminated by changing the platform we used to load the data. Figure \ref{fig:mumbai_merged} and Figure \ref{fig:capetown_merged} show the satellite imagery and ground-truth data of the locations, and Table \ref{tab:description_areas_chap4} presents an analysis of the areas covered in this chapter. As can be seen in Table \ref{tab:description_areas_chap4}, this is an imbalanced data set, as only 3\% of the tiles are slums in Mumbai and less than 1\% in Cape Town. \par

\begin{table}
\centering
\begin{tabular}{ccccccc}
         & Height & Width  & Non-slum & Slum~    & Non-slum & Slum      \\
Location & \# of pixels & \# of pixels & \# of tiles & \# of tiles & \% of tiles & \% of tiles  \\
    \midrule
Mumbai   & 3920   & 1980   & 18831    & 573      & 97.0\%   & 3.0\%     \\
Cape Town & 6080   & 5300   & 79799    & 761      & 99.1\%   & 0.9\%    \\
\hline
\end{tabular}
\caption{Data used in the experiments presented in Chapter \ref{chap:unsupervised}.}
\label{tab:description_areas_chap4}
\end{table}


\subsection{Data Pre-Processing and Modelling}

\begin{figure}
\centering
\includegraphics[width=1\columnwidth]{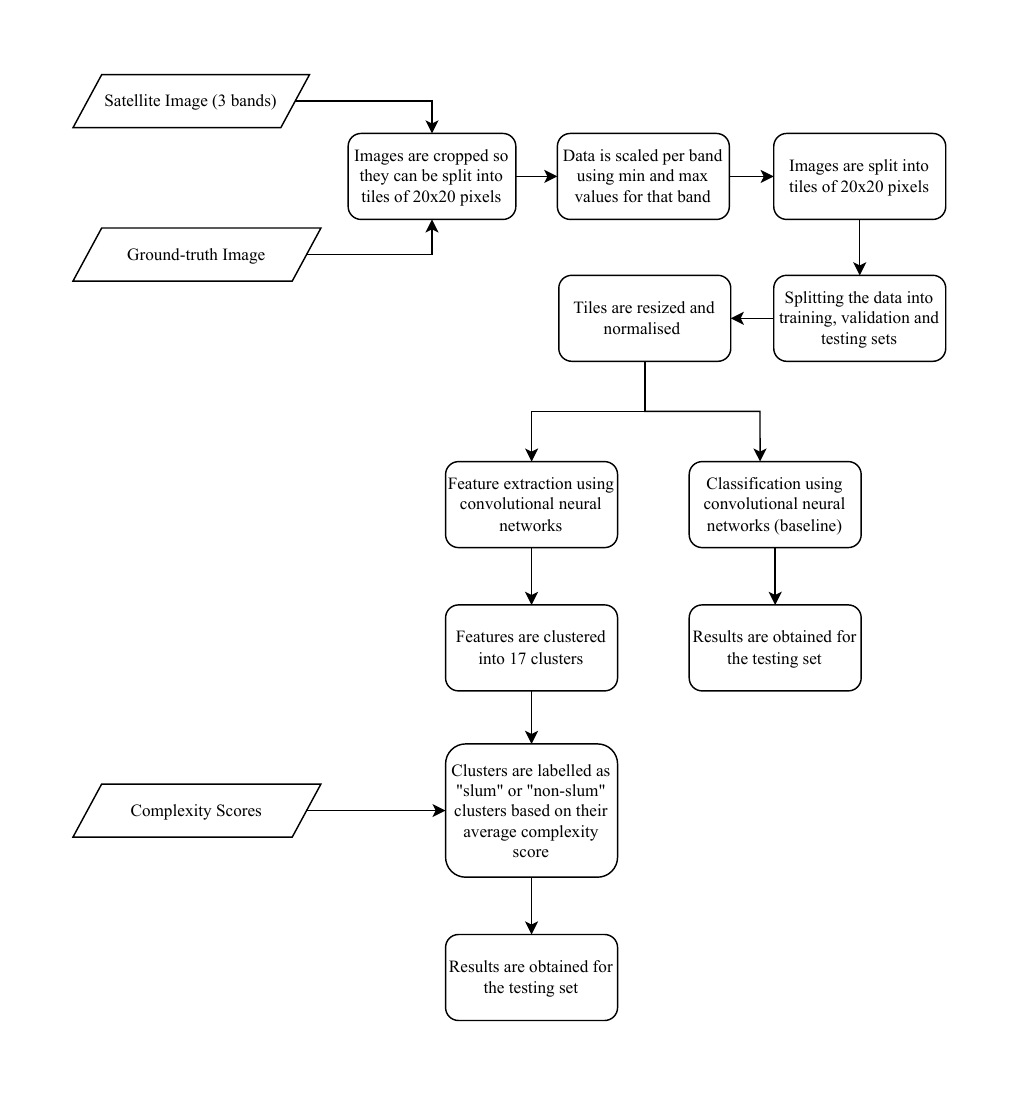} 
\caption{Methodology developed in our experiments.}
\label{fig:diagram_unsupervised}
\end{figure}

The methodology proposed in this experiment is shown in Figure \ref{fig:diagram_unsupervised}. 
Firstly, as in ~\citet{blockUnsupervisedDeepLearning2017}’s experiments, which performed experiments employing unsupervised learning to detect slums, only the visible bands (blue, green and red) are selected for processing. The imagery is scaled from 16-bit to 8-bit to ensure compatibility with the selected pre-trained deep learning model and with the image transformations applied. The data is scaled using the minimum and maximum values of each band to minimise the loss of information. \hl{Secondly, satellite imagery and ground-truth data are cropped to be divided into tiles of 20 by 20 pixels (approximately 200 x 200 metres), that were given as input to the convolutional neural network}. The size of the tiles was chosen based on the work of ~\citet{taubenbockSevenCityTypes2020}, who, as mentioned in Section \ref{sec:unsuper_related_work}, investigated common formation patterns in cities and whose work influenced the development of our data processing pipeline. Investigating approaches using less data for training is desirable in slum mapping as generating labels in a real scenario can be costly \cite{leonitaMachineLearningBasedSlum2018}. Thus, only 20\% of the slum tiles are used to train the model, and the remaining 80\% of slum tiles and non-slum tiles are used to test the model (Table \ref{tab:train_test_unsupervised} shows the number of tiles assigned for training and testing). In the case of the supervised learning approach, the training set was further divided so that 30\% of it was used for validation of the model during training. Also, when the majority of pixels in a tile were labelled as slums, then the tile was considered to be a slum tile. Otherwise, the tile was marked as a non-slum tile. To account for the imbalance in the data, the non-slum class is under-sampled with a proportion of four to one. Consequently, the baseline is trained with 399 tiles (80 slums and 319 non-slums) in the case of Mumbai and with 532 tiles (106 slums and 426 non-slums) for Cape Town. \par

\begin{table}
\centering
\begin{tabular}{lcc|cc}
                             & \multicolumn{2}{c}{Training set} & \multicolumn{2}{c}{Testing set} \\
                             & Non-Slum        & Slum           & Non-Slum      & Slum         \\
\hline
Location                     & \# tiles        & \# tiles       & \# tiles      & \# tiles     \\
\multicolumn{1}{c}{Mumbai}   & 319              & 80            & 18,375        & 459          \\
\multicolumn{1}{c}{Capetown} &    426          & 106            & 79,191        & 609         \\
\hline
\end{tabular}%
\caption{Tiles assigned for training (and validation in the case of supervised learning) and testing.}
\label{tab:train_test_unsupervised}
\end{table}

\textbf{Baseline Model}: the model adopted as the baseline is a  pre-trained ResNet18 architecture, trained initially on ImageNet images and fine-tuned for our data. As mentioned in Section  \ref{sec:lit_techniques_high_res}, convolutional neural networks apply filters to detect local patterns in the data. These filters have weights associated with them that are adjusted during the training phase of the model development. In the case of pre-trained models, the weights have already been adjusted, pre-trained, for another dataset (ImageNet) and are further modified during the fine-tuning phase for our data. This process, called transfer learning, makes training quicker and more effective in many computer vision applications, including mapping slums \cite{starkSatelliteBasedMappingUrban2020}. \par
The supervised model choice followed from~\citet{bellLocatingInformalUrban2020}, who tested ResNet models of different sizes for mapping slums with satellite imagery. Both the supervised model (baseline) and the unsupervised model were implemented in PyTorch 1.10.2. Before loading images for training, tiles were resized to 224 x 224 pixels and normalised as expected by the pre-trained ResNet18 model. The supervised model was trained using a batch size of eight and for 50 epochs. The small batch size is appropriate considering the small number of tiles available for training (399 and 532 for Mumbai and Cape Town, respectively) and the complexity of the architecture chosen, as it allows many updates of the model weights per epoch. Early stopping was triggered when the average loss of the validation set was 20\% higher than the average of the last ten epochs to prevent overfitting. \par

\textbf{Feature Extraction and Clustering}: As shown in Figure \ref{fig:diagram_unsupervised}, features were extracted using convolutional neural networks. Care was taken so that the same tiles were used to train both models, and the model chosen for the feature extraction was a ResNet18 model pre-trained with the ImageNet data set. The extracted features for each tile (a vector with 1000 rows) were subsequently fitted to a k-means model initialised using Scikit-learn's default initialisation and 100 repetitions. The number of repetitions was set following from~\citet{frantiHowMuchCan2019}, who performed long investigations to determine how much k-means can be improved using better initialisation and repeats. The number of clusters chosen is seventeen, and it was selected based on~\citet{taubenbockSevenCityTypes2020}'s work, mentioned earlier in this chapter, which analysed satellite imagery of 110 cities worldwide using the local climate zones classification scheme (that has seventeen different climate zones) and found that the number of clusters to be appropriate to describe the diversity of land covers found in urban areas. \par

\begin{figure}
    \centering
    \begin{minipage}{0.5\textwidth}
        \centering
        \includegraphics[width=0.9\textwidth]{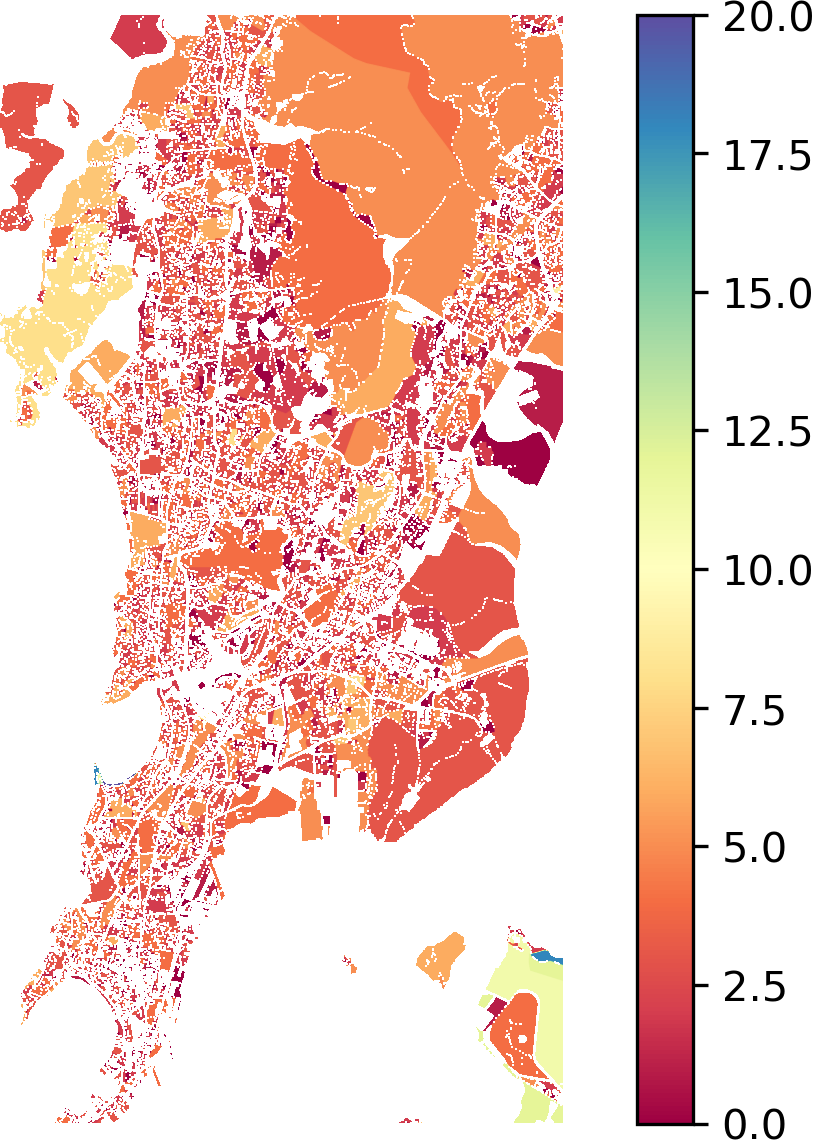}
  \caption{Complexity scores for Mumbai, India. }
\label{fig:complexity_mumbai}
    \end{minipage}\hfill
    \begin{minipage}{0.50\textwidth}
        \centering
        \includegraphics[width=0.9\textwidth]{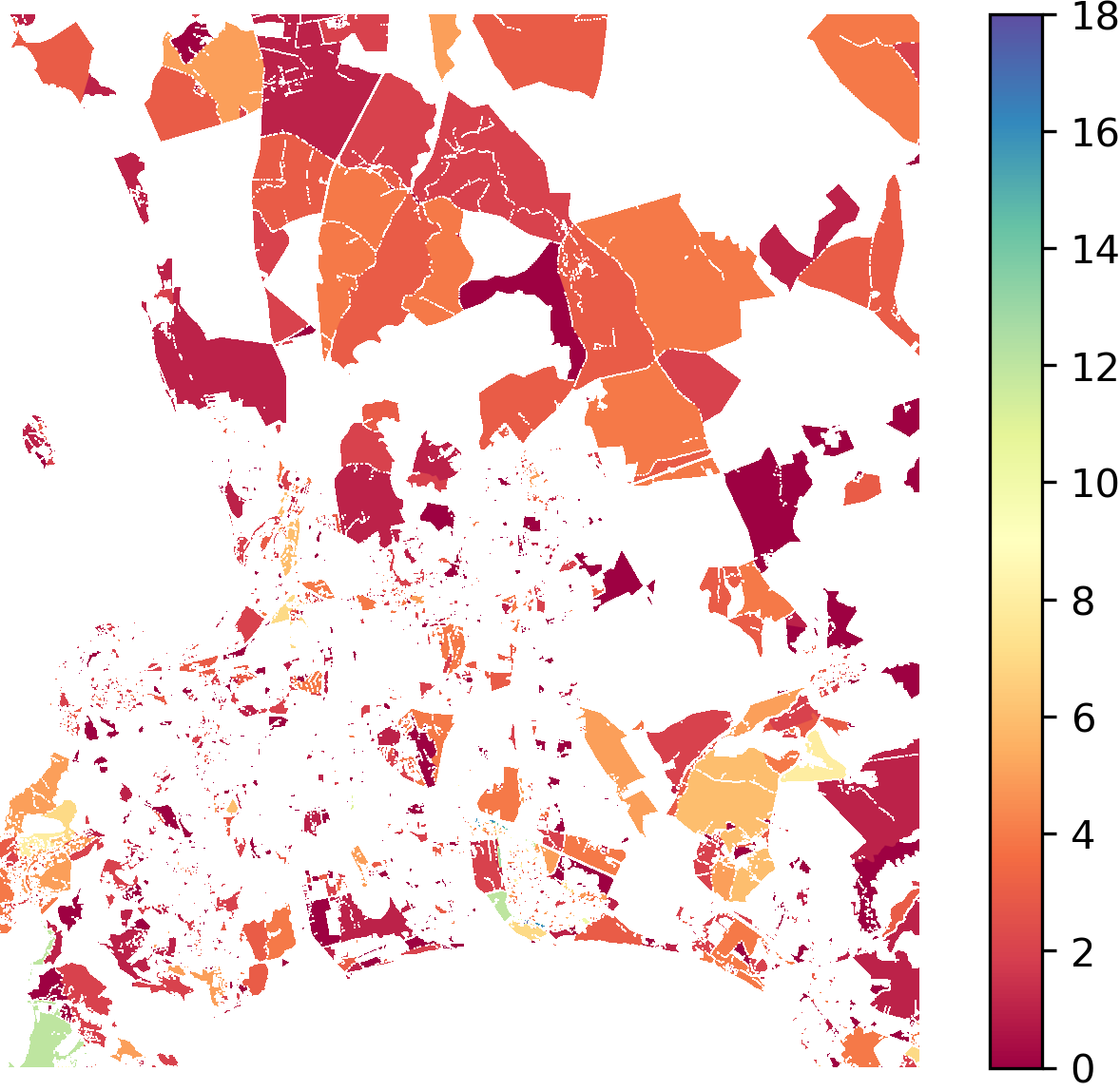}
  \caption{Complexity scores for Cape Town, South Africa. Higher scores denote more developed areas.}
\label{fig:complexity_capetown}
    \end{minipage}
\end{figure}

\textbf{Complexity Scores}: To decide which clusters should be considered slums and non-slums, the complexity score dataset designed by~\citet{somanWorldwideDetectionInformal2020} is leveraged. This dataset is not publicly available but can be requested through a form and is available free of charge for research purposes. The data consists of JSON files available per country. The India and South Africa files were downloaded and converted to a raster file. \hl{This raster has the same number of pixels as the Sentinel-2 image of each location}. The complexity score for Mumbai ranged between 0 and 20 and Cape Town between 0 and 18. As mentioned, lower scores denote less developed areas. Figures \ref{fig:complexity_mumbai} and \ref{fig:complexity_capetown} show the complexity score for the two areas investigated in this paper. This complexity score was set based on information available on OpenStreetMap.
For this reason, some locations within the city do not have a complexity score. In the case of Mumbai, 41\% of the area of the image, that is 41\% of the pixels, did not have a complexity score (mostly areas where water bodies are located), and in Cape Town, that was the case for 63\% of the image. \hl{To decide which clusters were considered ``slum clusters", a three-step process was followed. First, the image of the whole location was divided into tiles and the average complexity of each tile was calculated by averaging the complexity value of each pixel in that tile (a tile has a dimension of 20 by 20 pixels). Each tile in the image belongs to a cluster. Using all tiles assigned to each cluster it was possible to find a median complexity score for each cluster.} Subsequently, clusters with the lowest values of median complexity score, \hl{that is, clusters with complexity score below the median value for each location}, were assigned as ``slum clusters" (see details of each one in Table \ref{tab:cluster_info}). The results obtained by clustering the extracted features and the classification obtained using supervised learning were then compared at the pixel level using the evaluation metrics described below.




\subsection{Evaluation Metrics}

The results were compared using accuracy, the most common metric used to measure results in slum classification, and intersection over union, recommended when significant imbalances in the data exist. We also present the confusion matrices for each method. Although the models performed classification at the tile level, the metrics were calculated at the pixel level to allow better comparison with the results achieved by \cite{gram-hansenMappingInformalSettlements2019}, who performed experiments with this dataset using multispectral data classification at the pixel level. The mathematical expressions for the evaluation metrics can be found in Section \ref{sec:lit_lack_metrics}. \par

\section{Results}

In this experiment, we present a pipeline to process freely available satellite imagery to detect slums without requiring labels or visual inspection. We compare the results of our novel unsupervised learning approach with a baseline supervised learning model and with the results obtained by \cite{gram-hansenMappingInformalSettlements2019} for the same dataset. \par
As seen in Table \ref{tab:unsupervised_vs_supervised}, the supervised method performed better than the unsupervised method in both locations. The mean intersection over union was 0.46 and 0.51 for Mumbai and Capetown with the supervised learning method and 0.28 and 0.31 for the same cities with the unsupervised learning method. The supervised learning method had an accuracy of 0.83 for Mumbai and 0.95 in Cape Town, whereas the unsupervised method had an accuracy of 0.52 and 0.60 for the same locations.

\begin{table}[h]
\resizebox{\textwidth}{!}{%
\begin{tabular}{ccccc|cccc}
         & \multicolumn{4}{c}{Supervised learning}      & \multicolumn{4}{c}{Unsupervised   learning}  \\
        \hline
Location & Accuracy & IoU Non-slum & IoU Slum & Mean IoU & Accuracy & IoU Non-slum & IoU Slum & Mean IoU \\
Mumbai   & 0.84     & 0.84        & 0.08     & 0.46     & 0.53     & 0.52        & 0.03     & 0.27     \\
Capetown & 0.95     & 0.95        & 0.07     & 0.51     & 0.61     & 0.60        & 0.01     & 0.31    \\
\hline
\end{tabular}%
}
\caption{Results of the comparison of our unsupervised learning approach (feature extraction using convolutional neural networks and subsequent clustering) and a supervised learning approach (fine-tuned convolutional neural networks). Accuracy, Intersection over Union (IoU), and mean Intersection over Union (mean IoU) are shown.}
\label{tab:unsupervised_vs_supervised}
\end{table}

Also, the confusion matrices are provided (Tables \ref{tab:confusion_supervised} and \ref{tab:confusion_unsupervised}) for transparency and also to help assess the results of the models. As can be seen, the number of non-slum pixels assigned as slums in Mumbai was proportionally higher than in Cape Town; that is, there were more false positives (\(FP\)) in Mumbai. With regards to the false negatives, slum pixels assigned as non-slums, both models had several false negatives that have the same magnitude as the true positives. 

\begin{table}[h]
\centering
\begin{tabular}{cccc|cc}
\multicolumn{2}{c}{\multirow{3}{*}{}} & \multicolumn{2}{c}{Mumbai}    & \multicolumn{2}{c}{Cape Town} \\
\multicolumn{2}{c}{}                  & \multicolumn{2}{c}{Predicted} & \multicolumn{2}{c}{Predicted} \\
\multicolumn{2}{c}{}                  & Non-slum       & Slum         & Non-slum       & Slum         \\
\hline
\multirow{2}{*}{\begin{tabular}[c]{@{}c@{}}Ground \\ truth\end{tabular}} & Non-slum & 6,171,062 & 1,067,023 & 30,254,143 & 1,397,978 \\
                & Slum                & 170,138        & 125,377      & 147,857        & 120,022     \\
                \hline
\end{tabular}%
\caption{Confusion Matrix for Supervised Learning method using ResNet18 pre-trained with ImageNet images and fine-tuned for our dataset.}
\label{tab:confusion_supervised}
\end{table}

\begin{table}[h]
\centering
\begin{tabular}{cccc|cc}
\multicolumn{2}{c}{\multirow{3}{*}{}} & \multicolumn{2}{c}{Mumbai}    & \multicolumn{2}{c}{Cape Town} \\
\multicolumn{2}{c}{}                  & \multicolumn{2}{c}{Predicted} & \multicolumn{2}{c}{Predicted} \\
\multicolumn{2}{c}{}                  & Non-slum       & Slum         & Non-slum       & Slum         \\
\hline
\multirow{2}{*}{\begin{tabular}[c]{@{}c@{}}Ground \\ truth\end{tabular}} & Non-slum & 3,810,560 & 3,427,525 & 19,172,597 & 12,479,524 \\
                & Slum                & 124,240        & 171,275      & 107,803        & 160,076     \\
                \hline
\end{tabular}%
\caption{Confusion Matrix for Unsupervised Learning method using ResNet18 pre-trained with ImageNet images for feature extraction, clustering and complexity scores to assign "slum" and non-slum clusters.}
\label{tab:confusion_unsupervised}
\end{table}

\begin{figure}
    \centering
    \begin{minipage}{0.5\textwidth}
        \centering
        \includegraphics[width=0.9\textwidth]{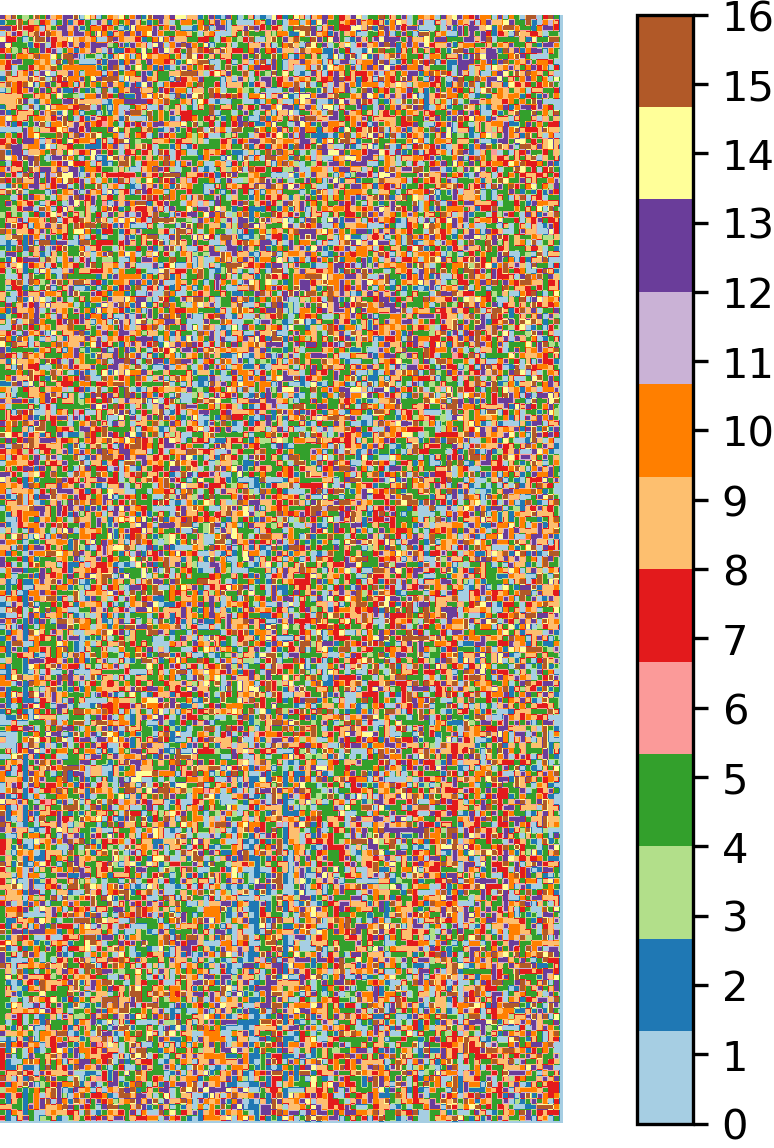} 
        \caption{Clusters in Mumbai}
        \label{fig:clusters_mumbai}
    \end{minipage}\hfill
    \begin{minipage}{0.50\textwidth}
        \centering
        \includegraphics[width=0.9\textwidth]{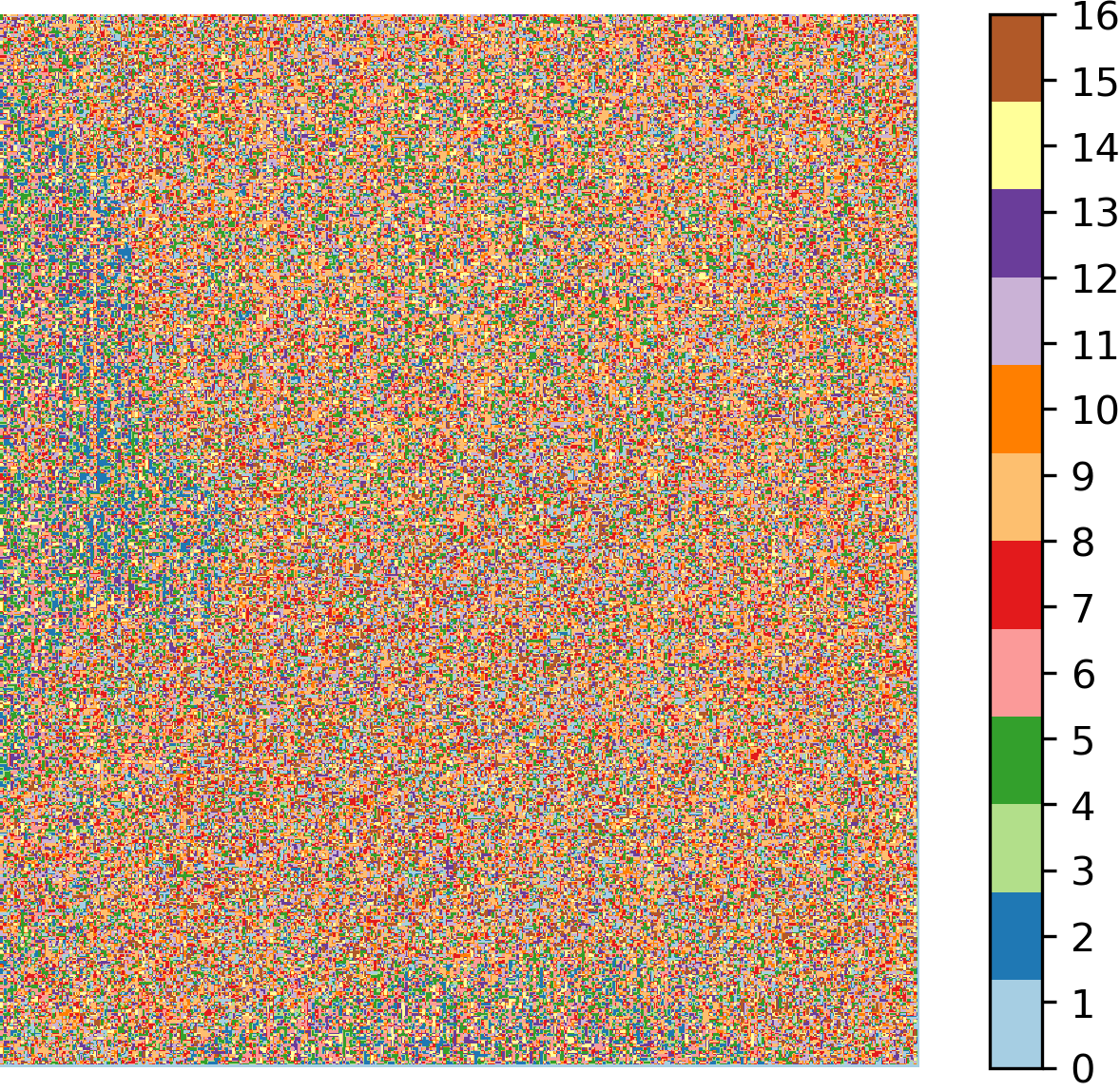} 
        \caption{Clusters in Cape Town}
        \label{fig:clusters_capetown}
    \end{minipage}
\end{figure}

\begin{figure}
  \centering
  \includegraphics[width=\linewidth]{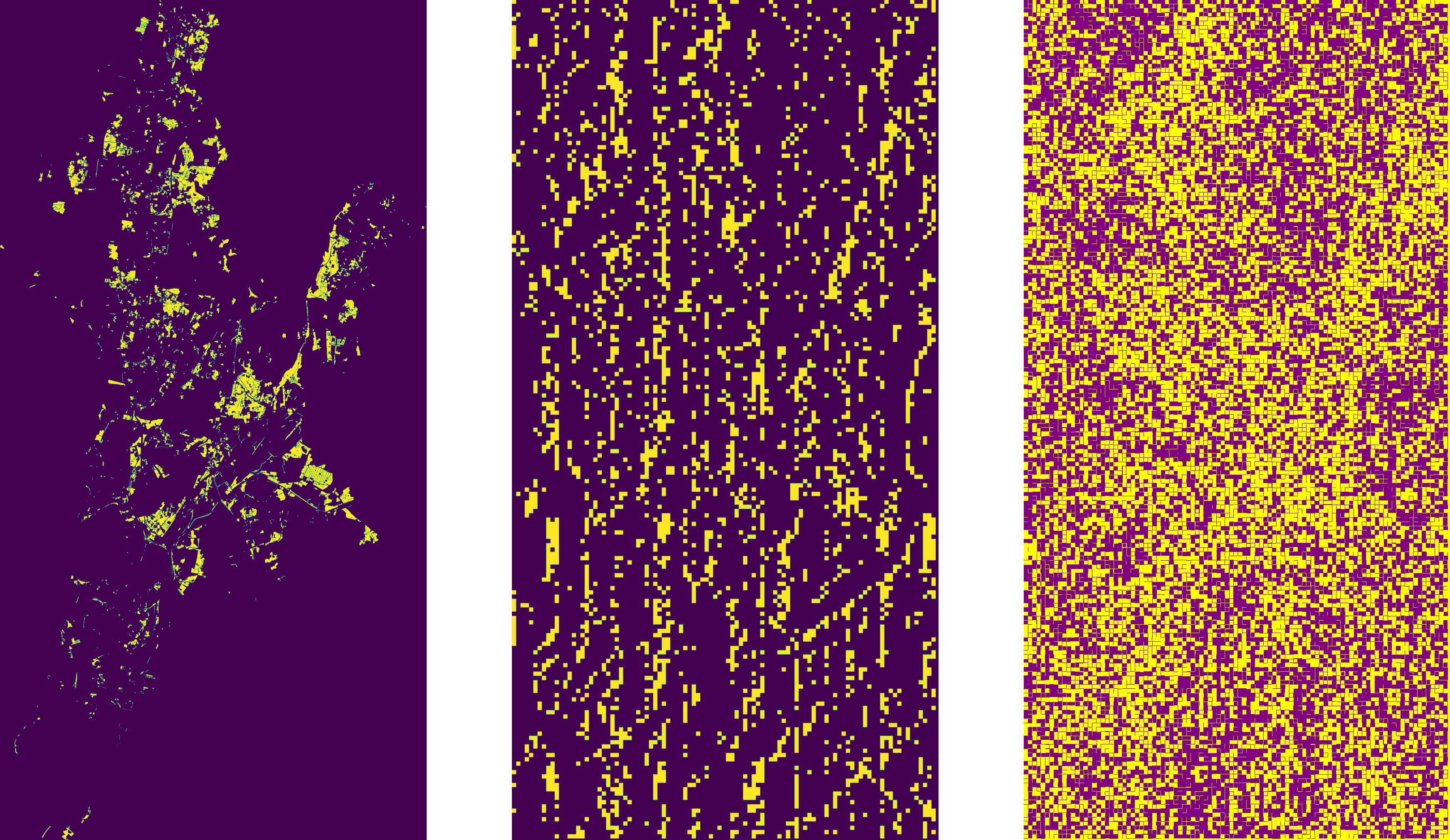}
  \caption{\textbf{Left:} Ground truth/Reference Map of Mumbai, India. The pixels in yellow denote slums, and in purple, non-slums. \textbf{Middle:} Results obtained with the supervised learning approach. \textbf{Right:} Unsupervised approach.}
\label{fig:mumbai_ground_super_unsu}
\end{figure}

\begin{figure}
  \centering
  \includegraphics[width=\linewidth]{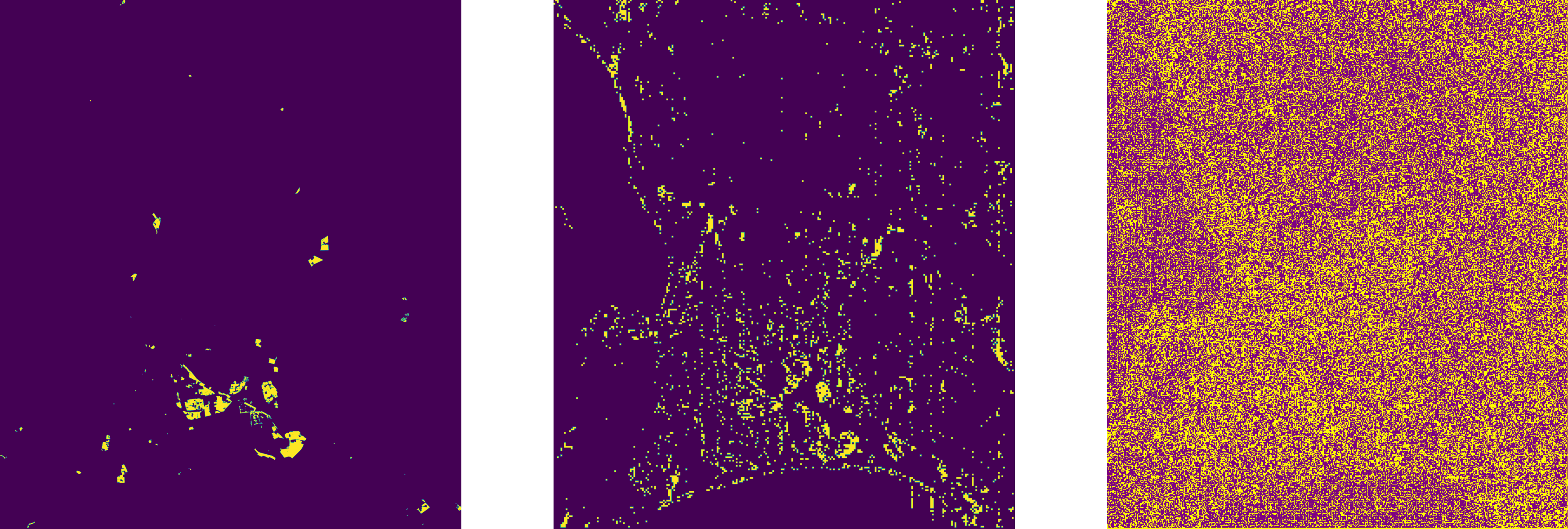}
  \caption{\textbf{Left:} Ground truth/Reference Map of Cape Town, South Africa. The pixels in yellow denote slums, and in purple, non-slums. \textbf{Middle:} Results obtained with the supervised learning approach. \textbf{Right:} Unsupervised approach.}
\label{fig:cape_ground_super_unsu}
\end{figure}

The decision of which clusters would be described as “slum clusters” considered the median complexity of clusters in each location. Table \ref{tab:cluster_info} presents the number of tiles in each cluster and the median complexity of clusters. For Mumbai, the percentage of tiles assigned to each cluster was in the range of 0.03\% to 10.5\%, and for Cape Town, it was in the range of 1.8\% to 10.4\%. Regarding the median complexity of clusters, in Mumbai, it was in the range of 2.95 to 4.0, and in the case of Cape Town, between 2.16 and 3.0. Clusters with a median complexity score below 3.5 were assigned as slum clusters in Mumbai (clusters with ID 0, 1, 3, 5, 7, 9, 15, 16) and below 3.0 in Cape Town (clusters with ID 0, 3, 5, 7, 11, 12, 15, 16). Using the ground-truth data, it is possible to observe that some clusters contain most of the slum tiles; for instance, clusters 5 and 7 for Mumbai have 13.5\%  and 15\% of the total slum tiles.
Similarly, clusters 1, 12 and 15 for Cape Town contain 11.8\%, 12.0\% and 17.4\% of all slum tiles. This information is available in Table \ref{tab:cluster_info} for reference and analysis of the results. Figures \ref{fig:clusters_mumbai} and \ref{fig:clusters_capetown} show the clusters in each location. Due to the high number of clusters, it can be challenging to visualise patterns of distributions in these images. We compare the results of the unsupervised and supervised approaches using the binary labels slum and non-slum for Mumbai in Figure \ref{fig:mumbai_ground_super_unsu} and for Cape Town in  Figure \ref{fig:cape_ground_super_unsu}. In the next section, there is a discussion about the obtained results.

\begin{table}

\centering
\resizebox{\textwidth}{!}{%
\begin{tabular}{ccccccccc}

            & \multicolumn{4}{c}{Mumbai}                                    & \multicolumn{4}{c}{Cape Town}                                  \\
Cluster\_ID & \# of tiles    &  \# of tiles        & Tiles per & Median        &  \# of tiles  & \# of tiles        & Tiles per & Median        \\
            & non-slum & slum & Cluster \%                & Complexity    & non-slum  & slum & Cluster \%                & Complexity    \\
    \midrule
0           & 1812        & 37          & 9.8\%             & \textbf{3.01} & 1452        & 35          & 1.9\%             & \textbf{2.87} \\
1           & 698         & 18          & 3.8\%             & \textbf{3.00} & 6553        & 72          & 8.3\%             & 3.00          \\
2           & 1252        & 25          & 6.8\%             & 3.89          & 3760        & 2           & 4.7\%             & 3.00          \\
3           & 272         & 5           & 1.5\%             & \textbf{2.95}          & 1413        & 9           & 1.8\%             & \textbf{2.21} \\
4           & 1708        & 32          & 9.2\%             & 3.49          & 5853        & 4           & 7.3\%             & 3.00          \\
5           & 1887        & 62          & 10.3\%            & \textbf{3.00} & 5147        & 56          & 6.5\%             & \textbf{2.77} \\
6           & 6           & 0           & 0.0\%             & 3.75          & 4588        & 6           & 5.8\%             & 3.00          \\
7           & 1461        & 69          & 8.1\%             & \textbf{3.00} & 4276        & 42          & 5.4\%             & \textbf{2.58} \\
8           & 1922        & 28          & 10.4\%            & 3.61          & 8238        & 54          & 10.4\%            & 3.00          \\
9           & 1038        & 21          & 5.6\%             & \textbf{3.00} & 7036        & 26          & 8.8\%             & 3.00          \\
10          & 1951        & 22          & 10.5\%            & 3.73          & 3121        & 37          & 4.0\%             & 3.00          \\
11          & 18          & 3           & 0.1\%             & 3.77          & 6944        & 37          & 8.7\%             & \textbf{2.91} \\
12          & 1133        & 35          & 6.2\%             & 4.00          & 5088        & 73          & 6.5\%             & \textbf{2.49} \\
13          & 1102        & 35          & 6.0\%             & 3.60          & 3006        & 5           & 3.8\%             & 3.00          \\
14          & 556         & 9           & 3.0\%             & 3.79          & 5808        & 32          & 7.3\%             & 3.00          \\
15          & 829         & 22          & 4.5\%             & \textbf{3.07} & 5167        & 106         & 6.6\%             & \textbf{2.16} \\
16          & 730         & 36          & 4.1\%             & \textbf{3.02} & 1741        & 13          & 2.2\%             & \textbf{2.74} \\
Total       & 18375       & 459         & 100\%             &               & 79191       & 609         & 100\%             &       \\    

\end{tabular}
}
\caption{Number of Tiles in Each Cluster and Median Complexity of Clusters. In Bold, Clusters That Were Identified as "Slum Clusters"}
\label{tab:cluster_info}
\end{table}

\section{Discussion}
\label{sec_unsupervised_discussion}
In this experiment, we compared the results of a supervised and a novel unsupervised approach to detect slums in cities (Figure \ref{fig:diagram_unsupervised}). The results show that the supervised approach performed better than the unsupervised approach in both accuracy and intersection over union. That is expected since the latter did not have access to any labels. The supervised model obtained accuracy results above 0.80 in both locations; however, it performed better in Cape Town than in Mumbai (0.84 and 0.95). In particular, the number of false positives was proportionally higher in Mumbai than in Cape Town (see Table \ref{tab:confusion_supervised}). Mumbai has a higher percentage of slums than Cape Town, and it is possible the diminutive size of the training data was insufficient to capture the diversity of slums in the location (only 80 slum tiles, of which 30\% were used for validation of the deep learning model). Interestingly, this phenomenon is more easily observed in the confusion matrix (Table \ref{tab:confusion_supervised}) and visualisation of the predictions of the model (Figure \ref{fig:mumbai_ground_super_unsu}) than in the other metrics. The difference in mean intersection over union between Mumbai and Cape Town is slight, 0.46 and 0.51, and the difference in accuracy is only 0.09 (the accuracy is 0.84 and 0.95 for Mumbai and Cape Town, respectively). This suggests that reporting confusion matrices along metrics might be beneficial. Also, visualisations can be helpful, especially when only a small fraction of areas are sampled from the imagery for training. Such visualisation may be less helpful when most pixels are used for training, as in the experiments conducted by~\citet{gram-hansenMappingInformalSettlements2019} for this dataset, whose paper does not include visualisations of the predictions made by the model. While some researchers in slum mapping publish the prediction visualisations for all data used for testing, such as~\citet{perselloDeepFullyConvolutional2017} (Figure \ref{paper_area_3}), others only publish results for some areas, such as \cite{dufitimanaLeveragingPotentialConvolutional2023} (Figure \ref{paper_area_4}), and some do not make such visualisations available at all, as in \cite{gram-hansenMappingInformalSettlements2019}. Yet, as seen in this chapter, visualisation can be helpful when assessing results. \par
As for the results found for the unsupervised model, due to most clusters having non-slum tiles in them (see Table \ref{tab:cluster_info}, column “\# of tiles non-slum”), overall, the unsupervised learning model did not perform as well as the supervised method. Both unsupervised models for Mumbai and Cape Town had an intersection over union below 0.10 for the slum class, caused by tiles being classified as slums even when not labelled like that in the ground-truth data. The methodology developed for assigning slum and non-slum clusters did a fair job at identifying the slums with the highest percentage of slums in both locations: clusters 16 and 7 for Mumbai, for example, and clusters 0 and 15 for Cape Town, but as mentioned, overestimated the slum areas in both locations. Interestingly, the mean intersection over union of the unsupervised method outperformed the results obtained by~\citet{gram-hansenMappingInformalSettlements2019} in the case of Capetown (0.17 versus 0.31) and was only slightly worse than the case of Mumbai (0.40 versus 0.27). That may be because our unsupervised learning method uses a patch instead of a single pixel to classify the areas. Table \ref{tab:comparison_gram_ours_unsupervised} compares the results found by \cite{gram-hansenMappingInformalSettlements2019} for the same dataset. \par
The result suggests that our pipeline can assist in detecting slums in cities but that the data the model is exposed to has to capture the diversity of the slums in the location. That did not seem to have been the case for Mumbai, where both the supervised model and the unsupervised model, when only exposed to 20\% of the slum tiles of the location, performed worse compared to Cape Town. \par
The tiles in this experiment were small (20 by 20 pixels - an area of approximately 200 metres by 200 metres), and as such, results were comparable to the ones found by~\citet{gram-hansenMappingInformalSettlements2019}. These results indicate that looking at a patch (tile) of an image can improve results compared to looking at the value of a single pixel, even if that means sacrificing resolution (that is, performing the classification at a tile level as opposed to at pixel level). \par
In Cape Town, the mean intersection over union found with convolutional neural networks was much higher than the found by~\citet{gram-hansenMappingInformalSettlements2019}, 0.51 versus 0.17. That is noteworthy, especially considering that~\citet{gram-hansenMappingInformalSettlements2019} performed experiments using 80\% of the data for training, and our experiment only employed 20\% of the available labelled data (in the case of the slum class and even less for non-slums due to the undersampling performed to address the imbalance in the dataset). This suggests that convolutional neural networks do a better job than multispectral classification data when an appropriate number of tiles is available for training. Overall, the results suggest that representations learned using unsupervised learning can outperform multispectral data pixel-level classification, but they do not match the performance of supervised learning using deep learning. They would, therefore, be recommended when no training data is available for a location. \par
\hl{Still the intersection over union for the slum class is low for both supervised and unsupervised learning methods, raising questions about the suitability of the methods for practical applications. The expected model performance will depend on the demands and expectations of stakeholders.}

\begin{table}
\begin{tabular}{ccc|cc|cc}
 & \multicolumn{2}{c}{\citet{gram-hansenMappingInformalSettlements2019}'s} & \multicolumn{2}{c}{Supervised (Ours)} & \multicolumn{2}{c}{Unsupervised (Ours)} \\
Location  & Accuracy & Mean IoU & Accuracy & Mean IoU & Accuracy & Mean IoU \\
\hline
Mumbai    & 0.97     & 0.40     & 0.84     & 0.46     & 0.53     & 0.27     \\
Cape Town & 0.92     & 0.17     & 0.95     & 0.51     & 0.61     & 0.31    \\
\hline
\end{tabular}
\caption{Comparison between our results and the results obtained by~\citet{gram-hansenMappingInformalSettlements2019} for the same data.~\citet{gram-hansenMappingInformalSettlements2019} employed multispectral data classification paired with canonical correlation forests in their experiments, and we employed convolutional neural networks in our supervised learning method and the deep learning feature extraction and clustering in the unsupervised method.}
\label{tab:comparison_gram_ours_unsupervised}
\end{table}

Limitations of our work include that the dataset used to assign clusters as slums is free but not openly available. Access had to be requested through a form \cite{somanWorldwideDetectionInformal2020}. Also, the complexity scores were generated using data available in OpenStreetMap in July 2019, which means that they may not be entirely up-to-date on new developments in slums in the investigated areas. Also, there may be a mismatch between the data of the auxiliary dataset used for identifying slum clusters (in our case, the complexity score data) and the satellite imagery. In the case of our experiment, that problem is minimised since both datasets are from 2019, but that can be an issue if more recent imagery is used. Also, the method used in this paper for identifying slum clusters led to an overestimation of the number of slums in each location. Hence, more accurate methods to assign the slum and non-slum clusters would be desirable. As for the supervised model, it would be desirable to investigate approaches where areas selected for training are not randomly selected from the whole area, as the latter may be closer to a real-world scenario. \par
Since the publication of our work, other researchers have investigated the potential of using unsupervised learning to detect slums. \citet{govoortsMappingUrbanDeprivation2023} employed Google
Open Buildings dataset to extract features of tiles of 100 x 100 metres for Nairobi City, Kenya. These features were later clustered into ten clusters. These clusters are then inspected using very-high-resolution imagery of the area and labelled as slums and non-slum clusters. The researchers found that two clusters were “slum” clusters. The authors then employed this weakly labelled data (slum and non-slum clusters) to train two supervised models for which the input data were Sentinel-1 and Sentinel-2 imagery with ten metres resolution. The authors did not share the ground truth for the area, confusion matrices, code, and data. Still, the best model's F1-score, which is correlated to intersection over union, as seen in Section \ref{sec:lit_lack_metrics}, is 0.57, and the accuracy is 0.95. Their results may indicate that smaller tiles than ours and other sources of data assign clusters, such as Google
Open Buildings dataset, which was not available for Mumbai at the time of our experiment, may be a valuable tool for slum mapping with unsupervised approaches. \par

\section{Conclusions}

In this chapter, we develop and evaluate the performance of a data pipeline to detect slums in cities that does not require labelled data. Our experiments show that our pipeline, which involves feature extraction using convolutional neural networks and subsequent clustering, an unsupervised machine learning method, can outperform single-pixel classifiers such as multispectral data classification in Cape Town. This result addresses research question 2 of this thesis. It suggests that feature extraction using deep learning and clustering can be effective in detecting slums when the model is exposed to enough data of the location (in our case 20\% of slum tiles and four times this amount of non-slum tiles) and the slum prevalence in the location is less than 3\%. Still, our pipeline overestimated the presence of slums, so improved methods for identifying slum clusters would be desirable. As for our second research question in this chapter, regarding the comparison of our novel pipeline with a baseline using convolutional neural networks, the baseline outperformed the novel approach in the studied locations; however, the new pipeline has the advantage of not requiring labels on the slum locations. \par
 Our contribution is the first, to the best of our knowledge, experiment to employ an unsupervised approach to detect slums and freely available medium-resolution satellite imagery. Moreover, the technique introduced does not require any labels or visual inspection, a limitation of previous studies. Also, we perform our experiments using open data and make the code used in our experiment freely available, something new in slum mapping. Our baseline, a supervised approach conducted at the tile level, outperforms the previous state-of-the-art for this dataset by a large margin.\par
These results indicate that unsupervised learning and freely available medium-resolution imagery can be a promising solution for mapping slums at scale. The possibility of not needing labels to detect slums in cities is significant given the challenges of obtaining ground-truth labelled data that can be used to train models and the difficulties of transferring models between locations. To develop a global slum inventory, the challenges related to the lack of labelled data need to be solved. Future work should focus on further developing approaches that require no labels, such as the one presented in this chapter.
 Also, more datasets with the locations of slums are needed to validate methods. This is the focus of Chapter \ref{chap:dataset}.
\doublespacing
\chapter{SlumMapVisionBR}
\label{chap:dataset}

In this chapter, we introduce SlumMapVisionBR, a new dataset composed of freely available medium-resolution images of over one hundred municipalities in Brazil and ground-truth data with slum areas for each location. \hl{We also assess the performance of commonly used slum mapping techniques on the SlumMapVisionBR dataset, providing a direct, unbiased comparison of models}.\par
The new dataset is freely available and can be accessed at: \href{https://zenodo.org/records/10073355}{https://zenodo.org/records/10073355}. The code to generate the dataset and model comparison can be accessed at: \href{https://github.com/ml-labs-crt/SlumMapVisionBR/}{https://github.com/ml-labs-crt/SlumMapVisionBR/}.

\section{Introduction \& Research Questions}
\label{sec:dataset_intro}

The UN-Habitat estimates that over one billion people live in slums; however, information on slums is only widely available at aggregate national levels and is not kept up to date. Efforts to automate the detection of slums rely on (very)-high-resolution satellite imagery that is costly to acquire and process and not freely available. Consequently, data are not openly shared and studies are limited to small areas. Hence, there is a lack of datasets that can be used to advance the development of a global slum inventory. \par
This chapter introduces a novel dataset for mapping slums with satellite imagery. SlumMapVisionBR is the first publicly available dataset of Landsat imagery with a 30-metre resolution and the largest available dataset for training models to detect slums with satellite imagery. It is comprised of imagery and ground-truth data from 116 municipalities in Brazil.  
Our dataset and experiments address Research Question 1 of this thesis: 
\begin{itemize}
\item\textbf{To what extent can freely available medium-resolution satellite imagery and machine learning models be used to accurately detect slums?}
\end{itemize}

Through our experiment, we are also able to answer the following derived questions:
   \begin{itemize}
     \item What difference in performance can be obtained when comparing multispectral data classification with random forests and semantic segmentation using convolutions neural networks? 
\end{itemize}

Our experiments show that deep learning performed, on average, better than multispectral data classification when both were evaluated using the same experimental setting. The average accuracy and mean intersection over union were 0.89 and 0.47 for the deep learning method and 0.77 and 0.42 for multispectral data classification. \par

Our contributions include a novel dataset that can used to train machine learning to detect slums with 30-metre Landsat imagery and ground-truth data obtained through census field surveys of 116 locations in Brazil that contain slums. Also, the code to generate the dataset. We benchmark the SlumMapVisionBR dataset with commonly used techniques to map slums: multispectral data classification with random forest (pixel-level classification) and semantic segmentation employing deep learning convolutional neural networks. To the best of our knowledge, our experiments are the largest in terms of area covered ever conducted to detect slums with satellite imagery and hence are an important step towards evaluating the feasibility of using satellite imagery to detect slums at scale. \par



We discuss this chapter's relevant related work in the next section. \par

\section{Related Work}
\label{sec:dataset_related_work}

As mentioned previously, most of the information about slums comes from census surveys, and it is only available at national levels, so data cannot be used to train machine learning models directly. 
Mapping slums with passive forms of data collection has many challenges that range from many differing definitions of what constitutes a slum \cite{lilfordBecauseSpaceMatters2019}, and high “interurban” variability of slums, which may cause machine learning models not to transfer well between locations, that is, models trained in one city may not work well in a different location \cite{gaoAssessingSpatialTransferability2020a,starkSatelliteBasedMappingUrban2020,gram-hansenMappingInformalSettlements2019}. Researchers have also found slums to have a high “intraurban” variability, so even within the same city, slums can have different morphological features \cite{starkSatelliteBasedMappingUrban2020}. Also, the boundaries between slums and non-slum areas can be fuzzy in some locations, and there may not be any clear visual distinction between them \cite{starkSatelliteBasedMappingUrban2020}. \par
Moreover, as discussed in Section \ref{sec:lit_lack_dataset}, most researchers in the field tend to work with high-resolution imagery and have not shared their datasets publicly. As a result, most studies tend to be highly concentrated in some areas of the globe (Figure \ref{fig:studies_location_mahabir}) \cite{mahabirCriticalReviewHigh2018} and limited to small geographical areas \cite{kufferSlumsSpace152016}. Since studies are conducted for diverse locations, using distinct metrics and methodologies, and for datasets that are not publicly available, study comparison is difficult \cite{mahabirCriticalReviewHigh2018, burkeUsingSatelliteImagery2020}. \par
Additionally, available datasets have not become standard due to the limitations in the areas they cover, such as \citet{bayleCaseStudyMapping2020} and \citet{vermaTransferLearningApproach2019}’s data, or not being shared in a repository for datasets with persistent links or provenance of the satellite imagery, as it is the case of \citet{gram-hansenMappingInformalSettlements2019} data, which we used in Chapters \ref{chap:med_res} and \ref{chap:unsupervised}. Therefore, there is no universal dataset for the task of mapping slums with satellite imagery \cite{kochupillaiEarthObservationArtificial2022, kufferSpatialInformationGaps2021}. \par
In this chapter, we aim to address this gap in the literature by releasing a new dataset for mapping slums, SlumMapVisionBR, and making our dataset openly and publicly available. \hl{To facilitate comparison with further studies and integration of new practices, we benchmark our dataset with two methods: multispectral data classification with random forests and semantic segmentation with convolutional neural networks}. Multispectral data classification with random forests was chosen due to its low variability across studies \cite{mahabirCriticalReviewHigh2018, kufferSlumsSpace152016} and simplicity. In comparison to other traditional image processing methods, such as grey-level co-occurrence matrix, it requires fewer hyperparameters to be set. It also has the advantage of producing inference for the whole imagery, differently from grey-level co-occurrence matrix feature extraction, in which features cannot be extracted for the edges of the imagery. This allows us to compare both methods using the same training data. Semantic segmentation with convolutional neural networks has been employed to detect slums in high-resolution images with satisfactory results \cite{dufitimanaLeveragingPotentialConvolutional2023}, however, its performance had not been investigated in LandSat, medium-resolution imagery, yet, something we do in this chapter. \par
In the next section, we discuss the details of our experiments.

\section{Experiments}
\label{sec:dataset_experiments}

This chapter aims to introduce the SlumMapVisionBR dataset and provide a benchmark for the dataset employing algorithms commonly used to detect slums. In our pipeline, we obtain satellite images with 30-metre resolution using the Landsat API and crop these images using data about slums (slum polygons obtained through census field surveys) and central locations of each municipality. We then develop machine learning models to detect slums in each of the locations in the dataset. Details of the data, pre-processing, models and evaluation metrics are given below and a diagram of our methodology can be seen in Figure \ref{fig:diagram_dataset}.\par

\subsection{Data}
\label{sec:dataset_experiments_data}
The images that make up the dataset belong to the Landsat 5TM mission (Collection 2 Level-2) and were obtained using the Landsat API. There are 116 images (rasters), and each corresponds to one municipality in Brazil that contains slums. Each image/raster has six bands (blue, red, green, two near-infrared and a thermal band). The average size of the rasters is 268 \begin{math}\pm\end{math} 312 pixels by 269\begin{math}\pm\end{math}303 pixels, which is equivalent to an area of approximately 65\begin{math}km^{2}\end{math}. In total, the dataset covers an area of approximately 14.963\begin{math}km^{2}\end{math} (roughly half of the size of Belgium) and sixty-five times larger than the data provided in \citet{gram-hansenMappingInformalSettlements2019}, which was employed in the experiments in Chapters \ref{chap:med_res} and \ref{chap:unsupervised} of this thesis. 
The slums represent only a small fraction of the total area of the rasters in the SlumMapVisionBR dataset; on average, only 6.5\begin{math}\pm\end{math}7.6\% of pixels in the images are labelled as slums. \par

As mentioned in Chapter \ref{chap:lit_review}, the main sources of freely available satellite imagery are the Sentinel Satellite Missions, sponsored by the European Space Agency (ESA) and the Landsat Missions, provided by the United States Geological Survey (USGS). The Sentinel mission has a higher resolution, ten metres, than the Landsat mission, with imagery with a resolution of fifteen and thirty metres (see Table \ref{tab:cost_imagery} for spatial resolution of different satellites). Yet, the first Sentinel satellite dates from 2014, four years after the ground-truth data was collected, and hence, Landsat imagery with a 30-metre resolution was chosen, as it is the only freely available satellite imagery captured during the census collection period and so aligns with the ground-truth data. \par
 
\begin{figure}
    \centering
    \includegraphics[width=1\linewidth]{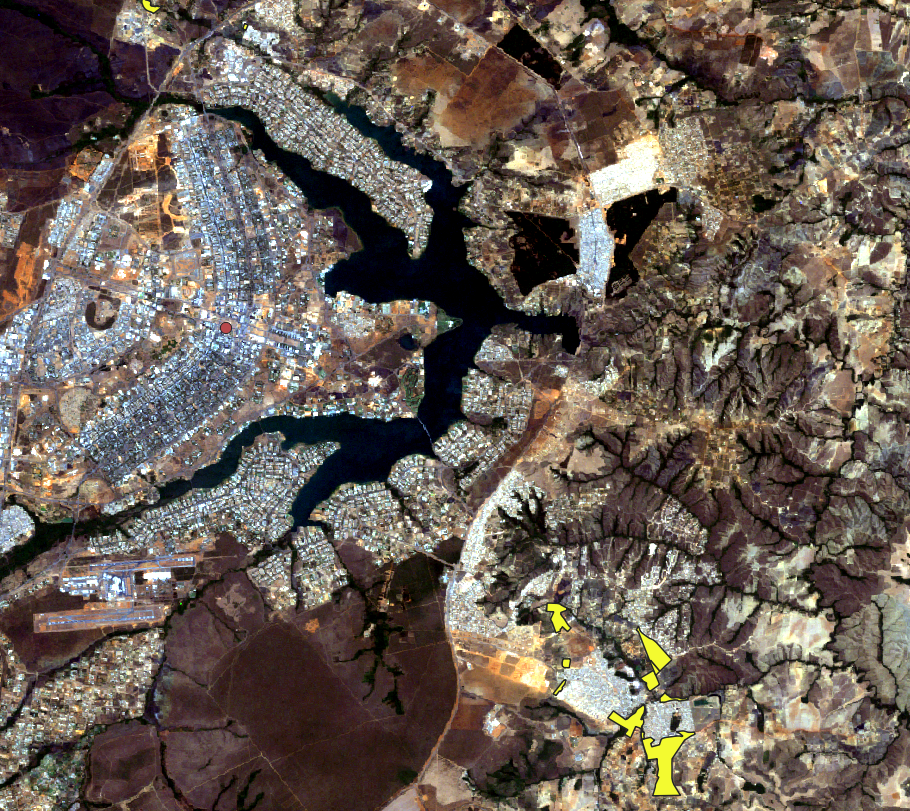}
    \caption{Part of the raster/image of Brasília in SlumMapVisioBR. Areas in yellow are slums, and the central point for the location is shown with a red dot (top left-hand side of the image). Original Landsat rasters were cropped so that a central point (red dot) of each municipality and all slums in that municipality were contained in the image that is part of the dataset.}
    \label{fig:part_raster}
\end{figure}

Only images with zero cloud cover were downloaded, and no other transformation was applied, as these images have already been processed for atmospheric effects. All bands were stacked and cropped using the boundaries of the slums and a central point for each municipality. This was done to make sure that the centre of the municipality was included in the raster, even if slums were only present on the outskirts of the location. This central point was obtained by downloading an auxiliary dataset made available by the Brazilian Statistics Authority \cite{ibgeLocalidadesIBGE2010}. See Figure \ref{fig:part_raster} for an example of the central location and raster of the municipality of Brasília.\par
All imagery was captured during the period of the Census 2010, between August and October of that year, so as to match the ground-truth data. The provenance of the satellite data is available as metadata in the repository where the SlumMapVisionBR data is available \cite{mattos_2023_10073355}.

\begin{figure}
  \centering
  \includegraphics[width=\linewidth]{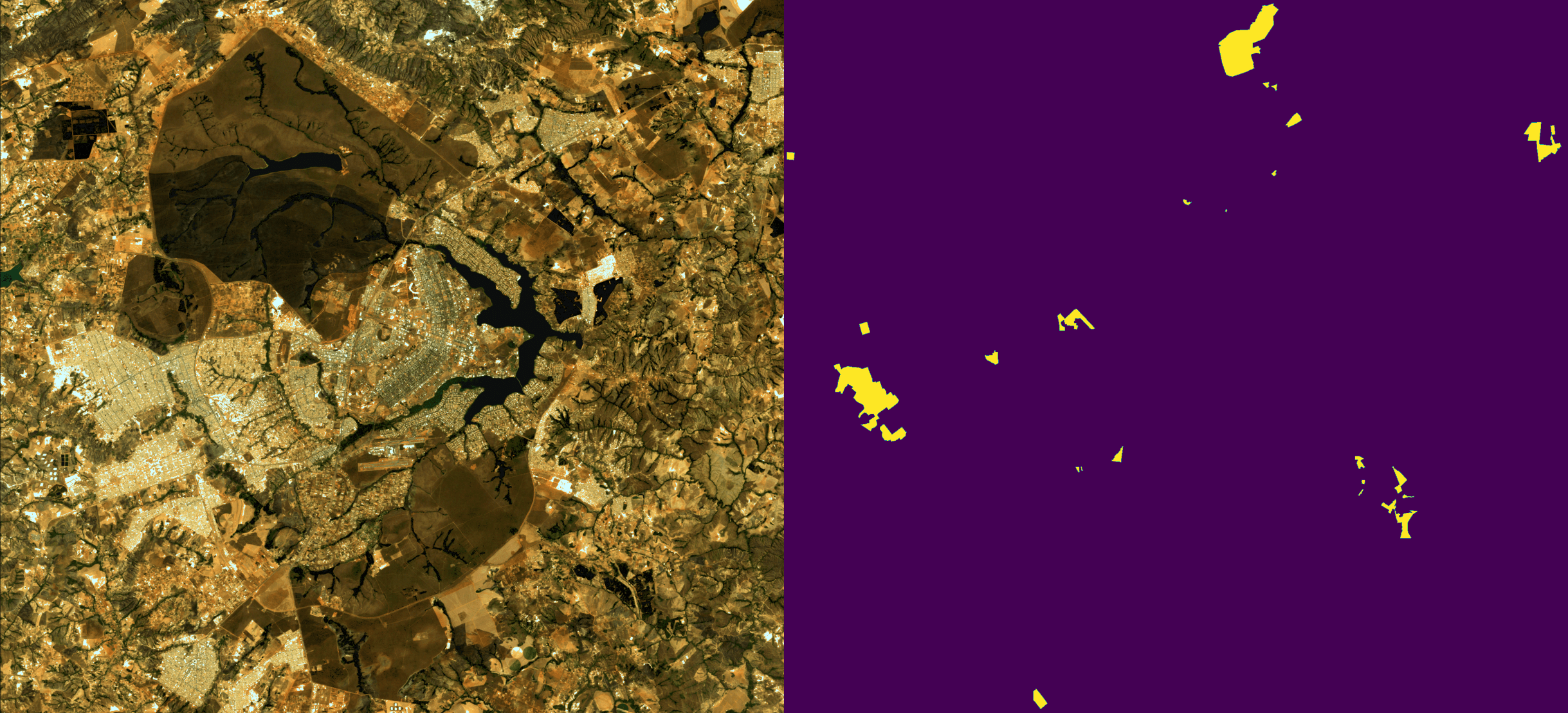}
  \caption{\textbf{Left:} Landsat image with thirty metres resolution of Brasília, Brazil. \textbf{Right:} Ground-truth/Reference Map. The yellow polygons were annotated as slum areas and were used as ground truth in the supervised model.}
\label{fig:brasilia_merged}
\end{figure}

\begin{figure}
  \centering
  \includegraphics[width=1\linewidth]{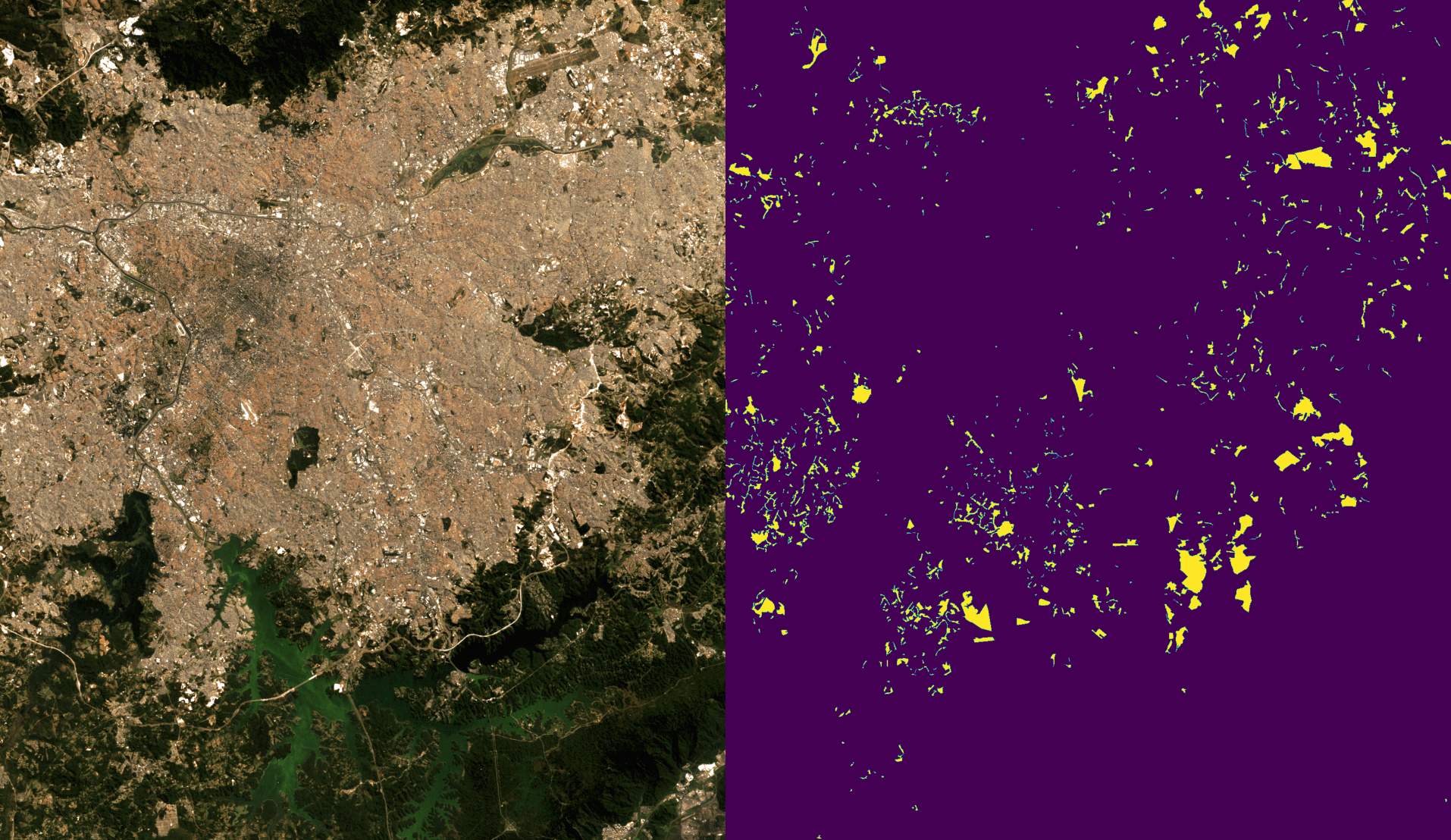}
  \caption{\textbf{Left:} Landsat image with thirty metres resolution of São Paulo, Brazil. \textbf{Right:} Ground-truth/Reference Map for the same location.}
\label{fig:sao_paulo_merged}
\end{figure}

\textbf{Ground-truth data:} The ground truth is composed of images (masks) with the same dimensions as the images described above but that have been annotated with zero and one labels representing the binary classification of non-slum and slum areas. \hl{The masks were generated by processing shape files (obtained from }\cite{ibgeAglomeradosSubnormais2010})\hl{ with the locations of the slums}. The data was made available as part of the Brazilian Census of 2010 and the geographical location of slums was obtained through field surveys. For an area to be labelled as slums, over half of the dwellings had to meet the following conditions: lacked tenure of the land, either presently or until recently, and one of the following: non-standard housing or non-standard access to the dwelling and lack of access to public services such as water, sanitation, waste collection or electricity. Figure \ref{fig:brazilian_slum} shows a picture of a slum in Brazil. Figures \ref{fig:brasilia_merged} and \ref{fig:sao_paulo_merged} show a visualisation of the RGB (red, green and blue) bands of the original imagery (outlier pixels were clipped) and the ground-truth data of two of the largest locations in our dataset. A visualisation of the RGB bands of all 116 locations is available in Appendix \ref{Appendix1}. \par
In the next section, the data pre-processing and modelling are presented.

\subsection{Data Pre-Processing and Modelling}
\begin{figure}
\centering
\includegraphics[width=1\columnwidth]{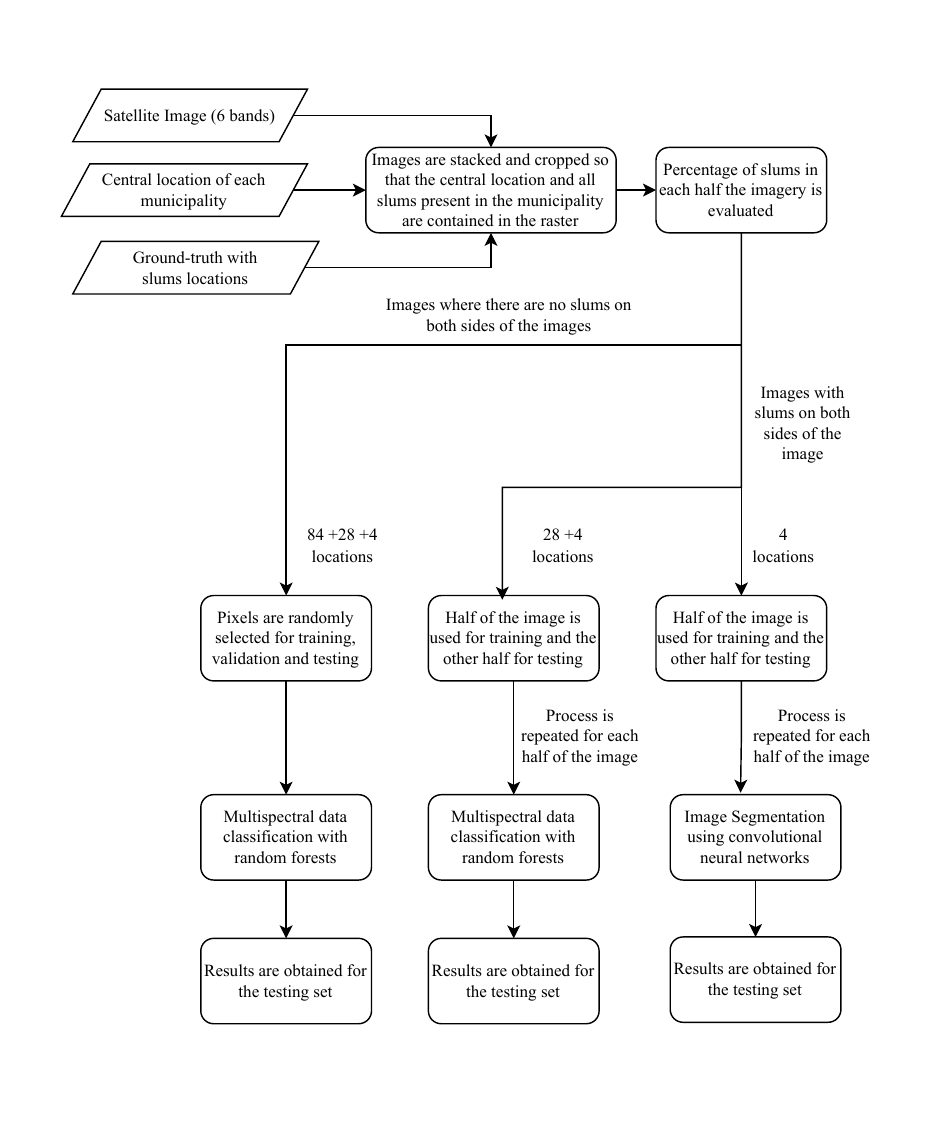} 
\caption{Methodology developed in our experiments.}
\label{fig:diagram_dataset}
\end{figure}

The methodology proposed in this experiment is shown in Figure \ref{fig:diagram_dataset}. As mentioned previously, in addition to introducing a new dataset, we also benchmark the dataset with models commonly used to detect slums: multispectral data classification with random forests and semantic segmentation with convolutional neural networks (deep learning). \hl{Firstly, rasters were evaluated in terms of raster size (dimensions) and percentage of slums on each side of the image}. \hl{Secondly, rasters were divided into one of three groups depending on their dimensions and the presence or not of slums on each side of the raster}. Different methods and sampling were applied to each group of rasters, as we explain in the next section. Thirdly, models were trained for each location. Lastly, results were reported using metrics commonly employed in slum mapping.

\textbf{Split of the Data:} As mentioned above, the locations were divided into groups depending on the size of the raster and the location of slums in the image. In particular, the percentage of slum pixels on each side of the imagery was computed, as well as the general dimensions of the raster. In the first group, with 84 locations, rasters are either small or slums are highly concentrated on only one side of the imagery. This group was evaluated with the multispectral data classification with random forests. Pixels were selected for training/testing using random sampling (MS + RF + Random Sampling) as due to the small size of the rasters and the distribution of slums within the raster, it would not be possible to train models with half of the image and test the model with the other half. Similarly to Chapter \ref{chap:med_res}, pixels were randomly sampled from the whole imagery for training and testing; however, differently from Chapter \ref{chap:med_res}, 50\% of the pixels were used for training and the remainder for testing. In Chapter \ref{chap:med_res}, 80\% of the pixels had been used for training as in \citet{gram-hansenMappingInformalSettlements2019} experiments. As mentioned in Chapter \ref{chap:unsupervised}, it would be desirable to train models with less labelled data \cite{leonitaMachineLearningBasedSlum2018}, and for that reason, a smaller percentage than in Chapter \ref{chap:med_res} was used for training in this experiment.\par
In the second group, with 28 locations, rasters have slums on both sides of the image. In this group, two approaches were tested.
In the first one, pixels are randomly selected from the image (MS + RF + Random Sampling), as described above and applied to the first group of rasters, and in the second approach, one half of the image is used for training and the other half for testing ((MS + RF + Geographical Sampling). It is usual in the remote sensing literature to subdivide a large raster into grids and sample tiles for training, validation and testing from these larger grids \cite{starkSatelliteBasedMappingUrban2020,wangWeaklySupervisedDeep2020}. However, due to the dimensions of the rasters in the SlumMapVisionBR dataset, which are less than 300 by 300 pixels on average (Section \ref{sec:dataset_experiments_data}), half of the image was used for training and half for testing. This process was repeated for both halves, resulting in two models per location. \par
The third group includes four locations capitals (3 state capitals and the Brazil's national capital): São Paulo, Brasília, Cuiabá and Belo Horizonte. These locations are the capitals of states in Brazil and the country's capital. Due to their large dimensions and the presence of a significant amount of slums, they could be evaluated with the two methods described above (MS + RF + Random Sampling and MS + RF + Geographical Sampling) and also with convolutional neural networks, an approach that requires more training data MS + RF. As we discuss below, even for these larger locations, data augmentation techniques were needed to ensure there was enough data per location for training the deep learning models. \par

The models were trained as a binary classification task in which the minority class was the slum class. Each model was trained for each location using only data available for that location. In the case of convolutional neural networks, the rasters were cut into patches/tiles with dimensions of 64 by 64 pixels, which are appropriate considering the extent of the rasters. \par

\textbf{Multispectral data classification with Random Forests (MS + RF):} as discussed Section \ref{sec:lit_techniques_high_res}, this method involves training a classifier with the absolute values of the pixels in each band of the image/raster to perform a pixel-wise classification. The seven bands available for Landsat 5 imagery (blue, green, red, near-infrared, thermal infrared, and two short-wave infrared bands with different wavelengths) were used.
Features were paired with a random forest algorithm with 100 trees and class weight set to ‘balanced’ to account for the imbalance in the dataset. The choice of the classifier is based on results obtained by \cite{matariraTextureAnalysisApproaches2022}. To avoid overfitting, a grid search was performed to find the value for the minimum samples per leaf parameter. Also, given the imbalance in the dataset, the scoring for the grid search was set to ‘Jaccard’ so that despite the imbalance in the dataset, the best parameters for the random forest would give equal importance to correctly classifying slums and non-slums.  \par

\textbf{Convolutional Neural Networks:} the semantic segmentation (classification at pixel-level) was performed employing the EfficientNetv3 architecture with Imagenet pre-trained weights. The model architecture was chosen because it allows patches with the dimension of our patches/tiles (64 by 64 pixels). The models were trained using TensorFlow and the Segmentation Models package. \par
The network was adapted to seven bands by duplicating the pre-trained weights of the RGB (Red, Green and Blue) bands for the other four bands. Half of the image was used for training and validation and half for testing (geographical sampling). Considering only the half of the image used for training and validation, 50\% of the tiles were used for training and 50\% for validation. Training data was augmented by randomly cutting 100 tiles from half of the image used for training and validation. 10\% of the tiles used for data augmentation were set to contain slums. Tiles/patches were further augmented with a random flip to help prevent overfitting. Other parameters were set as follows: learning rate of 0.001 as this is the TensorFlow default parameter and appropriate in many cases. Adam W optimiser with a weight decay of 0.5, which was tested as a strategy to overcome overfitting. The batch size is 8, and epochs are set to 100 with an early stopping patience of 20 epochs to minimise wasting computational resources. The batch size was kept low due to the reduced number of tiles available for training. The loss used to train the model was a sum of dice loss plus focal loss, as it is recommended in very imbalanced problems such as classification in the SlumMapVisionBR dataset where, on average, only 6\% of the pixels are slums (positive class).\par

\subsection{Evaluation Metrics}

The results were compared using accuracy, the most common metric used to measure results in slum classification, and intersection over union, recommended when significant imbalances in the data exist. Due to the large number of locations, we present the average results for each location. We show the visualisation of the predictions made by the models for selected locations in this chapter, and the visualisation of the results for all locations is available in Appendix \ref{Appendix1}. The mathematical expressions for the evaluation metrics can be found in Section \ref{sec:lit_lack_metrics}. \par

\section{Results}

As mentioned in the introduction of this chapter, along with our dataset, we benchmark the SlumMapVisionBR dataset with two models commonly used to detect slums: multispectral data classification with random forests (MS + RF) and semantic segmentation with convolutional neural networks. As discussed in Section \ref{sec: chapter_3_experiments}, different methods were analysed depending on the size of the raster/image and the location of slums within the image. All 116 locations were evaluated with MS + RF with random sampling of pixels for training, 32 locations were analysed with MS + RF and using half of the imagery for training (geographical sampling), and four locations, capitals, with convolutional neural networks (geographical sampling). In Table \ref{tab:results_benchmark_new}, we show the average results and standard deviation for each group of locations organised by the methods. In Appendix \ref{Appendix1}, we show disaggregated results for each method and location. \par

\begin{table}
\centering
\resizebox{\textwidth}{!}{%
\begin{tabular}{cccccc}
\#   locations &
  Method &
  \begin{tabular}[c]{@{}c@{}}Average\\  Accuracy\end{tabular} &
  \begin{tabular}[c]{@{}c@{}}Average \\ IoU Non-slum\end{tabular} &
  \begin{tabular}[c]{@{}c@{}}Average \\ IoU Slum\end{tabular} &
  \begin{tabular}[c]{@{}c@{}}Average \\ Mean IoU\end{tabular} \\
\hline
84                  & \begin{tabular}[c]{@{}c@{}}MS + RF \\ with random sampling\end{tabular}                & 0.92±0.07 & 0.92±0.08 & 0.25±0.16 & 0.58±0.07 \\
\hline
\multirow{2}{*}{28} & \begin{tabular}[c]{@{}c@{}}MS + RF \\ with random sampling\end{tabular}                & 0.9±0.05  & 0.89±0.05 & 0.23±0.12 & 0.56±0.06 \\
                    & \begin{tabular}[c]{@{}c@{}}MS + RF \\ with geographical sampling\end{tabular}          & 0.74±0.15 & 0.73±0.17 & 0.09±0.05 & 0.41±0.08 \\
\hline
\multirow{3}{*}{4}  & \begin{tabular}[c]{@{}c@{}}MS + RF \\ with random sampling\end{tabular}                & 0.94±0.04 & 0.94±0.05 & 0.2±0.1   & 0.57±0.04 \\
                    & \begin{tabular}[c]{@{}c@{}}MS + RF \\ with geographical sampling\end{tabular}          & 0.77±0.18 & 0.76±0.19 & 0.07±0.05 & 0.42±0.08 \\
                    & \begin{tabular}[c]{@{}c@{}}Convolutional Neural Networks \\ with geographical sampling\end{tabular} & 0.89±0.11 & 0.89±0.12 & 0.06±0.04 & 0.47±0.06 \\
                    \hline
\end{tabular}%
}
\caption{Results obtained for 1) multispectral data classification with random forests (MS + RF) with random sampling of pixels for training; 2) MS + RF with geographical sampling - half of the image used for training and the other half for testing; 3) Convolutional neural networks with geographical sampling. The average is calculated considering the number of locations in which each method was tested. Accuracy, Intersection over Union (IoU), and mean Intersection over Union (mIoU) are shown.}
\label{tab:results_benchmark_new}
\end{table}

Our results show that MS + RF with random sampling had the highest average accuracy and average mean intersection over union compared to other methods and performed equally well across all groups. The average accuracy was 0.92, 0.9 and 0.94 for the 84-location, 28-location and 4-location (capital) groups, respectively. The average mean intersection over union was 0.58, 0.56 and 0.57 for the same groups. However, the same method (MS + RF) yields lower average accuracy and mean intersection over union when training data is geographically isolated from the testing data. The average accuracy in this case was 0.74 and 0.77 for the 28-location and capital groups, respectively. The average mean intersection over union for the same groups was 0.41 and 0.42, respectively. \par
Figures \ref{fig:capital_brasilia} and \ref{fig:capital_saopaulo} have an illustration of these results. Image III shows MS + RF with random sampling, and image IV shows MS + RF with geographical sampling. As it can be seen, due to the different percentages of slums in each location and “intraurban” variability, models trained on each half perform differently. 

\begin{landscape}

\begin{figure}
\centering\includegraphics[width=1\linewidth]{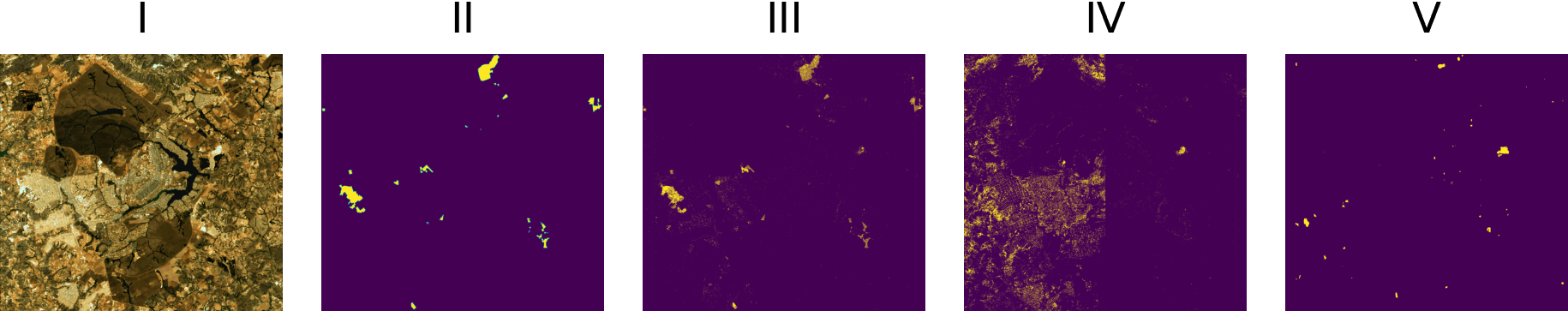}
\caption{Results for Brasília, DF (5300108). \textbf{I}: Visualisation of the RGB (red, green and blue) bands of the original imagery (outlier pixels were clipped). \textbf{II}: Ground-truth \textbf{III}: Multispectral data classification with random sampling \textbf{IV}: Multispectral data classification. Models were trained with half of the imagery and tested on the other half. This process was repeated for each half. \textbf{IV}: Convolutional Neural Networks trained with similar methodology as IV.}
\label{fig:capital_brasilia}
\end{figure}

\begin{figure}
\centering
    \includegraphics[width=1\linewidth]{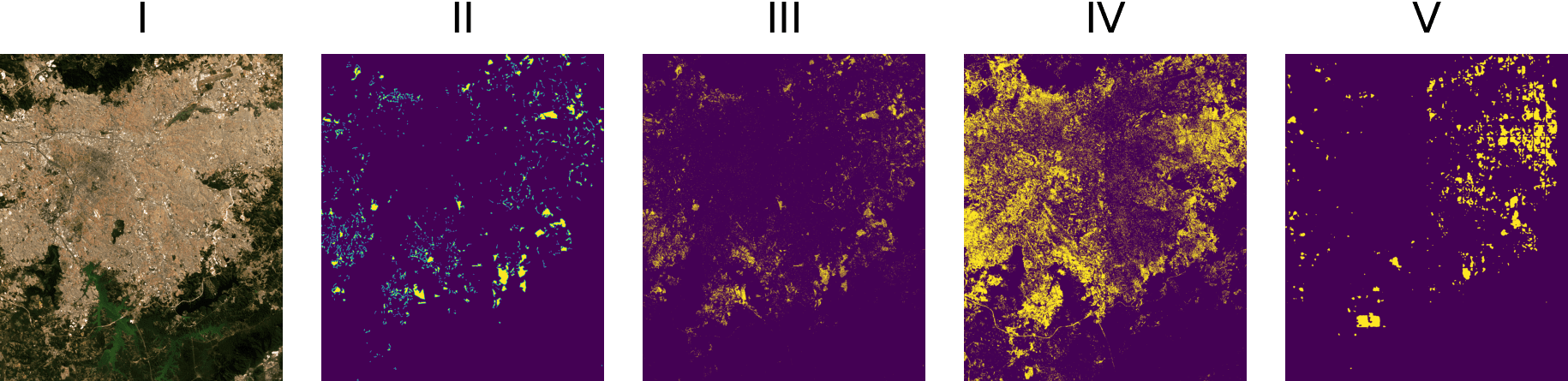}
    \caption{Results for São Paulo, SP (3550308).}
\label{fig:capital_saopaulo}
\end{figure}
\end{landscape}

In the case of Brasília (Figure \ref{fig:capital_brasilia}) and São Paulo (Figure \ref{fig:capital_saopaulo}), slums are overestimated when models are trained with the right half of the imagery. Interestingly, this phenomenon is attenuated in the case of convolutional neural networks in Brasília and inverted in the case of São Paulo, where convolutional neural networks overestimated slum when the model was trained with the left half of the image. \par

When comparing results where geographical sampling was employed, convolutional neural networks performed better than multispectral data classification in terms of average accuracy and average mean intersection over union. In the capitals (4-location group), the average accuracy values were 0.89 and 0.77 for convolutional neural networks and multispectral data classification, respectively. The average mean intersection over union was 0.47 and 0.42 for the same methods. MS + RF with geographical sampling had a standard deviation higher than convolutional neural networks. The accuracy standard deviation was 0.18 and 0.11, respectively, and 0.08 and 0.06 for mean intersection over union. Hence, a difference in accuracy, performance of 0.12 could be obtained when comparing results achieved with MS + RF and convolutional neural networks when tested using the same experimental setting.\par

To further investigate the performance of convolutional neural networks, the best-performing method when geographical sampling was applied, we detail the results found in each capital in Table \ref{tab:cnn_slummapvision}. As can be seen, accuracies ranged from 0.7 in Cuiabá to 0.99 in Brasília. However, when it comes to intersection over union, values ranged from 0.0 in the worst-performing location (Brasília Right - model trained with the right side of the image) to 0.12 in the best-performing location (São Paulo Left - model trained with the left side of the imagery). \par

\begin{table}
\centering
\resizebox{\textwidth}{!}{%
\begin{tabular}{ccccccc}
\begin{tabular}[c]{@{}c@{}}Municipality\\ Code\end{tabular} &
  \begin{tabular}[c]{@{}c@{}}Municipality Name\\ (NM\_MUNICIP)\end{tabular} &
  \begin{tabular}[c]{@{}c@{}}Training \\ set\end{tabular} &
  Accuracy &
  \begin{tabular}[c]{@{}c@{}}IoU \\ Non-slums\end{tabular} &
  \begin{tabular}[c]{@{}c@{}}IoU \\ Slums\end{tabular} &
  mIoU \\
\hline
3106200 & Belo Horizonte & Right & 0.89 & 0.89 & 0.1  & 0.49 \\
3106200 & Belo Horizonte & Left  & 0.96 & 0.96 & 0.04 & 0.5  \\
5300108 & Brasília       & Right & 0.99 & 0.99 & 0.0  & 0.49 \\
5300108 & Brasília       & Left  & 0.98 & 0.98 & 0.02 & 0.5  \\
5103403 & Cuiabá         & Right & 0.7  & 0.7  & 0.05 & 0.37 \\
5103403 & Cuiabá         & Left  & 0.72 & 0.71 & 0.06 & 0.39 \\
3550308 & São Paulo      & Right & 0.96 & 0.96 & 0.08 & 0.52 \\
3550308 & São Paulo      & Left  & 0.9  & 0.9  & 0.12 & 0.51 \\
\hline
\end{tabular}%
}
\caption{Results obtained with Convolutional Neural Networks.}
\label{tab:cnn_slummapvision}
\end{table}

Confusion matrices for these two locations are given in Table \ref{tab:confusion_cnn} along with visualisations of the predictions for these locations, images V in Figures \ref{fig:capital_brasilia} and \ref{fig:capital_saopaulo}. From Table \ref{tab:confusion_cnn}, it is possible to observe that the number of false negatives tends to be higher in most cases and, at times, twice the number of false positives. For example, in the case of São Paulo Right (model trained with the right side of the image), the number of false positives was 16,325 and false negatives 32,056. This means that the model is underestimating the slum areas.

\begin{table}[ht]
\centering
\resizebox{\textwidth}{!}{%
\begin{tabular}{cccc|cc|cc|cc}
\multicolumn{2}{c}{\multirow{3}{*}{}} & \multicolumn{2}{c}{Brasília Right} & \multicolumn{2}{c}{Brasília Left} & \multicolumn{2}{c}{São Paulo Right} & \multicolumn{2}{c}{São Paulo Left} \\
\multicolumn{2}{c}{} & \multicolumn{2}{c}{Predicted} & \multicolumn{2}{c}{Predicted} & \multicolumn{2}{c}{Predicted} & \multicolumn{2}{c}{Predicted} \\
\multicolumn{2}{c}{} & Non-slum & Slum & Non-slum & Slum & Non-slum & Slum & Non-slum & Slum \\ \hline
\multirow{2}{*}{\begin{tabular}[c]{@{}c@{}}Ground \\ truth\end{tabular}} &
Non-slum & 1,698,466 & 3,848 & 1,692,950 & 6,536 & 1,163,661 & 16,325 & 1,083,874 & 87,304 \\
                                                                        & Slum    
                                                                        
                                                                        & 18,006    & -     & 20,350    & 484   & 32,056    & 4,470  & 29,856    & 15,478\\
 \hline
\end{tabular}%
}
\caption{Confusion Matrix obtained using Convolutional Neural Networks.}
\label{tab:confusion_cnn}
\end{table}

Visualisations of the model predictions for all 116 locations are available in Appendix \ref{Appendix1}. \par
In the next section, a discussion of the results is provided.

\section{Discussion}
\label{sec_dataset_discussion}

In this chapter, we introduce the SlumMapVisionBR dataset and benchmark it with models commonly used to detect slums: multispectral data classification paired with random forests (MS + RF) and semantic segmentation with convolutional neural networks. Both methods perform classification at the pixel level. As it can be seen in Figures \ref{fig:capital_brasilia} and \ref{fig:capital_saopaulo}, individual classification of pixels with MS + RF works best when pixels are randomly selected from the whole imagery (image III) of Figures \ref{fig:capital_brasilia} and \ref{fig:capital_saopaulo}. That is likely due to satellite readings being highly correlated in space \cite{wangWeaklySupervisedDeep2020}. If focusing only on results obtained with geographical sampling, then the best results were achieved by the deep learning model (average accuracy of 0.89 and average mIoU of 0.47). The best performance may be attributed to convolutional neural networks using neighbouring pixels to perform the pixel classification (tiles have a dimension of 64 by 64 pixels).\par
Accuracies were above 0.77 for all models, which is positive as it is in line with results found using (very)-high-resolution imagery (see Figure \ref{fig:accuracy_evolution_burke} for results found using high-resolution imagery). However, as can be observed in the experiments described in this chapter, the methodology used to split the data from training and testing can change model performance. For instance, with MS + RF, there is a drop from 0.94 to 0.77 in average accuracy when moving from random sampling to geographical sampling in the capital group of locations. This highlights the importance of working with standard datasets and using the same training and testing data to compare approaches. \par
As mentioned in Chapter \ref{chap:lit_review}, slum mapping can be an imbalanced problem, where the minority class is only present in a small fraction of the pixels as the percentage of the urban population can be small compared to the total urban population. Figure \ref{fig:proportion_slums} shows the estimated percentage of the urban population living in slums, which varies from 
0 to 100\% across the globe. In cases where that slum percentage is small, and the percentage of slum pixels in the imagery is also small and hence accuracy may not be a sensible metric as it tends to over-value the always-negative classifier \cite{flachPrecisionRecallGainCurvesPR2015}. Other metrics, such as intersection over union, may be more appropriate as they ignore or give less importance to true negatives. \par
In this regard, testing the results on half of the image has the advantage of giving a more realistic performance of how models would perform in the real world where “intraurban” variability (discussed in Section \ref{sec:dataset_related_work}) is present. Testing the model on a large area, half of the image, also allows for a fairer estimate of the performance of the model as it offers the possibility of quantifying the impact of false positives in the metrics. This is especially true in regions like Brazil, where only a small area of the cities contains slums. As mentioned, in the SlumMapVisionBR dataset, the percentage of slums is around 6\%, much lower than that found in the \cite{gram-hansenMappingInformalSettlements2019} dataset used in the experiment in Chapters \ref{chap:med_res}. In those locations, the proportion of slums varied from 22\% to 43\%. \par
In comparison to the experiments in Chapter \ref{chap:med_res}, the experiments in this chapter are the first, to the best of our knowledge, to develop a pipeline to process medium-resolution with deep learning convolutional neural networks for semantic segmentation. Also, the experiments in this chapter have the advantage of being of a much larger scale, the provenance of the data is given, and there is clarity about the criteria used to label areas as slums. Moreover, the training and testing geographical sampling provides a better indication of how machine learning models to detect slums with satellite imagery would perform if deployed at scale to even larger regions. \par
While deep learning convolutional neural networks performed best, training deep learning models for such an imbalanced dataset comes with challenges: choosing from the many options for hyperparameters and possible augmentation strategies, models being data hungry and requiring more computational resources than traditional machine learning methods such as random forests. For this experiment, a large selection of models, learning rates, regularisation and augmentation strategies were investigated, but they did not produce satisfactory results. Additionally, as can be seen in Figures \ref{fig:capital_brasilia} and \ref{fig:capital_saopaulo}, the same model, augmentation, and hyperparameters did not yield similar results for different locations. For example, in Belo Horizonte Right, the intersection over union (IoU) for the slum class was 0.1 and in Belo Horizonte Left, it was 0.04. Similarly, Brasília Right had an intersection over union (IoU) for the slum class of 0.0 and 0.02 for Brasília Left. \par
However, the number of false positives was low for Brasília, as can be observed in the confusion matrix (Table \ref{tab:confusion_cnn}), which suggests that despite the seemingly low intersection over union for the slum class, the model was capable of separating slum from non-slum areas successfully. \hl{Still, the low IoU for slums raises doubts on whether these results can be of practical use, something that will depend on stakeholders' needs}. \par
Hyperparameter tuning, augmentation and regularisation are active areas of research in deep learning \cite{zhangUnderstandingDeepLearning2021}. We believe future work could focus on investigating the impact of different regularisation and augmentation strategies on the performance of models and the ability to capture the  “intraurban” and “interurban” variability of slums. The hyperparameters and data augmentation presented in our experiments may be a useful starting point for other researchers working with the SlumMapVisionBR data. On the other hand, multispectral data paired with random forests performed worse than image segmentation with convolutional neural networks but had the advantage of requiring less data from training and fewer computational resources. \par
\begin{figure}[h]\centering\includegraphics[width=1\linewidth]{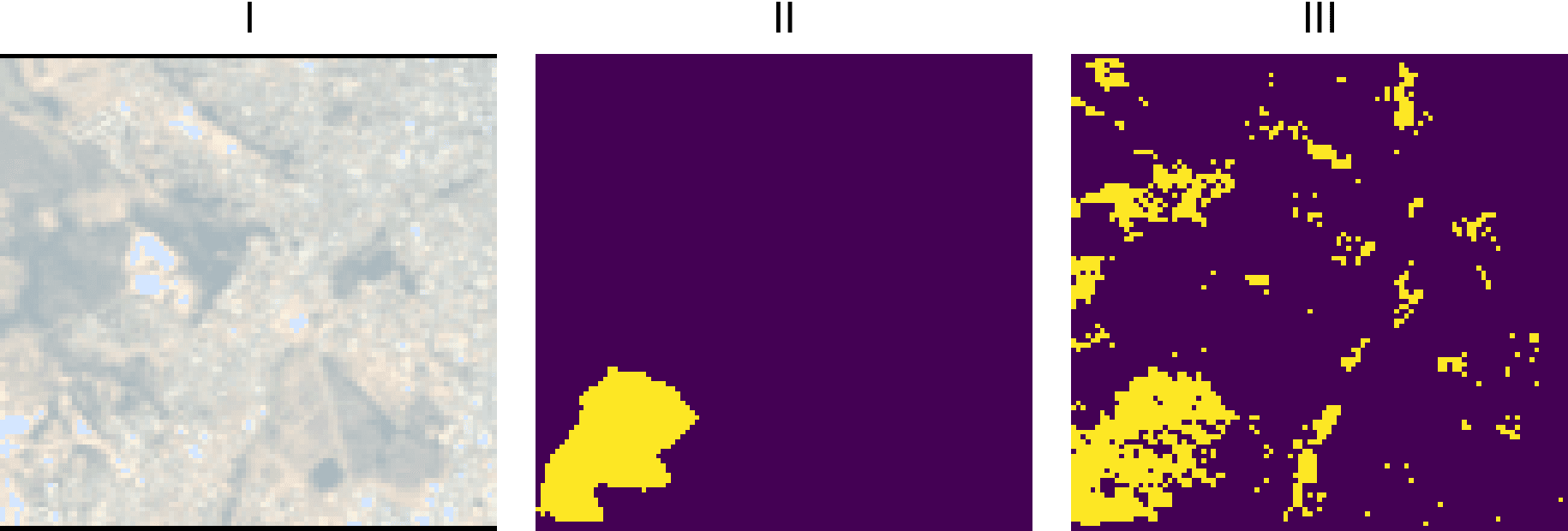}\caption{Results for Anápolis, GO (5201108)}
\label{fig_appendix_5201108}
\end{figure}
\begin{figure}[h]\centering\includegraphics[width=1\linewidth]{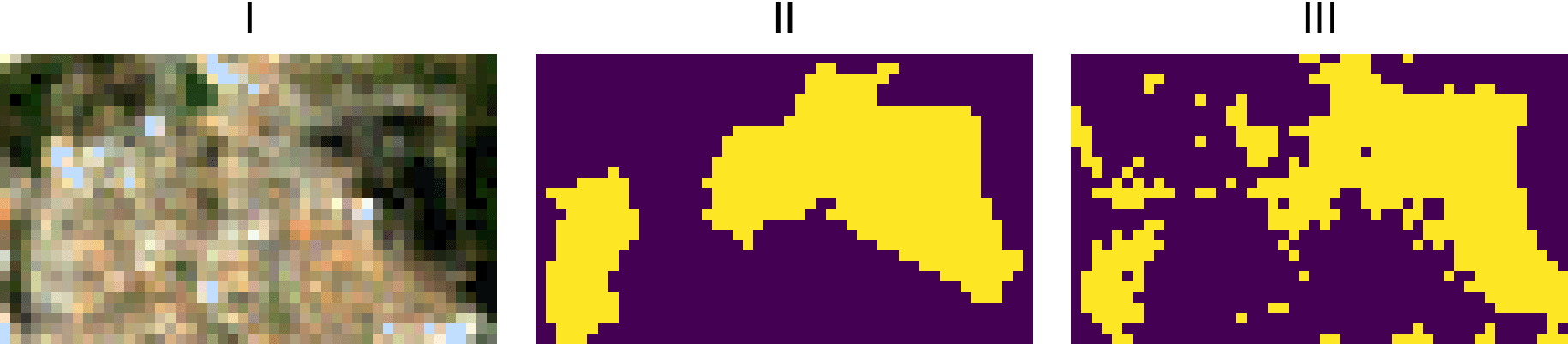}\caption{Results for Arraial Do Cabo, RJ (3300258)}
\label{fig_appendix_3300258}
\end{figure}
\begin{figure}[htbp]\centering\includegraphics[width=1\linewidth]{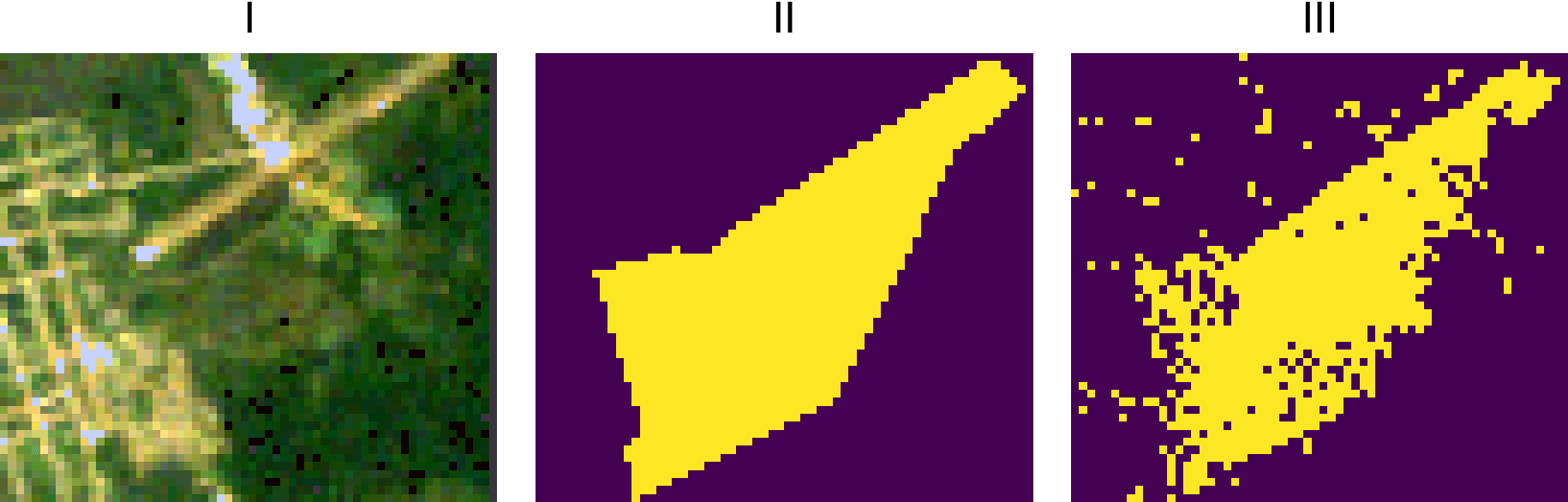}\caption{Results for Barreirinha, AM (1300508)}
\label{fig_appendix_1300508}
\end{figure}
\begin{figure}\centering\includegraphics[width=1\linewidth]{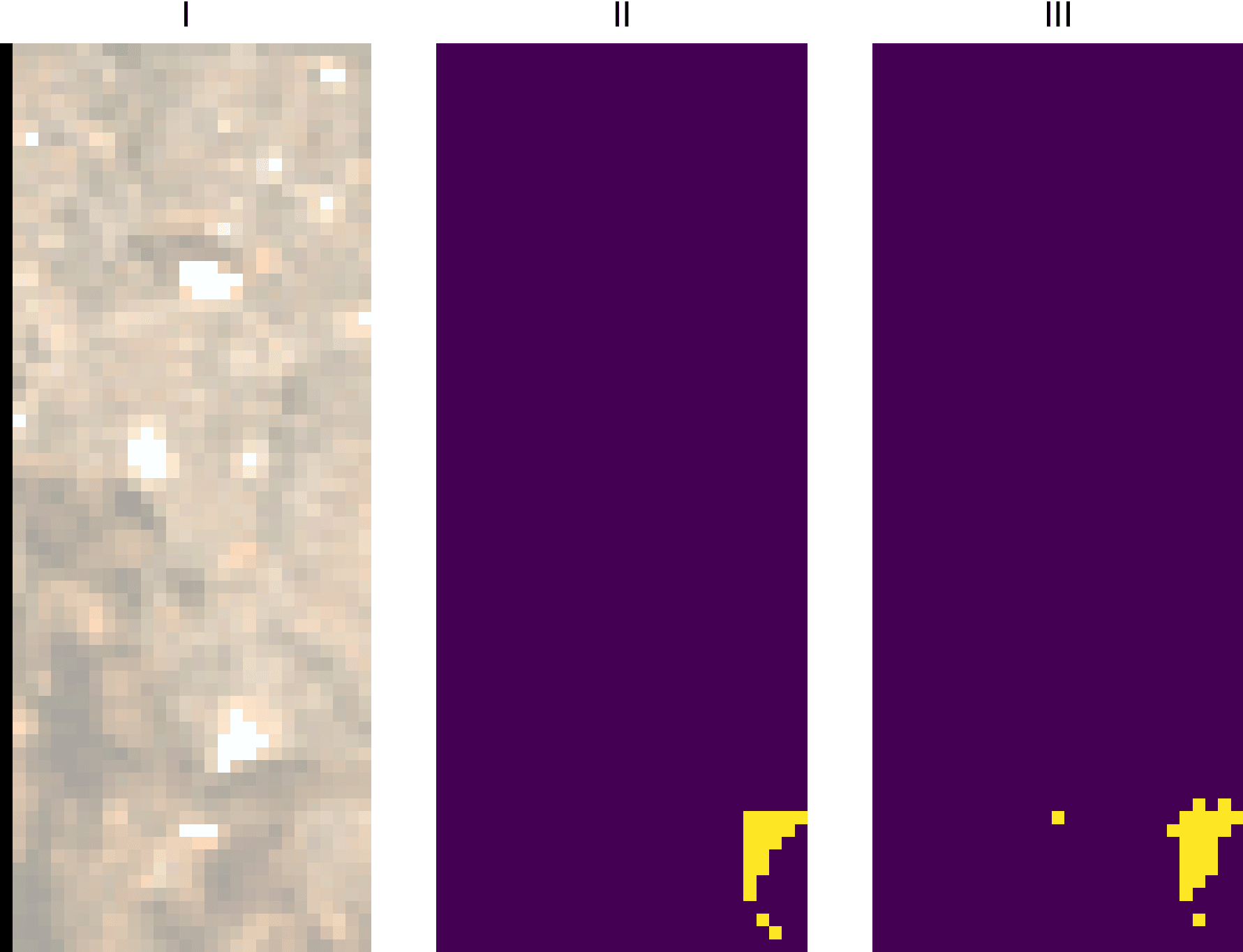}\caption{Results for Campo Belo, MG (3111200)}
\label{fig_appendix_3111200}
\end{figure}
\begin{figure}\centering\includegraphics[width=1\linewidth]{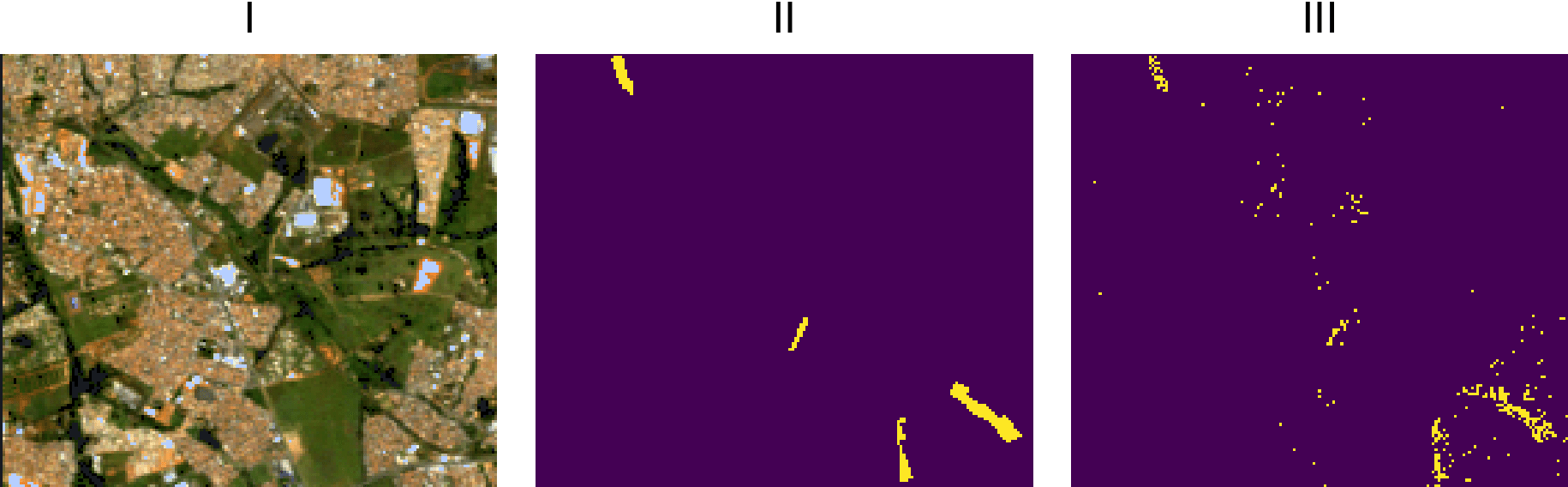}\caption{Results for Hortolândia, SP (3519071)}
\label{fig_appendix_3519071}
\end{figure}
\begin{figure}\centering\includegraphics[width=1\linewidth]{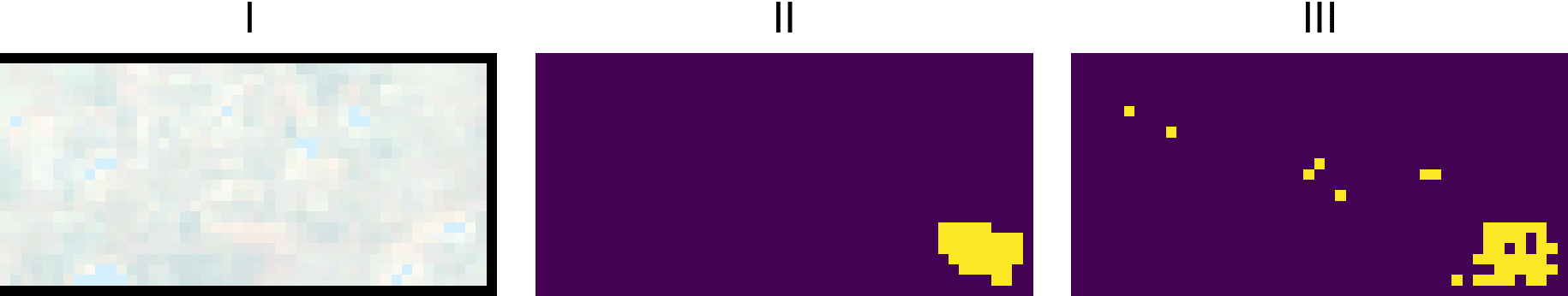}\caption{Results for Ibirarema, SP (3519501)}
\label{fig_appendix_3519501}
\end{figure}
\begin{figure}\centering\includegraphics[width=1\linewidth]{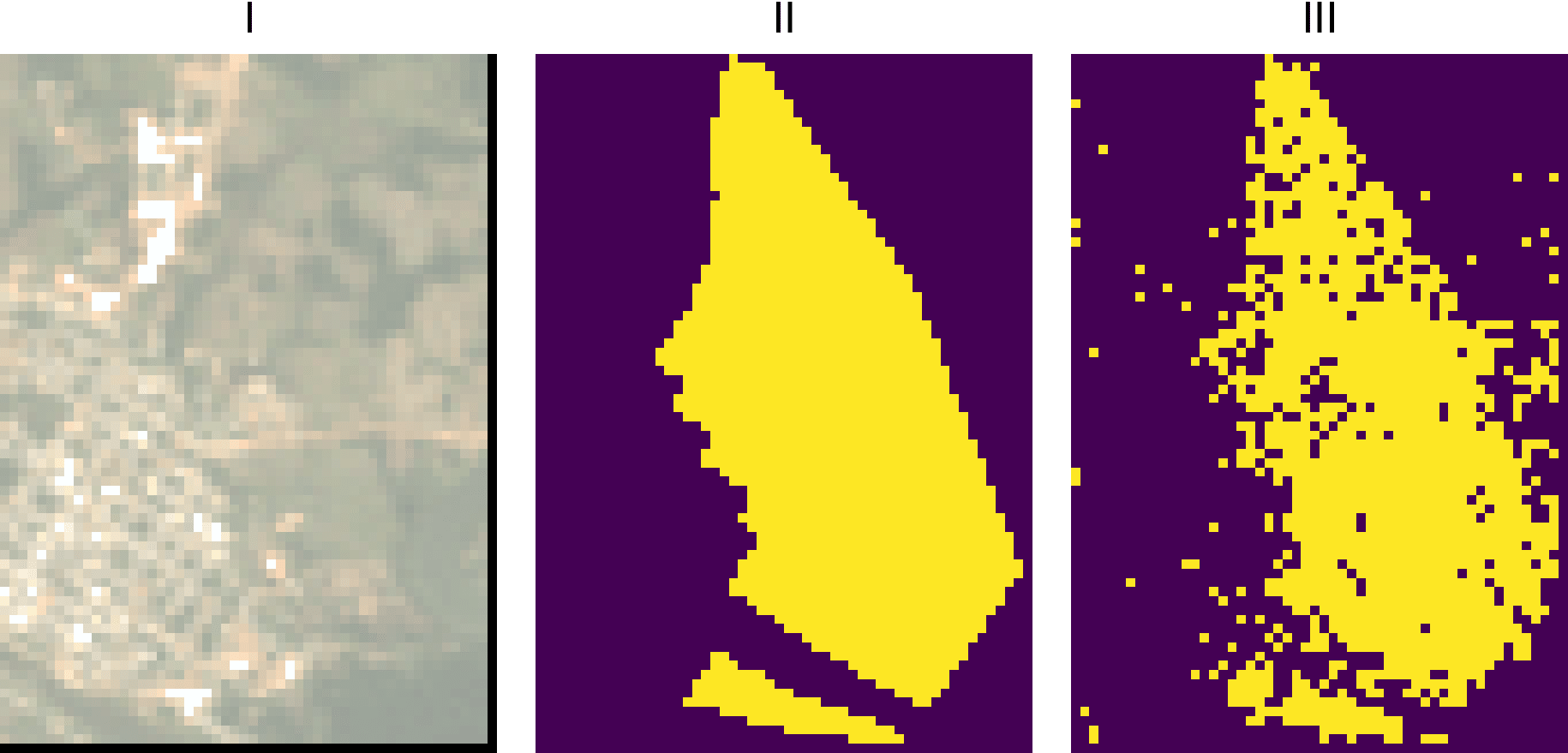}\caption{Results for Ipixuna, AM (1301803)}
\label{fig_appendix_1301803}
\end{figure}
\begin{figure}\centering\includegraphics[width=1\linewidth]{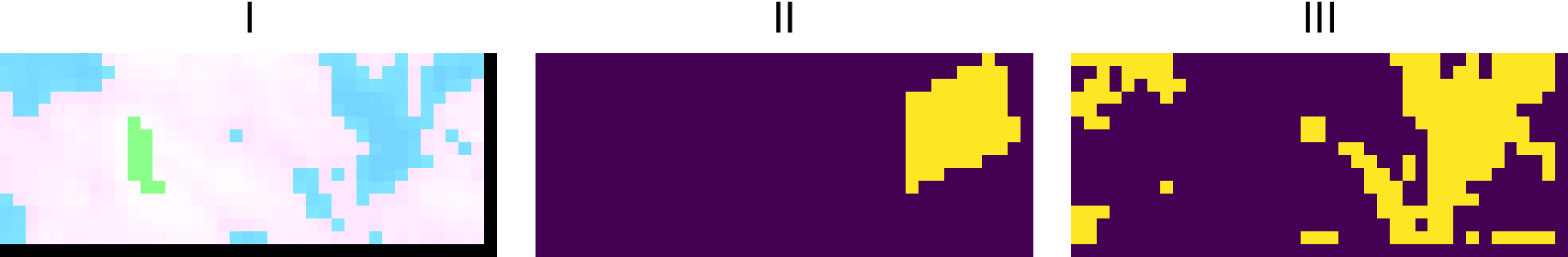}\caption{Results for Martinópolis, SP (3529203)}
\label{fig_appendix_3529203}
\end{figure}
\begin{figure}\centering\includegraphics[width=1\linewidth]{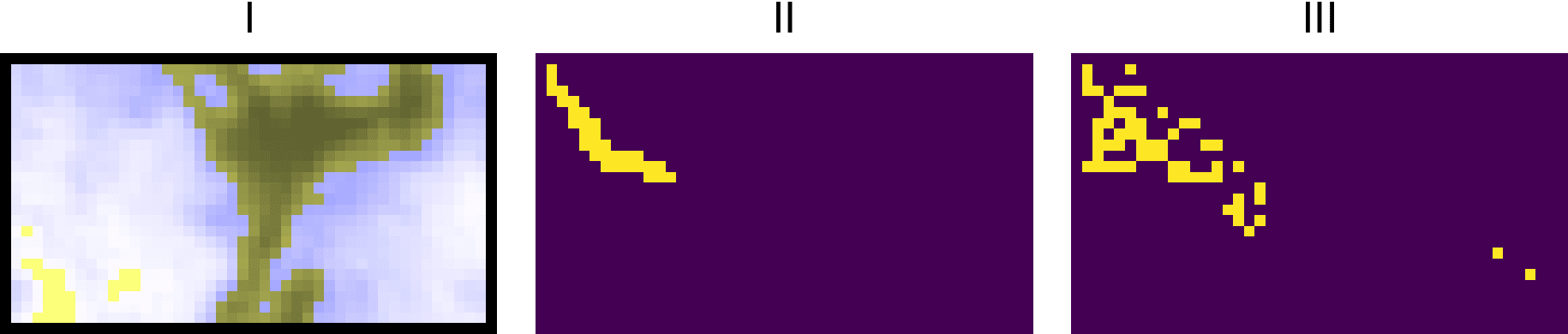}\caption{Results for Osvaldo Cruz, SP (3534609)}
\label{fig_appendix_3534609}
\end{figure}

One of the limitations of our work is that our data collection was restricted to areas with zero cloud cover and imagery captured during the census period. Also, some areas in our study are very small, for example, Figures \ref{fig_appendix_3300258}, \ref{fig_appendix_1300508} and \ref{fig_appendix_3111200}. Despite selecting images to be with zero percentage cloud, some locations do seem to contain clouds; for example, Figures \ref{fig_appendix_3529203} and \ref{fig_appendix_3534609}) or the images contain artefacts (Figures \ref{fig_appendix_3519071} and \ref{fig_appendix_3519501}). Depending on the coordinates of the slum polygons, a black line is created when clipping the rasters to adjust the coordinates (for example, Figures \ref{fig_appendix_5201108} and \ref{fig_appendix_1301803}). Being a real-world dataset, we believe future work could expand the processing of the data to improve data quality. \par
Another limitation is that all images are from only one country, Brazil, which has received attention from the research community before (Figure \ref{fig:studies_location_mahabir}). As mentioned in Chapter \ref{chap:lit_review}, most studies on slum mapping employ high-resolution imagery and are small in scale (94\% of studies covered only a city or an even smaller area) \cite{kufferSlumsSpace152016}; we hope that by releasing SlumMapVisionBR other researchers will feel compelled to do the same and that larger and more diverse datasets become available. Also, having a larger dataset to train models will facilitate the assessment of different techniques for mapping slums and, as a result, accelerate the development of a global slum inventory that can be used to keep track of goal 11.1 of the Sustainable Development Goals and ultimately improve the lives of people living in slums across the world. 

\section{Conclusions}

In this chapter, we introduce SlumMapVisionBR, a new and larger dataset for training and evaluating methods for mapping slums using satellite imagery. We benchmark this dataset using algorithms commonly used in the slum mapping literature: multispectral data classification with random forests and semantic segmentation using convolutional neural networks. Results are presented in aggregate in this chapter and disaggregate per location in Appendix \ref{Appendix1}. The dataset and experiments described in this chapter address research question 1 of this thesis and further demonstrate the extent to which freely available medium-resolution data (in the case of this chapter, with a resolution of 30 metres per pixel) can be used to detect slums. In particular, these experiments are of a much larger scale than the ones found in the literature and, therefore, allow us to have a better understanding of the limitations of models when applied to large areas, an important step towards developing a global slum inventory.\par
Our results show that multispectral data classification with random forest (MS + RF) and random sampling of pixels for training and testing performed better in terms of accuracy and intersection over union. However, when comparing models trained with geographical sampling, that is, when half of the imagery was used for training and the other half for testing, convolutional neural networks yielded an accuracy 0.12 superior to MS + RF with geographical sampling. One of our research questions in this chapter. \par
Our contribution is a novel dataset for detecting slums with Landsat images, which are freely available. We also benchmark this dataset with commonly used methods to detect slums. We make our code and dataset publicly available to facilitate further studies. Importantly, we also share the code to generate the dataset, which can assist other researchers working with the Landsat API. Openly sharing data and code and developing approaches that work well at scale is essential to the development of a global slum inventory, and the SlumMapVisionBR dataset and accompanying benchmark results are an important step towards a tool that can be used to keep track of slums at scale and promote sustainable development.\par
Still, as mentioned in Section \ref{sec:lit_estimating_pop}, for the information on slums to be useful for a larger variety of stakeholders and used directly to measure progress towards Goal 11.1 of the Sustainable Development Goals (Section \ref{sec:SDGs}), estimates of the population living in these communities are also needed. This is the topic of Chapter \ref{chap:population}.

\doublespacing
\chapter{Gridded Population Data}
\label{chap:population}

In this chapter, we introduce a novel data processing pipeline to estimate the population living in slums using gridded population data. We also demonstrate that gridded population data can be a cost-effective tool to estimate the population living in slums at a city scale. \par
The work presented in this chapter includes content from the following peer-reviewed publication:

\begin{itemize}
    
\item Agatha H. Mattos, Gavin McArdle, Michela Bertolotto: \textit{Assessing the Quality of Gridded Population Data for Quantifying the Population Living in Deprived Communities}. Conference on Neural Information Processing Systems (NeurIPS). Workshop on Machine Learning for Developing World (ML4D). 2020. \cite{demattosAssessingQualityGridded2020}.\par
    
\end{itemize}

The code developed for the experiment described in this chapter can be accessed at \href{https://github.com/ml-labs-crt/popgrids}{https://github.com/ml-labs-crt/popgrids}. 

\section{Introduction \& Research Questions}

More than half of the world's population lives in cities, and the United Nations Habitat estimates that over a billion live in slums \cite{habitatTrackingProgressInclusive2018}. However, most of the data about slums comes from census data, which is only available at aggregate levels and often excludes these settlements \cite{habitatTrackingProgressInclusive2018, thomsonHowAccurateAre2022}. 
Consequently, researchers have looked at alternative approaches to mapping the population living in slums. Still, as mentioned in Section \ref{sec:lit_estimating_pop}, there is very little research on estimating the population living in slums, and most techniques commonly rely on expensive high-resolution satellite imagery and field surveys, which hinders their large-scale applicability. \par

In this chapter, we propose a cost-effective approach by assessing the suitability of gridded population datasets to estimate the population living in areas mapped as slums in the metropolitan region of São Paulo, Brazil. Gridded population layers are freely available and consist of a raster file with values that represent the number of people living in a small square area, also called a grid. We develop a novel algorithm to process gridded population data and evaluate the accuracy of the \hl{WorldPop} \cite{sorichettaHighresolutionGriddedPopulation2015} \hl{and LandScan} \cite{brightLandScan20102011} population layers against ground-truth data composed of 1,703 georeferenced polygons that were mapped as deprived areas and which had their population surveyed through field surveys during the 2010 Brazilian census. Our experiments address Research Question 3 of this thesis: 

\begin{itemize}
\item \textbf{Can gridded population data be used to accurately estimate the population living in slums?}
\end{itemize}

Through our experiment, we are also able to answer the following derived question:
   \begin{itemize}
     \item Which gridded population data, WorldPop or LandScan, performs best for estimating the population living in slums in São Paulo?
\end{itemize}

We hypothesise that gridded population data, which is widely used in a variety of fields as diverse as health \cite{ahetoGeospatialAnalysesRecent2023} and mobility \cite{gausmanValidatingIndicatorsMonitoring2023}, in academia and industry \cite{burkeUsingSatelliteImagery2021}, may be a valuable tool to estimate the population living in slums. \par
Our experiments show that while the LandScan data did not produce satisfactory results for most polygons (slum areas), the WorldPop estimates were less than 20\% off for 67\% of the polygons, and the overall error for the totality of the studied area was -5.9\%. This small error margin indicates that population layers with a resolution of at least 100m, such as WorldPop's, can be valuable tools for estimating the population living in slums. \par
Our contributions include a novel algorithm to estimate the population living in slums using gridded population data. Our experiment is the first to assess the suitability of cost-effective gridded population data to estimate the population living in slums, an essential step to achieving a global slum inventory and keeping track of Sustainable Development Goal 11.1 \cite{kufferDigitalizationUrbanDevelopment2020, kufferSpatialInformationGaps2021}. Since the publication of our results, other researchers have employed gridded population data to estimate the population living in slums \cite{kufferDigitalizationUrbanDevelopment2020, thomsonEvaluatingAccuracyGridded2021, thomsonImprovingAccuracyGridded2021,thomsonHowAccurateAre2022,breuerMethodsAssessSpatiotemporal2023} and, to the best of our knowledge, our study is still the only one in which the code has also been publicly shared.\par
In the following section, we discuss the relevant related work to the experiment presented in this chapter.

\section{Related Work}

More than half of the world's population lives in cities, and it is estimated that over a billion live in slums \cite{habitatTrackingProgressInclusive2018}. In this context, the United Nations ratified Goal 11.1 of the Sustainable Development Goals, which states that adequate, safe and affordable housing should be accessible for all and that slums should be upgraded by 2030 (Section \ref{sec:SDGs}). Countries, therefore, are expected to be able to report the progress towards this goal, which includes providing reliable disaggregated data about the percentage of the population living in slums at national and sub-national levels \cite{habitatTrackingProgressInclusive2018}. However, most of the information about the population living in these areas comes from census data, which is only made available at aggregated levels \cite{klemmerPopulationMappingInformal2020} and updated at lengthy intervals, making the information obsolete and unsuitable to capture the dynamism of slums \cite{mahabirCriticalReviewHigh2018, kufferSpatialInformationGaps2021}. Moreover, some governments are reluctant to recognise slums, which are often excluded from official statistics \cite{habitatTrackingProgressInclusive2018, thomsonHowAccurateAre2022}. \par
As a result, other approaches to provide the percentage of the population living in slums have been developed, as discussed in Section \ref{sec:lit_estimating_pop}, such as using high-resolution satellite and data from field surveys to classify slum imagery patches according to their residential occupancy levels \cite{klemmerPopulationMappingInformal2020}. Yet, the cost of acquiring and processing high-resolution imagery, as well as conducting field surveys, hinders the application of these methods at scale. Moreover, as discussed in Section \ref{sec:lit_why_med_res}, high-resolution imagery is costly to acquire and process and studies that require field surveys are time and resource-consuming. An alternative would be to map areas using freely available satellite imagery (the focus of our work in previous chapters of this thesis) and employ other cost-effective sources to quantify the number of slum residents. \par
Until 2020, there were no works in the literature that investigated the potential of using gridded population data to estimate the population living in slums. However, papers by \citet{kemperCountrywideMappingMonitoring2015} and \citet{sliuzasAssessingQualityGlobal2017} suggest that global human settlement layers, which are developed similarly to gridded population data (Figure \ref{fig:ghl_methodology}), may be useful tools to provide information about slums. Though their work had a different objective from ours, the Global Human Settlement Layer has information on built-up areas and not on population; their studies inspired our experiments. \par
\citet{kemperCountrywideMappingMonitoring2015} studied five cities in South Africa that have slums and analysed whether the grids in the Human Global Settlement Layer were in agreement with the presence or absence of built-up structures they found by processing very-high-resolution imagery of these cities. As mentioned in Section \ref{sec:lit_estimating_pop}, they found accuracies/agreement values between 80\% and 94\%. \citet{sliuzasAssessingQualityGlobal2017} conducted a similar study, but for seven areas in Kampala, Uganda. They found an agreement of 61\% (aggregate results for all seven areas). These are encouraging results, but their experiments have some limitations.  \par
\begin{figure}
\centering
\includegraphics[width=0.8\columnwidth]{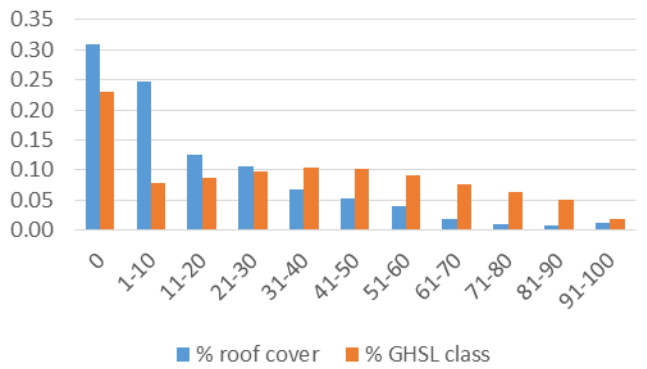} 
\caption{Comparison of the proportion of cells in each range of build-up area in Bwaise, a slum area in Kampala, Uganda. In the x-axis, grids are put into bins according to the percentage of built-up area. In the y-axis, the proportion of grids that fall into each bin is shown. \% roof cover (blue) denotes the reference data obtained by processing very-high-resolution imagery, and \% GHSL class (orange) denotes the results obtained using the Global Human Settlement Layer \citet{sliuzasAssessingQualityGlobal2017}.}
\label{sliuzas-result}
\end{figure}

For instance, the authors did not mention what the accuracy/agreement results mean in terms of the overall built-up area that is over/under-estimated for each location. Overall results per area would be particularly useful, especially in the case of the experiment by \citet{sliuzasAssessingQualityGlobal2017}, where it seems that the Global Human Settlement Layer may have produced results that in aggregation were close to the reference data in Bwaise, the only slum area in their study (see Figure \ref{sliuzas-result}). Also, \citet{sliuzasAssessingQualityGlobal2017}’s study is limited in the dimensions of the areas they cover; Bwaise is only 0.37 km\(^2\). In the case of \citet{kemperCountrywideMappingMonitoring2015}, slums are contained in larger cities, so it is not possible to evaluate how the settlement layer performed in the slum areas. It is also possible that the differences in the percentage of roof cover were introduced by their methodology for generating the reference data. Additionally, \citet{kemperCountrywideMappingMonitoring2015} and \citet{sliuzasAssessingQualityGlobal2017} did not make their data or code open-source, which would have been useful to the scientific community and for a better understanding of their results. Nonetheless, their work suggests that settlement layers and gridded population data may be valuable tools to obtain information about slum areas. As mentioned in Section \ref{sec:lit_estimating_pop}, for the information on the location of slums to be useful for a variety of stakeholders, estimates of the population living in these areas are needed \cite{kufferDigitalizationUrbanDevelopment2020,kufferWeUnderestimateGlobal2019,kufferSpatialInformationGaps2021}.\par

In our experiments, we seek to address the limitations of previous work: our ground-truth data is obtained through field surveys, we assess the suitability of gridded population data for over a thousand slum areas, present granular results and make our code publicly available. \par
In the next section, we introduce our proposed method to estimate the population living in slum areas using gridded population data.

\section{Experiments}

This experiment presents a new algorithm to process gridded population data to obtain population estimates of geographical areas. We also assess the suitability of two gridded population layers, WorldPOP \cite{sorichettaHighresolutionGriddedPopulation2015} and LandScan \cite{brightLandScan20102011}, by comparing the estimates produced with the gridded population datasets with ground-truth data obtained through census field surveys in 1,703 slum areas in metropolitan São Paulo, Brazil \cite{ibgeAglomeradosSubnormais2010}. Details of the gridded population layers, data pre-processing and evaluation criteria are given below.

\subsection{Data}

\begin{figure}
\centering
\includegraphics[width=0.95\columnwidth]{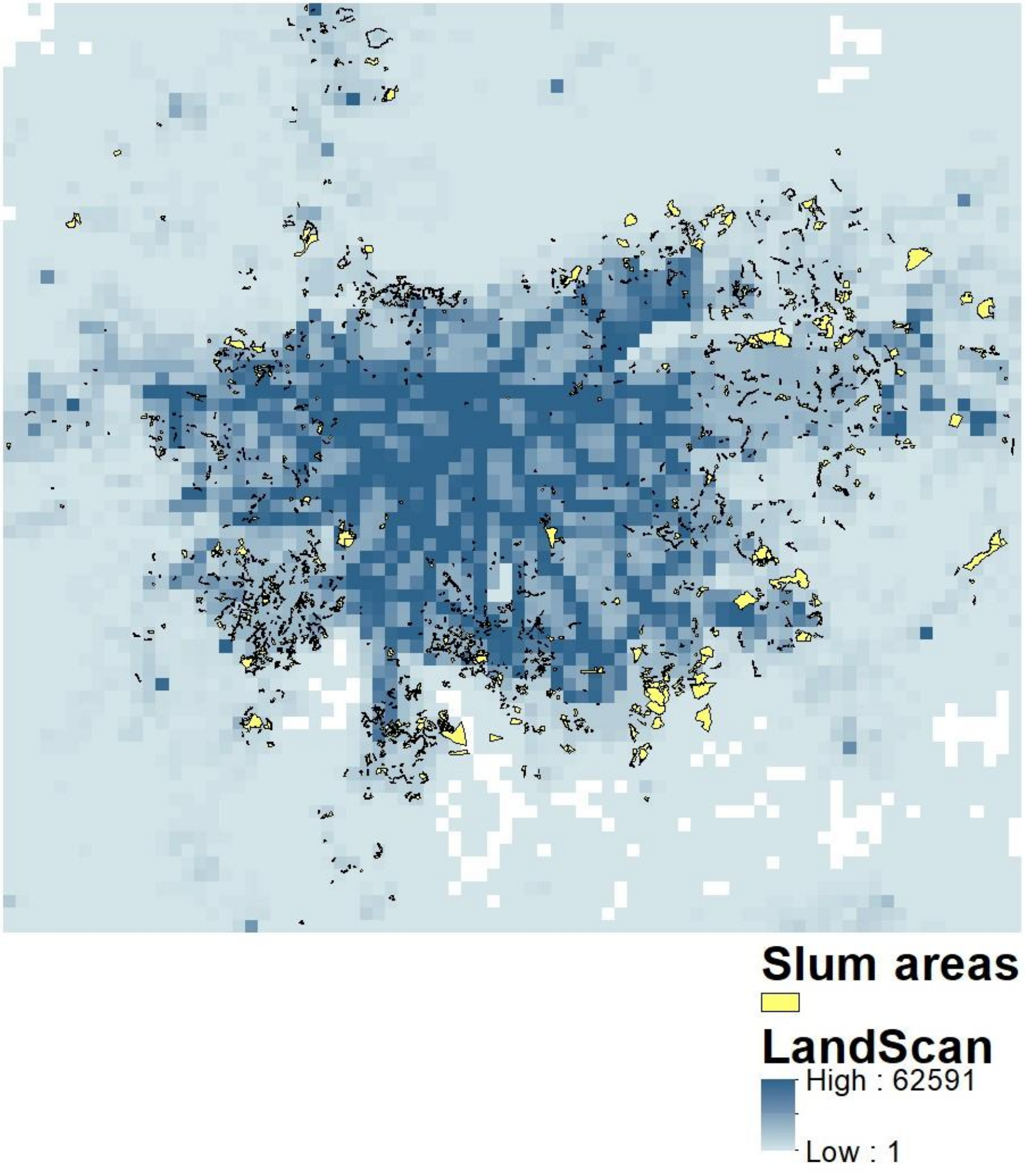} 
\caption{LandScan Gridded Population Data (2010) for the metropolitan region of São Paulo and georeferenced polygons of deprived areas (ground-truth data).}
\label{Grids}
\end{figure}

Gridded population layers and ground-truth data obtained through census field surveys were employed in this experiment. In this study, we evaluate two population layers, WorldPop and LandScan, as they were the only gridded population datasets available for the year 2010 when our ground-truth data was collected. The gridded population data consists of a raster file with values that represent the number of people living in a small square area, also called a grid, with a resolution that can go from a three arc-second (100 m), in the case of WorldPop, to 30 arc-second (1 km) for LandScan (see Figure \ref{Grids} for an example of the data for our area of interest). \par
Gridded population datasets are freely available and are usually produced by private companies or research institutions. The WorldPop data were developed with the support of many organisations \cite{sorichettaHighresolutionGriddedPopulation2015}, while the LandScan data were created by the Oak Ridge National Laboratory, sponsored by the U.S. Department of Energy \cite{brightLandScan20102011}. These datasets are generated by complex models that use a top-down approach to disaggregate census data. LandScan uses official census data and projections calculated by the U.S. Census Bureau International Programs, and WorldPop utilises the Gridded Population of the World 4.10 \cite{sedacGriddedPopulationWorld2016}. \par

Additionally, WorldPop offers two options for gridded population layers: one that is adjusted using United Nations statistics and one that is not adjusted. In this work, we chose the latter version as our ground truth is from the same year the census was conducted. As mentioned previously, census data and projection statistics are some of the inputs to these models that also employ many other parameters such as information on roads, land cover, built structures, cities or urban areas, infrastructure, environmental data, protected areas, water bodies and, in the case of WorldPop, night-time lights \cite{trendsLeavingNoOne2020} to disaggregate census population counts into grids. WorldPop uses random forests to select the geospatial features that will be used in the model and also makes its code open source \cite{sorichettaHighresolutionGriddedPopulation2015}. On the other hand, LandScan's model is not entirely open \cite{trendsLeavingNoOne2020} and is adapted to each region to account for specific geographical nature and data conditions \cite{landscanFrequentlyAskedQuestions2020}. \par

The ground-truth data used to assess the accuracy of the two gridded population datasets can be seen in Figure \ref{Grids} and is composed of 1,703 polygons that were mapped as deprived areas in the 2010 Brazilian census through field-surveys \cite{ibgeAglomeradosSubnormais2010}. Each polygon has information about the settlement's name, geographical coordinates and number of inhabitants. The polygons are contained in the metropolitan region of São Paulo, which in 2010 was home to 18.9\% of the total population living in slums. \hl{An auxiliary dataset was used to check the municipalities} that were part of the Metropolitan Region of São Paulo in 2010 \cite{ibgeRegioesMetropolitanasAglomeracoes2010}.\par

As mentioned in Chapter \ref{chap:intro}, slums, according to the Brazilian census, are areas where at least over half of dwellings in that area meet the following criteria: lack of tenure of the land, either presently or until recently, and have at least one of the following other conditions: nonstandard housing or nonstandard access to the dwelling; lack of access to public services such as water, sanitation, waste collection or electricity \cite{ibgeAglomeradosSubnormais2010}. Figure \ref{fig:brazilian_slum} shows an area in Brazil that meets the slum criteria. \par

\begin{figure}
\centering
 \includegraphics[width=1\columnwidth]
{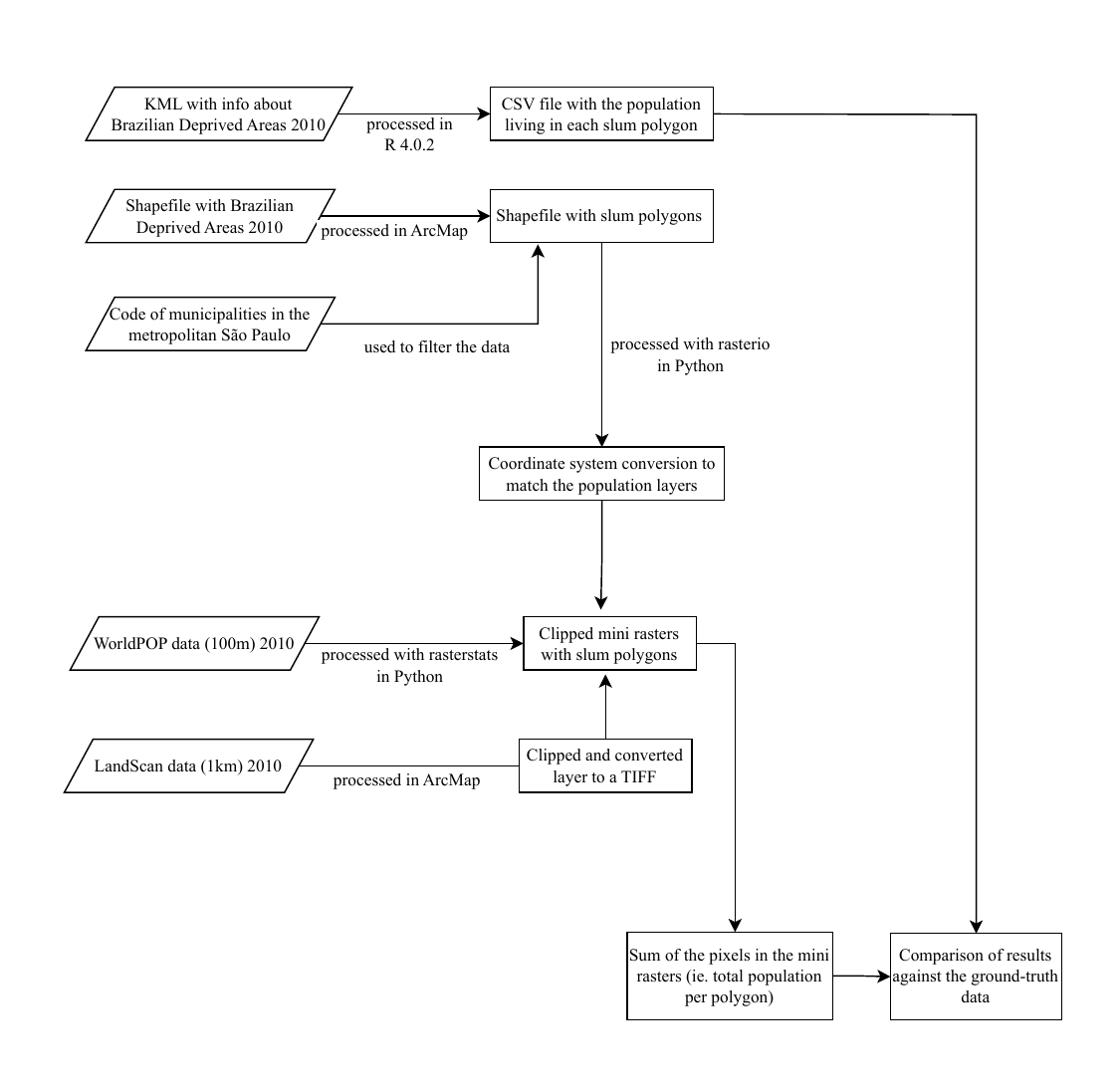} 
\caption{Methodology used to extract the population of each slum area in the metropolitan region of São Paulo.}
\label{Diagram}
\end{figure}

\subsection{Data Pre-Processing and Modelling}

Figure \ref{Diagram} summarises the methodology used in our experiments. Firstly, the ground-truth data, a Keyhole Markup Language (KML) file, was processed in R to extract population counts per slum polygon. The output of this processing was saved to a CSV (comma-separated values) file. Secondly, a shapefile containing the geographical location of the slums was processed using ArcMap to filter the municipalities of interest. That is necessary because the shapefile has information from many municipalities in the state of São Paulo and only the ones that are part of the Metropolitan Region of São Paulo were used in our experiment. This resulted in a file with a total of 1,703 polygons with the coordinates of slum locations. This file was then converted with rasterio in Python so that the slum locations were in the same coordinates as the gridded population data. Thirdly, population layers were clipped in mini-rasters matching the location of the slum polygons. Then the sum of values in these mini-rasters is computed; these are the estimates of the population in each polygon. Lastly, a comparison of the estimates obtained with the gridded population datasets and the ground-truth data was calculated using the metrics described below.

\subsection{Evaluation Metrics} 

The results obtained with gridded population data were compared using relative error \((\delta)\) (Equation \ref{exp:relative_error}), also called approximation error. The coefficient of determination (R\(^2\)) (Equation \ref{exp:r_square}) was also calculated as it is a metric that has been used in other studies that employed gridded population data, machine learning and satellite imagery for sustainable development  \cite{burkeUsingSatelliteImagery2020}. We present the equations to calculate these metrics below:

\begin{equation} 
\label{exp:relative_error}
Relative~error~(\delta) = \mid\frac{\hat{y} - y_{i}}{y_{i}}\mid\cdot100\%\end{equation}

In Equation \ref{exp:relative_error}, $\delta$ is the relative error, $\hat{y}$ is the actual observed value (estimation generated using gridded population data) and $y_{i}$ is the expected value (reference population coming from census surveys).

\begin{equation} 
\label{exp:r_square}
R^2 = 1 - \frac{\sum_{i}(y_{i}-\hat{y})^2}{\sum_{i}(y_{i}-\overline{y})^2}\end{equation}

In Equation \ref{exp:r_square}, R\(^2\) is the coefficient of determination, $y_{i}$ is the value in a sample (population of each polygon in the ground-truth data), $\hat{y}$ is the predicted value of $y_{i}$ (using gridded population data) and $\overline{y}$ the mean value of a sample (each polygon/slum area).\par
Next, we present the results of our experiments.

\section{Results}

As mentioned previously, in this experiment, we developed a novel algorithm to process gridded population data and obtain estimates of the population of slum areas. We compare our estimates with ground-truth data obtained through field surveys. We perform this operation for 1,703 polygons/slum areas in the metropolitan region of São Paulo in Brazil. Results for each of the polygons can be found in Appendix \ref{Appendix2} of this thesis. The comparison of the estimates obtained with WorldPop \cite{sorichettaHighresolutionGriddedPopulation2015} and LandScan data \cite{brightLandScan20102011} using relative error is shown in Table \ref{tab: grid_pop_relative_error}. 

\begin{table}
\centering
\begin{tabular}{ccccc}
& \multicolumn{2}{c}{WorldPop} & \multicolumn{2}{c}{LandScan} \\ \hline
Relative Error & \# of polygons & \% of polygons & \# of polygons & \% of polygons \\ \hline
0\% to $\pm$20\% & 1135 & 67\% & 7 & 0\% \\
+20 to +100\% & 138 & 8\% & 12 & 1\% \\
-20 to -100\% & 268 & 16\% & 27 & 2\% \\
\textgreater{}100\% & 22 & 1\% & 50 & 3\% \\
Non-Applicable & 140 & 8\% & 1607 & 94\% \\
\hline
\end{tabular}%
\caption{Relative error of the population estimates using WorldPop and LandScan gridded population data.}
\label{tab: grid_pop_relative_error}
\end{table}

As it can be seen in Table \ref{tab: grid_pop_relative_error}, the WorldPop estimated the population of 67\% of the polygons within a relative error between 0\% and $\pm$20\%, and 24\% of the polygons within an error ranging from $\pm$20 to $\pm$100\%. WorldPop produced an estimate of the population living in slums that was only 5.9\% less than the official data (it estimated 2,035,866 people living in the deprived areas, whereas the ground-truth data indicate 2,162,368). \par
On the other hand, LandScan's population layer did not produce satisfactory results for most polygons (94\% of the areas could not have their population estimated). LandScan's poor performance can be attributed to its coarse resolution in comparison to the area of the polygons, which leads to a situation in which any strategy to count the values of the pixels can produce errors. That is, if pixels that only partially overlap the polygons are included, they generate an overestimation of the population, whereas if they are not included, many polygons' population estimates result in null values.  \par
\begin{figure}
\centering
\includegraphics[width=0.8\columnwidth]
{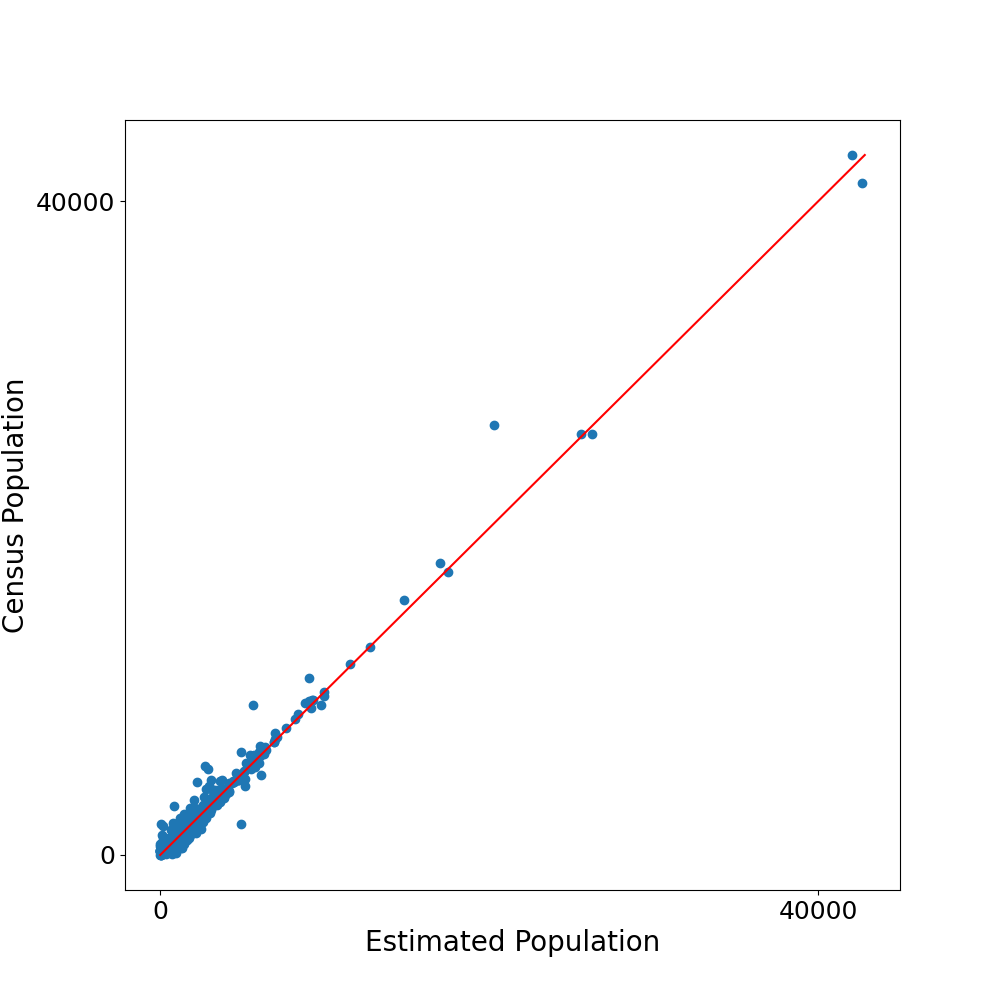} 
\caption{Plot of the estimated population using WorldPop 100m and ground-truth population counts for each of the 1,703 slums (polygons) in the metropolitan region of São Paulo. The red line indicates what would be a perfect agreement (R\(^2\) =1).}
\label{r2}
\end{figure}

WorldPop results were also evaluated using the coefficient of determination. Figure \ref{r2} shows the estimated population and ground-truth population counts for each of the 1,703 slums (polygons) in the metropolitan region of São Paulo (the coefficient of determination (R\(^2\) is 0.98). \par

In the next section, there is a discussion about the results obtained.

\section{Discussion}
Our experiment was the first to investigate the possibility of using gridded population data to estimate the population living in slums. As mentioned in the results, the overall relative error for the metropolitan region of São Paulo is below 6\% with WorldPop, which is a satisfactory estimate. These results are in line with findings by other authors working in sustainable development applications. \citet{burkeUsingSatelliteImagery2020} observes that when evaluating gridded population data, agreement improves when comparisons are made at increasingly aggregate levels, with correlations approaching R\(^2\) = 1.0 when estimates are aggregated to 100km pixels. \par
Still, there were inaccuracies at the polygon (slum community) level, which suggests that estimates generated by WorldPop (the best-performing gridded population data) may be a valuable tool for estimating the population of slums at city-scale level, but that at the community level, inaccuracies of at least 20\% can be expected. One possible reason for the difference could be related to the fact that WorldPop is generated from Landsat imagery, which has a relatively low resolution of 15 to 30 meters, depending on the band. Hence, it may be missing some built structures in visually challenging areas such as slums. Indeed, WorldPop has already been found to overlook built structures in rural areas \cite{trendsLeavingNoOne2020}. Other gridded population data, such as the High-Resolution Settlement Layer \cite{facebookHighResolutionSettlement2016}, uses satellite imagery with higher resolution than WorldPop in their model, which could potentially lead to better results. However, such datasets are not available for the year 2010, when the ground-truth data was collected, and for this reason, they were not included in this analysis. \par
One of the advantages of our experiment is that the population counts were obtained through field surveys and not a computational method; however, that is also a limitation as the census counts (though in a different level of aggregation) are used to generate the WorldPop/LandScan data. Another limitation is that our study is restricted to only one country, Brazil, and also that we only estimate the population living in slum areas and not the percentage of the urban population living in slum areas, as required in Goal 11. 1 of the Sustainable Development Goals (Section \ref{sec:SDGs}). \par
We believe future work could focus on generating the percentage of the population living in slums for other regions of the globe, especially in Asia, where most of the population living in slums reside (Figure \ref{fig:population_slums}), and in Africa, where the highest proportions of the urban population are found (Figure \ref{fig:proportion_slums}).\par
One of the main disadvantages of using gridded population data is that it is usually only available at specific years (commonly every five years), which may not coincide with the date of the ground-truth data or date of interest. Another limitation is that both WorldPop and LandScan make use of a top-down approach to estimate the population living in slums that do require interaction with the local communities, something that researchers have argued to be desirable \cite{klemmerPopulationMappingInformal2020}. On the other hand, the approach is very cost-effective and, in aggregate, only underestimated the population living in slums by a small margin. The methodology proposed in this paper can easily be replicated for other regions, expanded to even larger areas, and potentially integrated as part of a pipeline to map and estimate the population living in slums.  \par
Since the publication of our work, other researchers attempted similar comparisons. \citet{kufferDigitalizationUrbanDevelopment2020} investigated the performance of WorldPop in a slum in Mumbai, India. \citet{thomsonEvaluatingAccuracyGridded2021} studied the performance of gridded population data in Lagos and Port Harcourt, in Nigeria, and Nairobi, in Kenya and then further investigated the same in Khomas, Namibia \citet{thomsonImprovingAccuracyGridded2021}. These three works also found that the population living in slums tends to be underestimated in gridded population data, though the degree depends on the studied location and study comparison is challenging due to the different metrics used to assess results. Importantly, in all these comparisons, there is a mismatch between the year the data used as ground truth and the gridded population data. Also, none of the researchers had access to “true” population counts for the same year as the gridded population data. Instead, they used census data from a different year than the gridded population data \cite{kufferDigitalizationUrbanDevelopment2020}, estimations provided by local authorities, non-governmental organisations or by other researchers \cite{kufferDigitalizationUrbanDevelopment2020,thomsonEvaluatingAccuracyGridded2021} or simulated population \cite{thomsonImprovingAccuracyGridded2021}. \par
More recently, \citet{thomsonHowAccurateAre2022} focus on only one gridded population data, WorldPop, and in the slums in Khomas, Namibia. They evaluated the accuracy of WorldPop in 32 cells of 100 by 100 metres and found that the population in high-density urban areas (non-slum) and slums tend to be underestimated. When adjusted for population, the results indicate that for every person estimated in an urban non-slum cell, 0.5 to 1 person is omitted; and for every person estimated in an urban slum cell, 0.75 to 1.5 people are omitted. Interestingly, they find that as cells were aggregated, the percentage of misallocated population dropped precipitously, and the overall estimates for the constituency-level input were only 1\% off. Therefore, the results found by \citet{thomsonHowAccurateAre2022} are in line with the conclusions of our experiment and \cite{burkeUsingSatelliteImagery2020}’s. \par
As WorldPop continues to release new versions of its data and improve its model, studies like ours and \citet{kufferDigitalizationUrbanDevelopment2020,thomsonHowAccurateAre2022} suggest that adding information about the location of slums may enhance the quality of the model for small-scale/cell population distribution \cite{thomsonHowAccurateAre2022}. Also, moving from using Landsat to Sentinel data may improve the model \cite{thomsonHowAccurateAre2022} as Sentinel imagery has a higher resolution than LandSat’s. Nonetheless, given its satisfactory results at the aggregate level, WorldPop may be a valuable tool for estimating the population living in deprived communities and it has been indeed recently used for that end in a recent study to assess the spatiotemporal changes of slum populations \cite{breuerMethodsAssessSpatiotemporal2023}.\par

\section{Conclusions}
In this chapter, we advanced the research that aims at providing up-to-date maps of the urban population living in slums by assessing the quality of two gridded population data (WorldPop and LandScan) for estimating the population living in slums. Our results show that WorldPop results at the polygon level (slum-area level) were in the zero to 20\% relative error margin for 67\% of the polygons, which indicates that gridded population data with a resolution of at least 100m can be a valuable tool for estimating the population living in slums. Moreover, WorldPop provided a total slum population estimate that was just 5.9\% less than the ground-truth data for the metropolitan region of São Paulo, showing that gridded population data can be used to estimate the population living in slums at the city-scale level. On the other hand, LandScan did not produce satisfactory results at the aggregate (entire region) or polygon level. \par
The experiments described in this chapter address Research Question 3 of this thesis, related to the accuracy of gridded population data to estimate the population living in slums. Also, our experiments allow us to conclude which of the two analysed gridded population datasets performed best in our study area. \par
Our contribution is a novel algorithm to estimate the population living in slums using gridded population data and, as well, the results obtained with WorldPop and LandScan. Aggregated results are presented in this chapter and results for each of the 1,703 slum locations in metropolitan São Paulo are given in Appendix \ref{Appendix2}. Data and code to reproduce our experiments are openly and freely available. Also, our experiment is the first to show that gridded population data can be a valuable tool for estimating the population living in slums. \par
The algorithm presented in this chapter, along with techniques to detect slums with machine learning and freely available medium-resolution satellite imagery, the focus of the other chapters of this thesis, address the main gaps in the current literature on slum mapping using satellite imagery and are a contribute towards the development of a global slum inventory that can be used to keep track of Goal 11.1 of the Sustainable Development Goals.

\doublespacing
\chapter{Conclusion}
\label{chap:conclusions}

In this thesis, we conducted research to advance the development of techniques that can be used to detect slums and estimate the population living in these communities. Knowing the location and population living in deprived communities across the globe is important to inform public policy, promote disaster preparedness, promote public and government action, and ensure accountability. Also, to keep track of Goal 11.1 of the Sustainable Development Goals, which states that adequate, safe and affordable housing should be accessible for all and that slums should be upgraded by 2030. \par
In our literature review, we found that notwithstanding the amount of research that has been dedicated to slum mapping, models were developed for small regions, the population living in slums was not quantified, and data and code were not openly shared, making research less accessible and the integration of new findings challenging. \par
Our experiments show that freely available medium-resolution satellite imagery can be used to accurately detect slums in cities. We employed Landsat imagery with a thirty-metre resolution and Sentinel imagery with a ten-metre resolution. We obtained accuracies which are in the same range as the ones obtained with higher resolution imagery, around 0.8. In addition to being freely available, medium-resolution satellite imagery is also lighter to process, which contributes to the ability to extend methods to large areas, a requirement for the development of a global slum inventory.\par
Our experiments with unsupervised learning obtained results that can outperform supervised learning results but that, on average, performed less favourably than supervised learning models trained with deep learning convolutional neural networks. Yet, our method does not require labels or visual inspection and, hence, can be more easily scalable to regions where training data is not available. This is also essential to the development of a global slum inventory, as there is a lack of data to train and assess machine learning models to detect slums.\par
We release the SlumMapVisionBR dataset, which, to the best of our knowledge, is currently the largest dataset with satellite imagery and masks with slum locations publicly available. We hope that our benchmark results serve as a bedrock on which newer approaches to mapping slums are developed and tested. Also, more researchers working in the field feel encouraged to openly share their data and code.\par
We demonstrate that gridded population data, WorldPop in particular, can produce city-scale estimates of the population living in slums that are only marginally inferior to the ones obtained through census field surveys but much more affordable than estimates produced with high-resolution satellite imagery or other manual forms of data collection.\par
Our work in this thesis can lead to a cost-effective and scalable end-to-end process to detect and quantify the population living in slums and contribute to the progress of a technical solution to understand and promote sustainable development in slums worldwide. Also, to keep track of Goal 11.1 of the Sustainable Development Goals. Additionally, our thesis contributes to the advancement of research on the applicability of machine learning in real-world applications related to sustainable development and improves the understanding of how advanced computer vision techniques can be used with satellite imagery data. \par
To facilitate the reproduction of our results and integration of new findings by the scientific community, the code used in our experiments and SlumMapVisionBR are made publicly available (links are available in Section \ref{sec:reproducibility_ML}). \par
Next, we summarise the limitations of our work and suggest directions for future research on slum mapping using machine learning and satellite imagery.

\section{Limitations}

The experiments presented in this thesis have some limitations. Firstly, they only cover a small fraction of the locations that have slums around the globe. To generate a global slum inventory, studies need to be expanded to new and, ideally, even larger areas. \par
Secondly, our models were trained using a binary understanding of deprivation. An area either was a slum or not, but the reality may be more nuanced as different areas have different degrees of deprivation; for example, a household may have been built with nonstandard housing materials but have access to basic public services such as water and sanitation. Also, the understanding of what should be included and the level of basic public service access for an area/household to be considered deprived may vary for distinct stakeholders. \par
Thirdly, models were trained to classify areas based on patterns that can be seen in images; however, as mentioned in Section \ref{sec:definition_slums}, there are many definitions of what constitutes a slum, and some of them may not be visible in images, such as the tenure of the land. Therefore, there is an intrinsic limitation to mapping slums with satellite imagery. Indeed, as discussed in Section \ref{sec:lit_role_passive}, it is likely that estimates obtained with passive forms of collecting data, such as satellite images, will be used in conjunction with field surveys rather than replace them. \par
Many of our models employ labelled data in an amount and with a granularity that is not available for most parts of the world, so the techniques introduced in this thesis may need to be adapted if applied to other regions where less labelled data is available. \par
Approaches to mapping slums with passive forms of data collection are, quite literally, top-down as they do not engage with the local communities, who may not be pleased to have their areas labelled as slums by an algorithm. On the other hand, approaches using remote sensing have the advantage of being inexpensive compared to ground surveys and, due to satellite images being constantly updated, can allow more frequent updates. In this thesis, we did not publicly release newer information on the locations of slums (the location data used in the SlumMapVisionBR dataset is already publicly available as part of the Brazilian Census), but it is possible that with the development of a global slum inventory, that newer areas will be identified as slums and that could further expose these communities and even potentially make them the target of eviction policies. We believe this is a concern that may become even more relevant as methods to map deprived communities become more accurate and areas covered larger. \par
One of the challenges related to studying urban areas is delineating the urban and rural borders. In our work, we circumvent this challenge by using datasets that have already been curated by other researchers or auxiliary data that helped limit the areas of interest; however, this is an issue that needs to be addressed for the development of a global slum inventory. \par
Finally, another limitation of our work is that in SlumMapVisionBR, the areas needed to have been free of clouds when the images were captured during the period of the census. We believe future work could focus on removing clouds from the areas that did not meet this requirement or including images captured outside the census period.
We discuss these and other suggestions in the next section.

\section{Future Work}

In our thesis, we advance the development of a technical solution to generate a global slum inventory by showing that freely available medium-resolution imagery can be used to accurately detect slums and that unsupervised learning may also be a valuable tool to map deprived communities. We introduce SlumMapVisionBR and demonstrate that gridded population data can be a cost-effective tool to estimate the population living in slums at the city-level scale. \par

We believe future work could expand and examine aspects we did not cover in this thesis. In particular, future work in the field should focus on expanding studies, especially to larger areas and other geographical regions. Ideally, focus should be given to the African continent, where the percentage of the urban population is the highest (Figure \ref{fig:proportion_slums}), and to Asia, where most of the population living in slums is located (Figure \ref{fig:population_slums}). Also, making sure that alongside the detection of potential slum areas, the percentage of the urban population living in these settlements is also estimated. As discussed in Section \ref{sec:lit_estimating_pop}, this is essential for many stakeholders working in slum mapping.\par
In line with the work done in this thesis, we believe future work should focus on approaches that require less labelled data or no labelled data. Our results with the SlumMapVisionBR dataset suggest that data augmentation may help tackle the “intraurban” diversity of slums (Section \ref{sec_dataset_discussion}), so we believe data augmentation techniques could be even further explored, potentially to assist models generalise to regions where there is no training data.\par
The inclusion of other auxiliary data with worldwide coverage to aid slum identification, as we did in Chapter \ref{chap:unsupervised}, seems to be a novel trend among researchers in the field (Section \ref{sec_unsupervised_discussion}) and one we believe has the potential to assist in identifying deprived areas.\par
Since the publication of our work, other researchers have started developing approaches that employ freely available medium-resolution imagery. We believe that is positive, especially for large-scale estimates. For more granular studies, it is possible that super-resolution may assist in improving results that can be obtained with medium-resolution imagery. \par
We believe collaboration between academia and organisations that require information about slum locations may help assist in future directing the research. In particular, with regard to including explainability with model predictions, something that has not been the focus of researchers in the field. \par
These developments may advance the research to the point that a global slum inventory can be generated and effectively used to monitor the changes in slums across the globe.  Also, in the future, temporal studies of slum mapping may help shed light on factors behind slum development and urbanisation.


\bibliography{bib/references}
\newpage
\singlespacing
\chapter{Appendix I}
\label{Appendix1}

This appendix contains the complete results and visualisation of results obtained in Chapter \ref{chap:dataset} for each of the 116 locations. 



\section{Results}

\subsection{Multispectral Data Classification with Random Forests (MS + RF) and Random Sampling}

\begin{longtable}[c]{ccccrc}
\multicolumn{6}{c}{MS + RF with Random Sampling}     \\
\begin{tabular}[c]{@{}c@{}}Municipality\\ Code\end{tabular} &
  \begin{tabular}[c]{@{}c@{}}Municipality Name\\ (NM\_MUNICIP)\end{tabular} &
  Accuracy &
  \begin{tabular}[c]{@{}c@{}}IoU \\ Non-slums\end{tabular} &
  \begin{tabular}[c]{@{}r@{}}IoU \\ Slums\end{tabular} &
  mIoU \\
\endhead
\hline
3101508  & Além Paraíba          & 0.83     & 0.82          & 0.34      & 0.58 \\
5201108  & Anápolis              & 0.9      & 0.89          & 0.29      & 0.59 \\
1702109  & Araguaína             & 0.84     & 0.83          & 0.35      & 0.59 \\
3300209  & Araruama              & 0.97     & 0.97          & 0.14      & 0.55 \\
3300233  & Armação Dos Búzios    & 0.99     & 0.99          & 0.27      & 0.63 \\
3300258  & Arraial Do Cabo       & 0.81     & 0.74          & 0.57      & 0.66 \\
3504107  & Atibaia               & 0.93     & 0.93          & 0.25      & 0.59 \\
1300508  & Barreirinha           & 0.85     & 0.8           & 0.58      & 0.69 \\
3505708  & Barueri               & 0.95     & 0.95          & 0.07      & 0.51 \\
3506003  & Bauru                 & 0.96     & 0.96          & 0.08      & 0.52 \\
3106200  & Belo Horizonte        & 0.95     & 0.95          & 0.14      & 0.54 \\
3506359  & Bertioga              & 0.97     & 0.97          & 0.46      & 0.72 \\
3106705  & Betim                 & 0.98     & 0.98          & 0.24      & 0.61 \\
1300706  & Boca Do Acre          & 0.85     & 0.83          & 0.44      & 0.64 \\
3107802  & Bom Jesus Do Galho    & 1.0      & 1.0           & 0.25      & 0.62 \\
5300108  & Brasília              & 0.99     & 0.99          & 0.19      & 0.59 \\
3300704  & Cabo Frio             & 0.92     & 0.92          & 0.32      & 0.62 \\
3509007  & Caieiras              & 0.97     & 0.97          & 0.04      & 0.5  \\
3509205  & Cajamar               & 0.99     & 0.99          & 0.16      & 0.57 \\
3509502  & Campinas              & 0.95     & 0.95          & 0.18      & 0.57 \\
3111200  & Campo Belo            & 0.99     & 0.99          & 0.6       & 0.8  \\
5002704  & Campo Grande          & 0.97     & 0.97          & 0.29      & 0.63 \\
3301009  & Campos Dos Goytacazes & 0.99     & 0.99          & 0.16      & 0.57 \\
3510401  & Capivari              & 0.84     & 0.84          & 0.1       & 0.47 \\
3510609  & Carapicuíba           & 0.85     & 0.85          & 0.09      & 0.47 \\
3113404  & Caratinga             & 0.78     & 0.75          & 0.35      & 0.55 \\
3301306  & Casimiro De Abreu     & 1.0      & 1.0           & 0.48      & 0.74 \\
3508504  & Caçapava              & 0.91     & 0.91          & 0.28      & 0.6  \\
3118601  & Contagem              & 0.94     & 0.94          & 0.19      & 0.57 \\
3119401  & Coronel Fabriciano    & 0.83     & 0.82          & 0.25      & 0.54 \\
3512803  & Cosmópolis            & 0.83     & 0.82          & 0.23      & 0.53 \\
3513009  & Cotia                 & 0.97     & 0.97          & 0.02      & 0.5  \\
1200203  & Cruzeiro Do Sul       & 0.77     & 0.71          & 0.45      & 0.58 \\
5103403  & Cuiabá                & 0.88     & 0.88          & 0.35      & 0.61 \\
3513801  & Diadema               & 0.91     & 0.91          & 0.16      & 0.54 \\
1301407  & Eirunepé              & 0.9      & 0.89          & 0.52      & 0.7  \\
3515004  & Embu                  & 0.8      & 0.79          & 0.11      & 0.45 \\
1301506  & Envira                & 0.86     & 0.85          & 0.33      & 0.59 \\
3124104  & Esmeraldas            & 0.99     & 0.99          & 0.2       & 0.59 \\
3515707  & Ferraz De Vasconcelos & 0.94     & 0.94          & 0.16      & 0.55 \\
3516309  & Francisco Morato      & 0.85     & 0.85          & 0.06      & 0.45 \\
3516408  & Franco Da Rocha       & 0.92     & 0.92          & 0.2       & 0.56 \\
5208707  & Goiânia               & 0.99     & 0.99          & 0.08      & 0.53 \\
1301654  & Guajará               & 0.83     & 0.81          & 0.43      & 0.62 \\
3518800  & Guarulhos             & 0.93     & 0.93          & 0.2       & 0.57 \\
3519071  & Hortolândia           & 0.98     & 0.98          & 0.11      & 0.55 \\
3519501  & Ibirarema             & 0.96     & 0.96          & 0.34      & 0.65 \\
3129806  & Ibirité               & 0.89     & 0.88          & 0.28      & 0.58 \\
1301803  & Ipixuna               & 0.82     & 0.75          & 0.6       & 0.67 \\
3131703  & Itabira               & 0.93     & 0.93          & 0.2       & 0.57 \\
3522208  & Itapecerica Da Serra  & 0.99     & 0.99          & 0.1       & 0.54 \\
3522505  & Itapevi               & 0.99     & 0.99          & 0.26      & 0.62 \\
3523107  & Itaquaquecetuba       & 0.94     & 0.94          & 0.2       & 0.57 \\
3523909  & Itu                   & 1.0      & 1.0           & 0.2       & 0.6  \\
3524402  & Jacareí               & 0.98     & 0.98          & 0.14      & 0.56 \\
3525003  & Jandira               & 0.88     & 0.88          & 0.05      & 0.47 \\
3135209  & Januária              & 0.9      & 0.9           & 0.19      & 0.55 \\
4112702  & Jataizinho            & 0.9      & 0.89          & 0.26      & 0.58 \\
3136702  & Juiz De Fora          & 1.0      & 1.0           & 0.08      & 0.54 \\
3525904  & Jundiaí               & 0.98     & 0.98          & 0.08      & 0.53 \\
3526407  & Laranjal Paulista     & 0.84     & 0.83          & 0.28      & 0.56 \\
1302405  & Lábrea                & 0.83     & 0.8           & 0.41      & 0.61 \\
3302403  & Macaé                 & 0.85     & 0.83          & 0.45      & 0.64 \\
3139409  & Manhuaçu              & 0.87     & 0.86          & 0.07      & 0.47 \\
3139508  & Manhumirim            & 0.86     & 0.85          & 0.35      & 0.6  \\
3529203  & Martinópolis          & 0.77     & 0.75          & 0.26      & 0.5  \\
3529005  & Marília               & 0.94     & 0.94          & 0.06      & 0.5  \\
3529401  & Mauá                  & 0.88     & 0.88          & 0.21      & 0.55 \\
3143302  & Montes Claros         & 0.94     & 0.94          & 0.09      & 0.51 \\
3303401  & Nova Friburgo         & 0.96     & 0.96          & 0.0       & 0.48 \\
5215231  & Novo Gama             & 0.94     & 0.93          & 0.53      & 0.73 \\
3534401  & Osasco                & 0.83     & 0.82          & 0.12      & 0.47 \\
3534609  & Osvaldo Cruz          & 0.95     & 0.95          & 0.18      & 0.56 \\
1303403  & Parintins             & 0.87     & 0.86          & 0.35      & 0.6  \\
3147105  & Pará De Minas         & 0.86     & 0.84          & 0.42      & 0.63 \\
3147907  & Passos                & 0.9      & 0.89          & 0.32      & 0.61 \\
3536505  & Paulínia              & 0.99     & 0.99          & 0.21      & 0.6  \\
3303955  & Pinheiral             & 0.96     & 0.96          & 0.2       & 0.58 \\
3538709  & Piracicaba            & 0.98     & 0.98          & 0.09      & 0.53 \\
3540705  & Porto Ferreira        & 0.92     & 0.92          & 0.15      & 0.54 \\
3541307  & Presidente Epitácio   & 0.93     & 0.93          & 0.29      & 0.61 \\
3154606  & Ribeirão Das Neves    & 0.98     & 0.98          & 0.12      & 0.55 \\
3543303  & Ribeirão Pires        & 0.93     & 0.92          & 0.19      & 0.56 \\
3543402  & Ribeirão Preto        & 0.97     & 0.97          & 0.06      & 0.52 \\
3304300  & Rio Bonito            & 0.99     & 0.99          & 0.07      & 0.53 \\
1200401  & Rio Branco            & 0.87     & 0.86          & 0.45      & 0.65 \\
3304524  & Rio Das Ostras        & 0.92     & 0.92          & 0.24      & 0.58 \\
3156700  & Sabará                & 0.95     & 0.95          & 0.37      & 0.66 \\
3545803  & Santa Bárbara D'Oeste & 0.99     & 0.99          & 0.32      & 0.66 \\
3157807  & Santa Luzia           & 0.9      & 0.9           & 0.33      & 0.61 \\
3547304  & Santana De Parnaíba   & 0.95     & 0.95          & 0.35      & 0.65 \\
3547809  & Santo André           & 0.87     & 0.86          & 0.32      & 0.59 \\
3551900  & Severínia             & 0.94     & 0.94          & 0.0       & 0.47 \\
3305604  & Silva Jardim          & 0.83     & 0.78          & 0.59      & 0.69 \\
3552403  & Sumaré                & 0.94     & 0.94          & 0.09      & 0.51 \\
3552502  & Suzano                & 0.96     & 0.96          & 0.13      & 0.55 \\
3548708  & São Bernardo Do Campo & 0.91     & 0.91          & 0.21      & 0.56 \\
3162955  & São José Da Lapa      & 0.99     & 0.99          & 0.18      & 0.58 \\
3549904  & São José Dos Campos   & 0.97     & 0.97          & 0.46      & 0.71 \\
3550308  & São Paulo             & 0.95     & 0.95          & 0.12      & 0.54 \\
3305208  & São Pedro Da Aldeia   & 0.98     & 0.98          & 0.25      & 0.62 \\
3552700  & Tabatinga             & 0.96     & 0.96          & 0.33      & 0.65 \\
3552809  & Taboão Da Serra       & 0.77     & 0.76          & 0.18      & 0.47 \\
3553401  & Tanabi                & 0.96     & 0.95          & 0.49      & 0.72 \\
4217907  & Tangará               & 0.86     & 0.84          & 0.47      & 0.65 \\
3305802  & Teresópolis           & 0.99     & 0.99          & 0.19      & 0.59 \\
3168705  & Timóteo               & 0.89     & 0.88          & 0.34      & 0.61 \\
4128104  & Umuarama              & 0.8      & 0.79          & 0.11      & 0.45 \\
3306107  & Valença               & 1.0      & 1.0           & 0.0       & 0.5  \\
5221858  & Valparaíso De Goiás   & 0.95     & 0.95          & 0.35      & 0.65 \\
3171204  & Vespasiano            & 0.86     & 0.85          & 0.29      & 0.57 \\
3306305  & Volta Redonda         & 0.91     & 0.91          & 0.19      & 0.55 \\
3557006  & Votorantim            & 0.97     & 0.97          & 0.06      & 0.51 \\
3557105  & Votuporanga           & 0.93     & 0.93          & 0.23      & 0.58 \\
5108402  & Várzea Grande         & 0.95     & 0.95          & 0.19      & 0.57 \\
3556503  & Várzea Paulista       & 0.88     & 0.88          & 0.29      & 0.58 \\
\hline
\caption{Results obtained with MS + RF and random sampling. Models were trained with pixels randomly sampled from the whole image.}
\label{tab:multi-random}
\end{longtable}

\subsection{Multispectral Data Classification with Random Forests (MS + RF) and Geographical Sampling}

\begin{longtable}[c]{cccccc}
\multicolumn{6}{c}{MS + RF with Geographical Sampling}                  \\
\endhead
\begin{tabular}[c]{@{}c@{}}Municipality\\ Code\end{tabular} &
  \begin{tabular}[c]{@{}c@{}}Training \\ set\end{tabular} &
  Accuracy &
  \begin{tabular}[c]{@{}c@{}}IoU \\ Non-slums\end{tabular} &
  \begin{tabular}[c]{@{}c@{}}IoU \\ Slums\end{tabular} &
  mIoU \\
  \hline
1702109 & Left  & 0.58 & 0.54 & 0.18 & 0.36 \\
1702109 & Right & 0.49 & 0.47 & 0.08 & 0.27 \\
3300209 & Left  & 0.91 & 0.91 & 0.06 & 0.49 \\
3300209 & Right & 0.69 & 0.69 & 0.05 & 0.37 \\
3106200 & Right & 0.75 & 0.74 & 0.07 & 0.4  \\
3106200 & Left  & 0.87 & 0.87 & 0.06 & 0.47 \\
5300108 & Right & 0.91 & 0.9  & 0.03 & 0.47 \\
5300108 & Left  & 0.99 & 0.99 & 0.01 & 0.5  \\
3300704 & Left  & 0.68 & 0.66 & 0.12 & 0.39 \\
3300704 & Right & 0.64 & 0.63 & 0.09 & 0.36 \\
3509502 & Right & 0.89 & 0.89 & 0.15 & 0.52 \\
3509502 & Left  & 0.82 & 0.82 & 0.07 & 0.44 \\
3510609 & Right & 0.85 & 0.85 & 0.05 & 0.45 \\
3510609 & Left  & 0.49 & 0.48 & 0.04 & 0.26 \\
3118601 & Left  & 0.53 & 0.51 & 0.08 & 0.29 \\
3118601 & Right & 0.84 & 0.84 & 0.1  & 0.47 \\
3119401 & Left  & 0.54 & 0.51 & 0.13 & 0.32 \\
3119401 & Right & 0.59 & 0.57 & 0.1  & 0.34 \\
5103403 & Left  & 0.69 & 0.67 & 0.17 & 0.42 \\
5103403 & Right & 0.4  & 0.36 & 0.1  & 0.23 \\
3513801 & Right & 0.79 & 0.79 & 0.09 & 0.44 \\
3513801 & Left  & 0.8  & 0.8  & 0.1  & 0.45 \\
1301407 & Left  & 0.83 & 0.83 & 0.04 & 0.43 \\
1301407 & Right & 0.79 & 0.78 & 0.09 & 0.44 \\
3515004 & Left  & 0.44 & 0.4  & 0.09 & 0.25 \\
3515004 & Right & 0.85 & 0.85 & 0.02 & 0.43 \\
3516309 & Left  & 0.91 & 0.91 & 0.03 & 0.47 \\
3516309 & Right & 0.75 & 0.75 & 0.03 & 0.39 \\
3516408 & Right & 0.93 & 0.93 & 0.03 & 0.48 \\
3516408 & Left  & 0.84 & 0.84 & 0.09 & 0.46 \\
3518800 & Left  & 0.6  & 0.58 & 0.09 & 0.34 \\
3518800 & Right & 0.78 & 0.78 & 0.08 & 0.43 \\
3129806 & Right & 0.84 & 0.83 & 0.16 & 0.49 \\
3129806 & Left  & 0.64 & 0.62 & 0.13 & 0.38 \\
3523107 & Right & 0.62 & 0.61 & 0.08 & 0.34 \\
3523107 & Left  & 0.85 & 0.85 & 0.05 & 0.45 \\
3302403 & Left  & 0.83 & 0.83 & 0.1  & 0.47 \\
3302403 & Right & 0.26 & 0.14 & 0.16 & 0.15 \\
3529401 & Left  & 0.82 & 0.81 & 0.1  & 0.46 \\
3529401 & Right & 0.77 & 0.76 & 0.09 & 0.42 \\
3143302 & Left  & 0.94 & 0.94 & 0.01 & 0.47 \\
3143302 & Right & 0.75 & 0.75 & 0.02 & 0.39 \\
3534401 & Right & 0.7  & 0.7  & 0.06 & 0.38 \\
3534401 & Left  & 0.7  & 0.7  & 0.07 & 0.38 \\
3154606 & Left  & 0.88 & 0.88 & 0.02 & 0.45 \\
3154606 & Right & 0.92 & 0.92 & 0.06 & 0.49 \\
1200401 & Right & 0.57 & 0.52 & 0.21 & 0.36 \\
1200401 & Left  & 0.58 & 0.55 & 0.12 & 0.34 \\
3156700 & Left  & 0.98 & 0.98 & 0.01 & 0.49 \\
3156700 & Right & 0.93 & 0.93 & 0.01 & 0.47 \\
3547809 & Left  & 0.67 & 0.64 & 0.21 & 0.42 \\
3547809 & Right & 0.78 & 0.77 & 0.18 & 0.47 \\
3552502 & Right & 0.85 & 0.85 & 0.05 & 0.45 \\
3552502 & Left  & 0.82 & 0.82 & 0.05 & 0.43 \\
3548708 & Right & 0.84 & 0.83 & 0.1  & 0.46 \\
3548708 & Left  & 0.87 & 0.86 & 0.17 & 0.52 \\
3550308 & Right & 0.72 & 0.71 & 0.07 & 0.39 \\
3550308 & Left  & 0.85 & 0.84 & 0.09 & 0.47 \\
3168705 & Left  & 0.65 & 0.64 & 0.06 & 0.35 \\
3168705 & Right & 0.59 & 0.57 & 0.11 & 0.34 \\
3171204 & Right & 0.54 & 0.51 & 0.12 & 0.31 \\
3171204 & Left  & 0.78 & 0.77 & 0.1  & 0.44 \\
3306305 & Left  & 0.89 & 0.89 & 0.08 & 0.48 \\
3306305 & Right & 0.9  & 0.9  & 0.08 & 0.49 \\
\hline
\caption{Results obtained with MS + RF with Geographical Sampling. Models were trained with half of the imagery and tested on the other half. This process was repeated for each half.}
\label{tab:multi_halves}
\end{longtable}

\subsection{Convolutional Neural Networks with Geographical Sampling}

\begin{longtable}[c]{cccccc}
\multicolumn{6}{c}{Convolutional Neural Networks with Geographical Sampling}                  \\
\endhead
\begin{tabular}[c]{@{}c@{}}Municipality\\ Code\end{tabular} &
  \begin{tabular}[c]{@{}c@{}}Training \\ set\end{tabular} &
  Accuracy &
  \begin{tabular}[c]{@{}c@{}}IoU \\ Non-slums\end{tabular} &
  \begin{tabular}[c]{@{}c@{}}IoU \\ Slums\end{tabular} &
  mIoU \\
  \hline
3106200  & Right        & 0.89     & 0.89          & 0.1       & 0.49 \\
3106200  & Left         & 0.96     & 0.96          & 0.04      & 0.5  \\
5300108  & Right        & 0.99     & 0.99          & 0.0       & 0.49 \\
5300108  & Left         & 0.98     & 0.98          & 0.02      & 0.5  \\
5103403  & Right        & 0.7      & 0.7           & 0.05      & 0.37 \\
5103403  & Left         & 0.72     & 0.71          & 0.06      & 0.39 \\
3550308  & Right        & 0.96     & 0.96          & 0.08      & 0.52 \\
3550308  & Left         & 0.9      & 0.9           & 0.12      & 0.51 \\
\hline
\caption{Results obtained with convolutional neural networks. Models were trained with half of the imagery and tested on the other half. This process was repeated for each half.}
\label{tab:cnn_halves}
\end{longtable}

\section{Visualisations}

I: Visualisation of the RGB (red, green and blue) bands of the original imagery (outlier pixels - 2\% percentile were clamped transformed).\par
II: Ground-truth/Reference Map.\par
II: MS + RF with random sampling. Models were trained with pixels randomly selected from the whole image.\par
IV: MS + RF with geographical sampling. Models were trained with half of the imagery and tested on the other half. This process was repeated for each half.\par
V: Convolutional Neural Networks. Models were trained with half of the imagery and tested on the other half. This process was repeated for each half.\par

\subsection{Capitals}

\begin{figure}[h]\centering\includegraphics[width=1\linewidth]{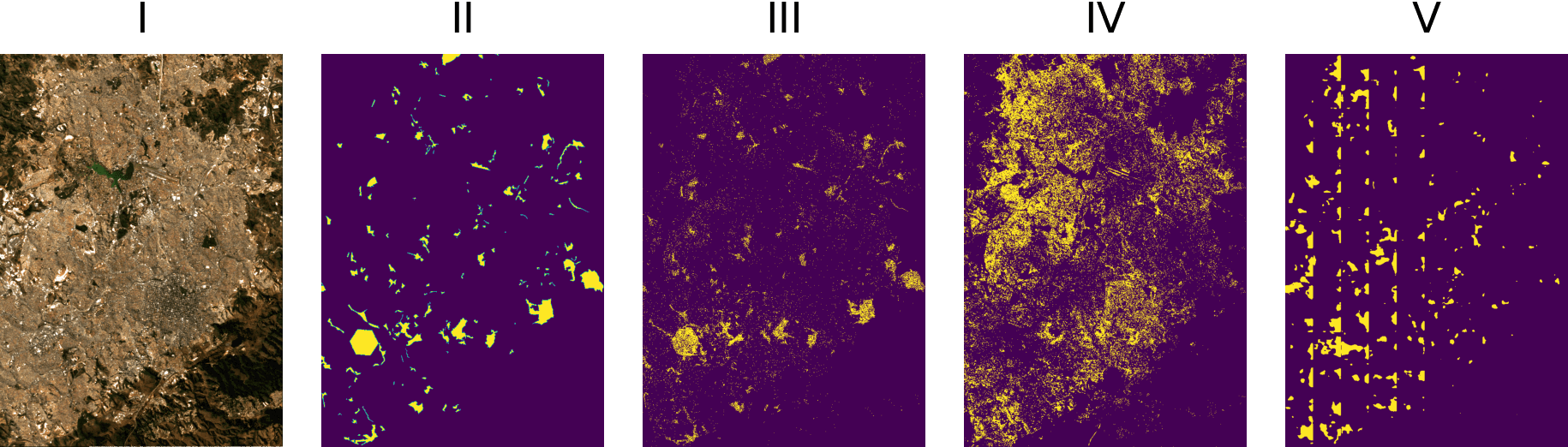}\caption{Results for Belo Horizonte, MG (3106200)}\end{figure}

\begin{figure}[h]\centering\includegraphics[width=1\linewidth]{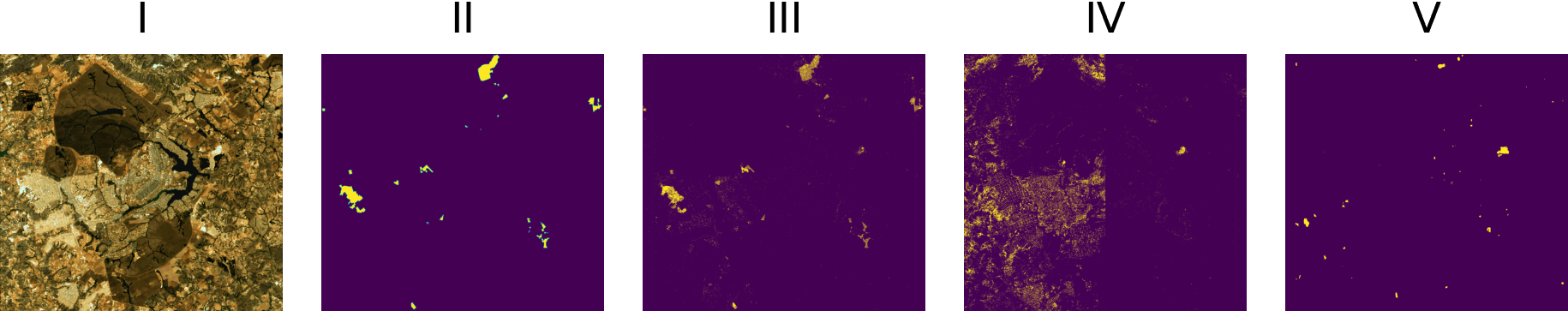}\caption{Results for Brasília, DF (5300108)}\end{figure}

\begin{figure}[h]\centering\includegraphics[width=1\linewidth]{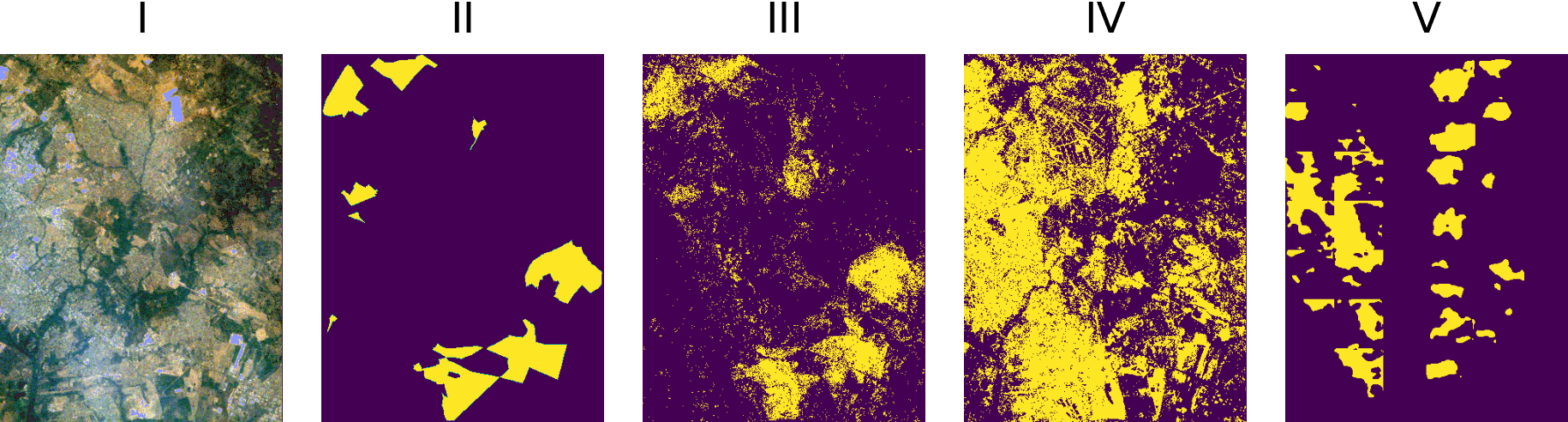}\caption{Results for Cuiabá, MT (5103403)}\end{figure}

\begin{figure}[h]\centering\includegraphics[width=1\linewidth]{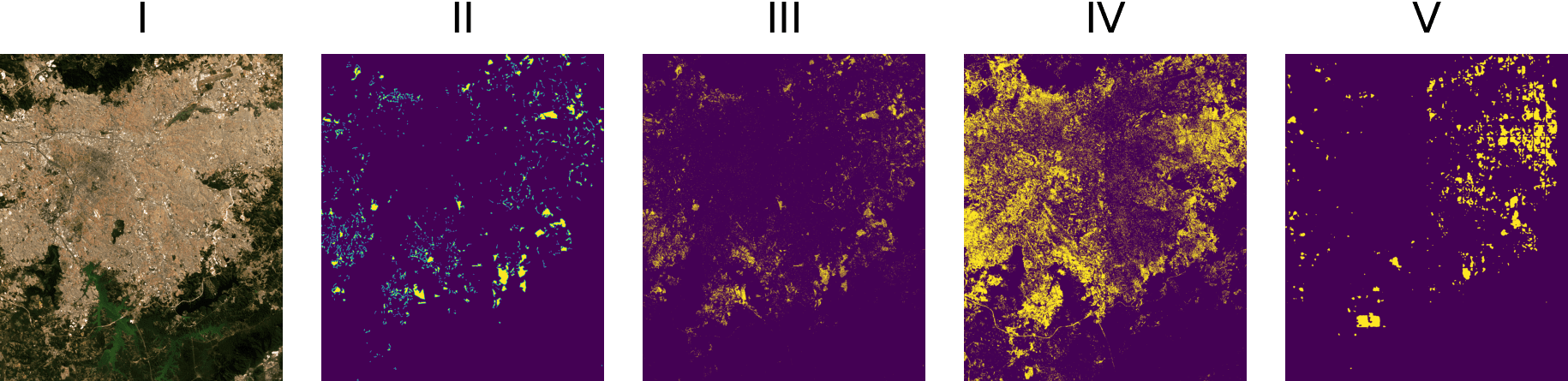}\caption{Results for São Paulo, SP (3550308)}\end{figure}

\clearpage

\subsection{32 locations}

\begin{figure}[h]\centering\includegraphics[width=1\linewidth]{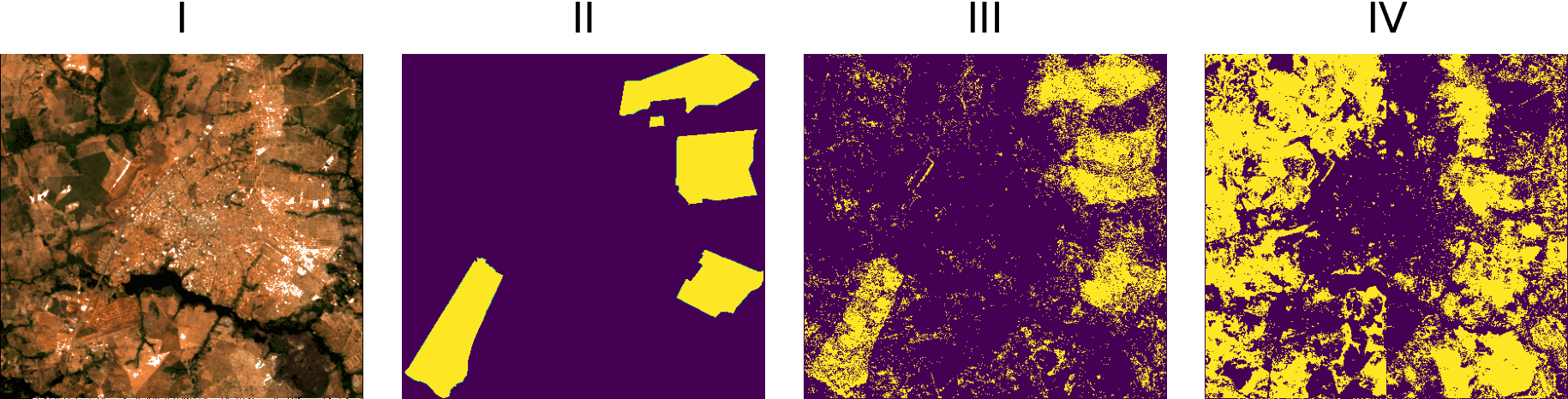}\caption{Results for Araguaína, TO (1702109)}\end{figure}

\begin{figure}[h]\centering\includegraphics[width=1\linewidth]{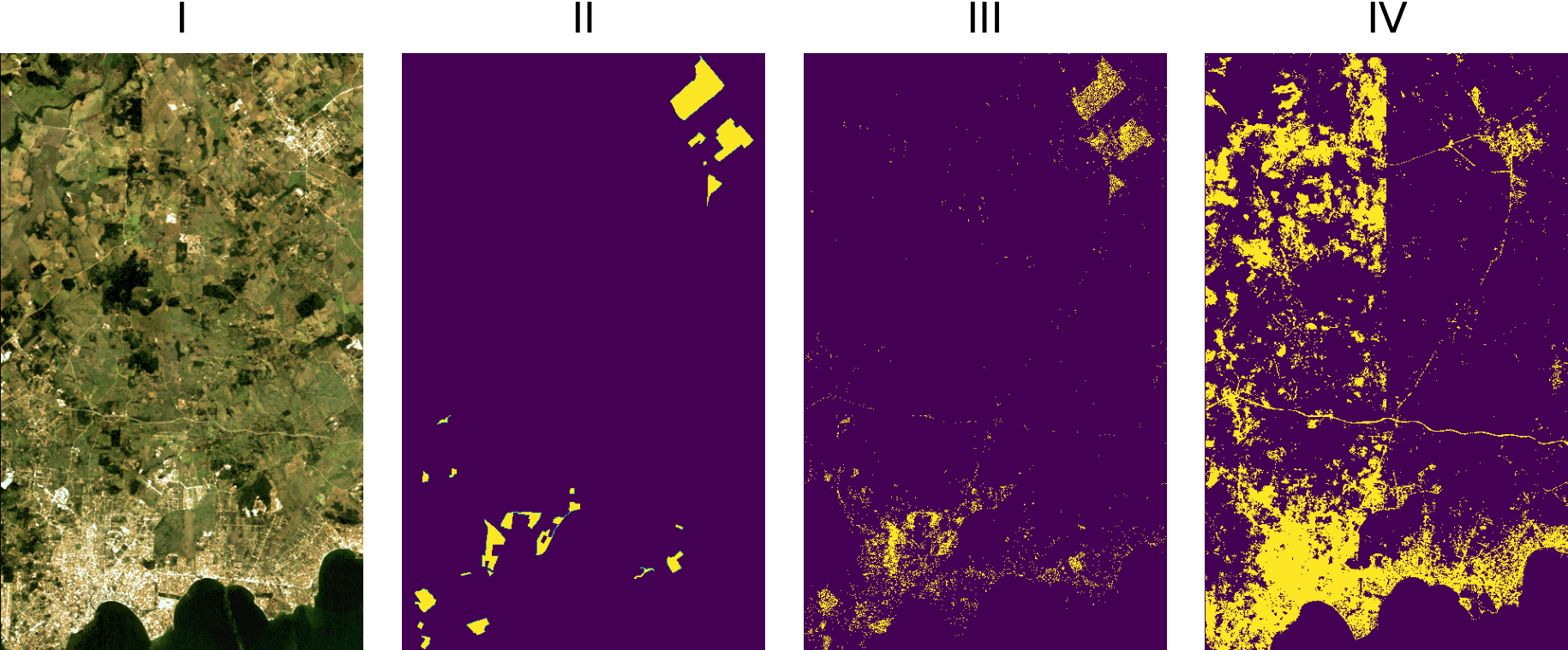}\caption{Results for Araruama, RJ (3300209)}\end{figure}

\begin{figure}[h]\centering\includegraphics[width=1\linewidth]{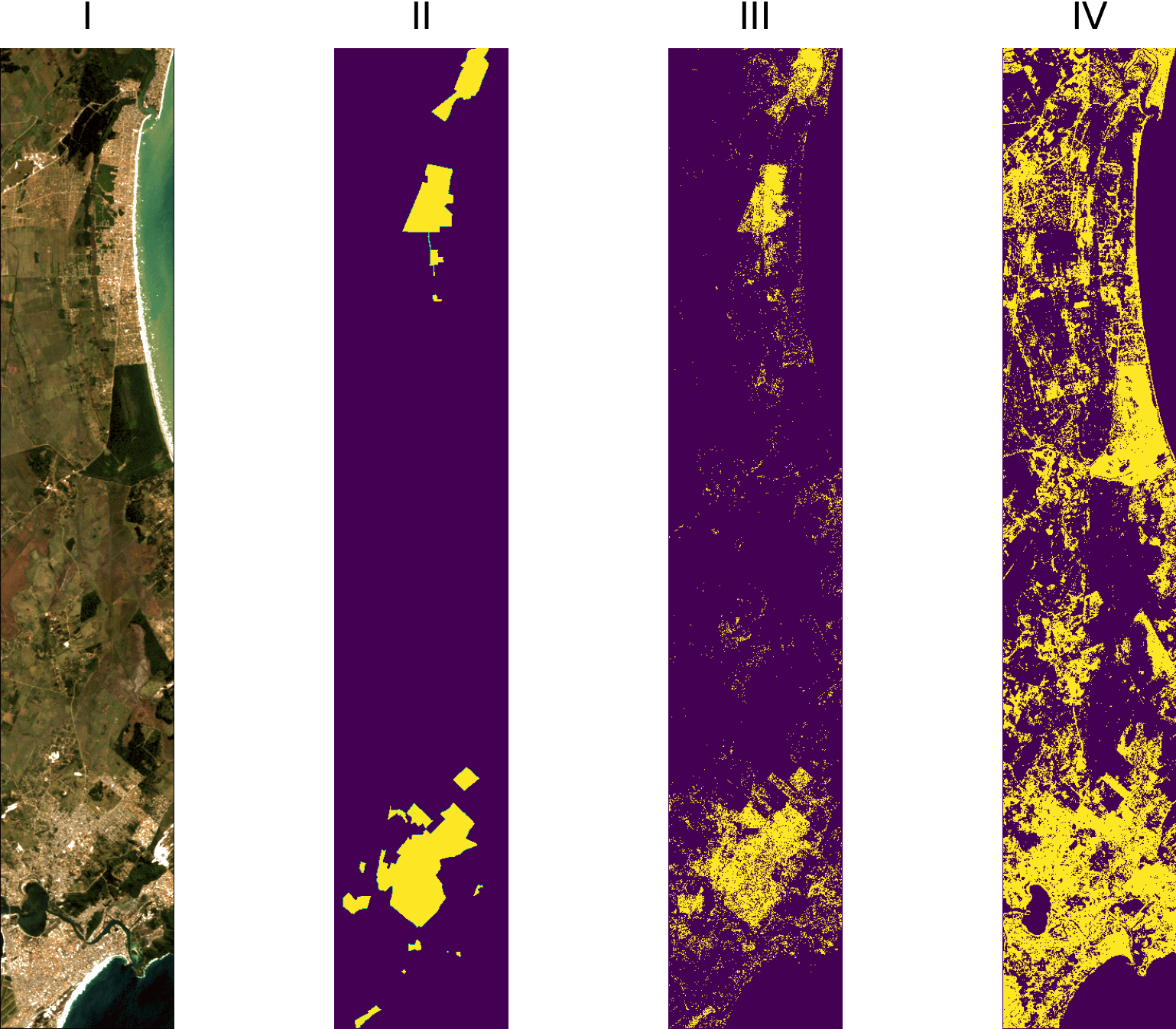}\caption{Results for Cabo Frio, RJ (3300704)}\end{figure}

\begin{figure}[h]\centering\includegraphics[width=1\linewidth]{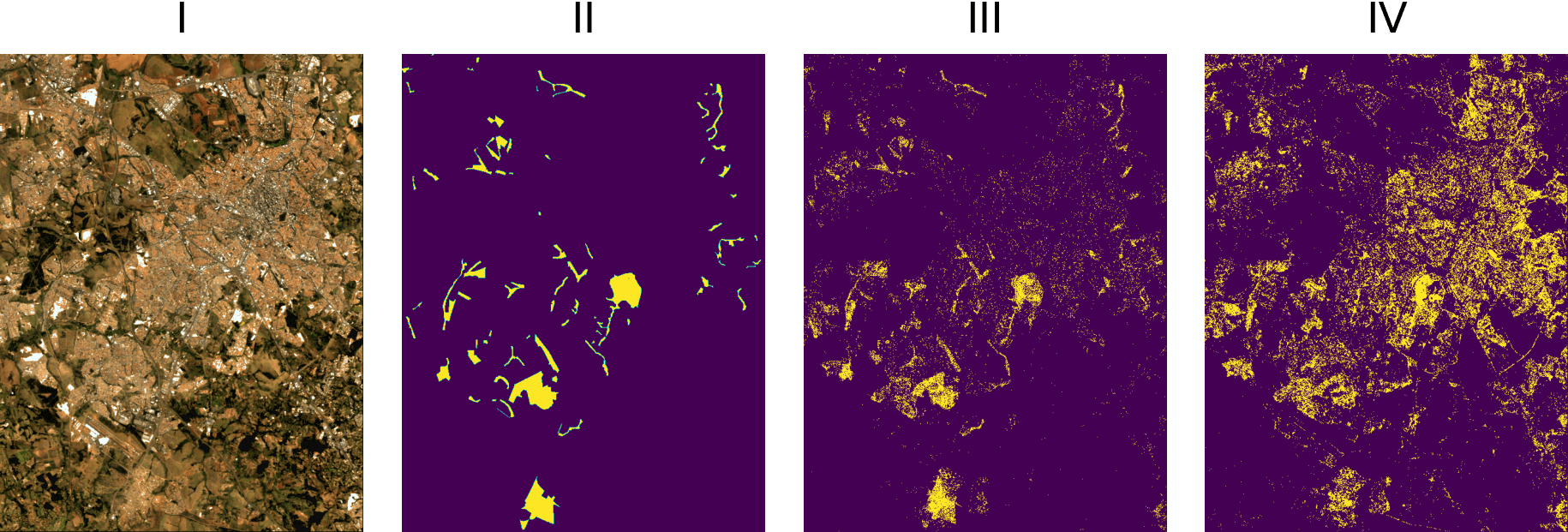}\caption{Results for Campinas, SP (3509502)}\end{figure}

\begin{figure}\centering\includegraphics[width=1\linewidth]{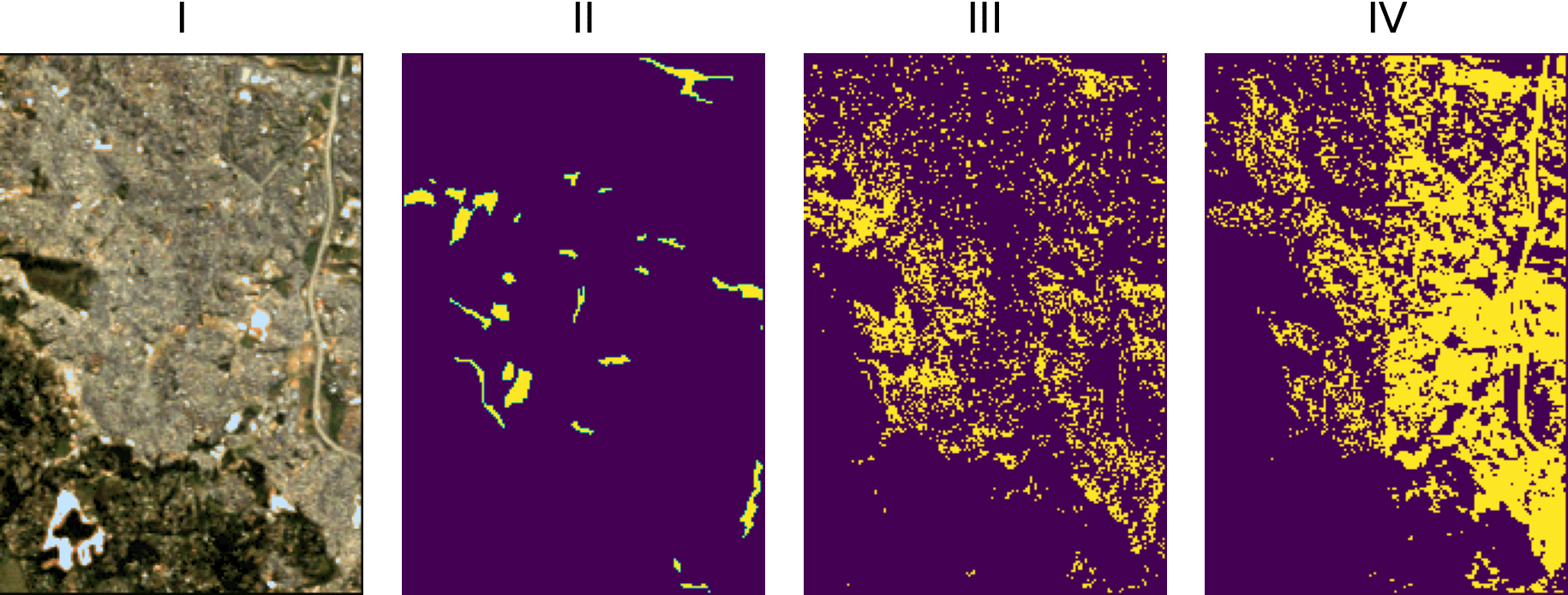}\caption{Results for Carapicuíba, SP (3510609)}\end{figure}

\begin{figure}\centering\includegraphics[width=1\linewidth]{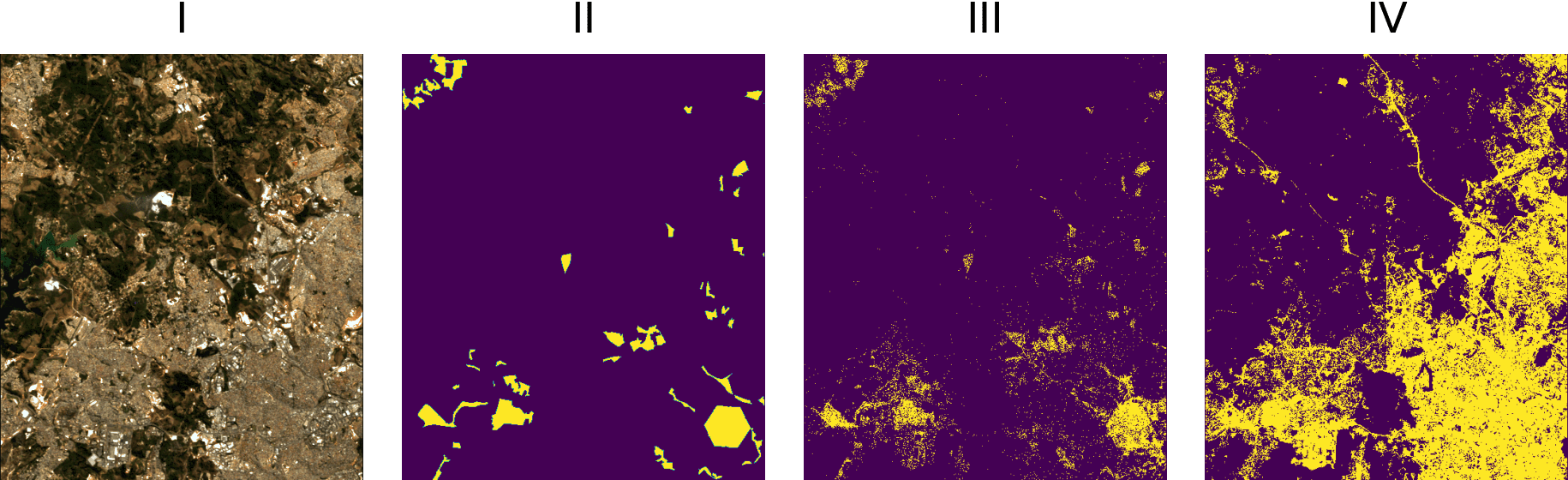}\caption{Results for Contagem, MG (3118601)}\end{figure}

\begin{figure}\centering\includegraphics[width=1\linewidth]{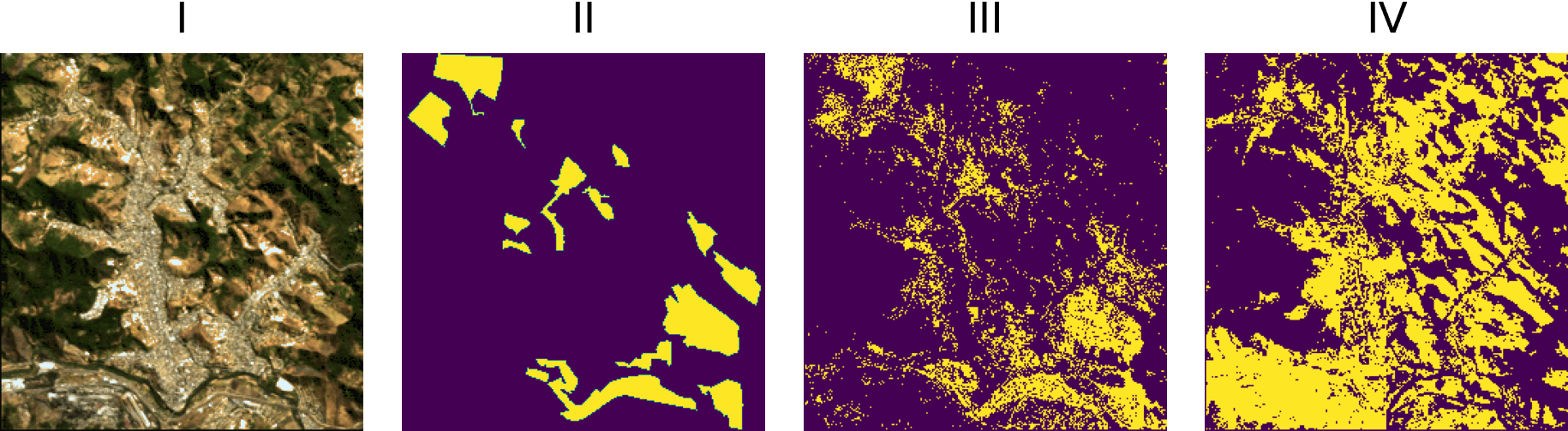}\caption{Results for Coronel Fabriciano, MG (3119401)}\end{figure}

\begin{figure}\centering\includegraphics[width=1\linewidth]{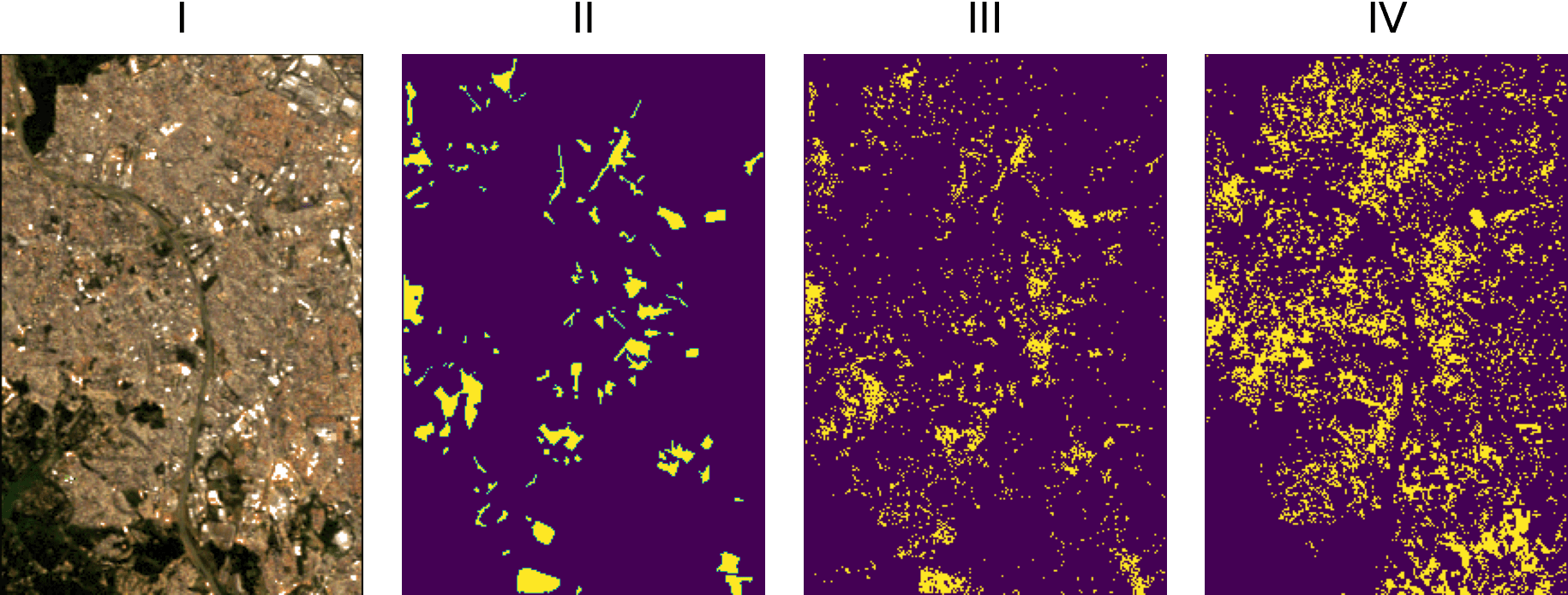}\caption{Results for Diadema, SP (3513801)}\end{figure}

\begin{figure}\centering\includegraphics[width=1\linewidth]{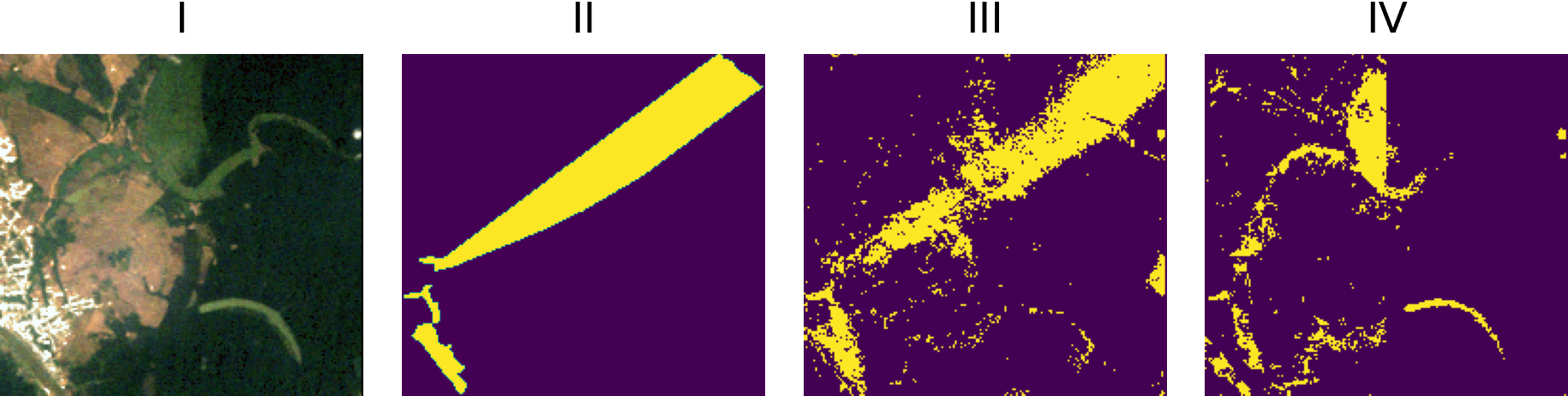}\caption{Results for Eirunepé, AM (1301407)}\end{figure}

\begin{figure}\centering\includegraphics[width=1\linewidth]{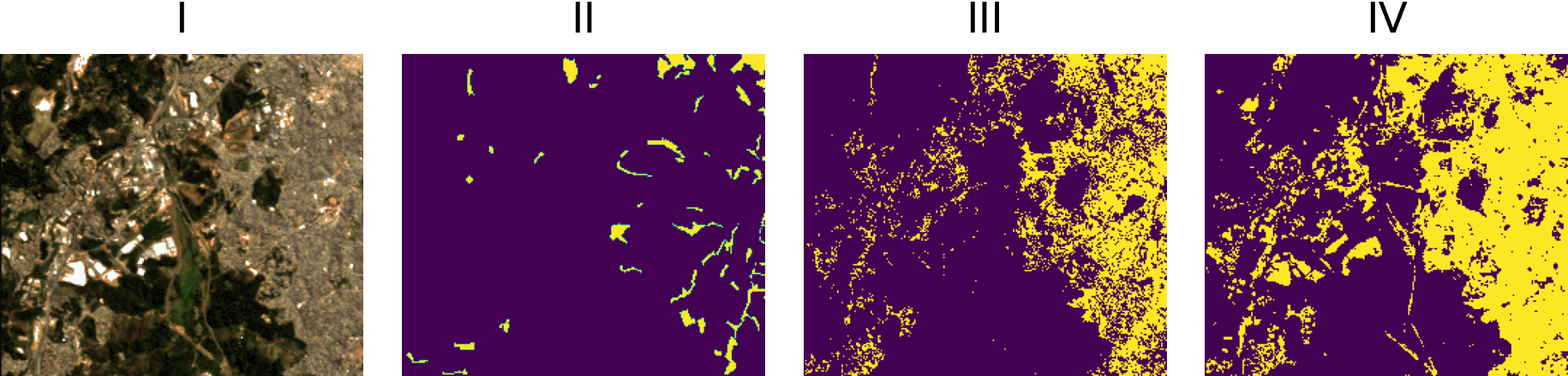}\caption{Results for Embu, SP (3515004)}\end{figure}

\begin{figure}\centering\includegraphics[width=1\linewidth]{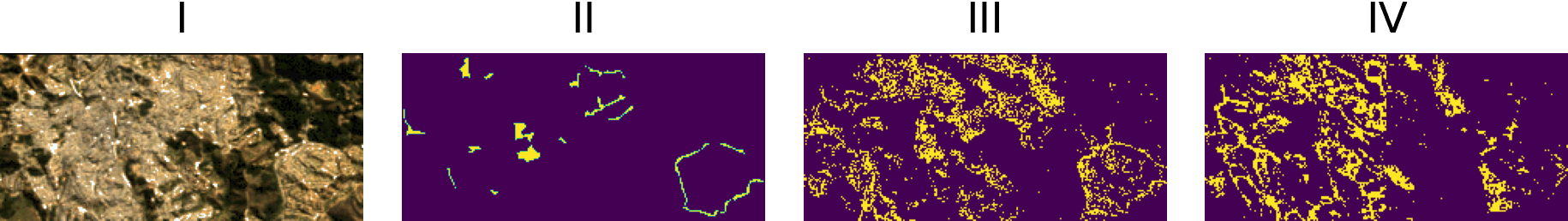}\caption{Results for Francisco Morato, SP (3516309)}\end{figure}

\begin{figure}\centering\includegraphics[width=1\linewidth]{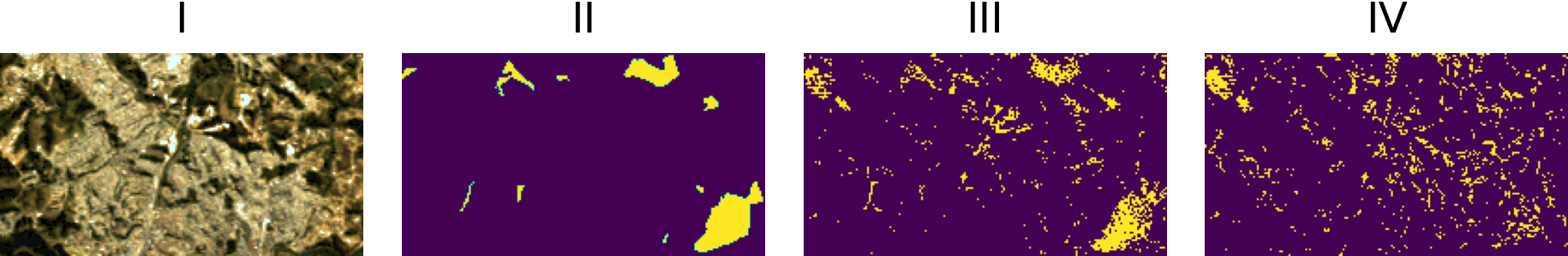}\caption{Results for Franco Da Rocha, SP (3516408)}\end{figure}

\begin{figure}\centering\includegraphics[width=1\linewidth]{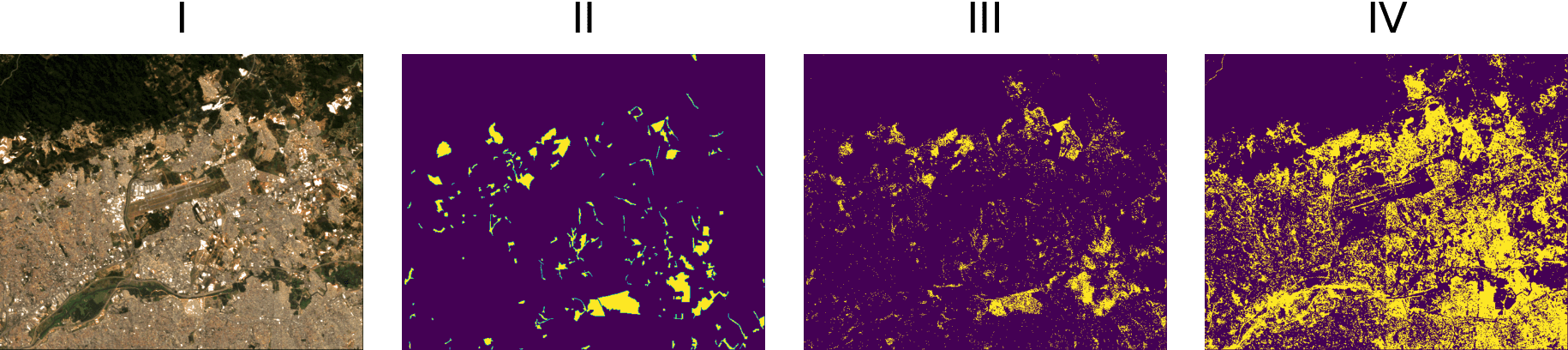}\caption{Results for Guarulhos, SP (3518800)}\end{figure}

\begin{figure}\centering\includegraphics[width=1\linewidth]{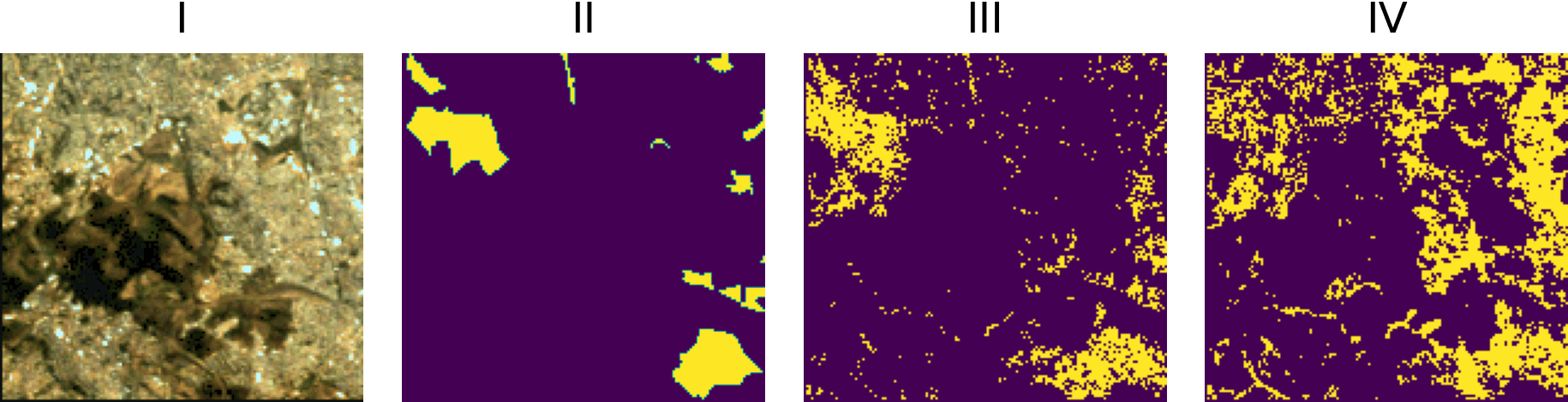}\caption{Results for Ibirité, MG (3129806)}\end{figure}

\begin{figure}\centering\includegraphics[width=1\linewidth]{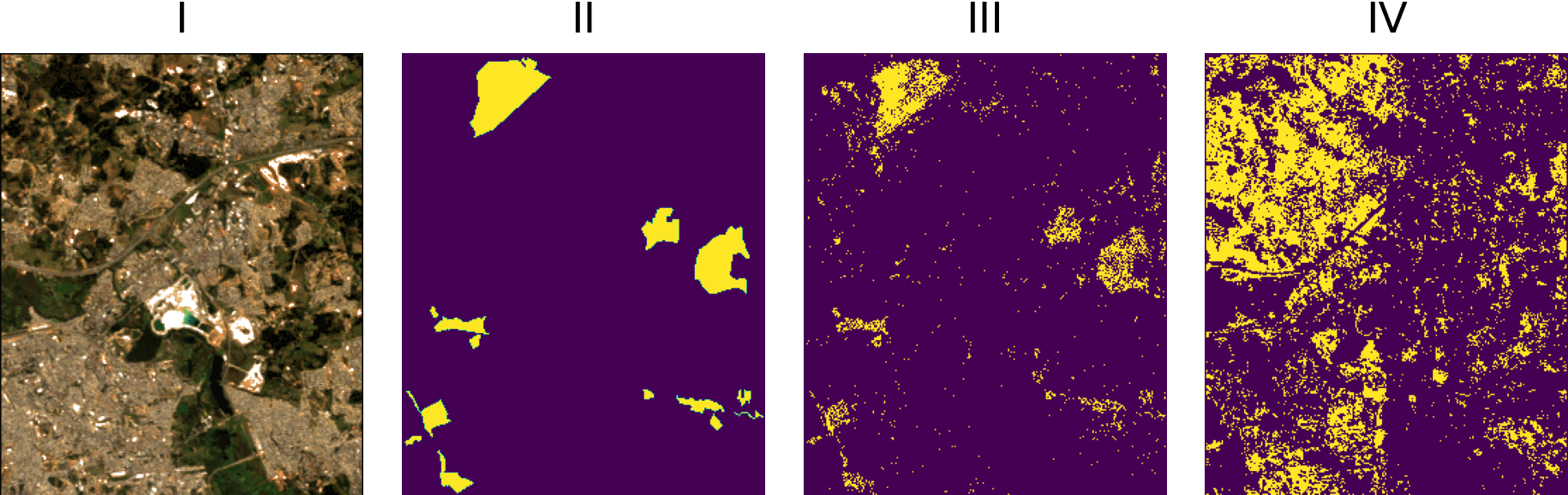}\caption{Results for Itaquaquecetuba, SP (3523107)}\end{figure}

\begin{figure}\centering\includegraphics[width=1\linewidth]{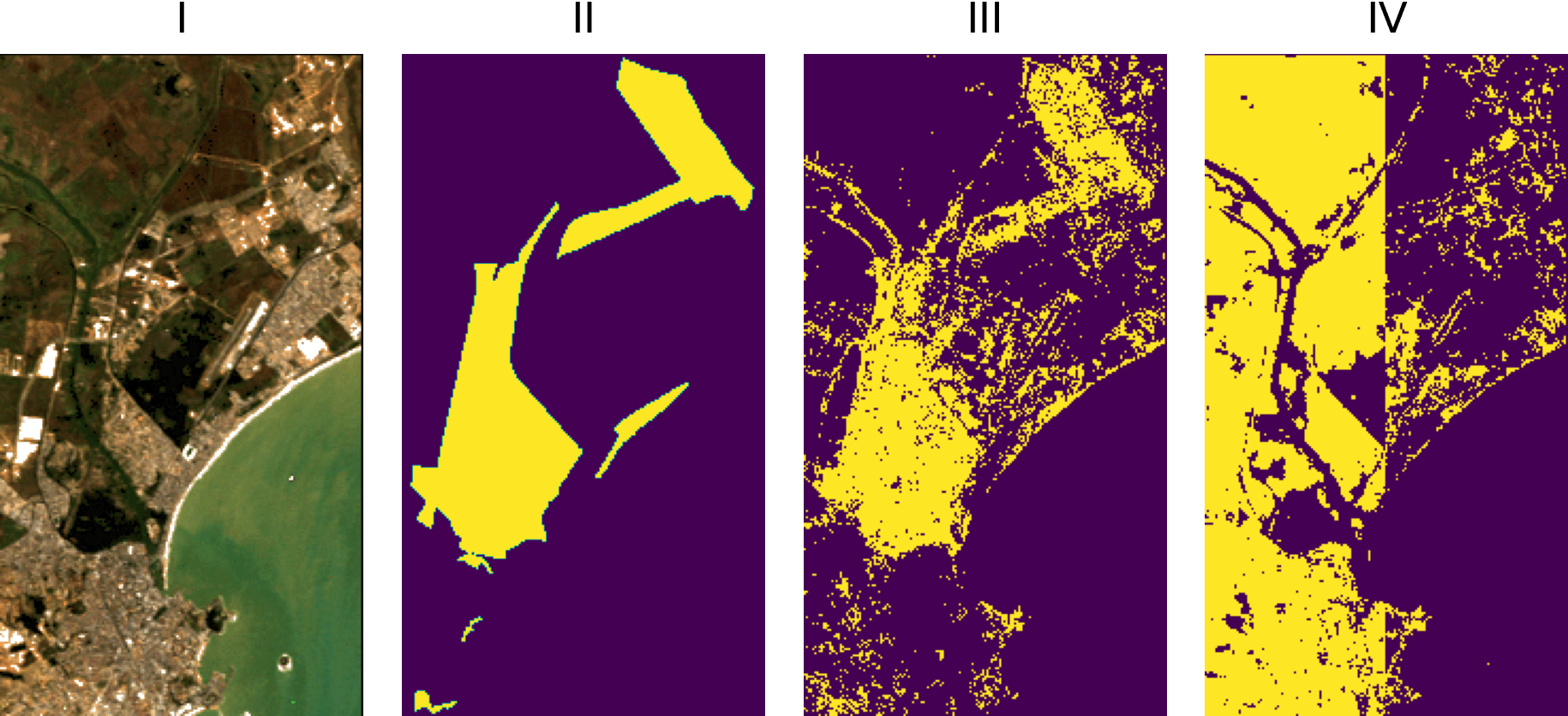}\caption{Results for Macaé, RJ (3302403)}\end{figure}

\begin{figure}\centering\includegraphics[width=1\linewidth]{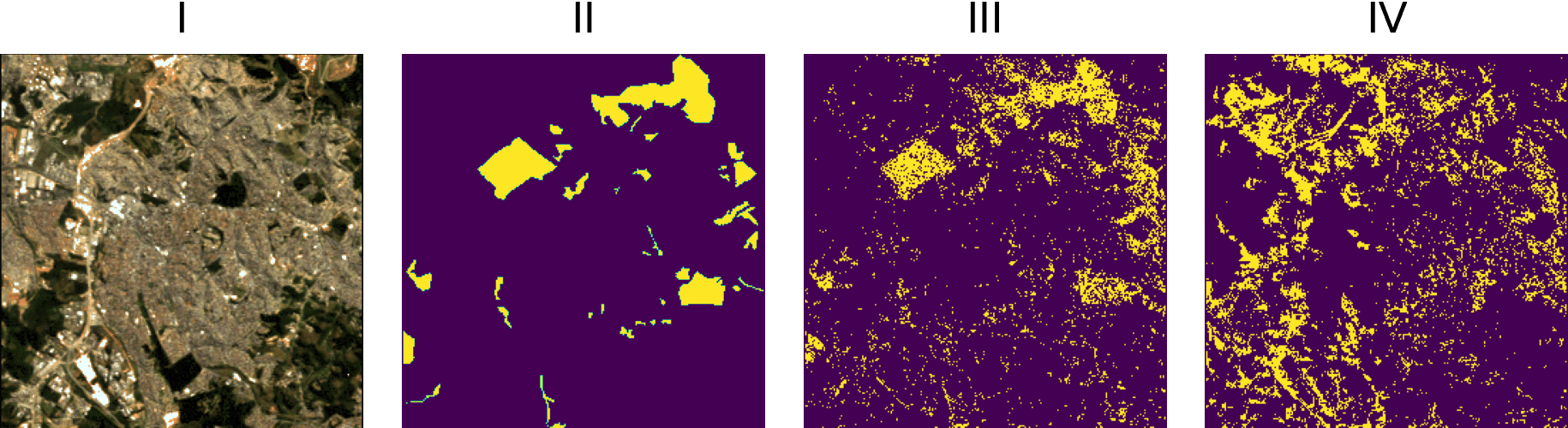}\caption{Results for Mauá, SP (3529401)}\end{figure}

\begin{figure}\centering\includegraphics[width=1\linewidth]{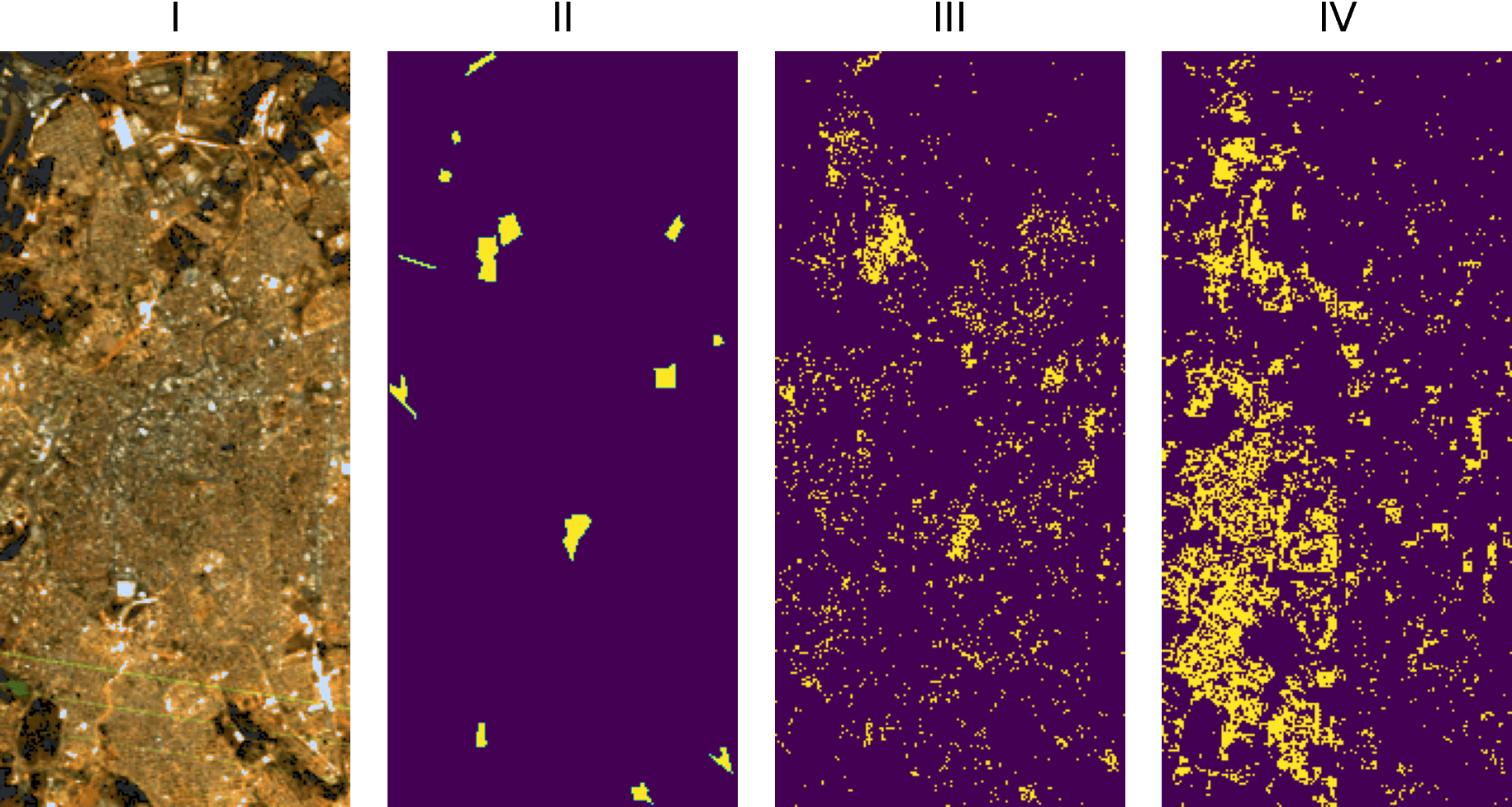}\caption{Results for Montes Claros, MG (3143302)}\end{figure}

\begin{figure}\centering\includegraphics[width=1\linewidth]{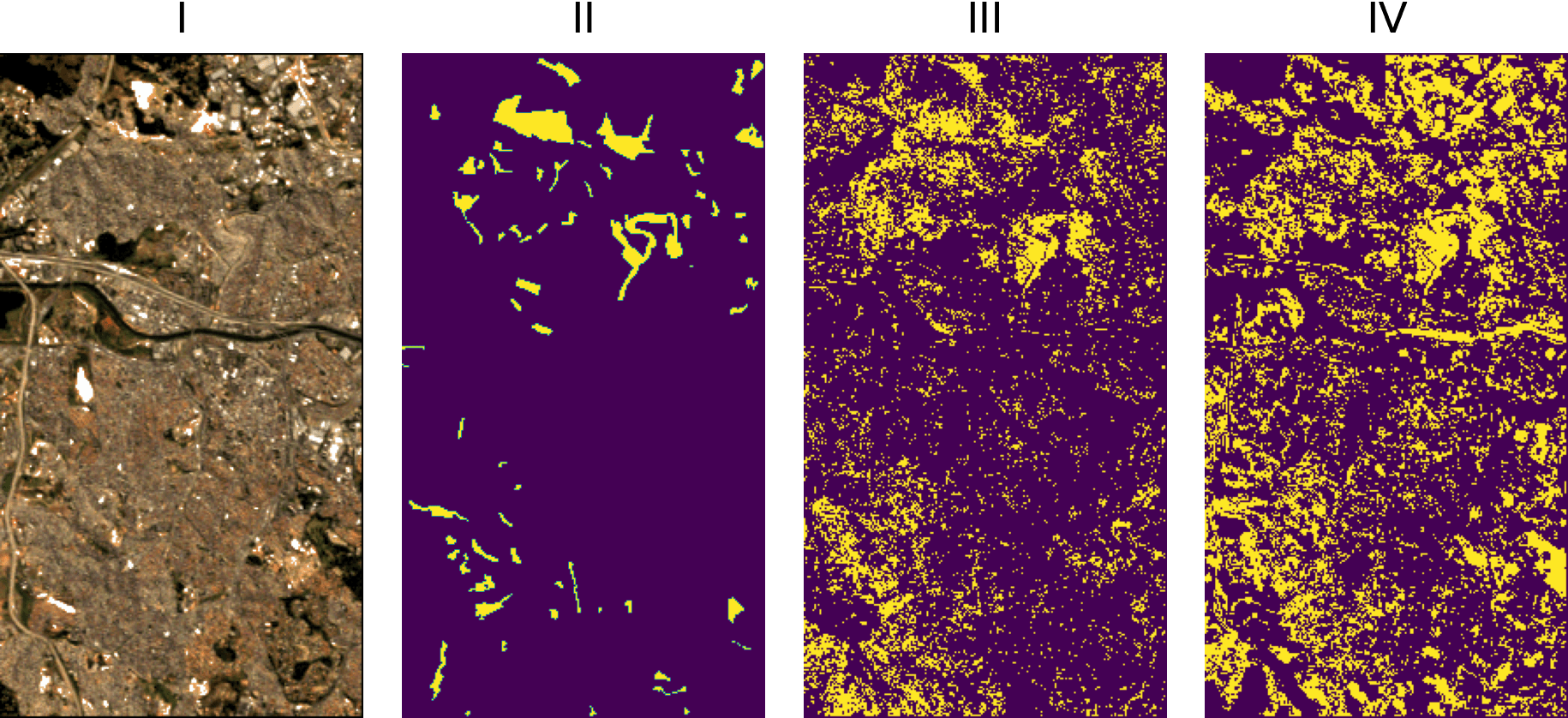}\caption{Results for Osasco, SP (3534401)}\end{figure}

\begin{figure}\centering\includegraphics[width=1\linewidth]{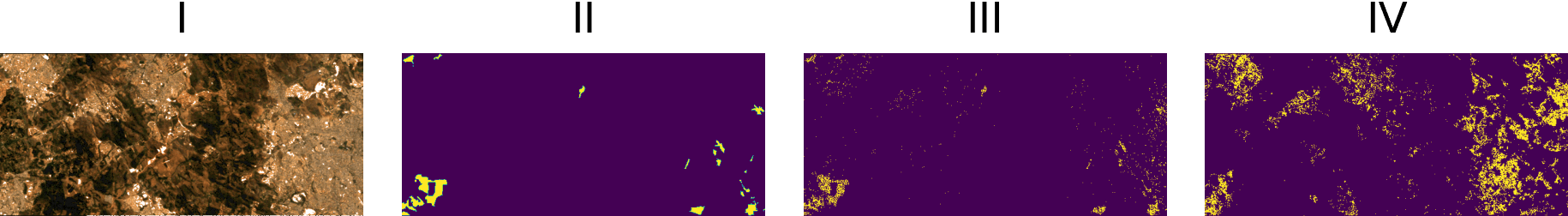}\caption{Results for Ribeirão Das Neves, MG (3154606)}\end{figure}

\begin{figure}\centering\includegraphics[width=1\linewidth]{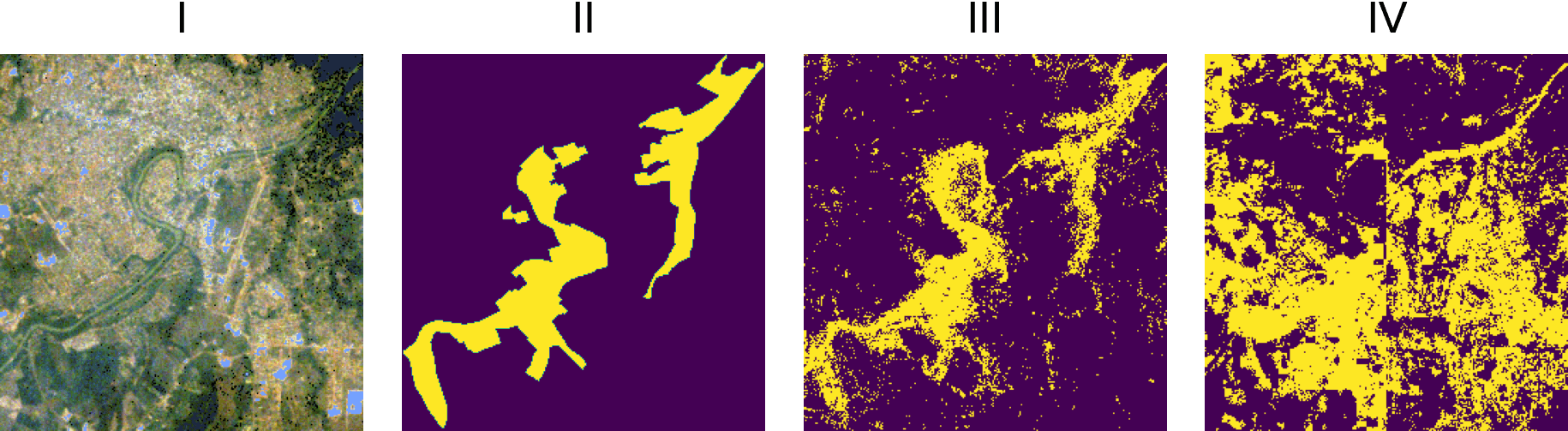}\caption{Results for Rio Branco, AC (1200401)}\end{figure}

\begin{figure}\centering\includegraphics[width=1\linewidth]{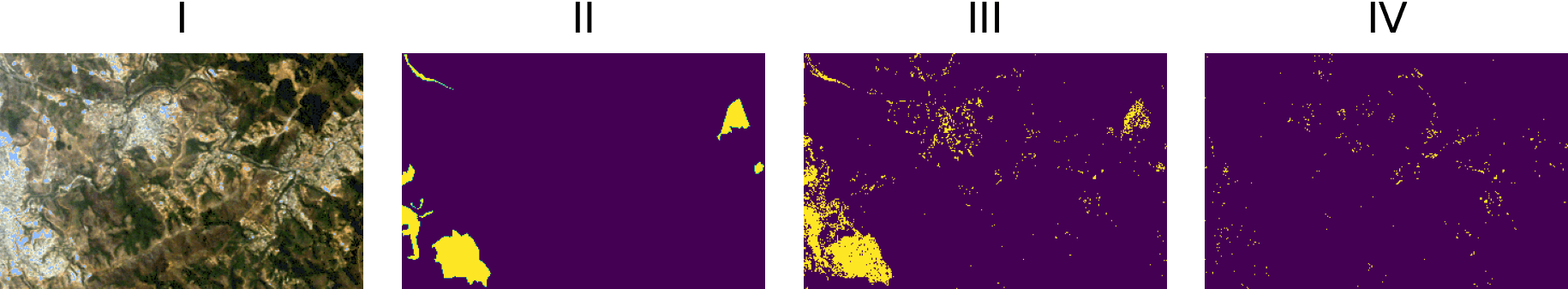}\caption{Results for Sabará, MG (3156700)}\end{figure}

\begin{figure}\centering\includegraphics[width=1\linewidth]{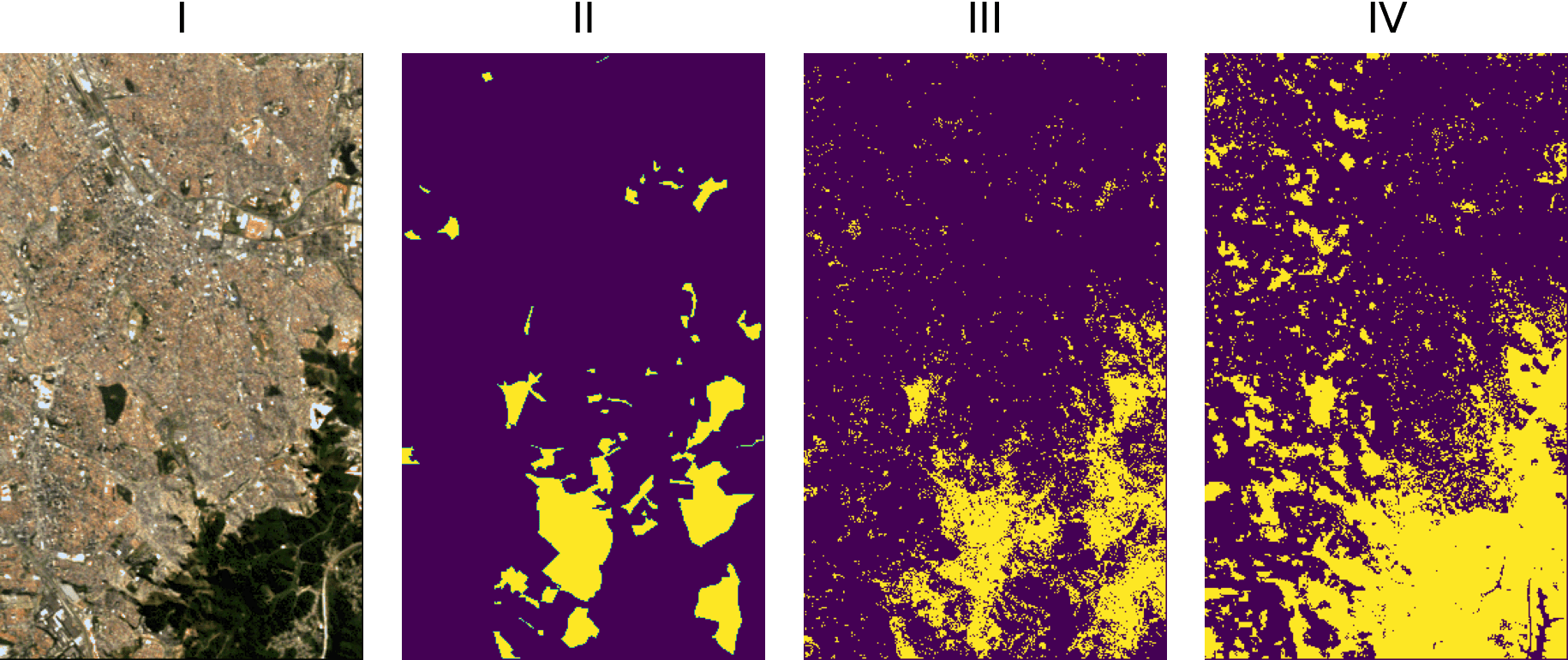}\caption{Results for Santo André, SP (3547809)}\end{figure}

\begin{figure}\centering\includegraphics[width=1\linewidth]{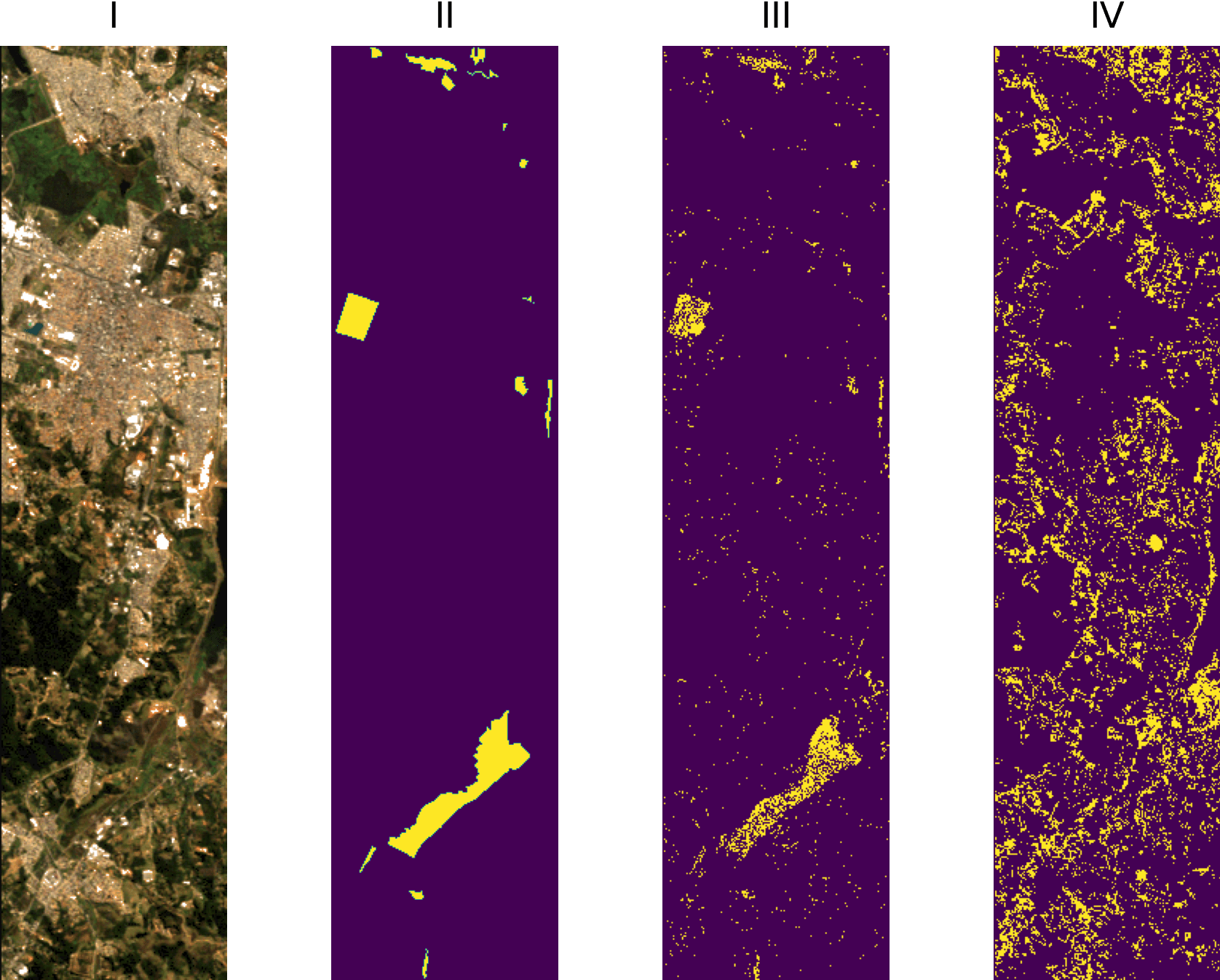}\caption{Results for Suzano, SP (3552502)}\end{figure}

\begin{figure}\centering\includegraphics[width=1\linewidth]{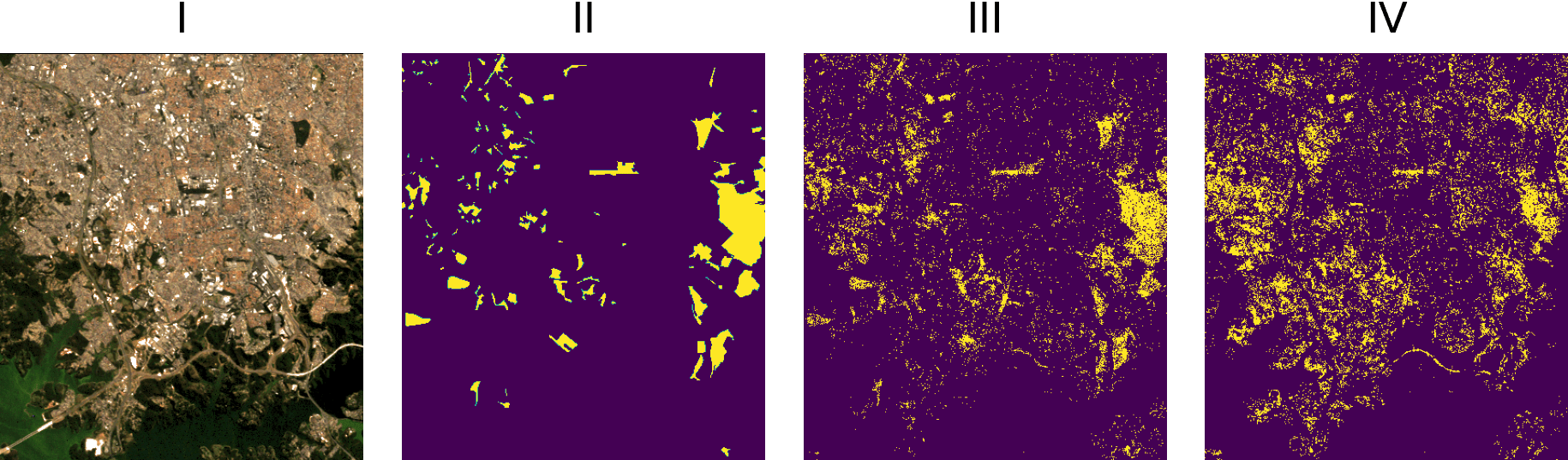}\caption{Results for São Bernardo Do Campo, SP (3548708)}\end{figure}

\begin{figure}\centering\includegraphics[width=1\linewidth]{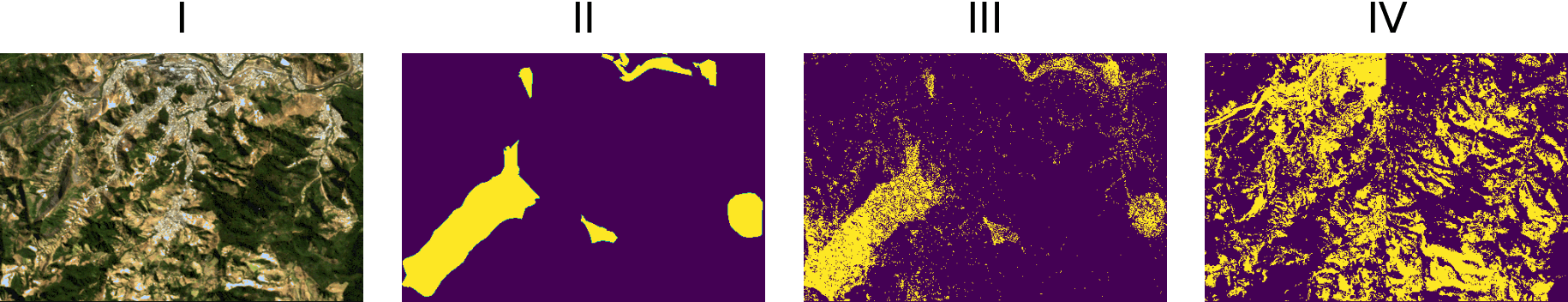}\caption{Results for Timóteo, MG (3168705)}\end{figure}

\begin{figure}\centering\includegraphics[width=1\linewidth]{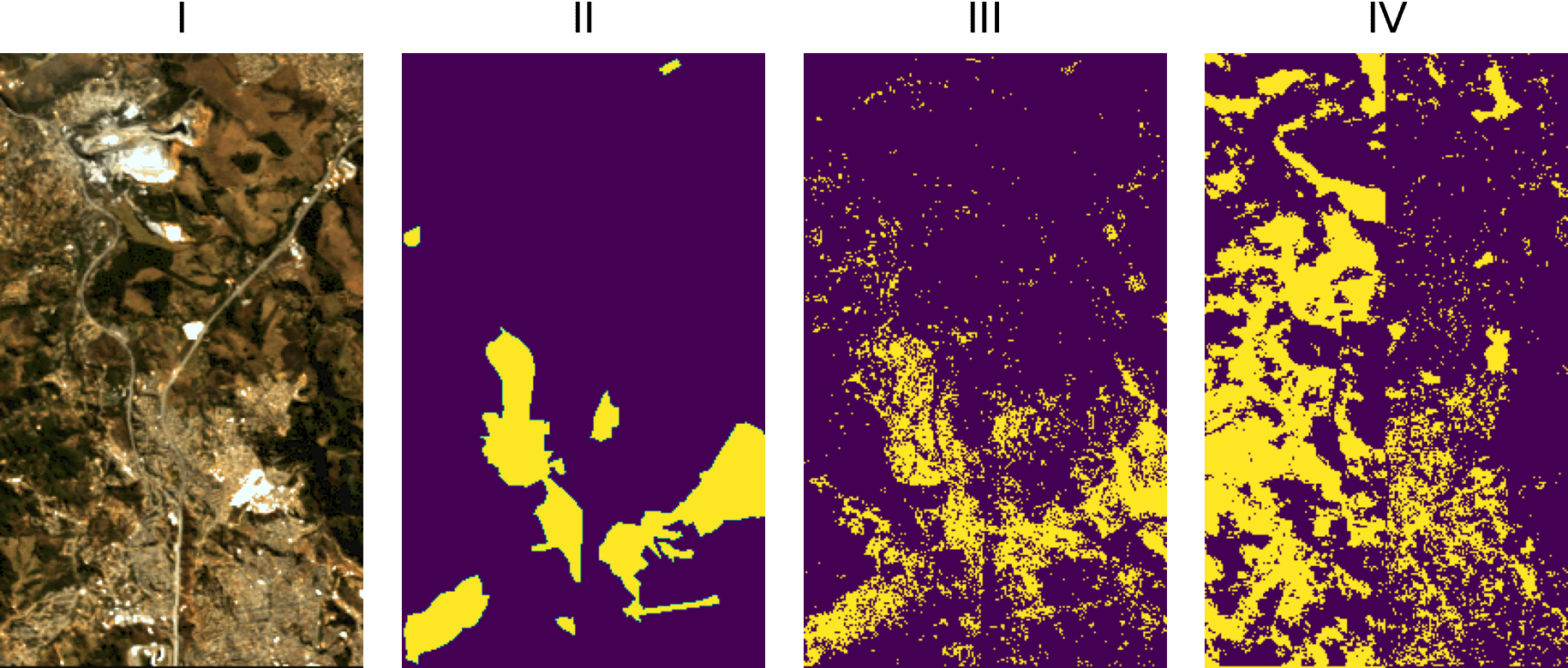}\caption{Results for Vespasiano, MG (3171204)}\end{figure}

\begin{figure}\centering\includegraphics[width=1\linewidth]{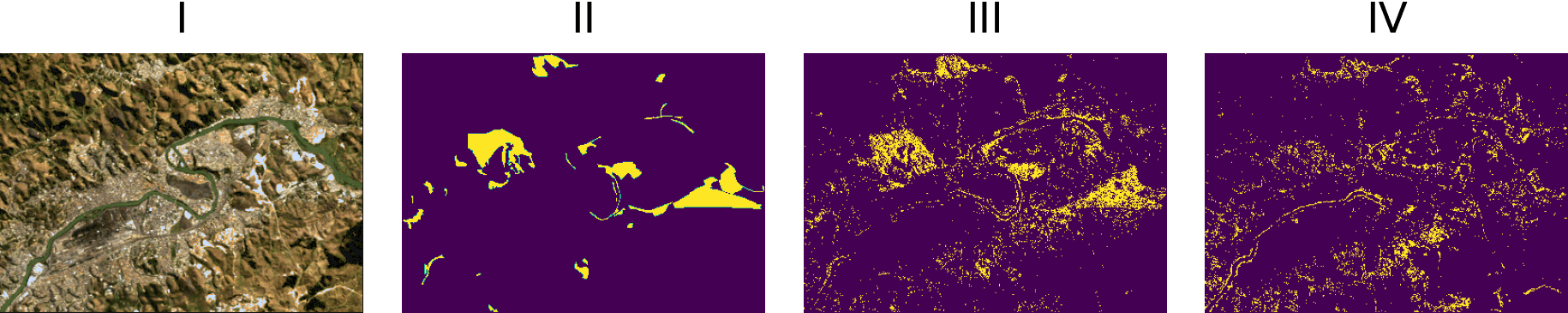}\caption{Results for Volta Redonda, RJ (3306305)}\end{figure}

\clearpage
\newpage

\subsection{84 locations}

\begin{figure}[h]\centering\includegraphics[width=1\linewidth]{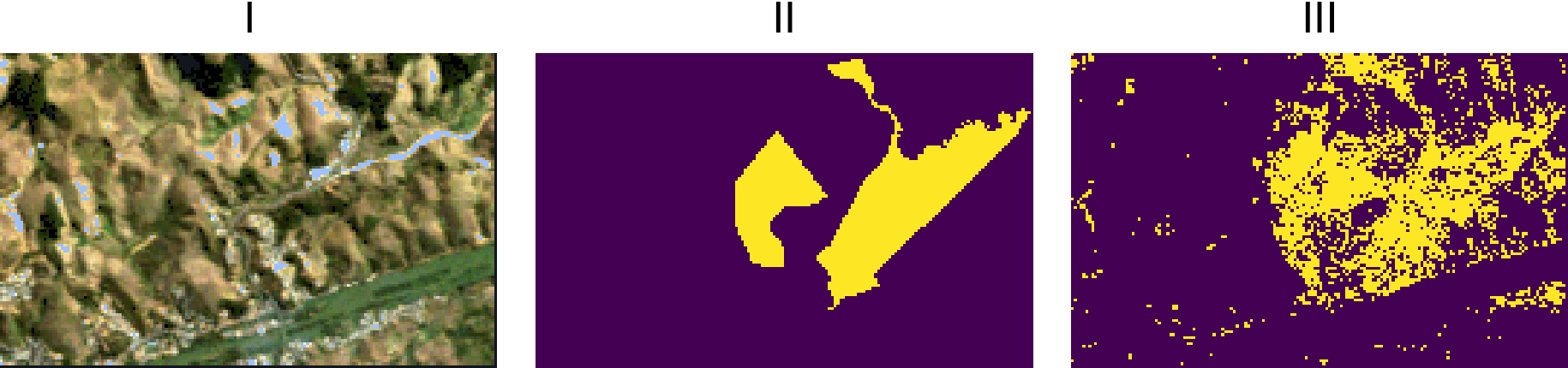}\caption{Results for Além Paraíba, MG (3101508)}\end{figure}

\begin{figure}[h]\centering\includegraphics[width=1\linewidth]{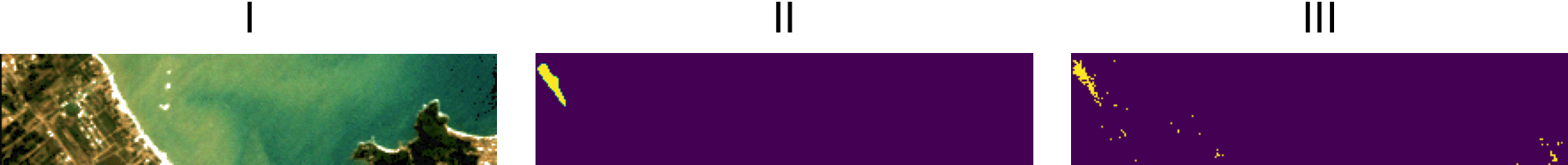}\caption{Results for Armação Dos Búzios, RJ (3300233)}\end{figure}

\begin{figure}\centering\includegraphics[width=1\linewidth]{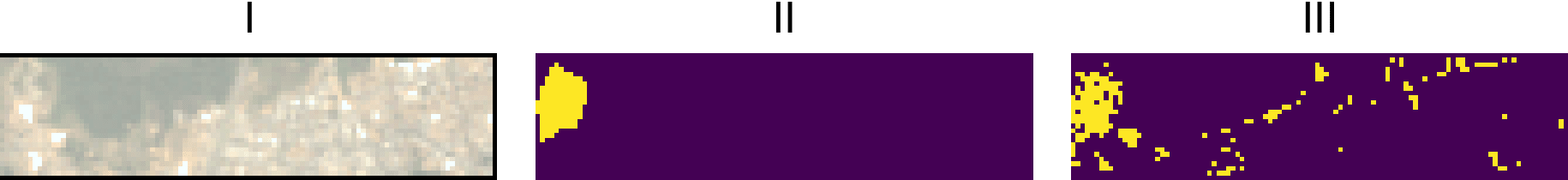}\caption{Results for Atibaia, SP (3504107)}\end{figure}

\begin{figure}[htbp]\centering\includegraphics[width=1\linewidth]{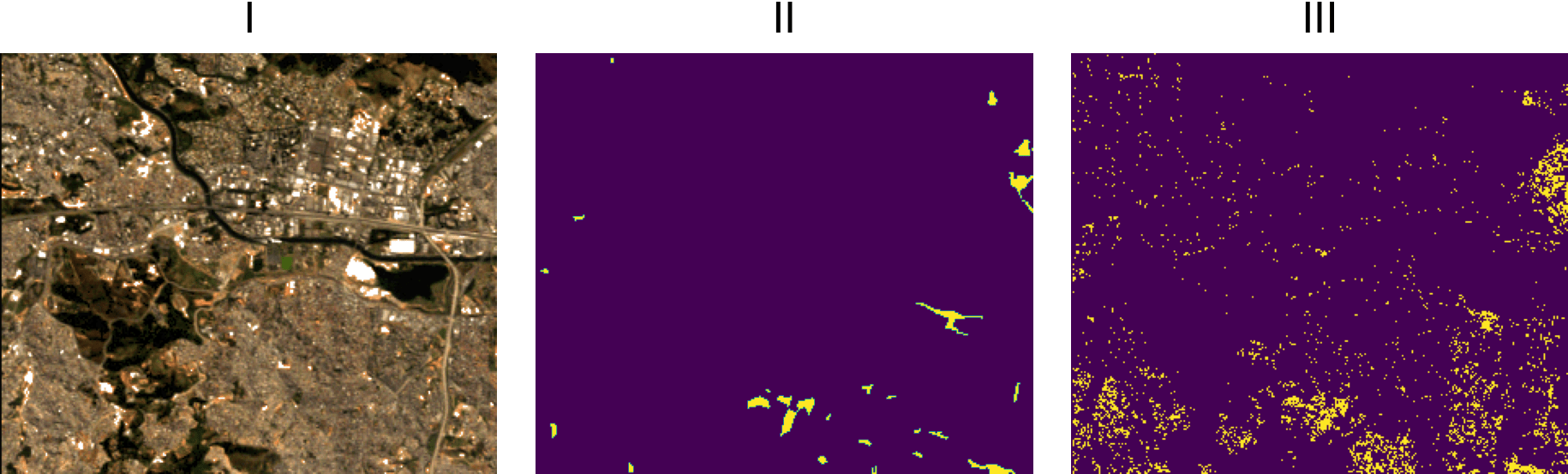}\caption{Results for Barueri, SP (3505708)}\end{figure}

\begin{figure}[htbp]\centering\includegraphics[width=1\linewidth]{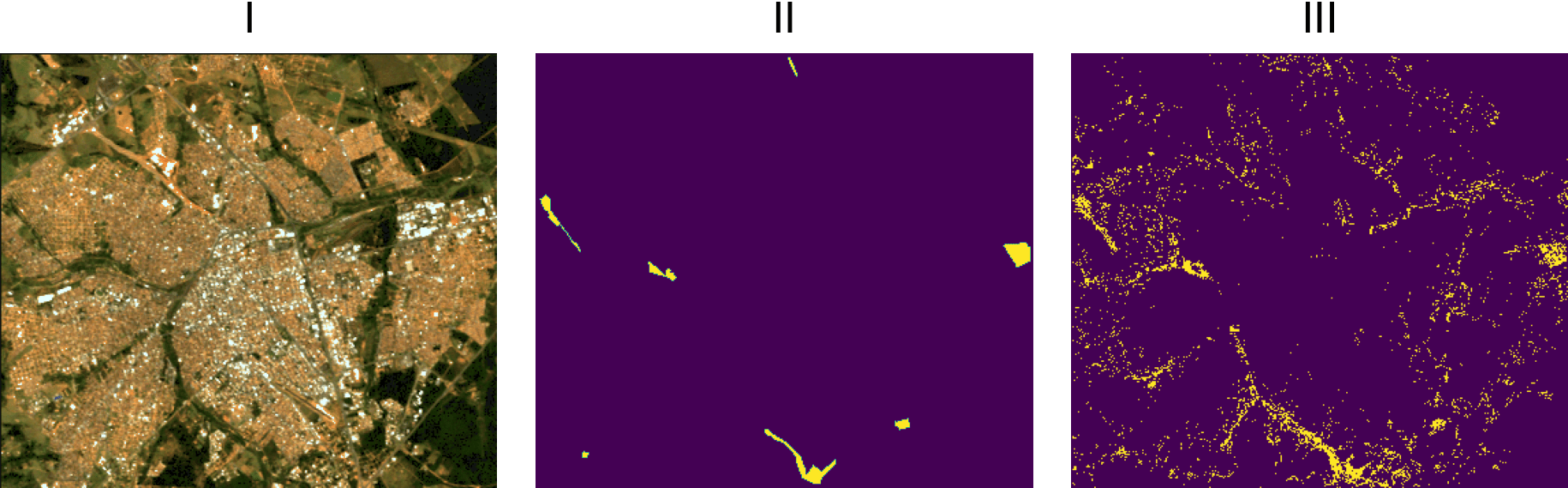}\caption{Results for Bauru, SP (3506003)}\end{figure}

\begin{figure}\centering\includegraphics[width=1\linewidth]{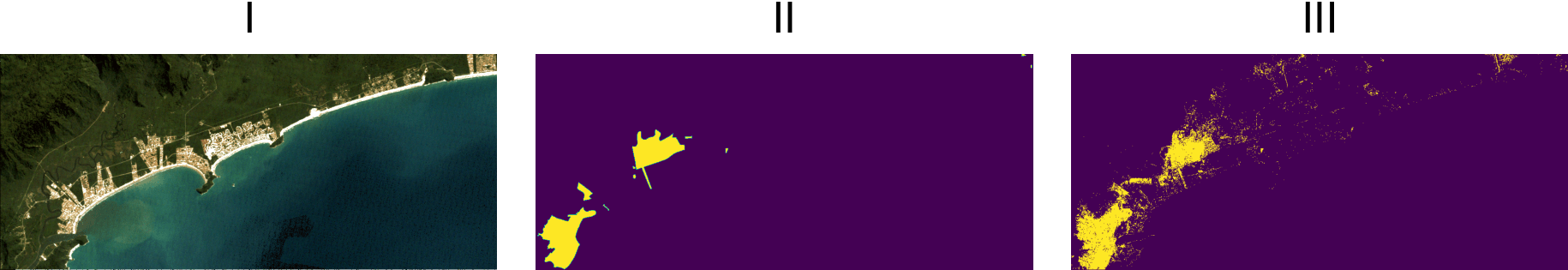}\caption{Results for Bertioga, SP (3506359)}\end{figure}

\begin{figure}\centering\includegraphics[width=1\linewidth]{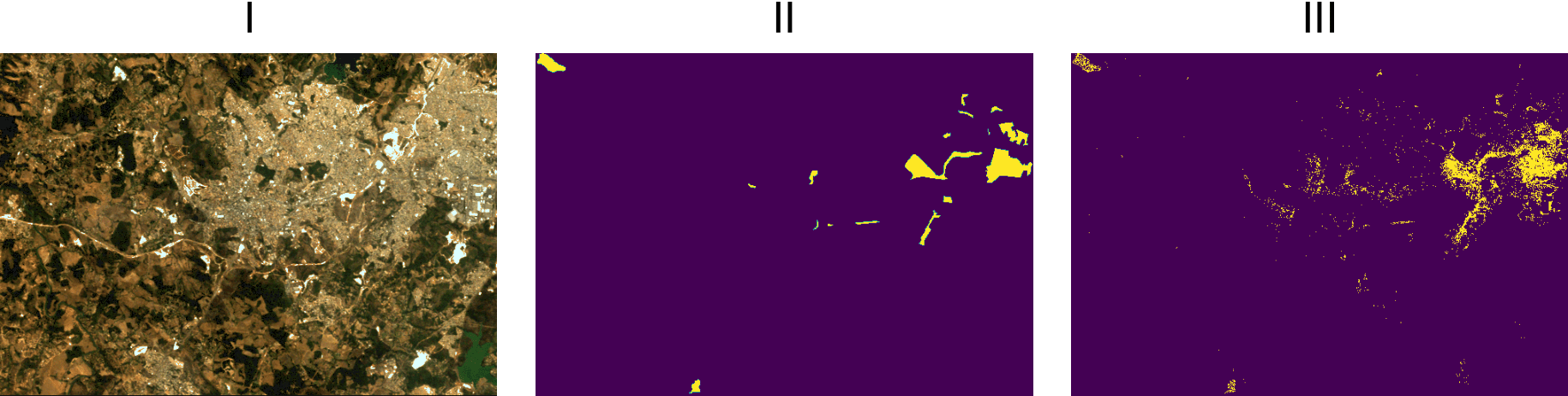}\caption{Results for Betim, MG (3106705)}\end{figure}

\begin{figure}\centering\includegraphics[width=1\linewidth]{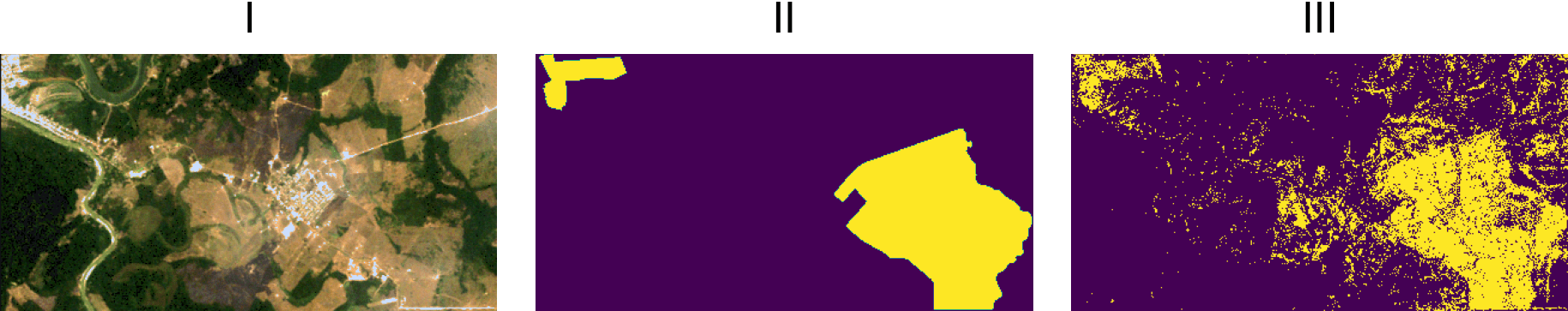}\caption{Results for Boca Do Acre, AM (1300706)}\end{figure}

\begin{figure}\centering\includegraphics[width=1\linewidth]{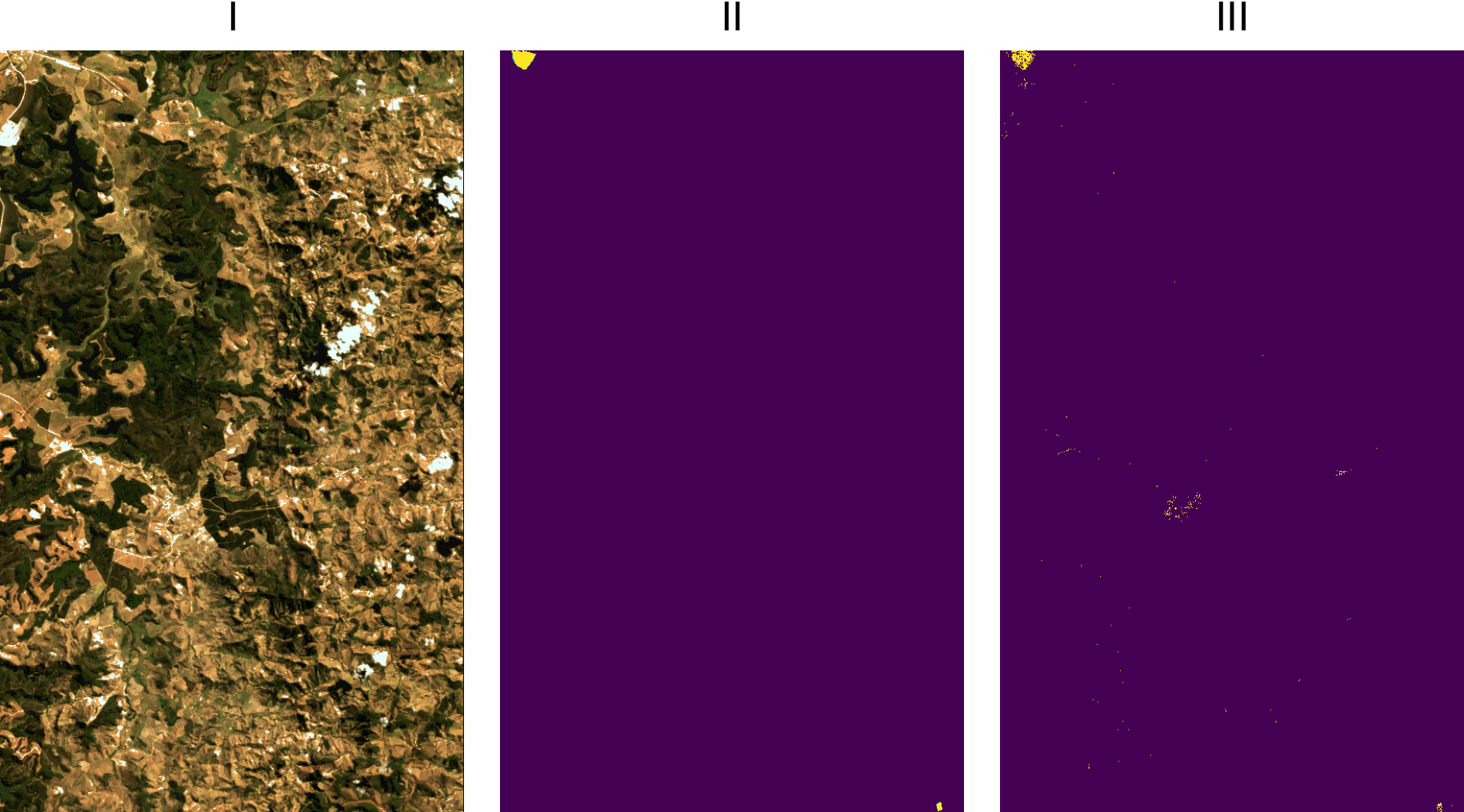}\caption{Results for Bom Jesus Do Galho, MG (3107802)}\end{figure}

\begin{figure}\centering\includegraphics[width=1\linewidth]{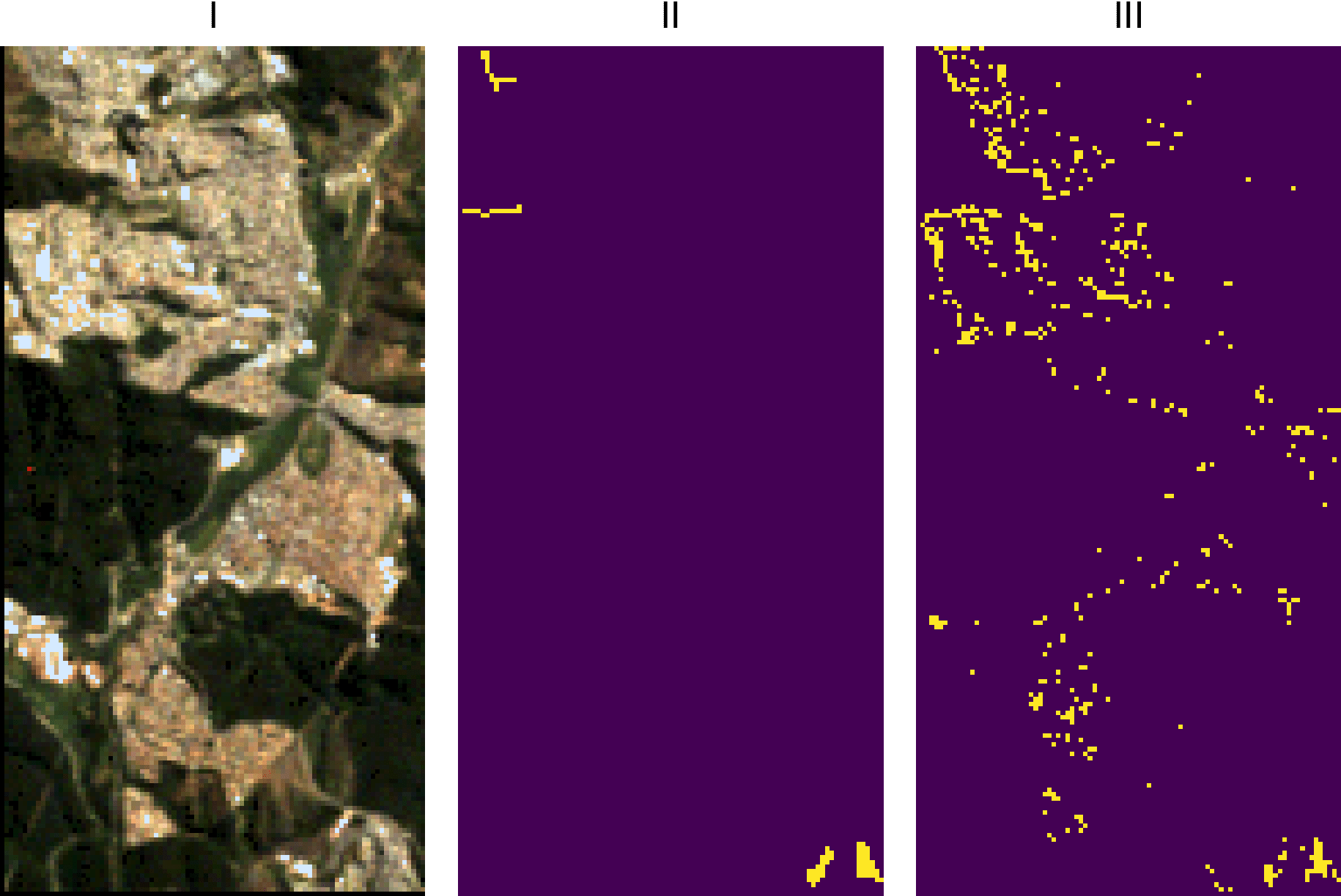}\caption{Results for Caieiras, SP (3509007)}\end{figure}

\begin{figure}\centering\includegraphics[width=1\linewidth]{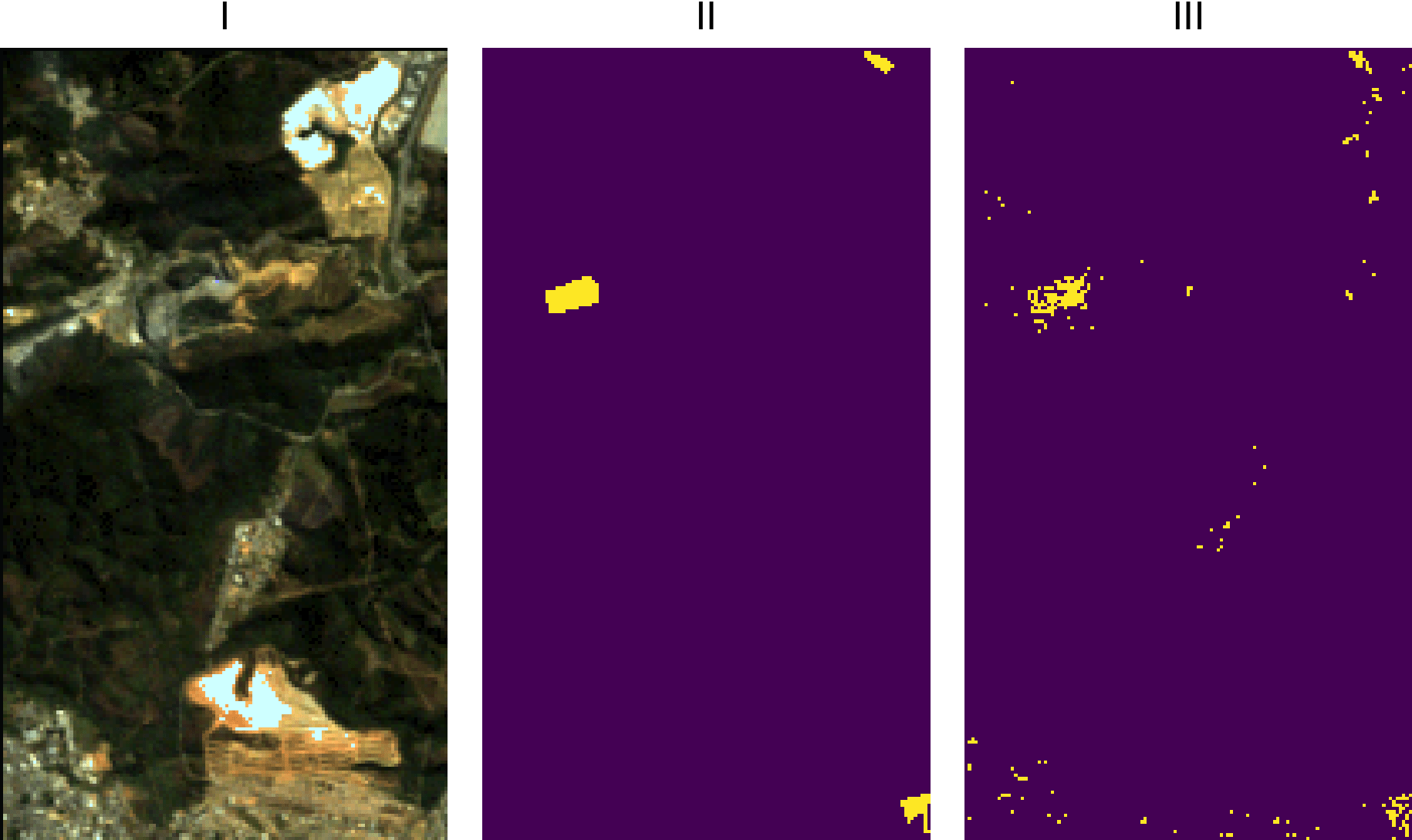}\caption{Results for Cajamar, SP (3509205)}\end{figure}

\begin{figure}\centering\includegraphics[width=1\linewidth]{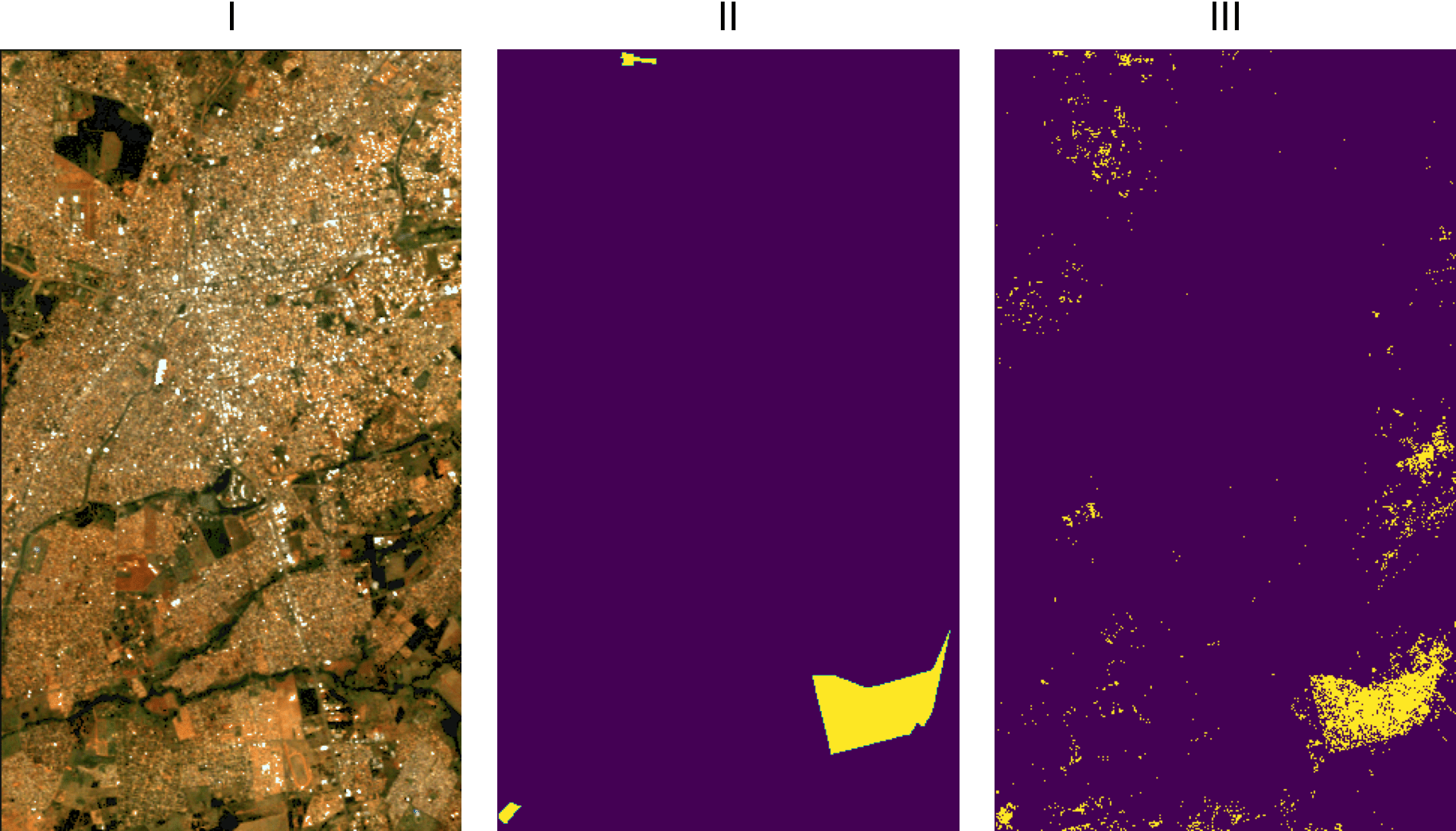}\caption{Results for Campo Grande, MS (5002704)}\end{figure}

\begin{figure}\centering\includegraphics[width=1\linewidth]{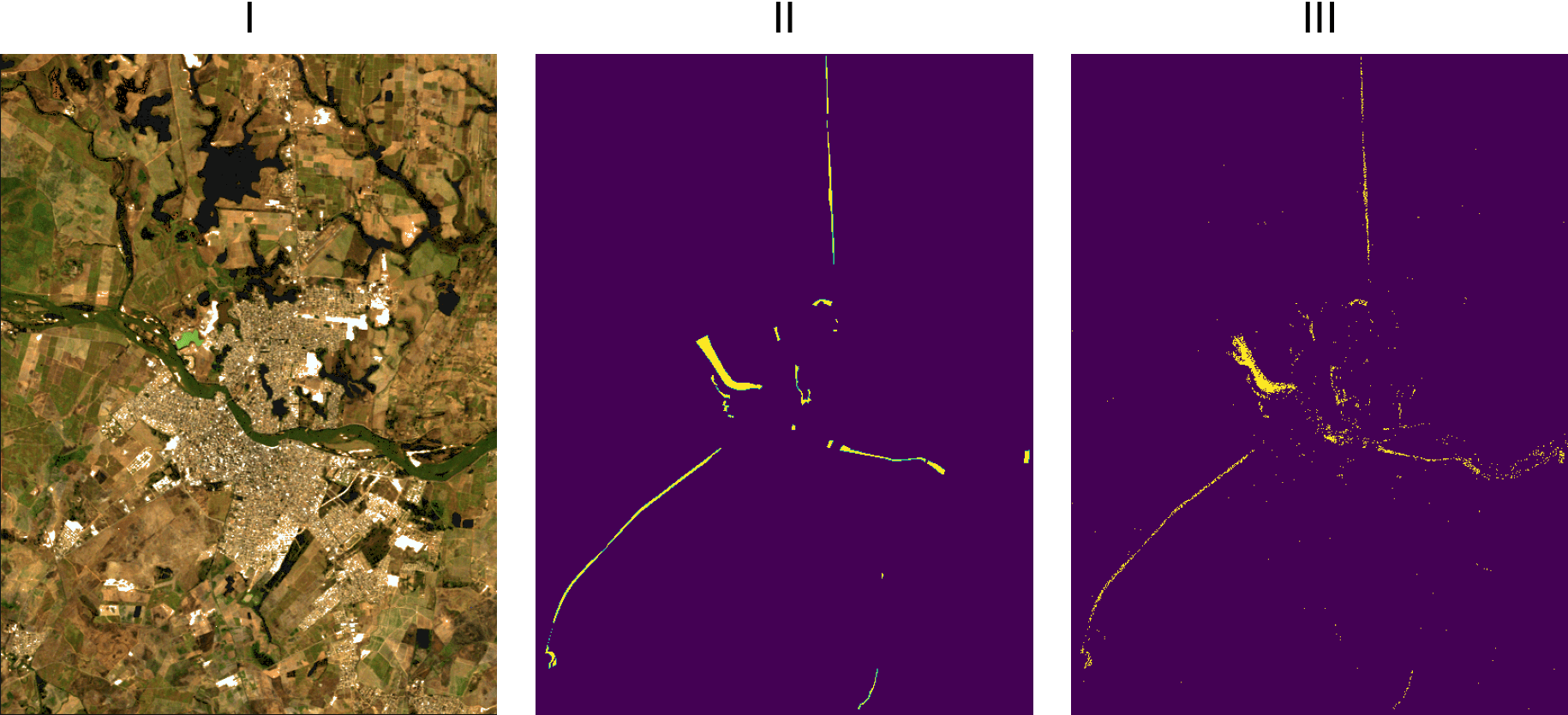}\caption{Results for Campos Dos Goytacazes, RJ (3301009)}\end{figure}

\begin{figure}\centering\includegraphics[width=1\linewidth]{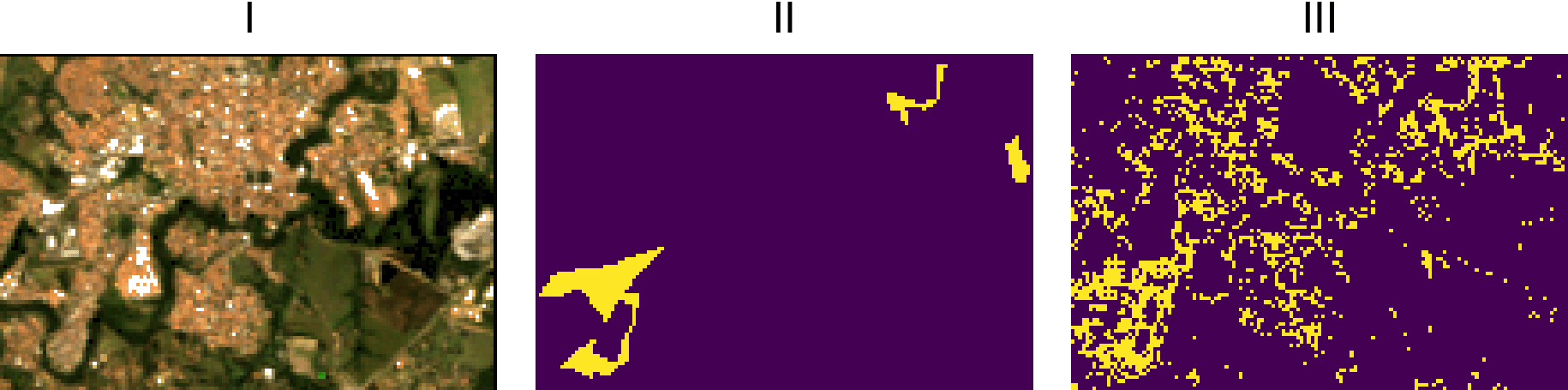}\caption{Results for Capivari, SP (3510401)}\end{figure}

\begin{figure}\centering\includegraphics[width=1\linewidth]{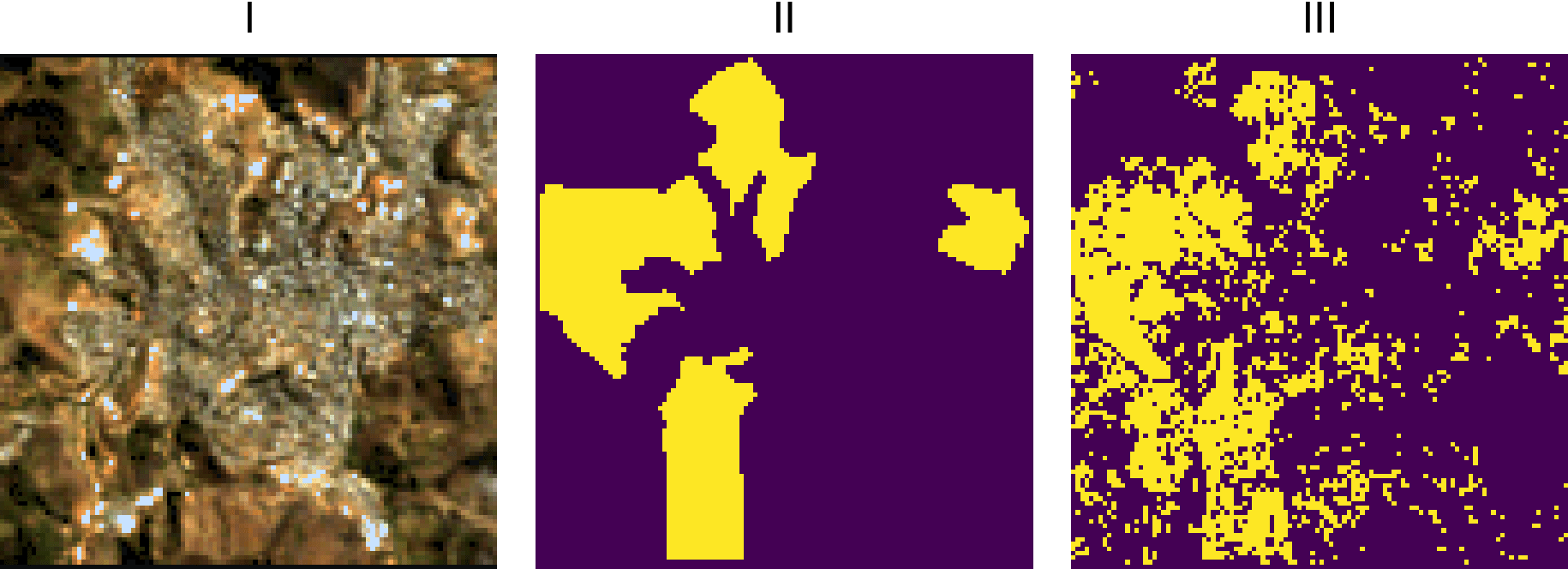}\caption{Results for Caratinga, MG (3113404)}\end{figure}

\begin{figure}\centering\includegraphics[width=1\linewidth]{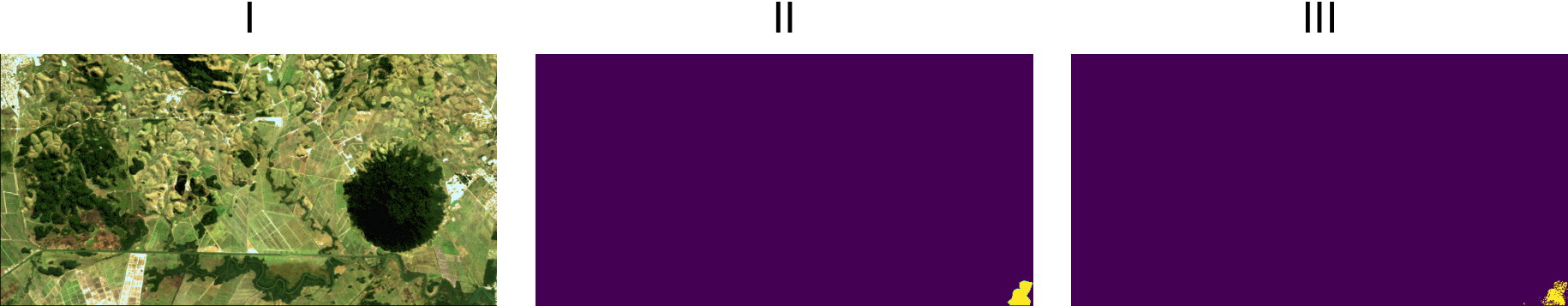}\caption{Results for Casimiro De Abreu, RJ (3301306)}\end{figure}

\begin{figure}\centering\includegraphics[width=1\linewidth]{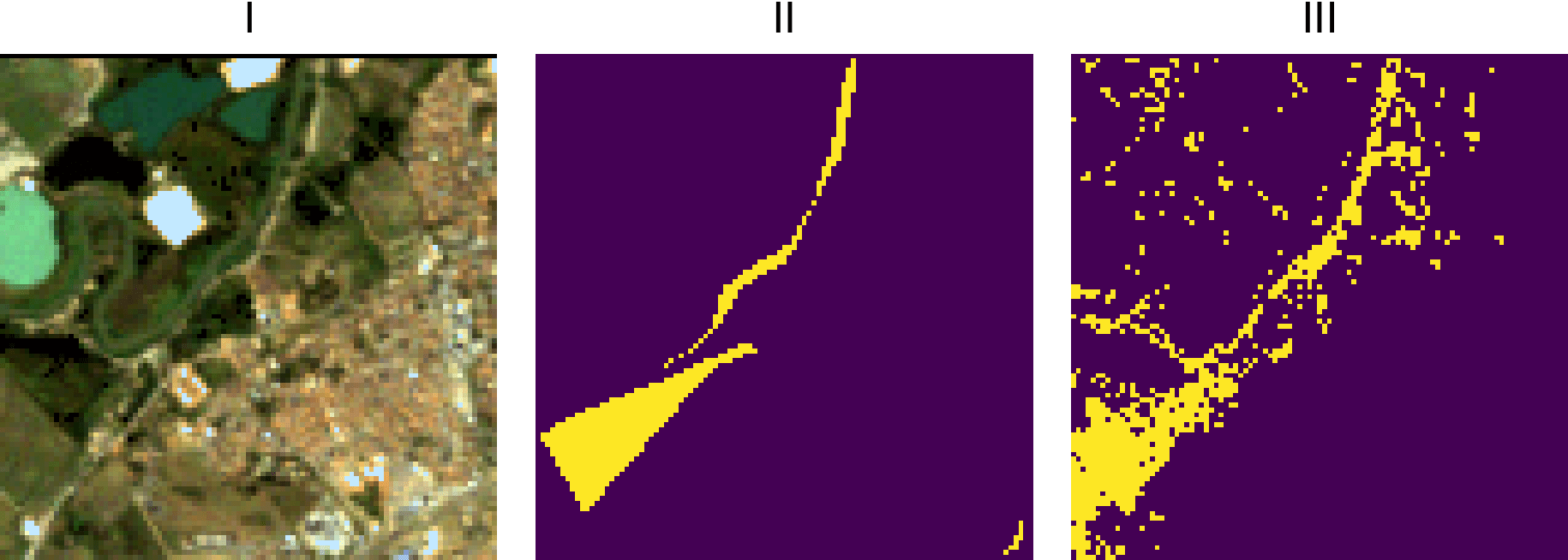}\caption{Results for Caçapava, SP (3508504)}\end{figure}

\begin{figure}\centering\includegraphics[width=1\linewidth]{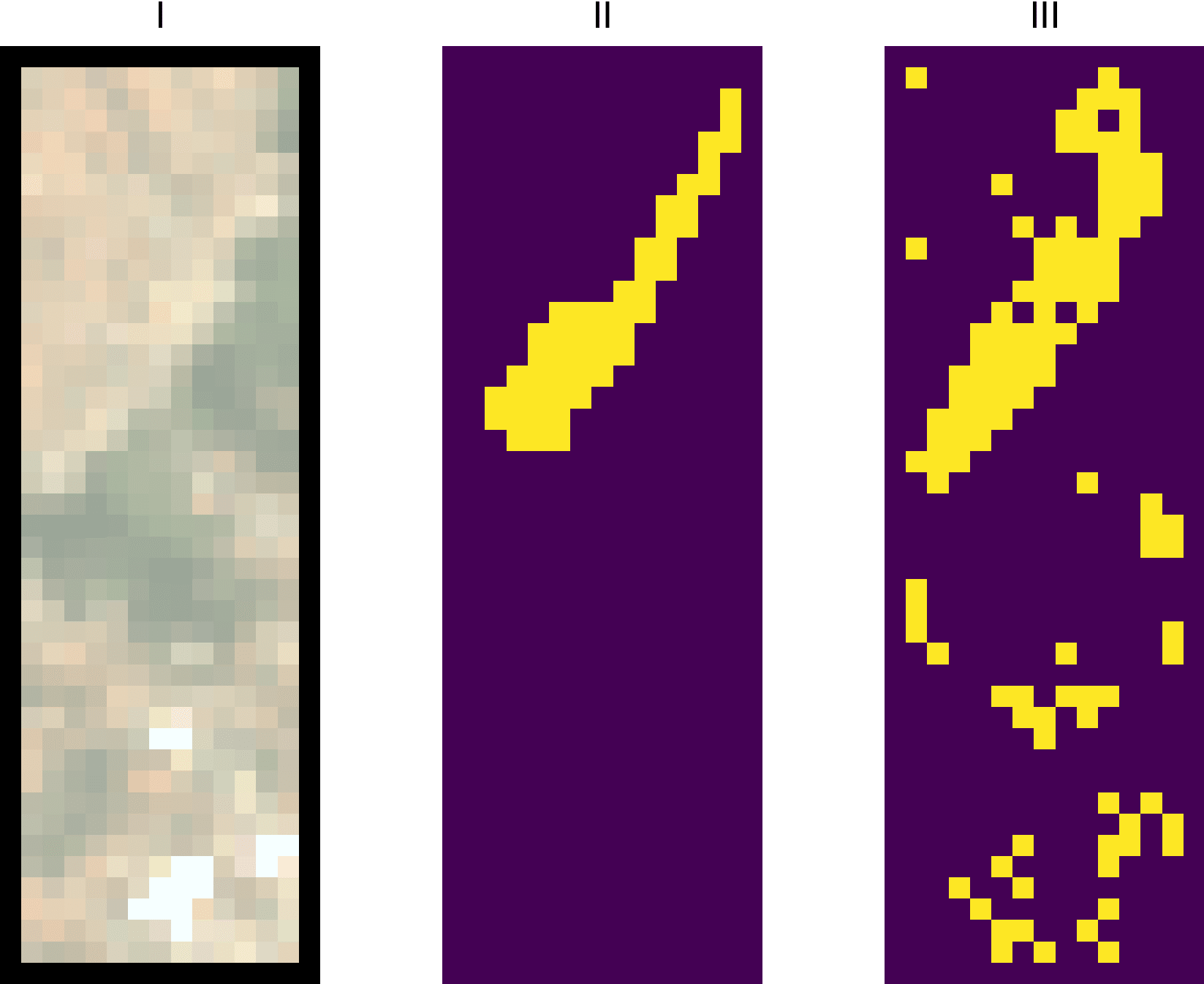}\caption{Results for Cosmópolis, SP (3512803)}\end{figure}

\begin{figure}\centering\includegraphics[width=1\linewidth]{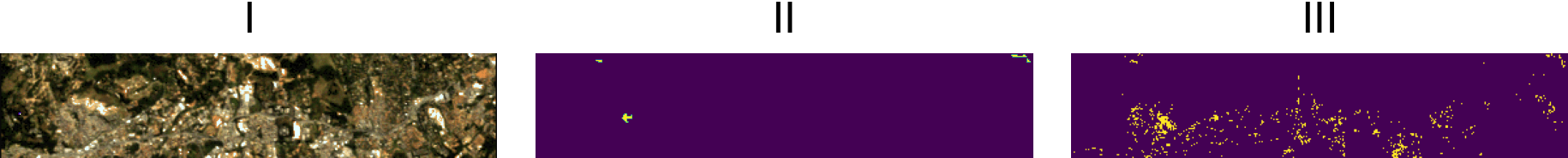}\caption{Results for Cotia, SP (3513009)}\end{figure}

\begin{figure}\centering\includegraphics[width=1\linewidth]{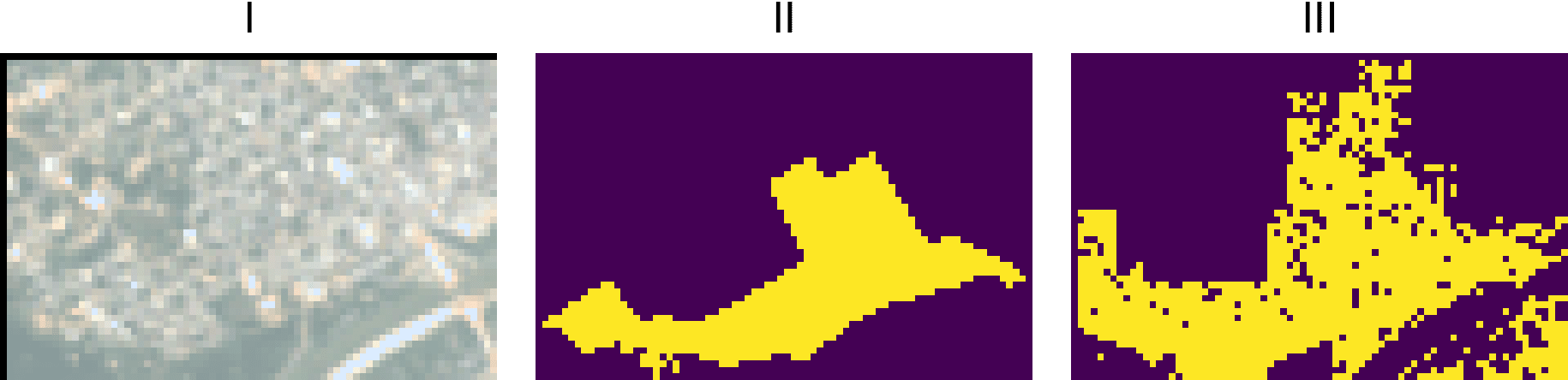}\caption{Results for Cruzeiro Do Sul, AC (1200203)}\end{figure}

\begin{figure}\centering\includegraphics[width=1\linewidth]{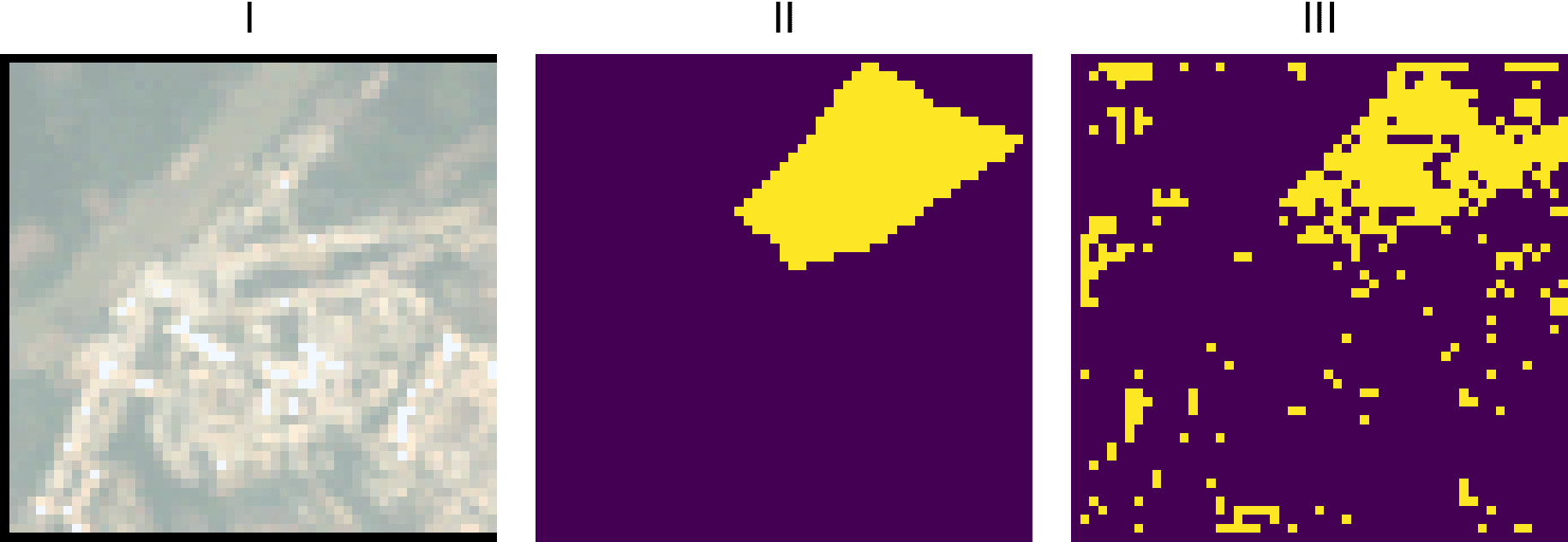}\caption{Results for Envira, AM (1301506)}\end{figure}

\begin{figure}\centering\includegraphics[width=1\linewidth]{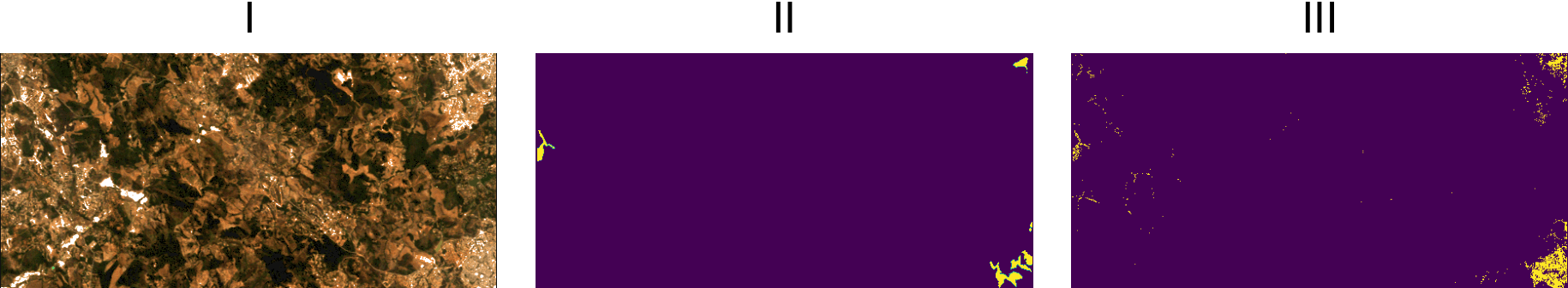}\caption{Results for Esmeraldas, MG (3124104)}\end{figure}

\begin{figure}\centering\includegraphics[width=1\linewidth]{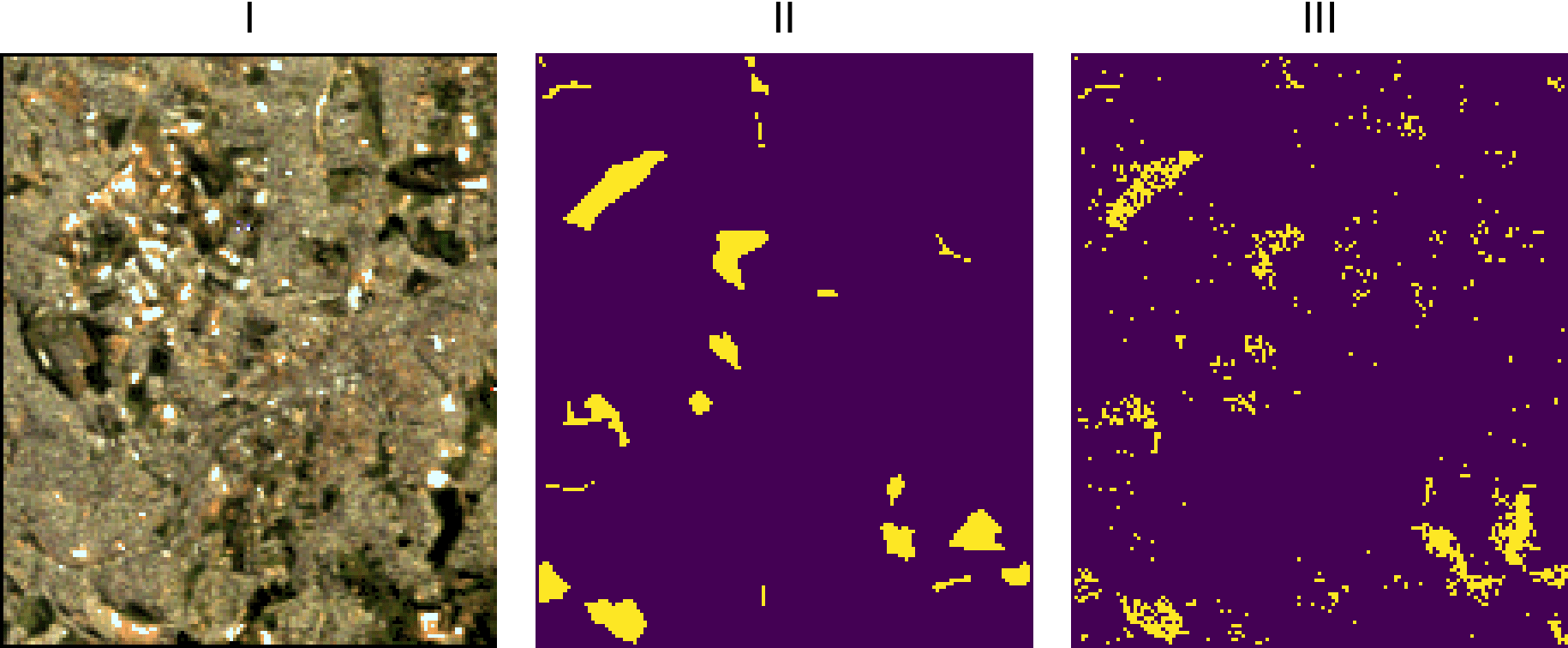}\caption{Results for Ferraz De Vasconcelos, SP (3515707)}\end{figure}

\begin{figure}\centering\includegraphics[width=1\linewidth]{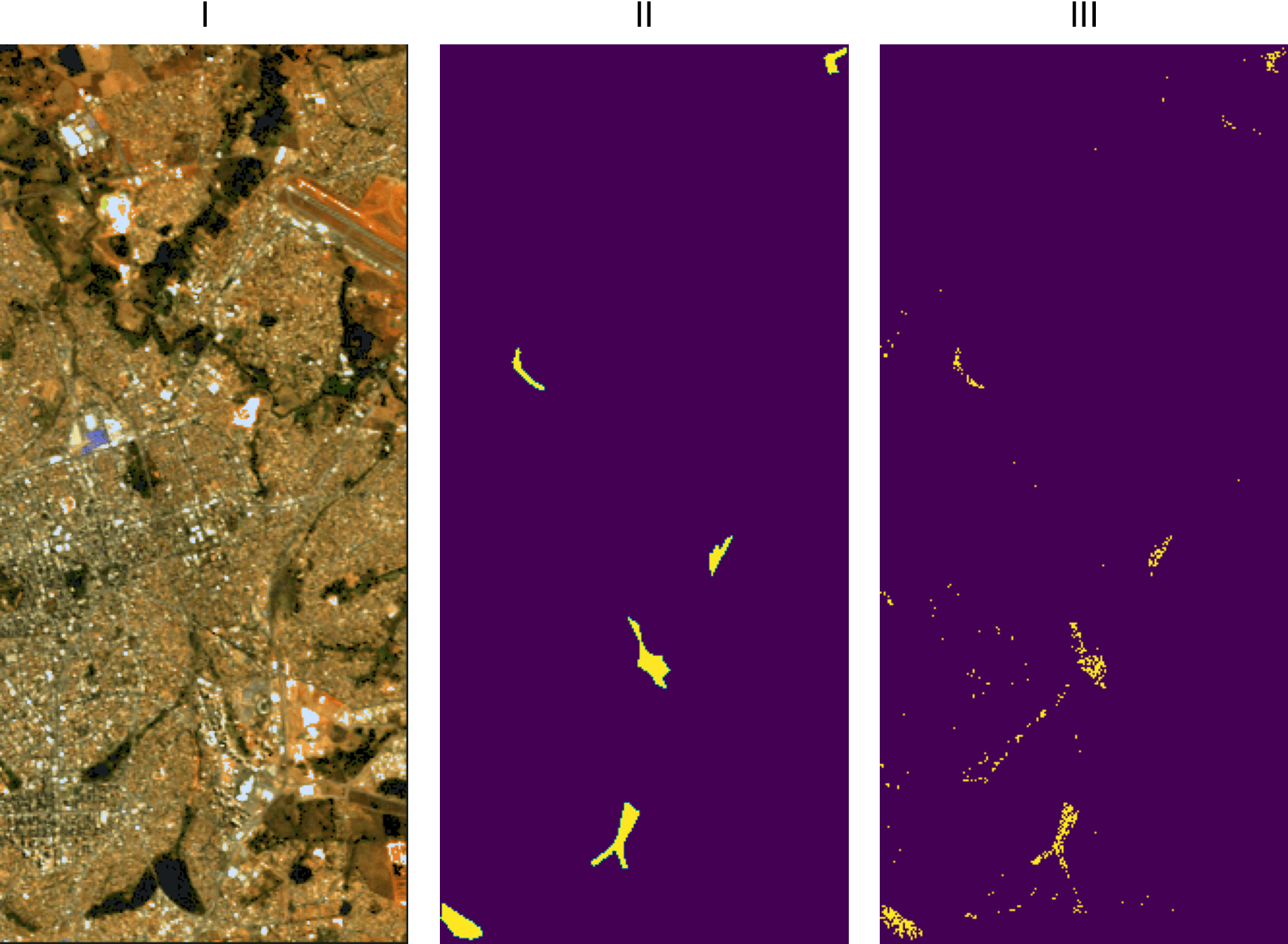}\caption{Results for Goiânia, GO (5208707)}\end{figure}

\begin{figure}\centering\includegraphics[width=1\linewidth]{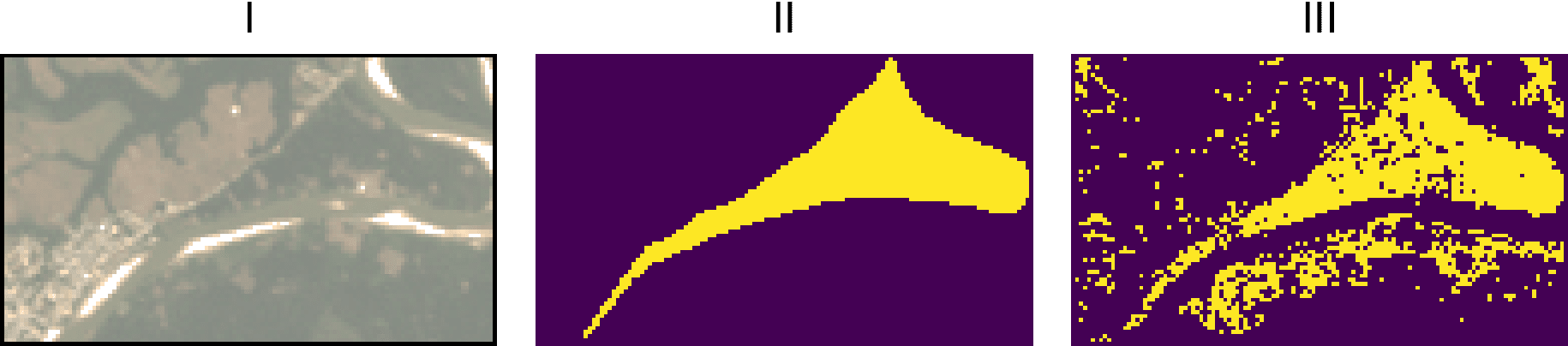}\caption{Results for Guajará, AM (1301654)}\end{figure}

\begin{figure}\centering\includegraphics[width=1\linewidth]{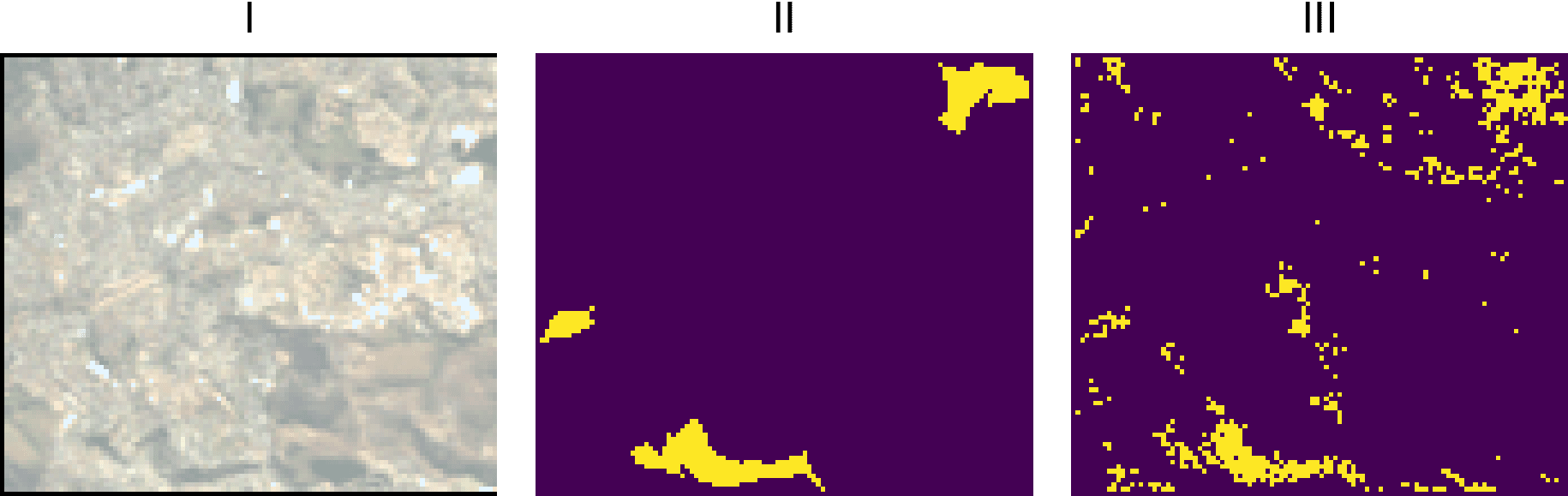}\caption{Results for Itabira, MG (3131703)}\end{figure}

\begin{figure}\centering\includegraphics[width=1\linewidth]{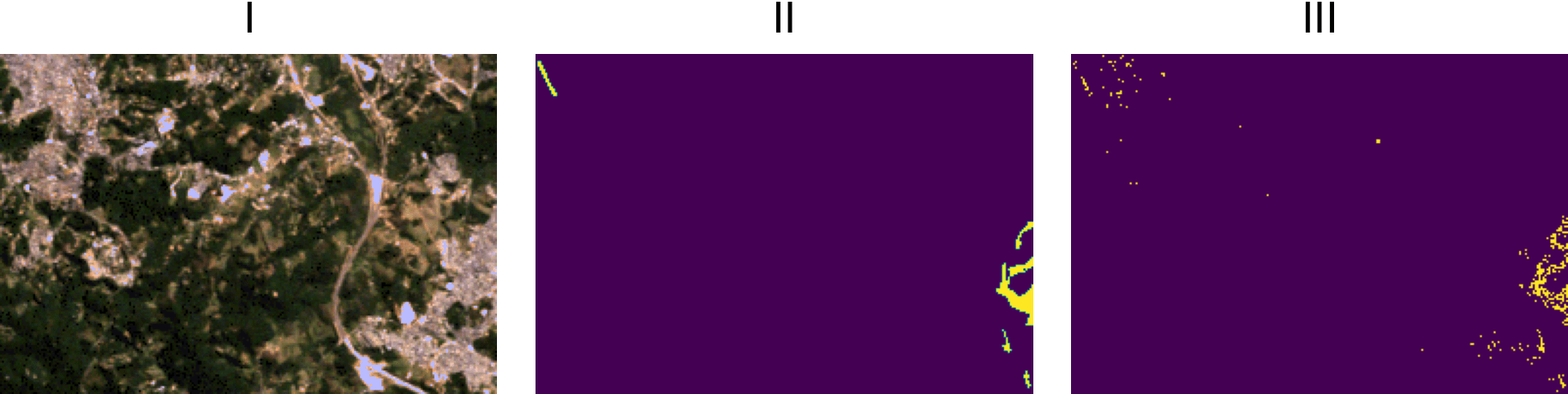}\caption{Results for Itapecerica Da Serra, SP (3522208)}\end{figure}

\begin{figure}\centering\includegraphics[width=1\linewidth]{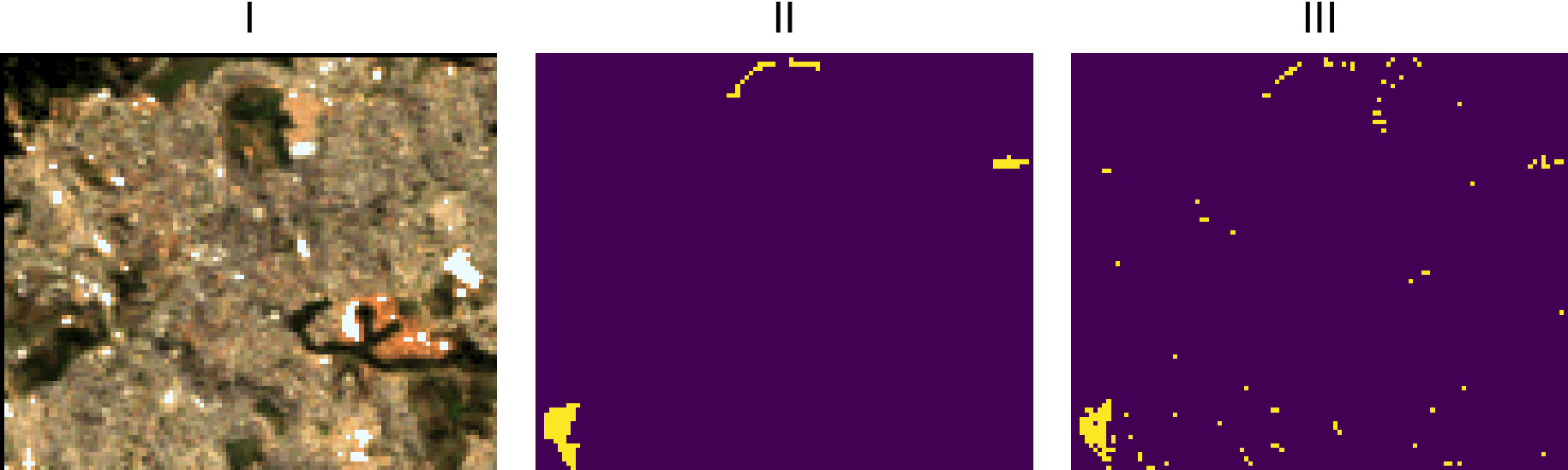}\caption{Results for Itapevi, SP (3522505)}\end{figure}

\begin{figure}\centering\includegraphics[width=1\linewidth]{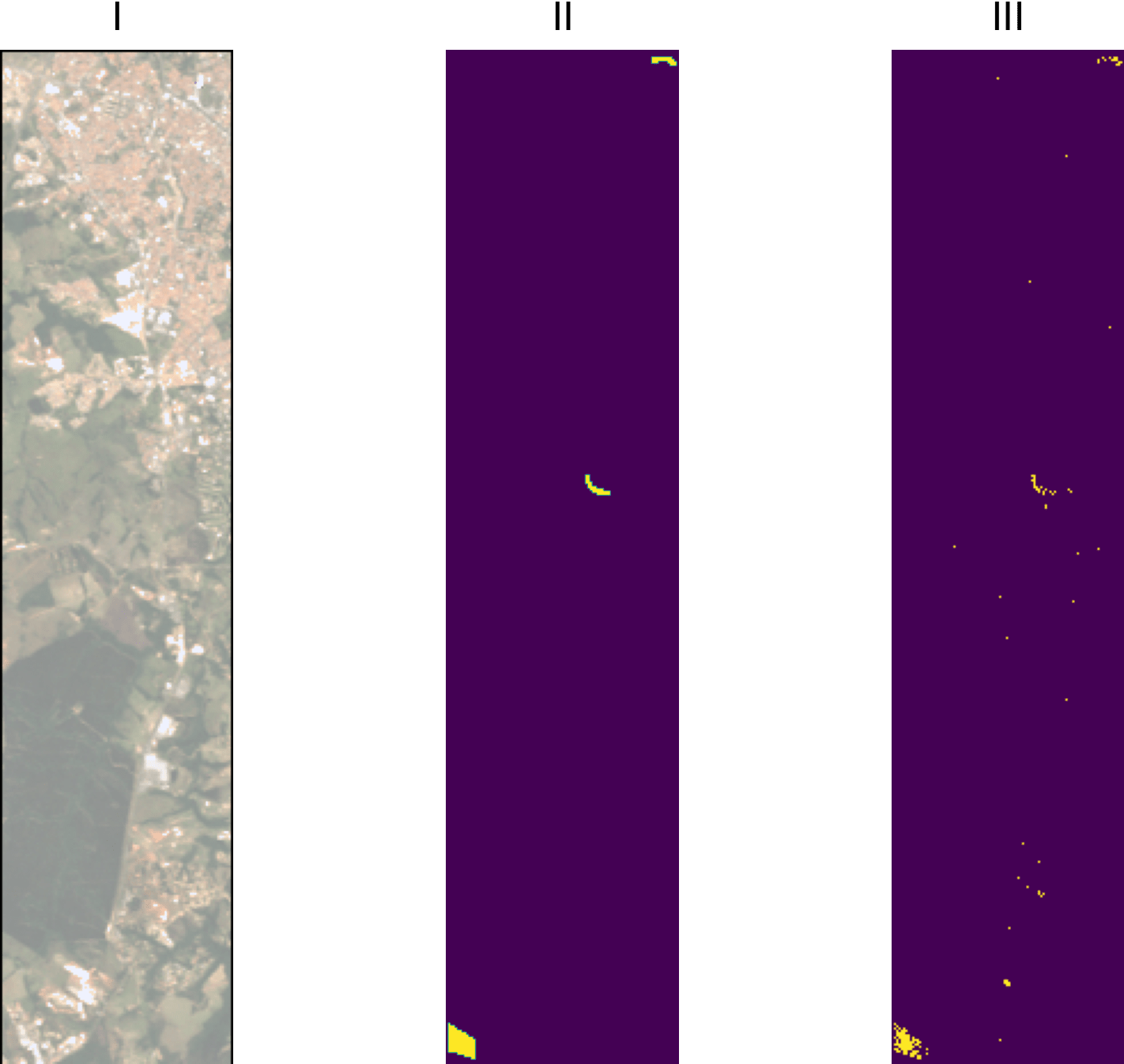}\caption{Results for Itu, SP (3523909)}\end{figure}

\begin{figure}\centering\includegraphics[width=1\linewidth]{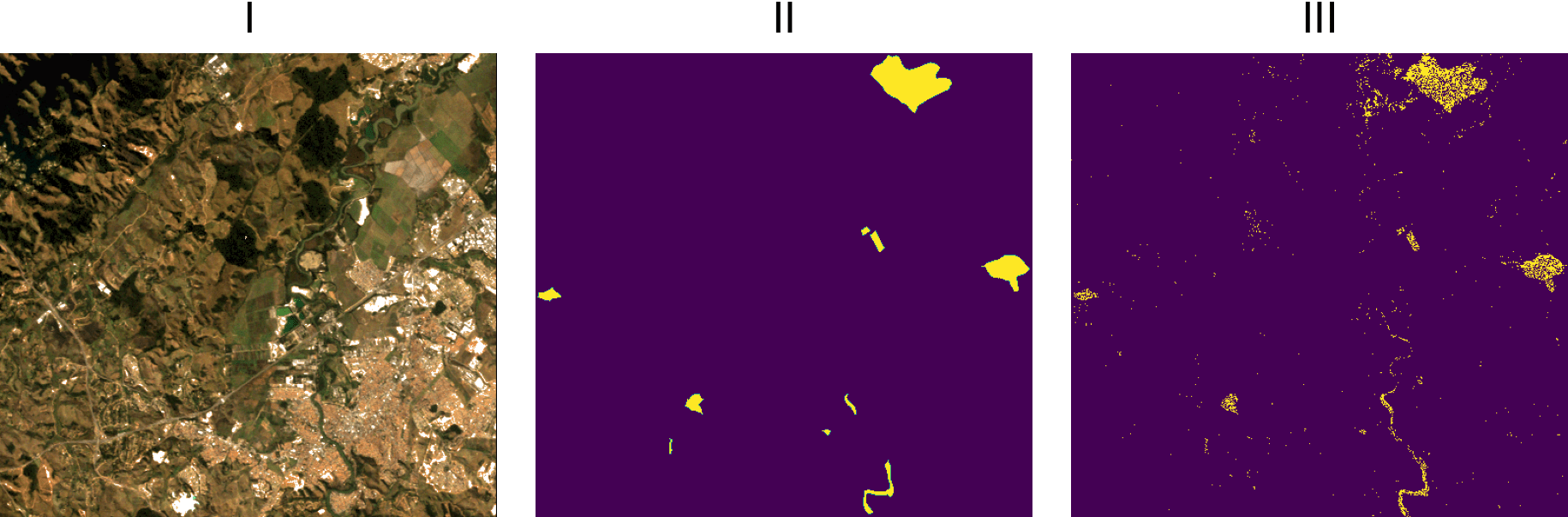}\caption{Results for Jacareí, SP (3524402)}\end{figure}

\begin{figure}\centering\includegraphics[width=1\linewidth]{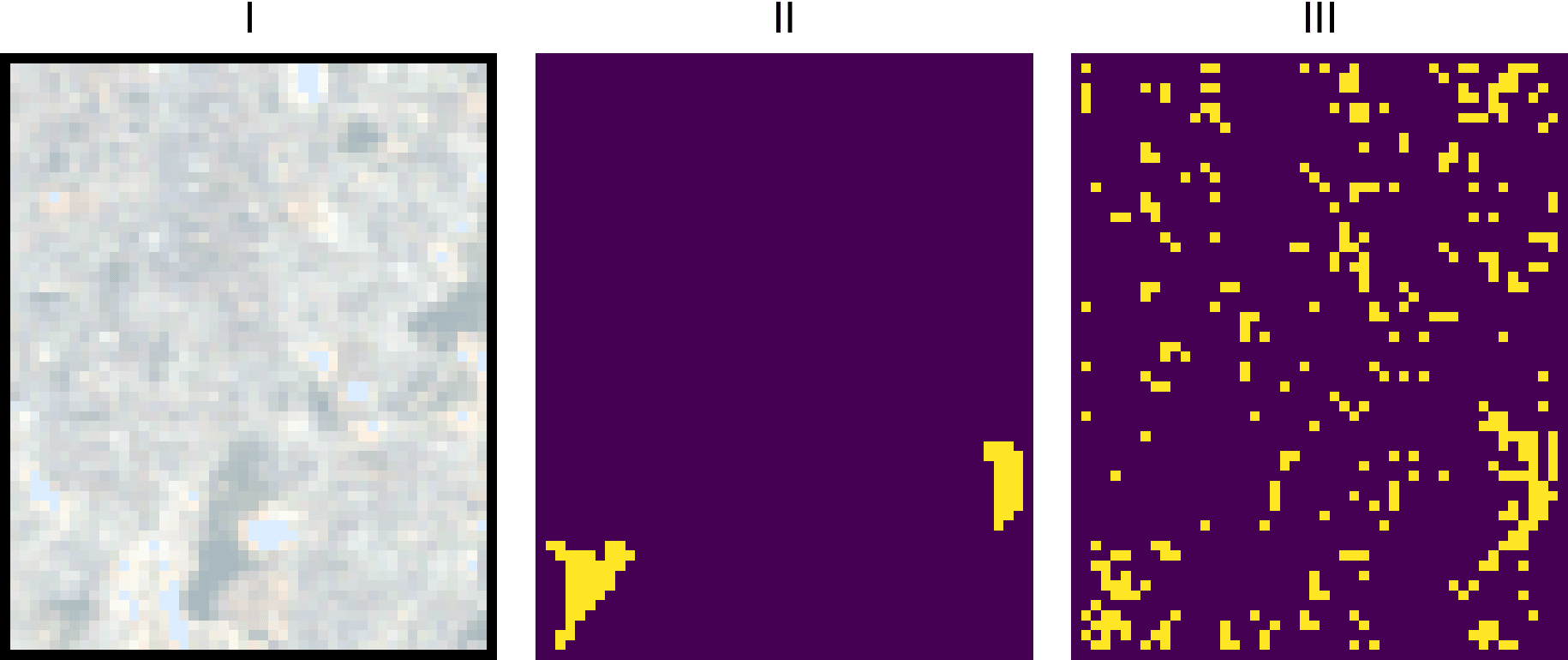}\caption{Results for Jandira, SP (3525003)}\end{figure}

\begin{figure}\centering\includegraphics[width=1\linewidth]{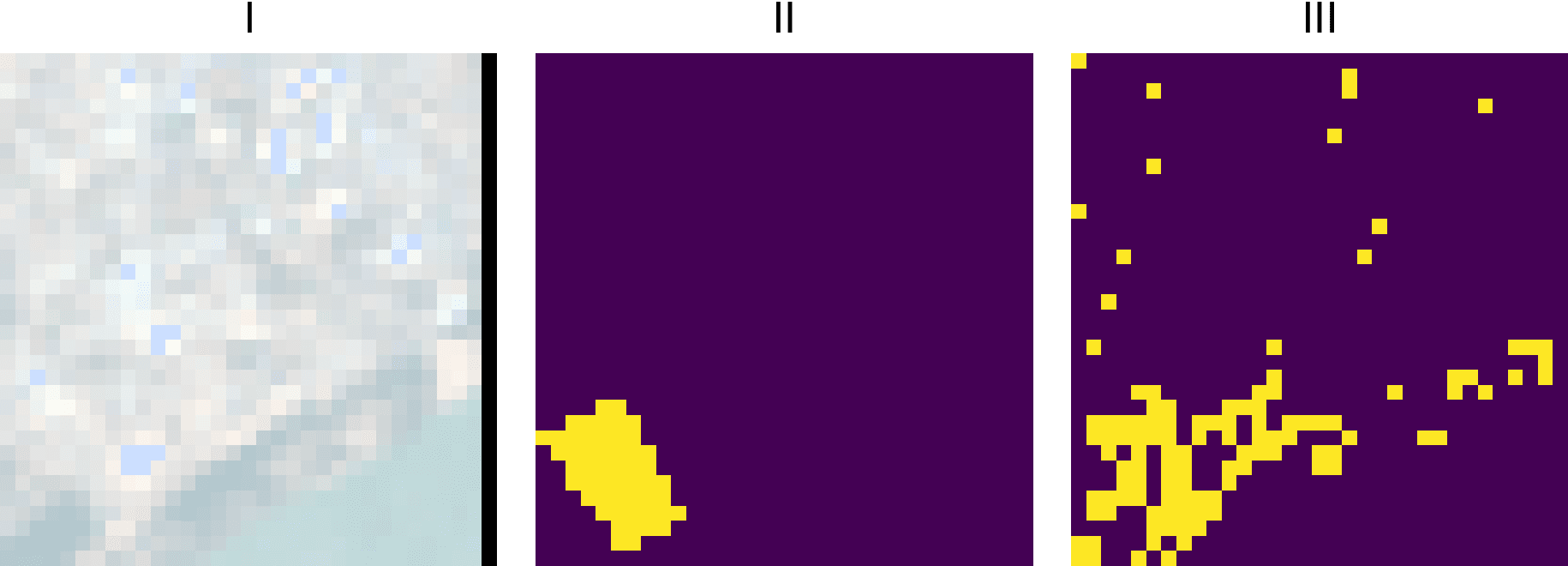}\caption{Results for Januária, MG (3135209)}\end{figure}

\clearpage

\begin{figure}\centering\includegraphics[width=1\linewidth]{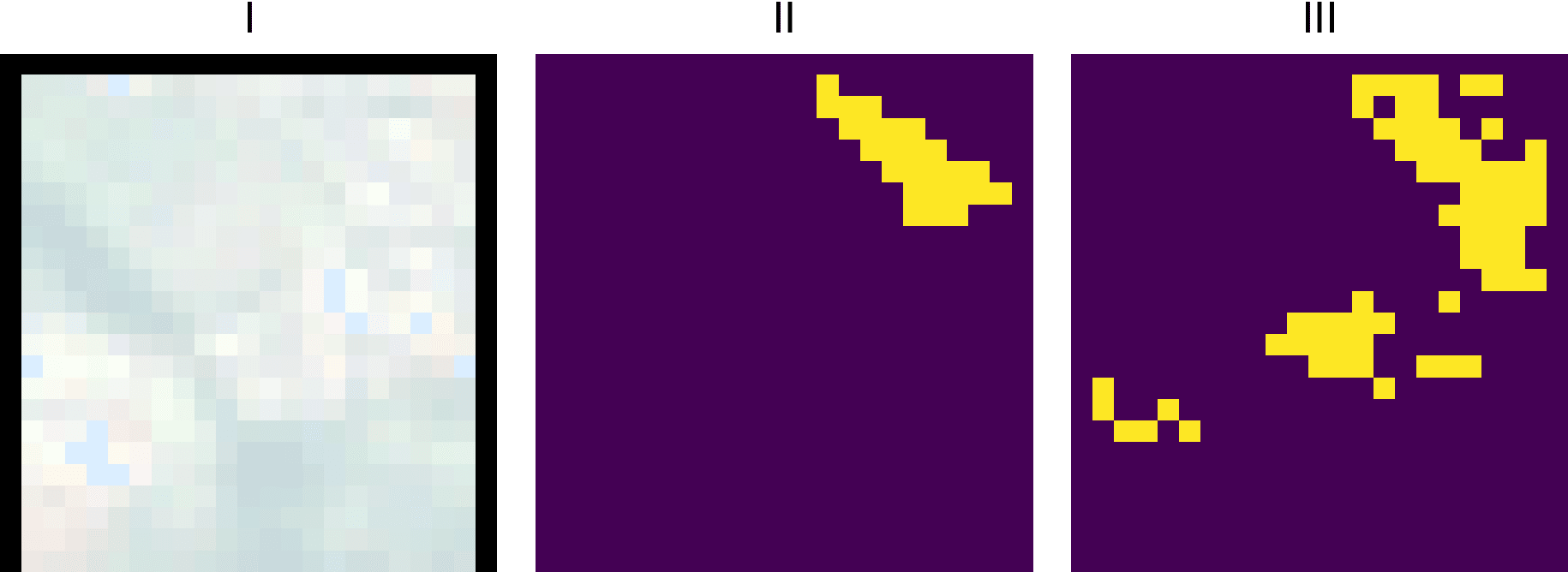}\caption{Results for Jataizinho, PR (4112702)}\end{figure}

\begin{figure}\centering\includegraphics[width=1\linewidth]{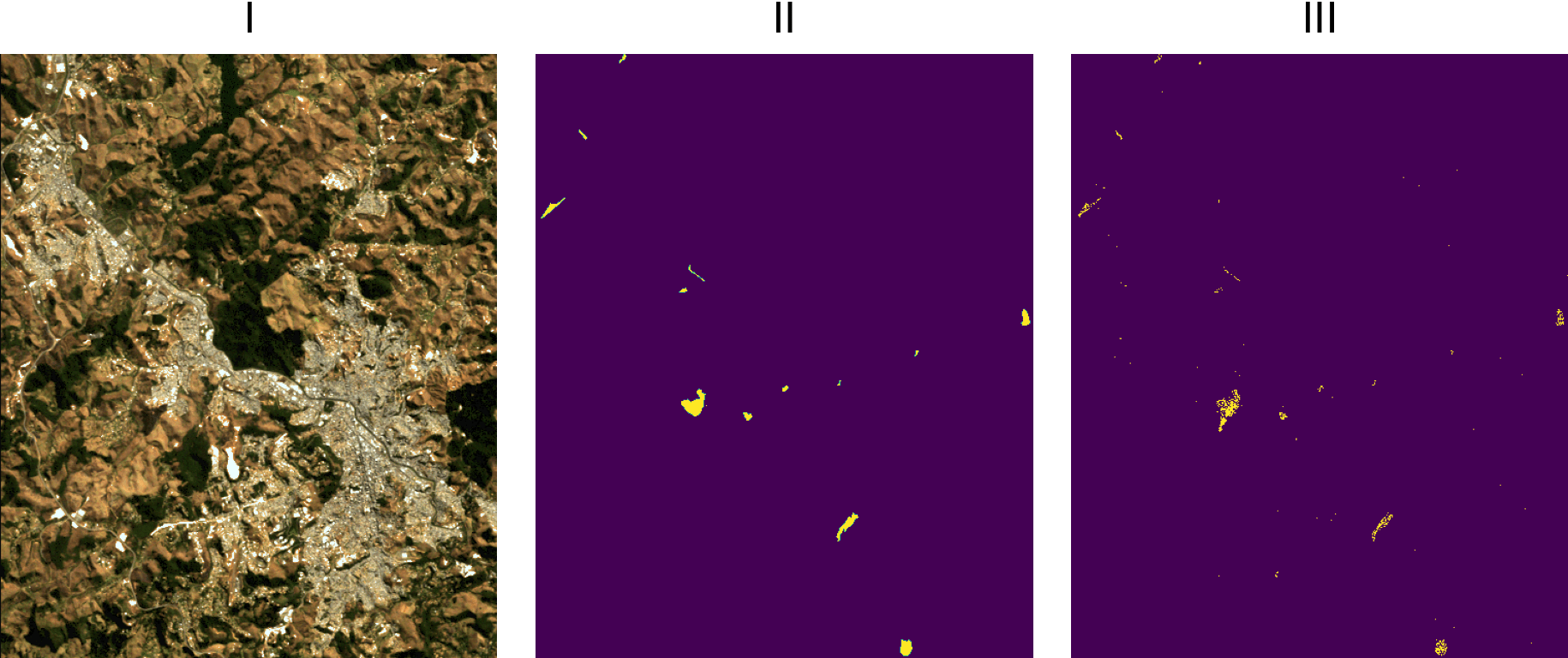}\caption{Results for Juiz De Fora, MG (3136702)}\end{figure}

\begin{figure}\centering\includegraphics[width=1\linewidth]{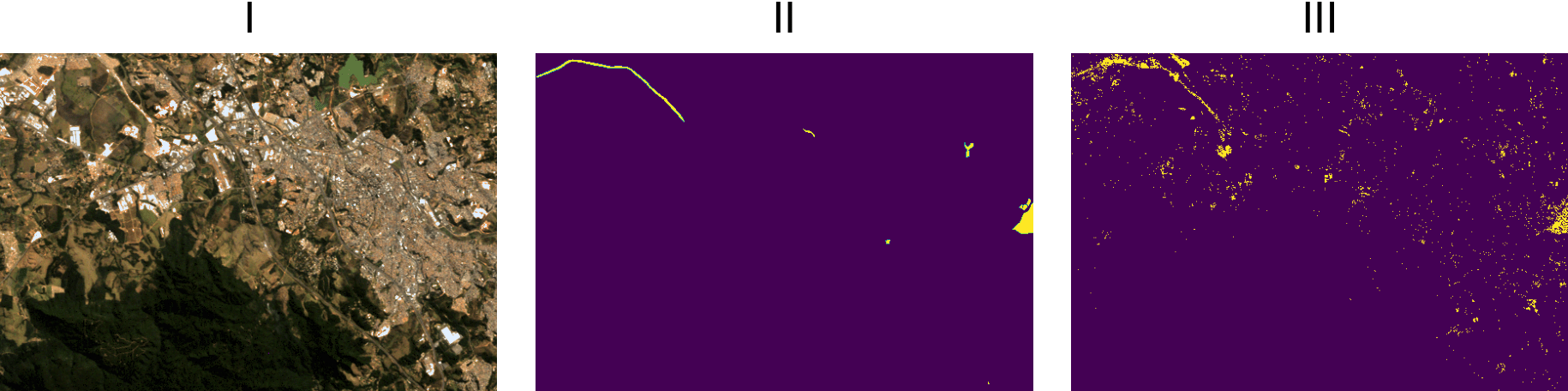}\caption{Results for Jundiaí, SP (3525904)}\end{figure}

\begin{figure}\centering\includegraphics[width=1\linewidth]{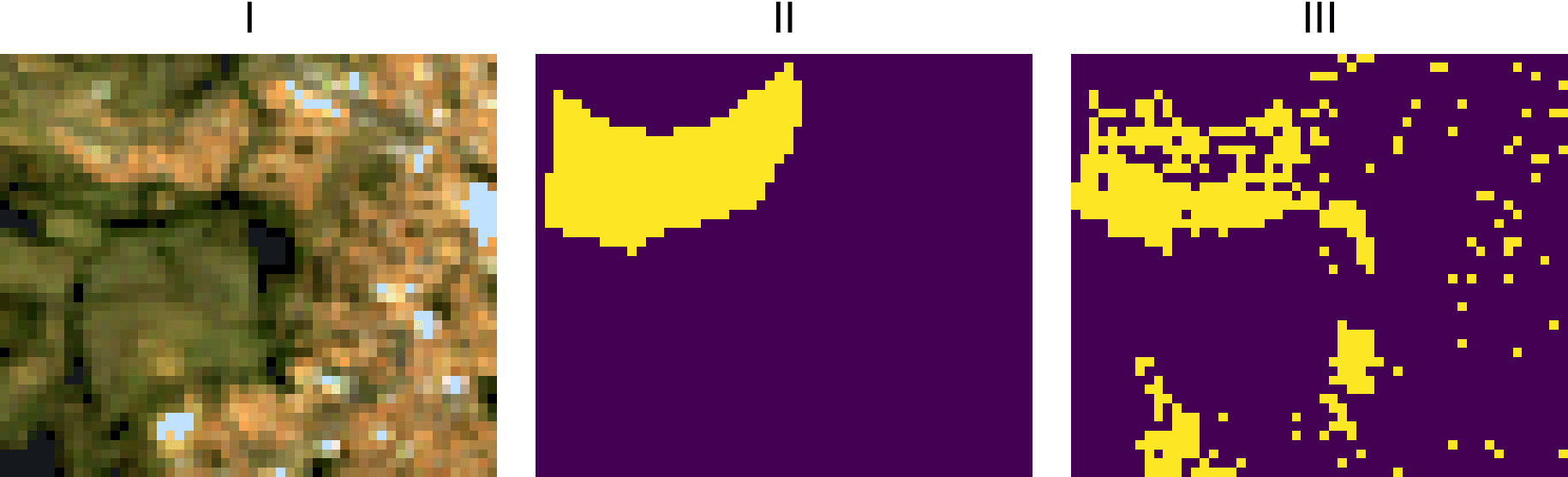}\caption{Results for Laranjal Paulista, SP (3526407)}\end{figure}

\begin{figure}\centering\includegraphics[width=1\linewidth]{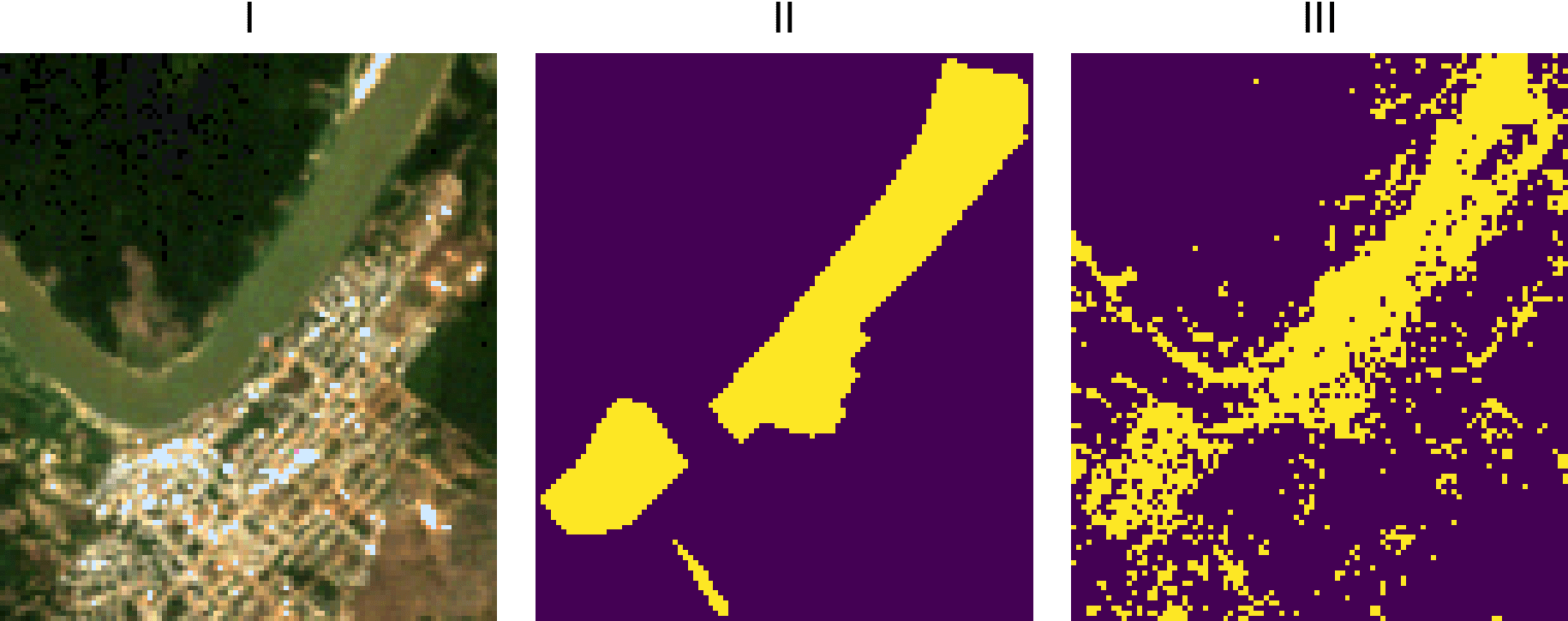}\caption{Results for Lábrea, AM (1302405)}\end{figure}

\begin{figure}\centering\includegraphics[width=1\linewidth]{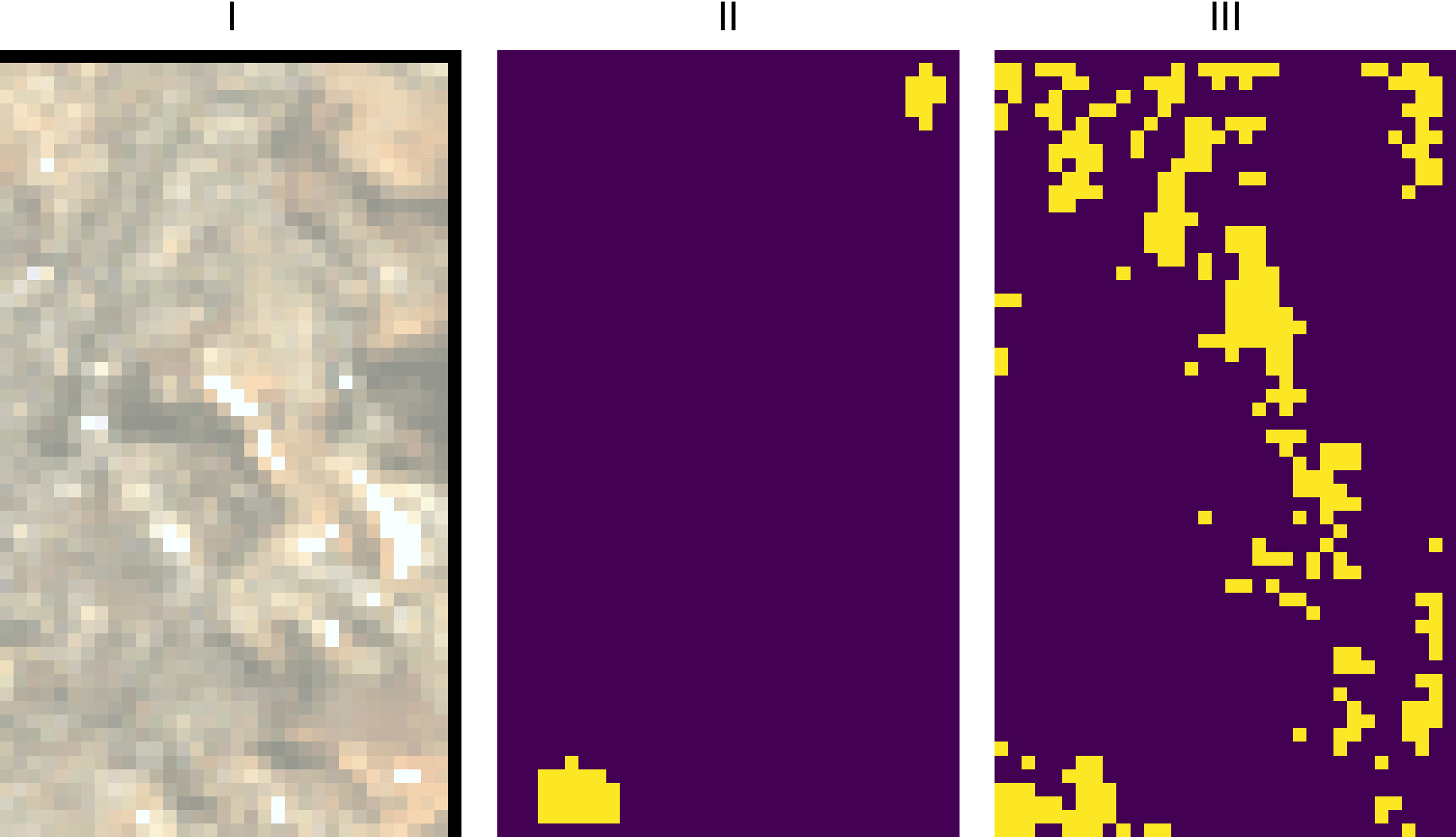}\caption{Results for Manhuaçu, MG (3139409)}\end{figure}

\begin{figure}\centering\includegraphics[width=1\linewidth]{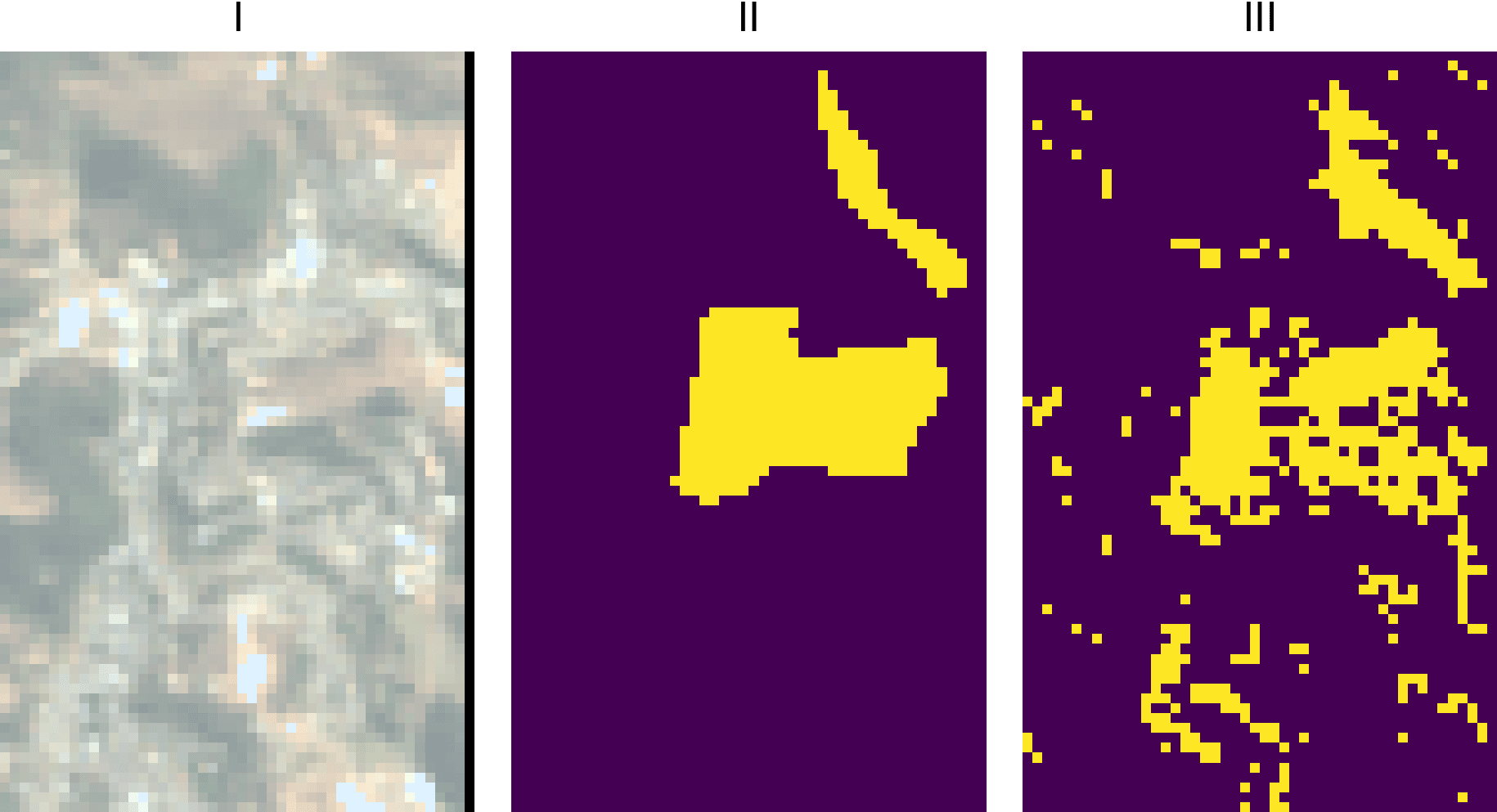}\caption{Results for Manhumirim, MG (3139508)}\end{figure}

\begin{figure}\centering\includegraphics[width=1\linewidth]{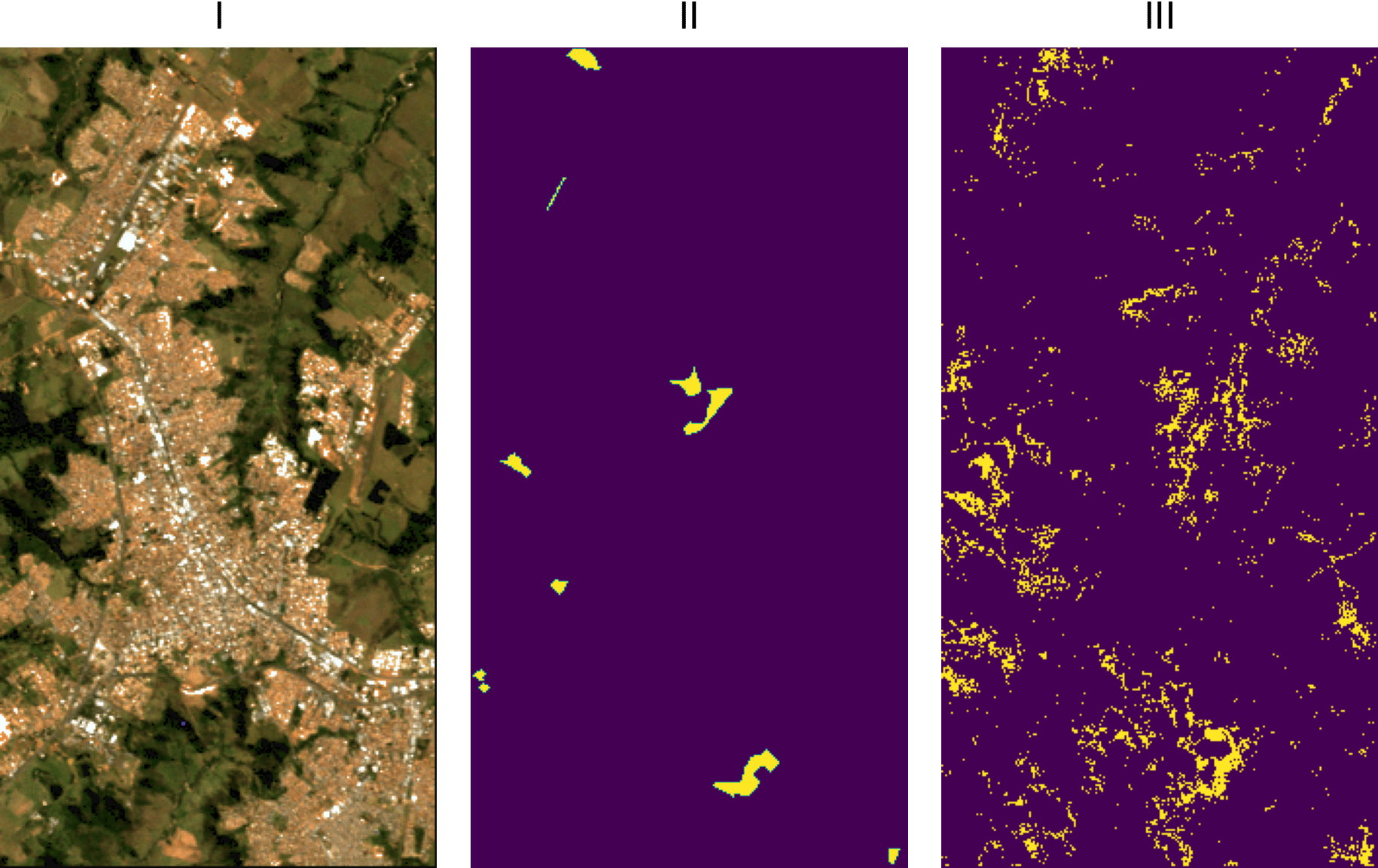}\caption{Results for Marília, SP (3529005)}\end{figure}

\begin{figure}\centering\includegraphics[width=1\linewidth]{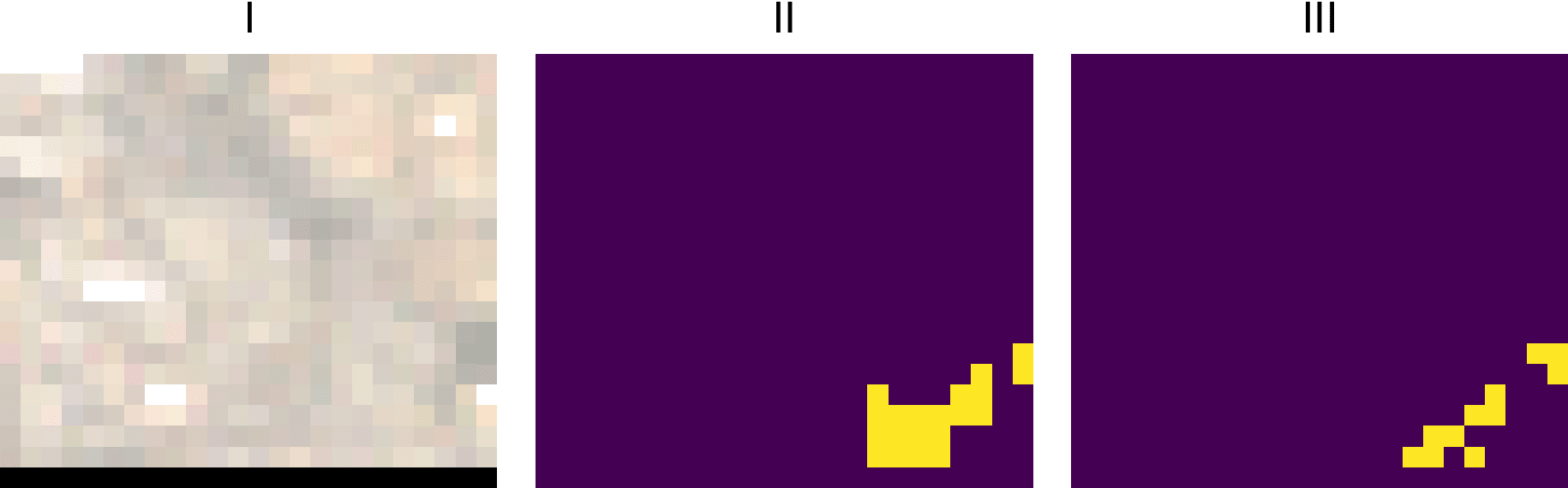}\caption{Results for Nova Friburgo, RJ (3303401)}\end{figure}

\begin{figure}\centering\includegraphics[width=1\linewidth]{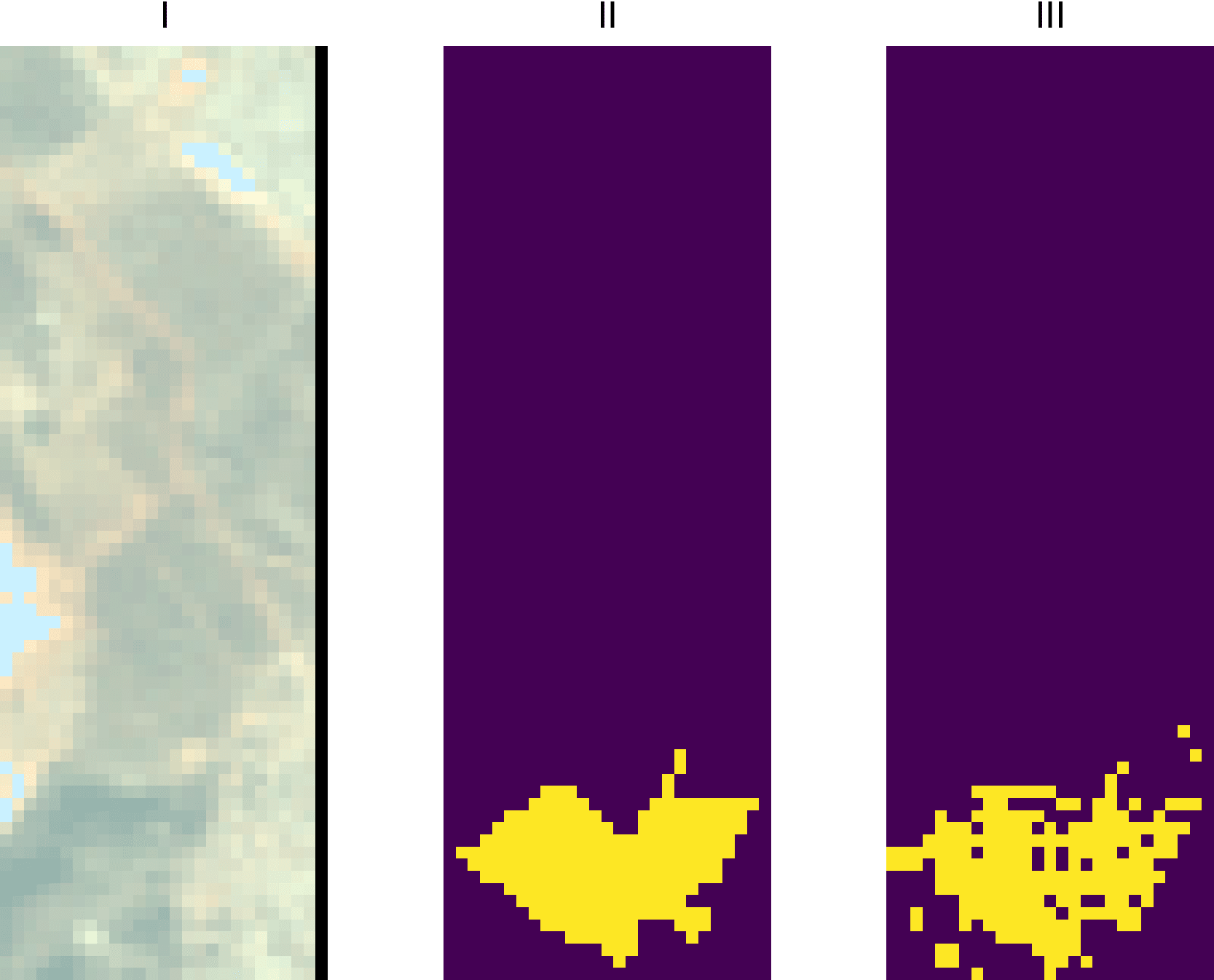}\caption{Results for Novo Gama, GO (5215231)}\end{figure}

\begin{figure}\centering\includegraphics[width=1\linewidth]{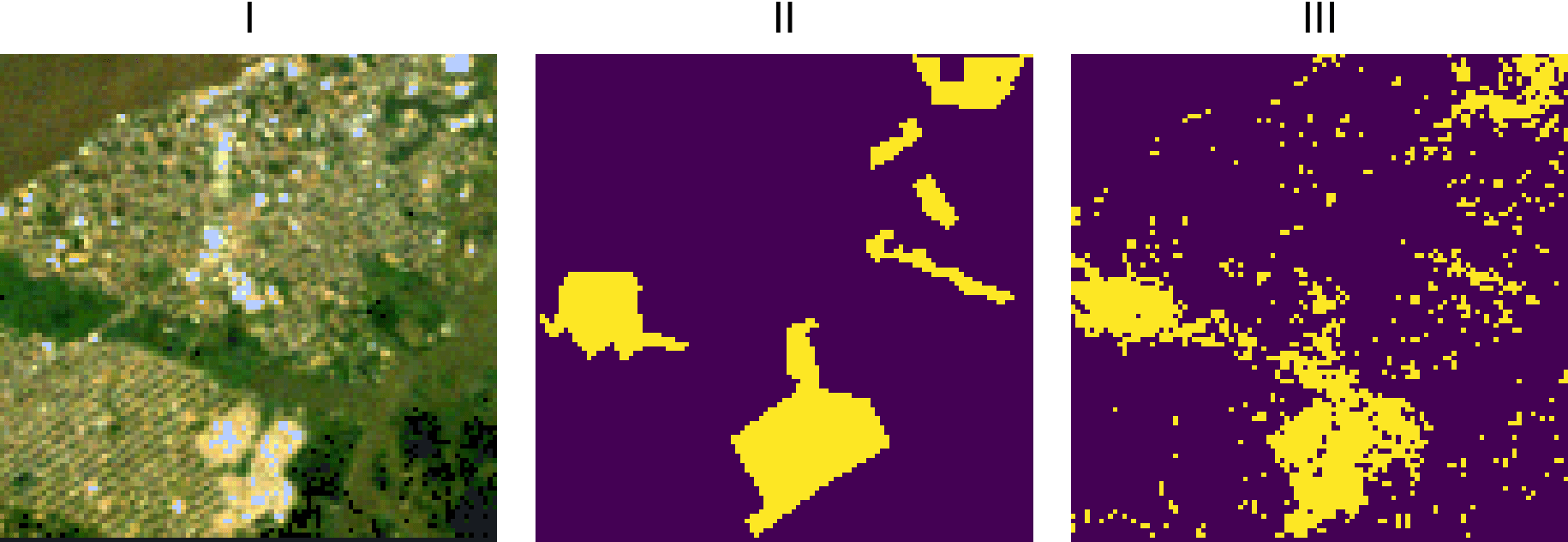}\caption{Results for Parintins, AM (1303403)}\end{figure}

\begin{figure}\centering\includegraphics[width=1\linewidth]{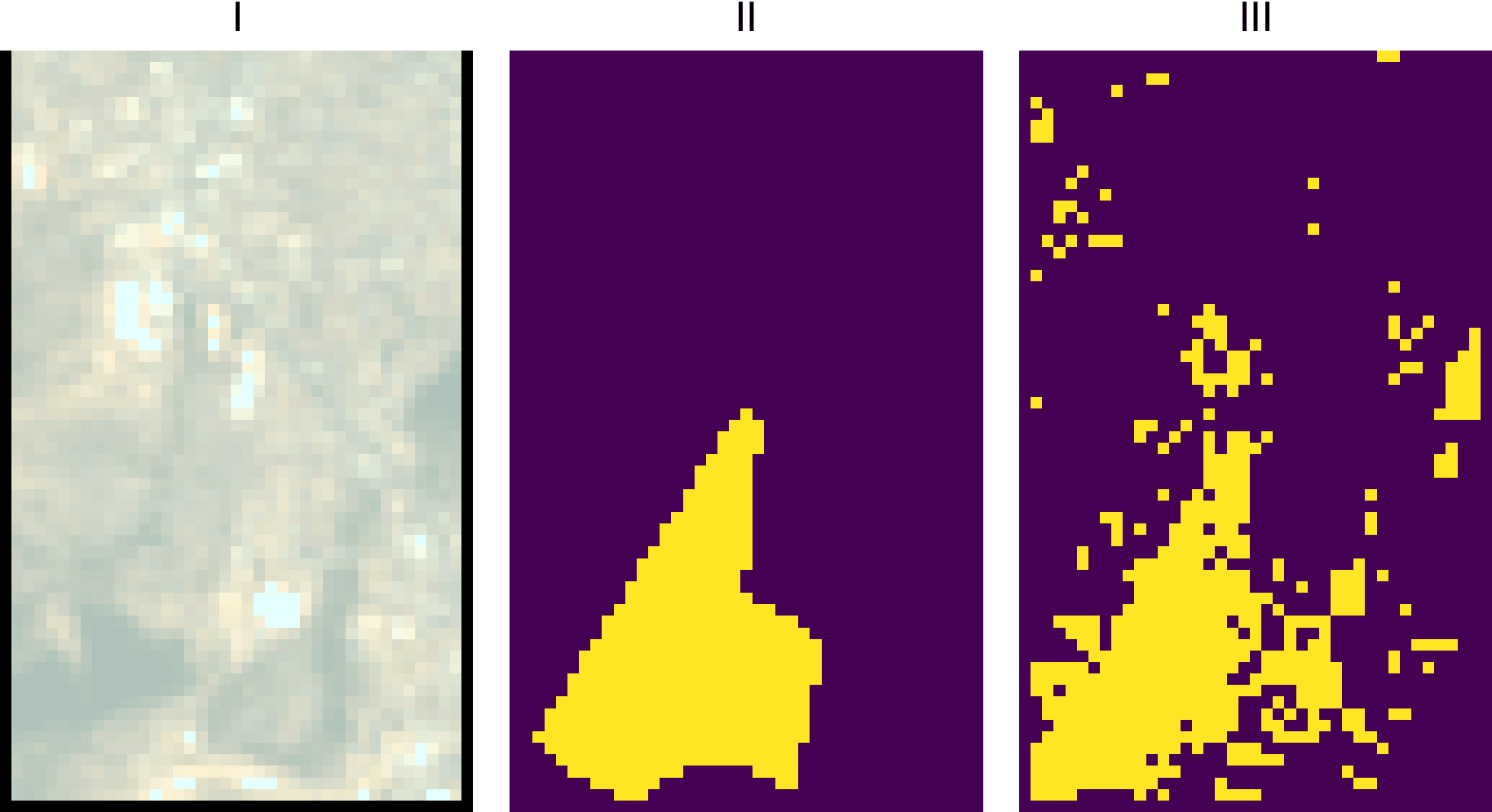}\caption{Results for Pará De Minas, MG (3147105)}\end{figure}

\begin{figure}\centering\includegraphics[width=1\linewidth]{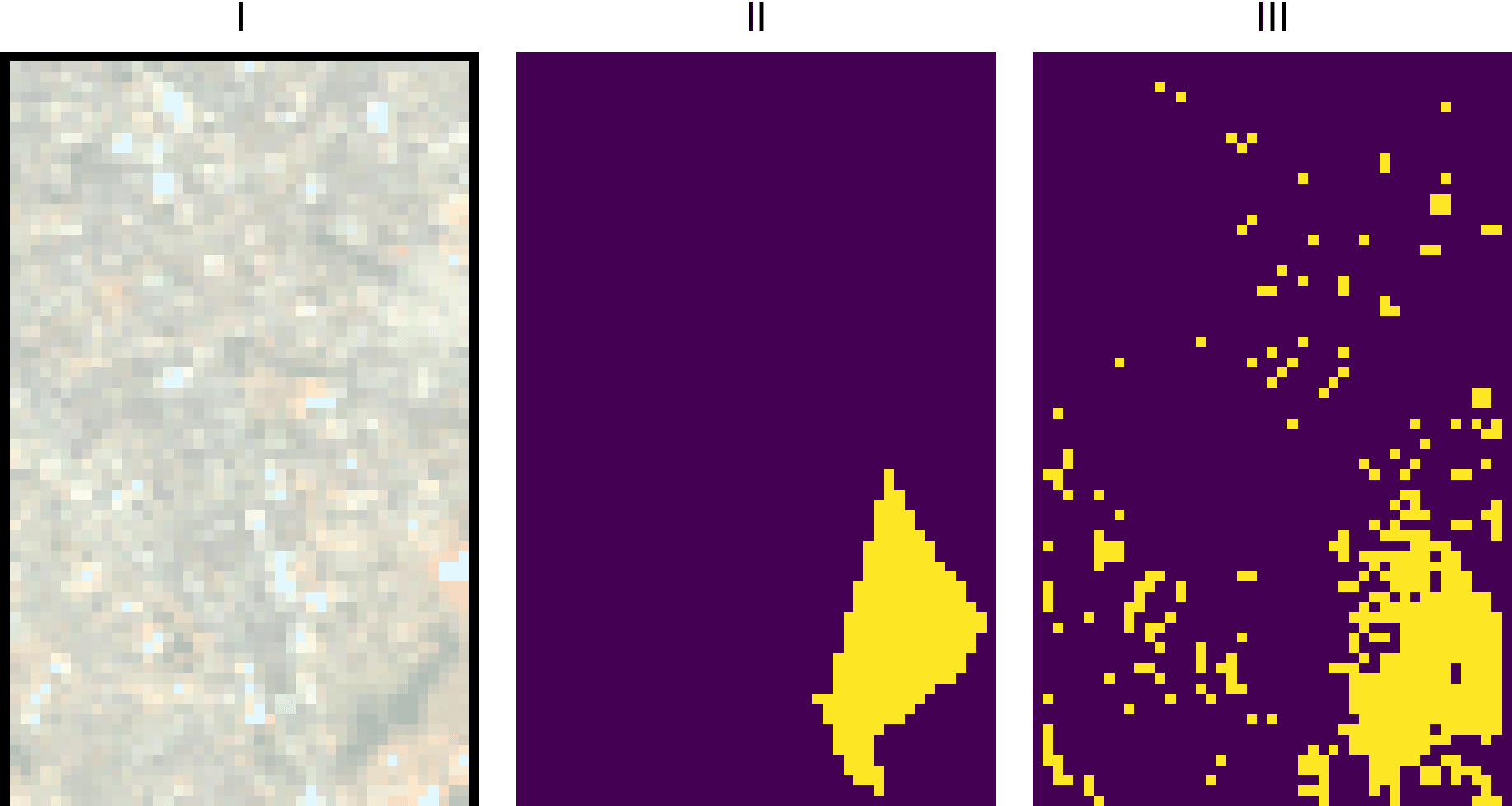}\caption{Results for Passos, MG (3147907)}\end{figure}

\begin{figure}\centering\includegraphics[width=1\linewidth]{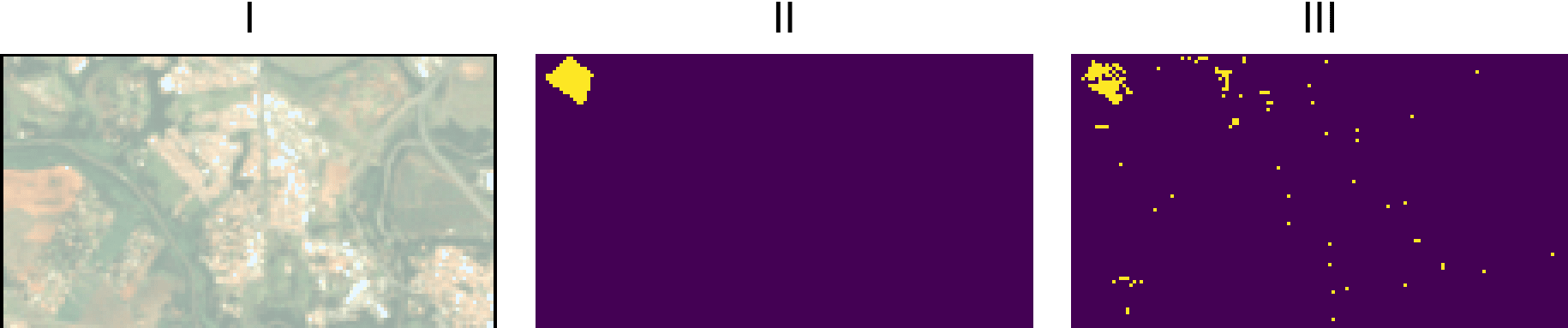}\caption{Results for Paulínia, SP (3536505)}\end{figure}

\begin{figure}\centering\includegraphics[width=1\linewidth]{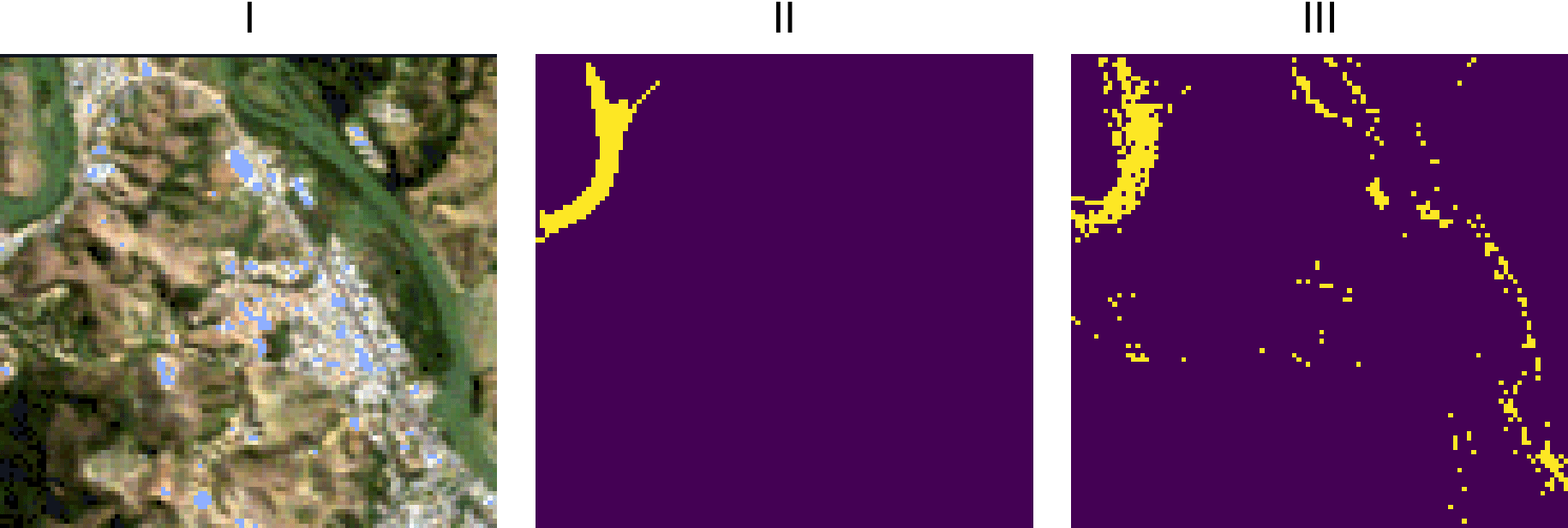}\caption{Results for Pinheiral, RJ (3303955)}\end{figure}

\begin{figure}\centering\includegraphics[width=1\linewidth]{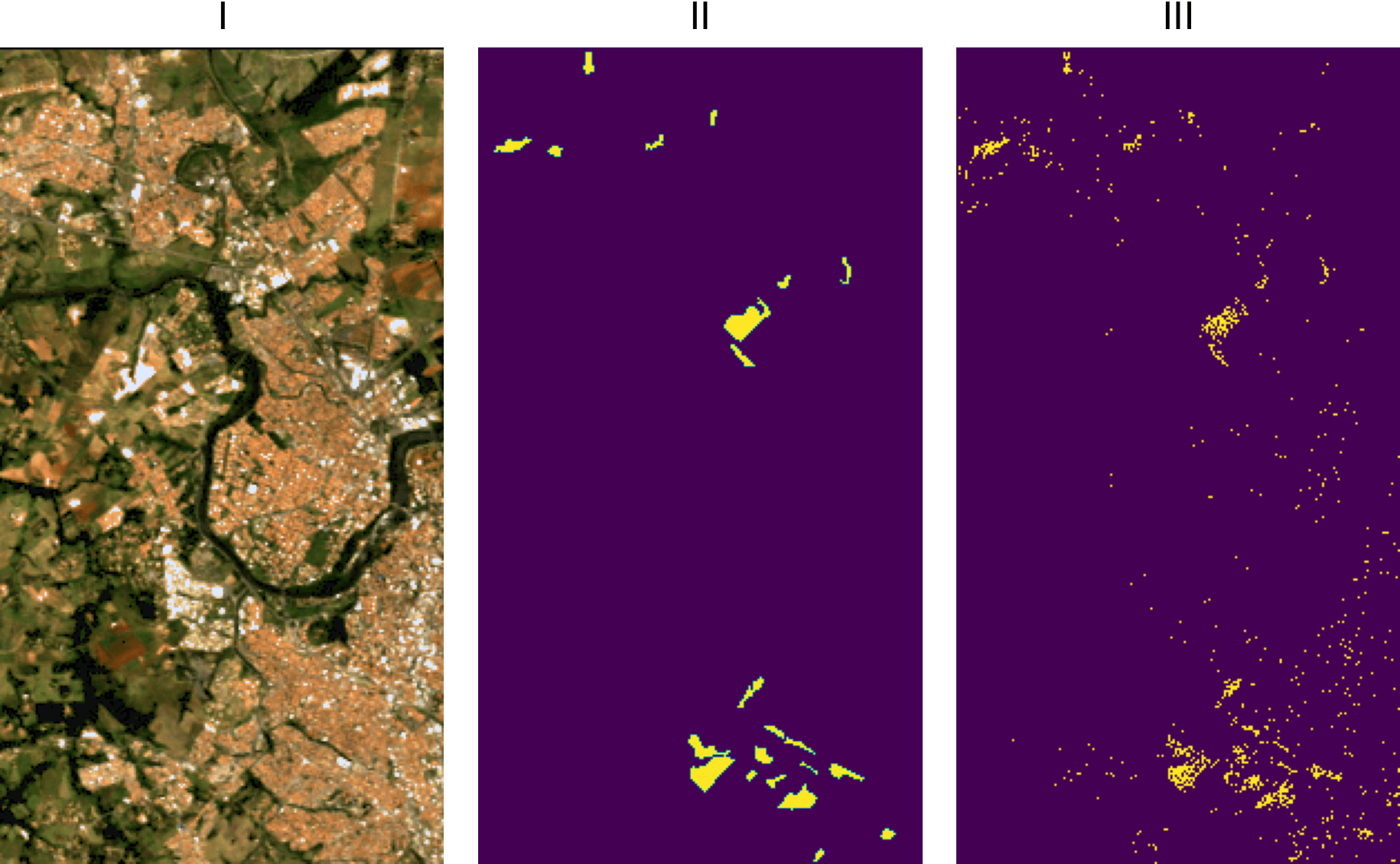}\caption{Results for Piracicaba, SP (3538709)}\end{figure}

\begin{figure}\centering\includegraphics[width=1\linewidth]{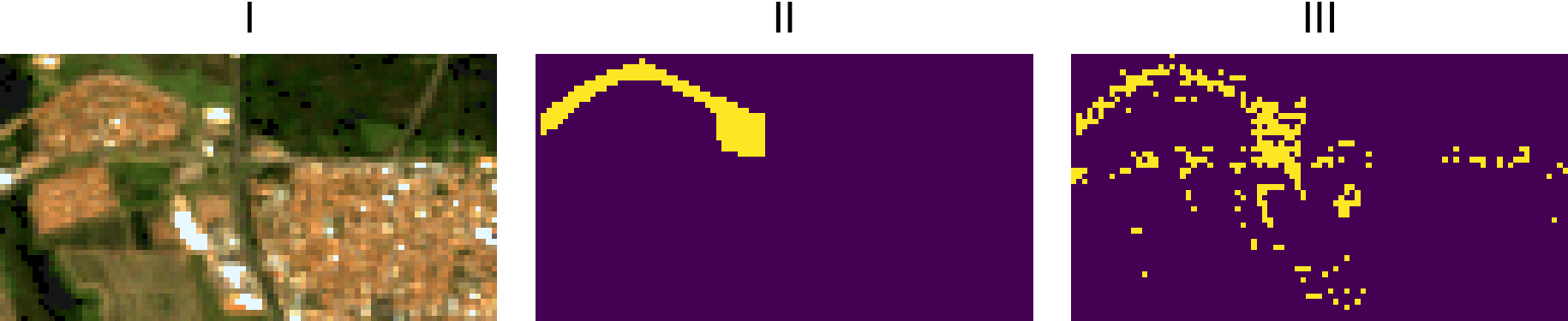}\caption{Results for Porto Ferreira, SP (3540705)}\end{figure}

\begin{figure}\centering\includegraphics[width=1\linewidth]{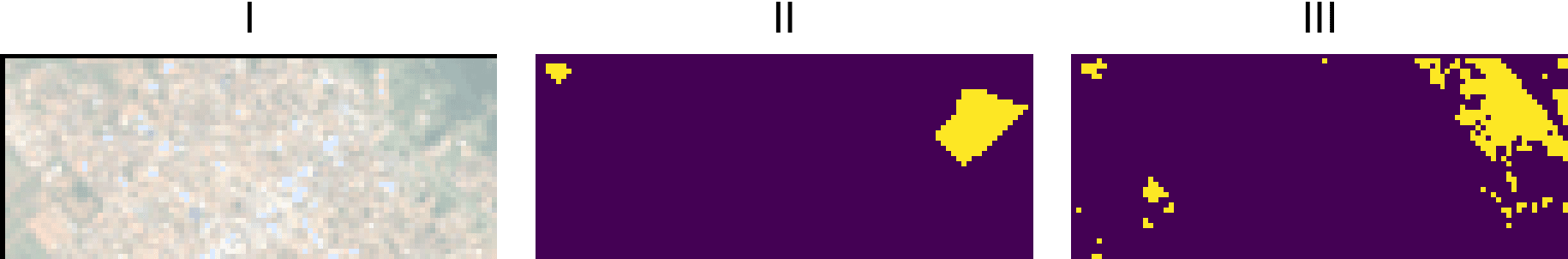}\caption{Results for Presidente Epitácio, SP (3541307)}\end{figure}

\begin{figure}\centering\includegraphics[width=1\linewidth]{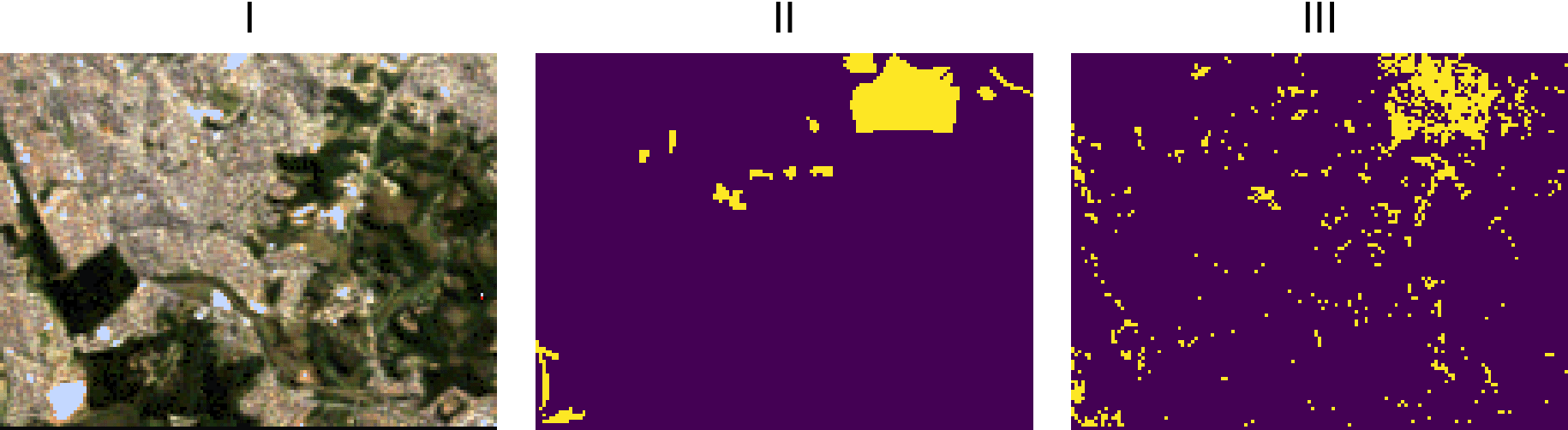}\caption{Results for Ribeirão Pires, SP (3543303)}\end{figure}

\begin{figure}\centering\includegraphics[width=1\linewidth]{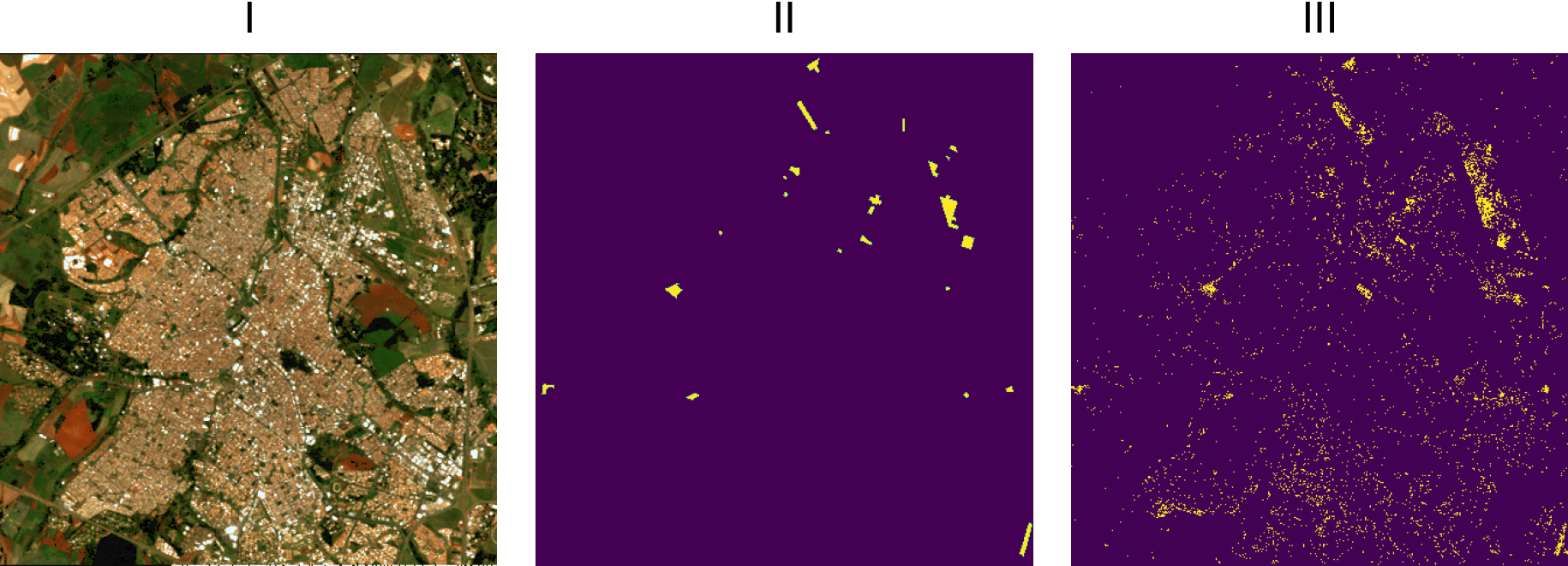}\caption{Results for Ribeirão Preto, SP (3543402)}\end{figure}

\begin{figure}\centering\includegraphics[width=1\linewidth]{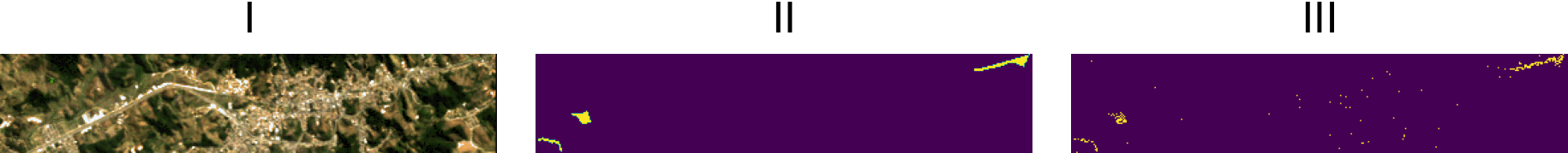}\caption{Results for Rio Bonito, RJ (3304300)}\end{figure}

\begin{figure}\centering\includegraphics[width=1\linewidth]{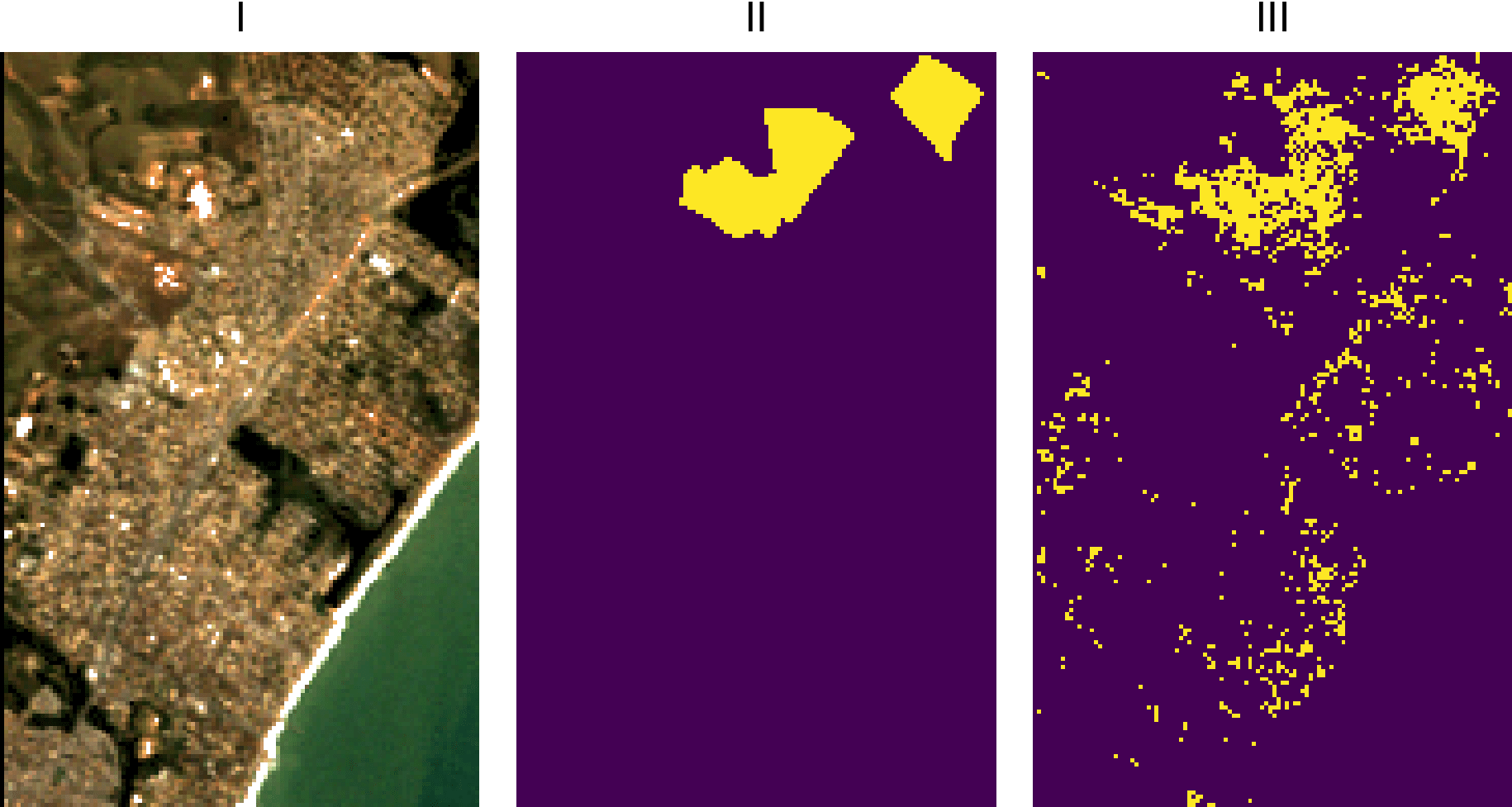}\caption{Results for Rio Das Ostras, RJ (3304524)}\end{figure}

\begin{figure}\centering\includegraphics[width=1\linewidth]{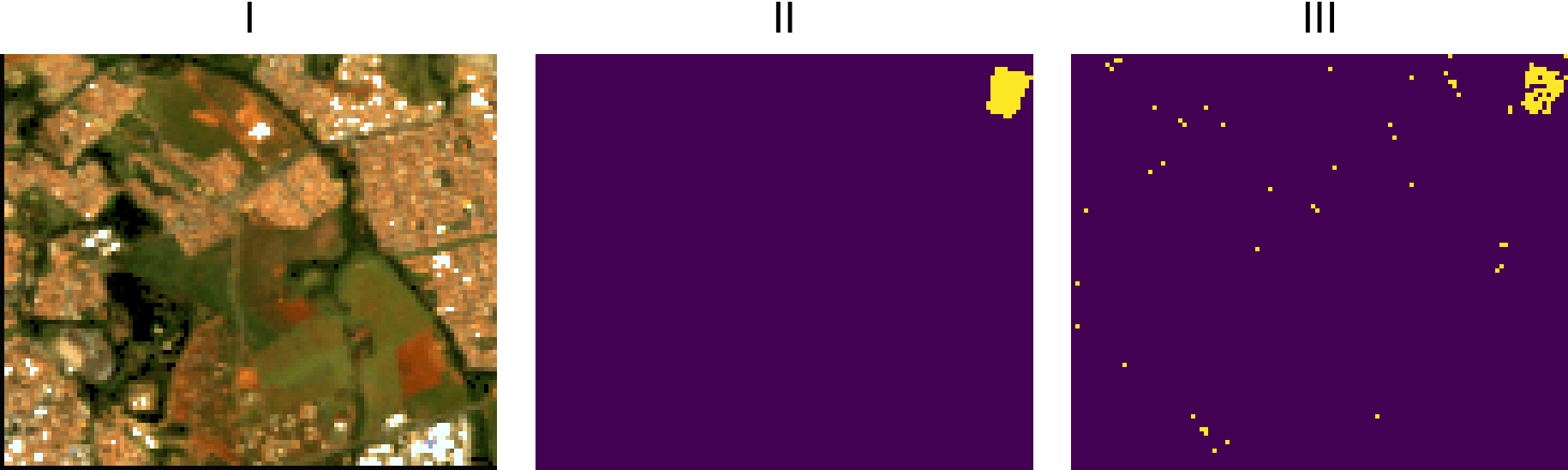}\caption{Results for Santa Bárbara D'Oeste, SP (3545803)}\end{figure}

\begin{figure}\centering\includegraphics[width=1\linewidth]{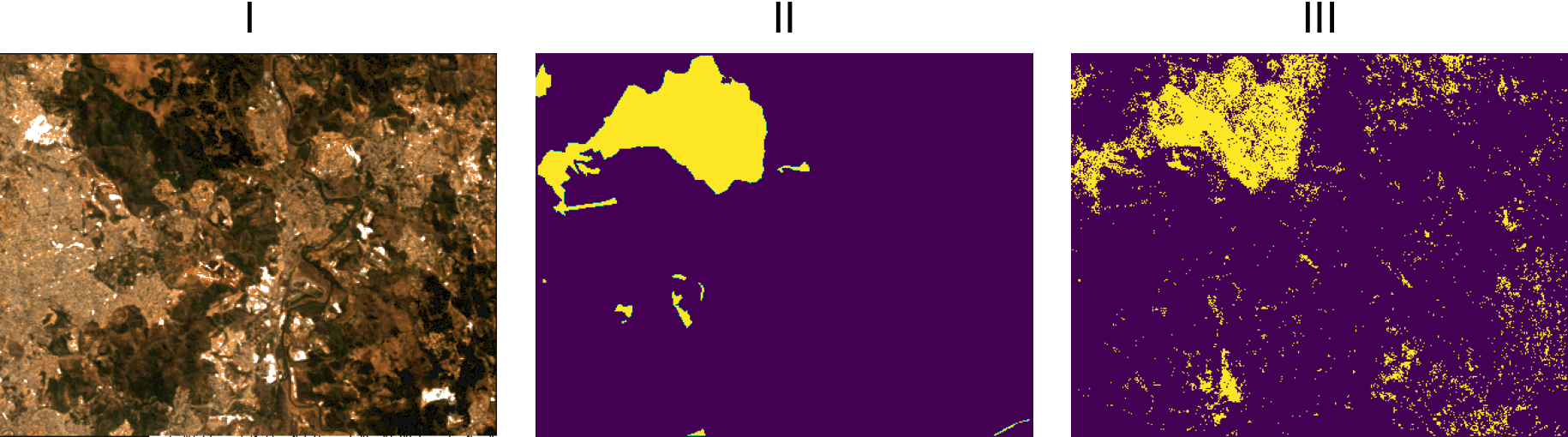}\caption{Results for Santa Luzia, MG (3157807)}\end{figure}

\begin{figure}\centering\includegraphics[width=1\linewidth]{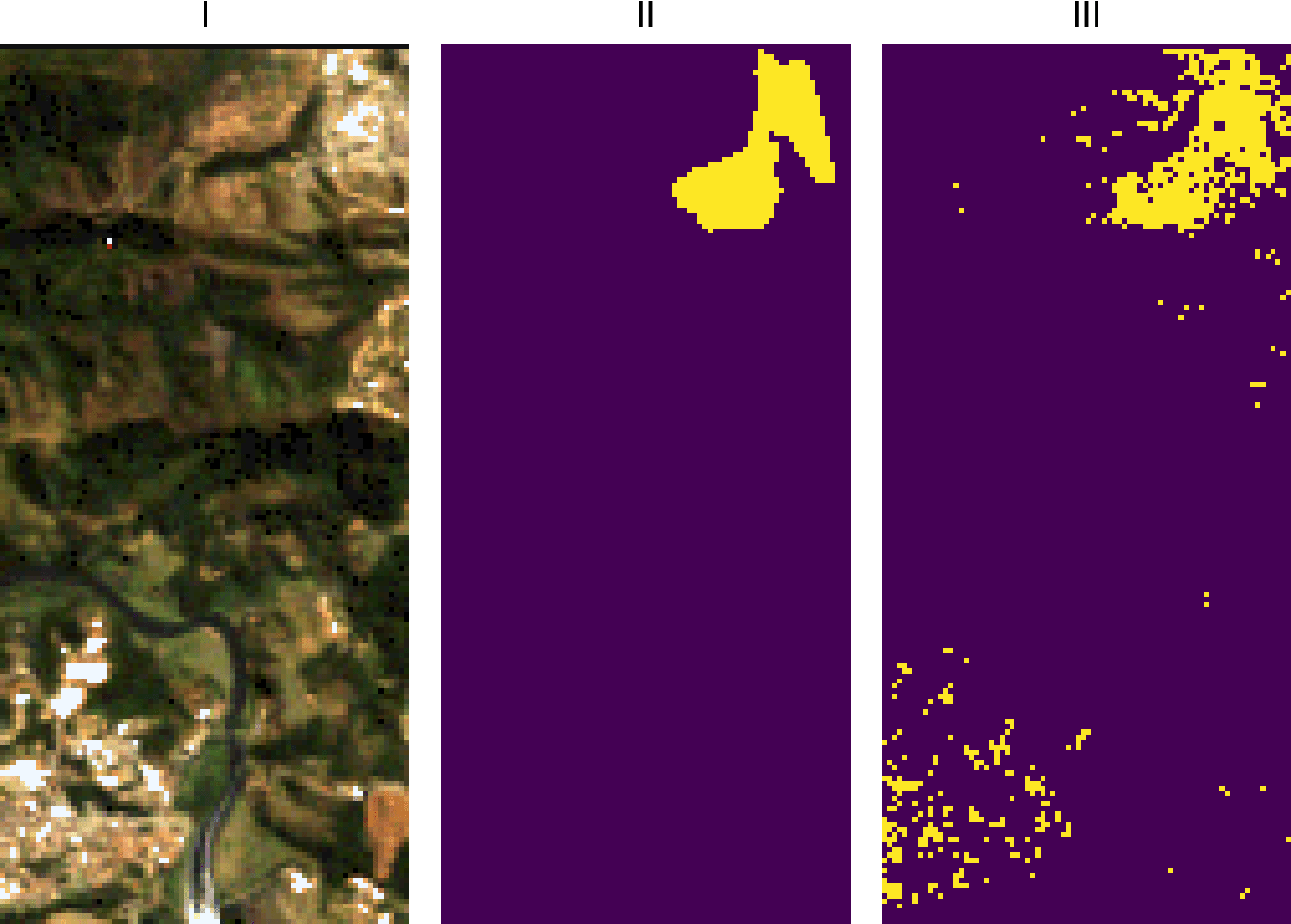}\caption{Results for Santana De Parnaíba, SP (3547304)}\end{figure}

\begin{figure}\centering\includegraphics[width=1\linewidth]{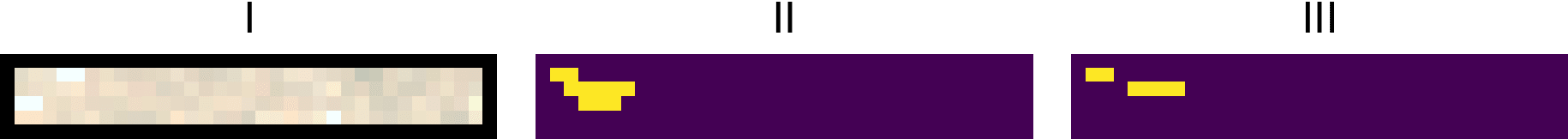}\caption{Results for Severínia, SP (3551900)}\end{figure}

\begin{figure}\centering\includegraphics[width=1\linewidth]{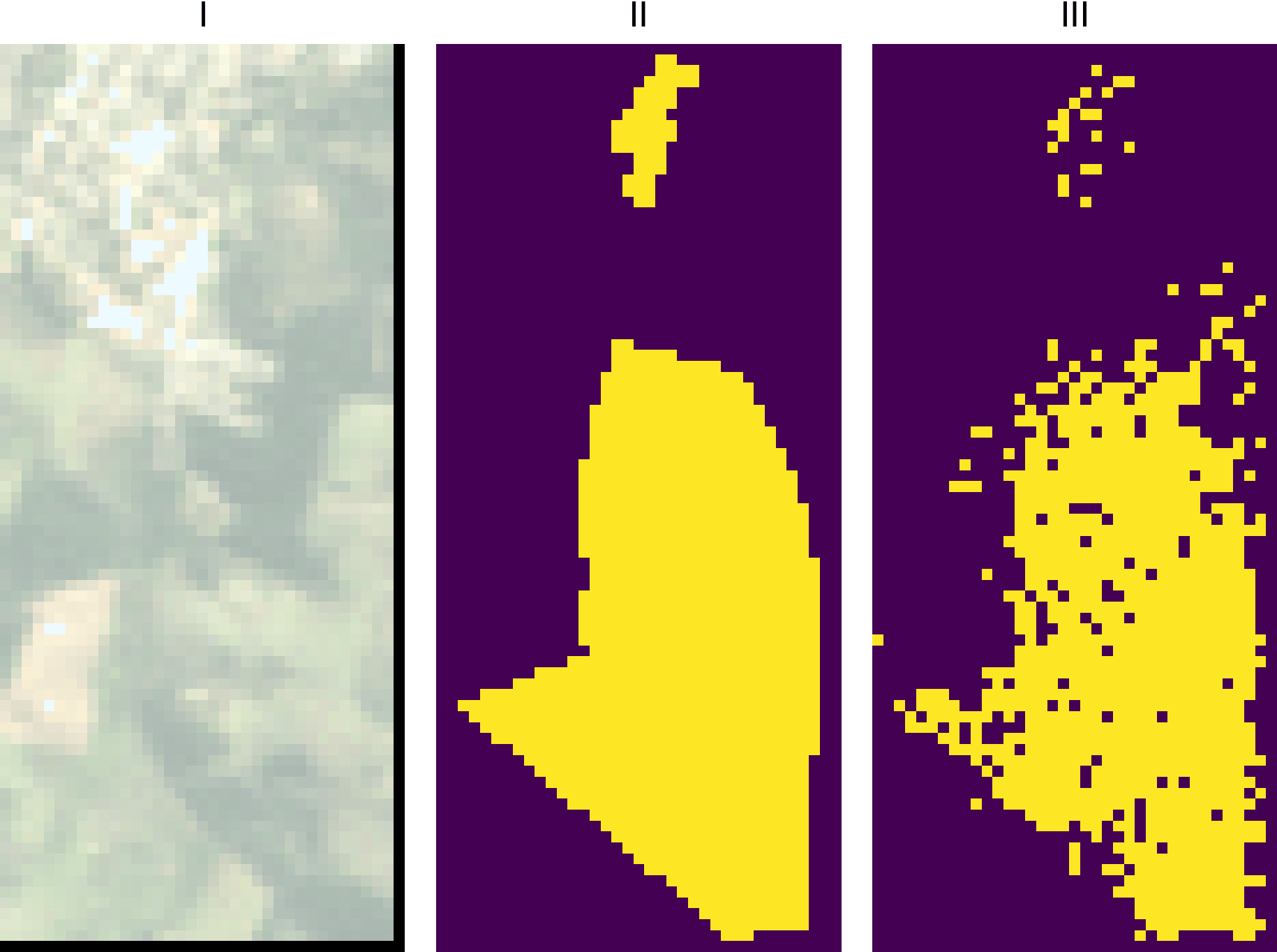}\caption{Results for Silva Jardim, RJ (3305604)}\end{figure}

\begin{figure}\centering\includegraphics[width=1\linewidth]{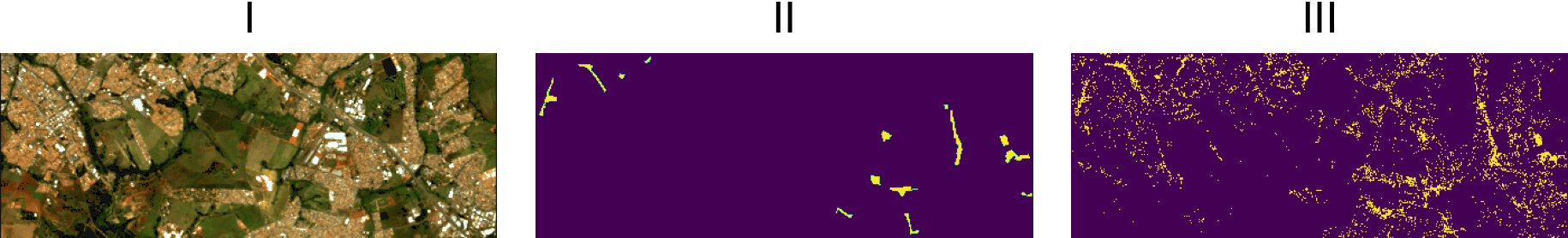}\caption{Results for Sumaré, SP (3552403)}\end{figure}

\begin{figure}\centering\includegraphics[width=1\linewidth]{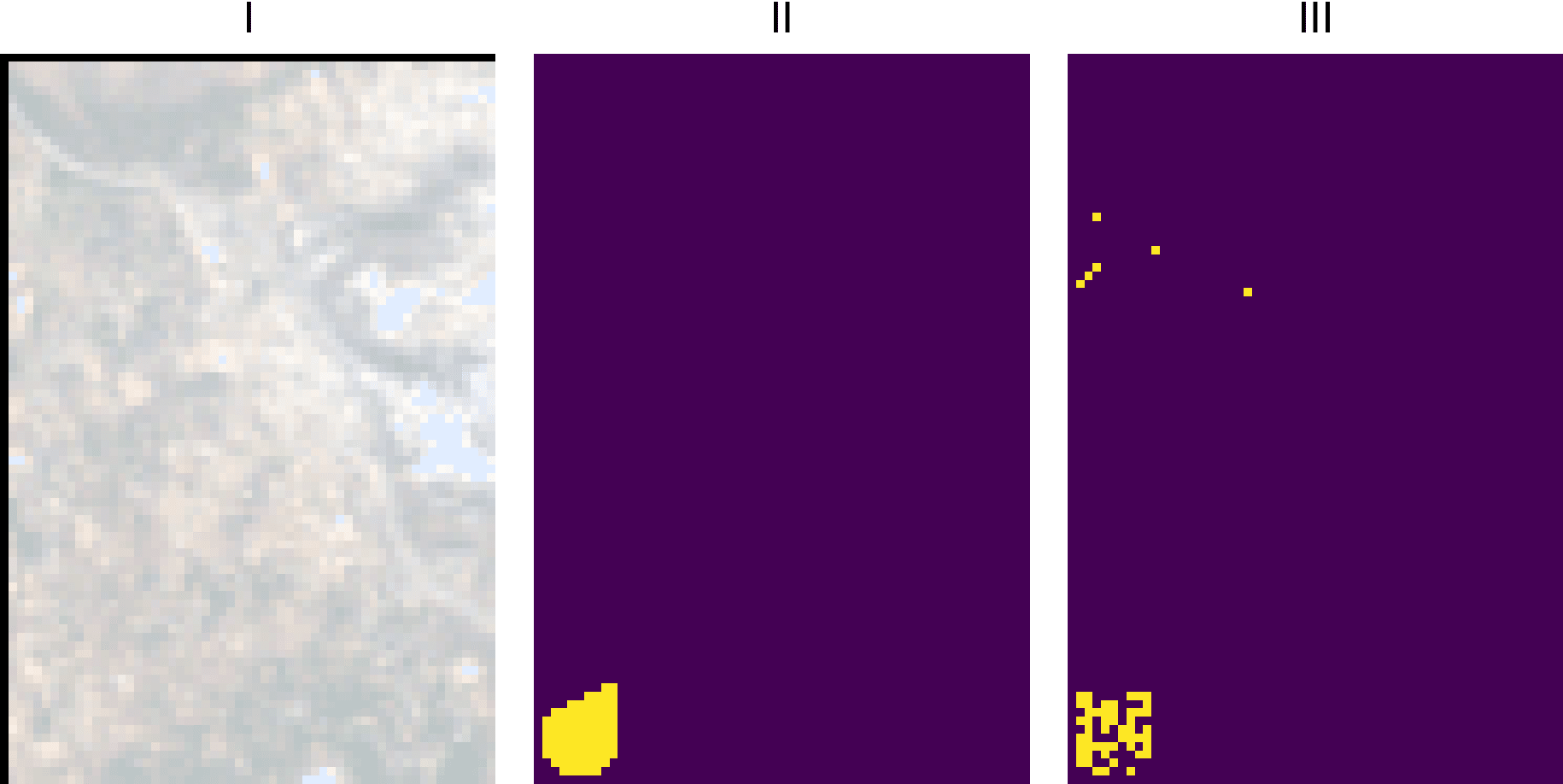}\caption{Results for São José Da Lapa, MG (3162955)}\end{figure}

\begin{figure}\centering\includegraphics[width=1\linewidth]{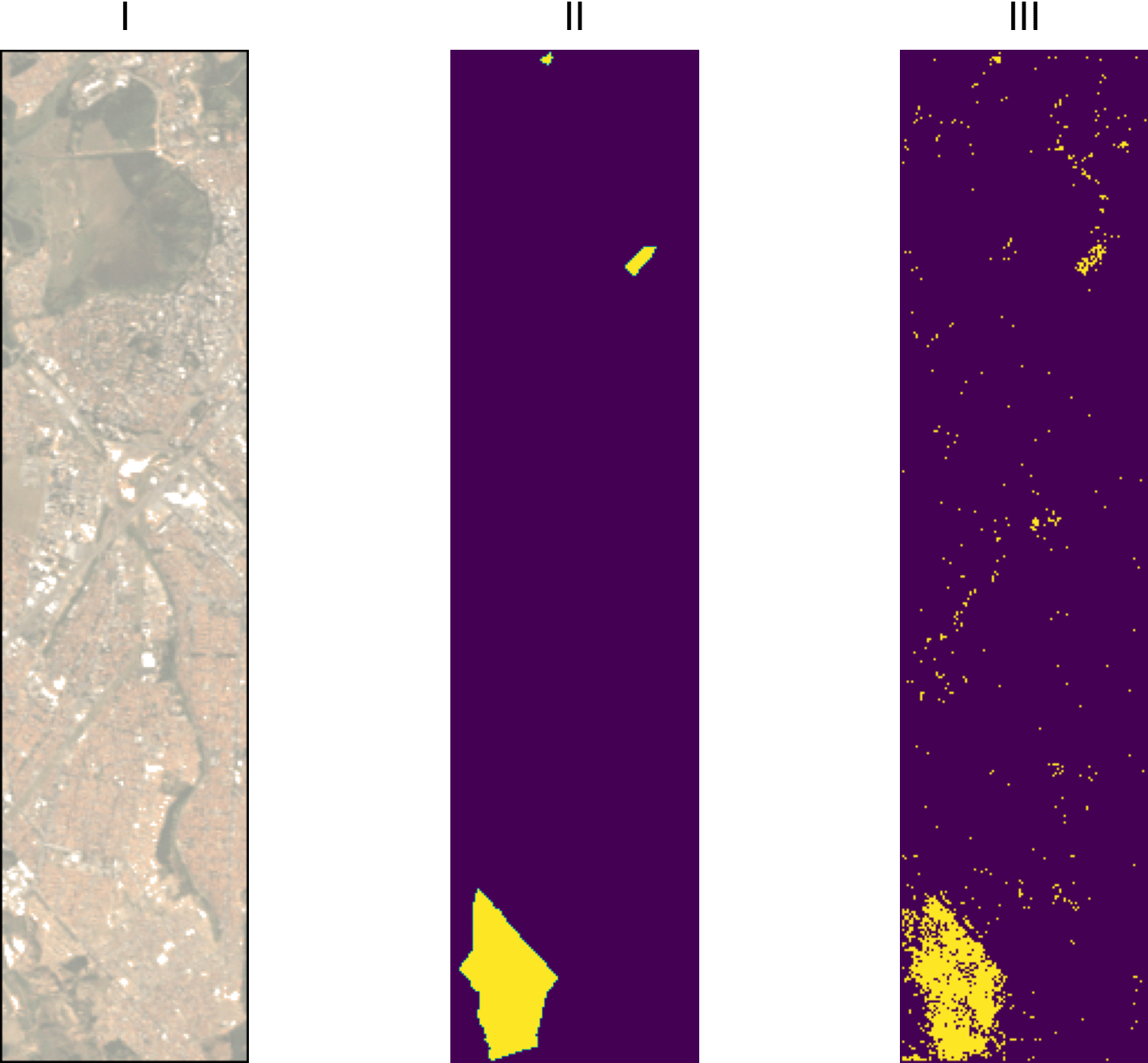}\caption{Results for São José Dos Campos, SP (3549904)}\end{figure}

\begin{figure}\centering\includegraphics[width=1\linewidth]{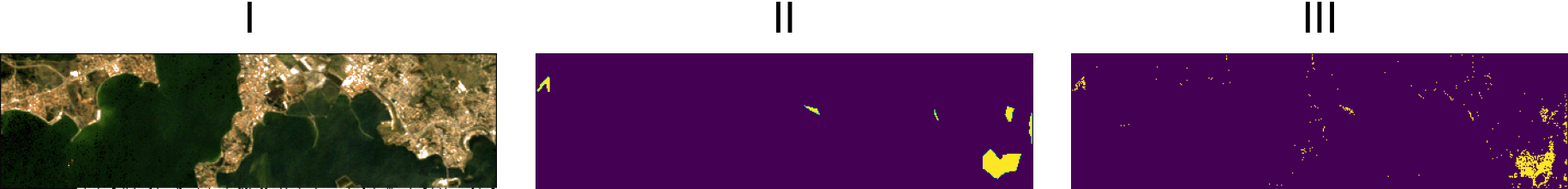}\caption{Results for São Pedro Da Aldeia, RJ (3305208)}\end{figure}

\begin{figure}\centering\includegraphics[width=1\linewidth]{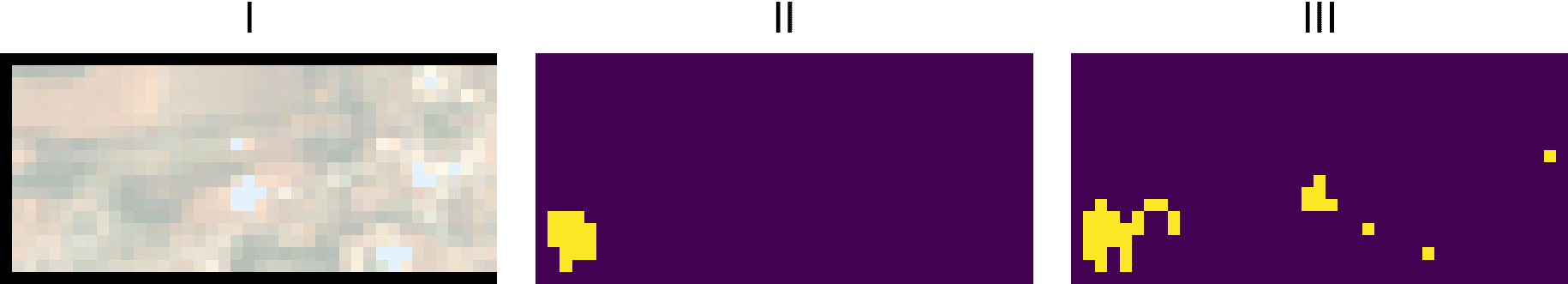}\caption{Results for Tabatinga, SP (3552700)}\end{figure}

\begin{figure}\centering\includegraphics[width=1\linewidth]{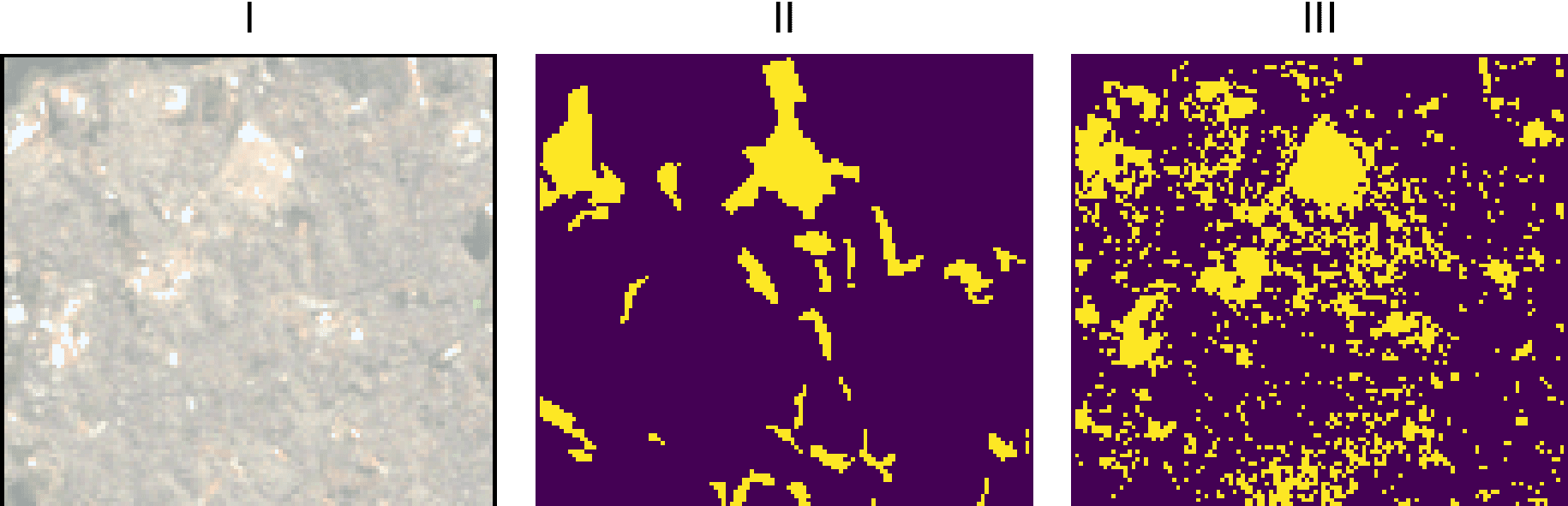}\caption{Results for Taboão Da Serra, SP (3552809)}\end{figure}

\begin{figure}\centering\includegraphics[width=1\linewidth]{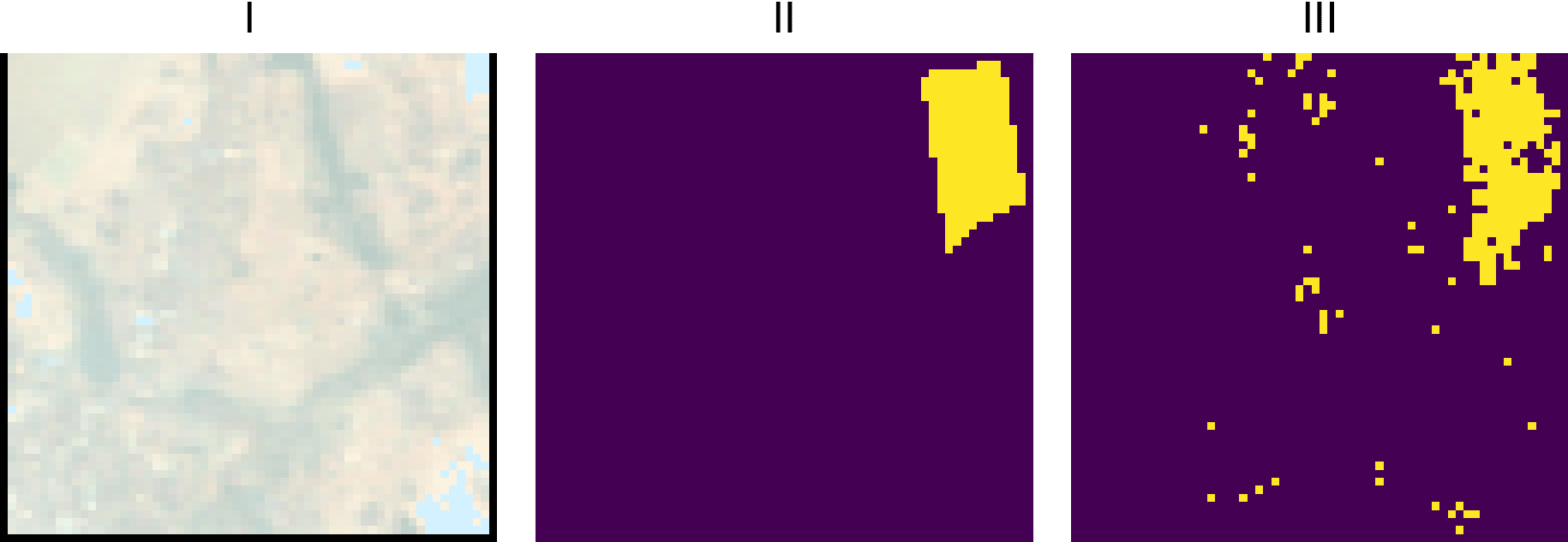}\caption{Results for Tanabi, SP (3553401)}\end{figure}

\begin{figure}\centering\includegraphics[width=1\linewidth]{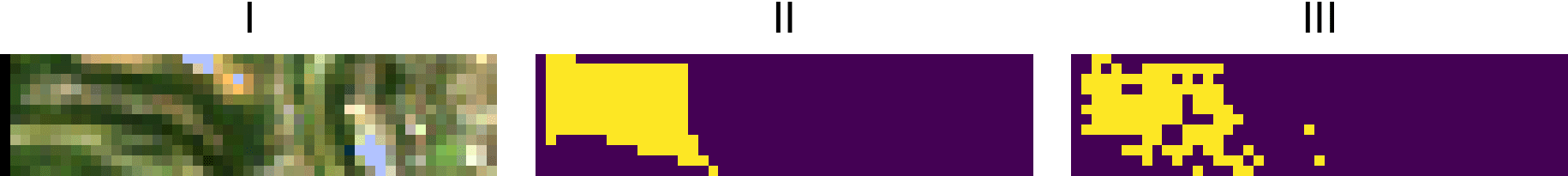}\caption{Results for Tangará, SC (4217907)}\end{figure}

\begin{figure}\centering\includegraphics[width=1\linewidth]{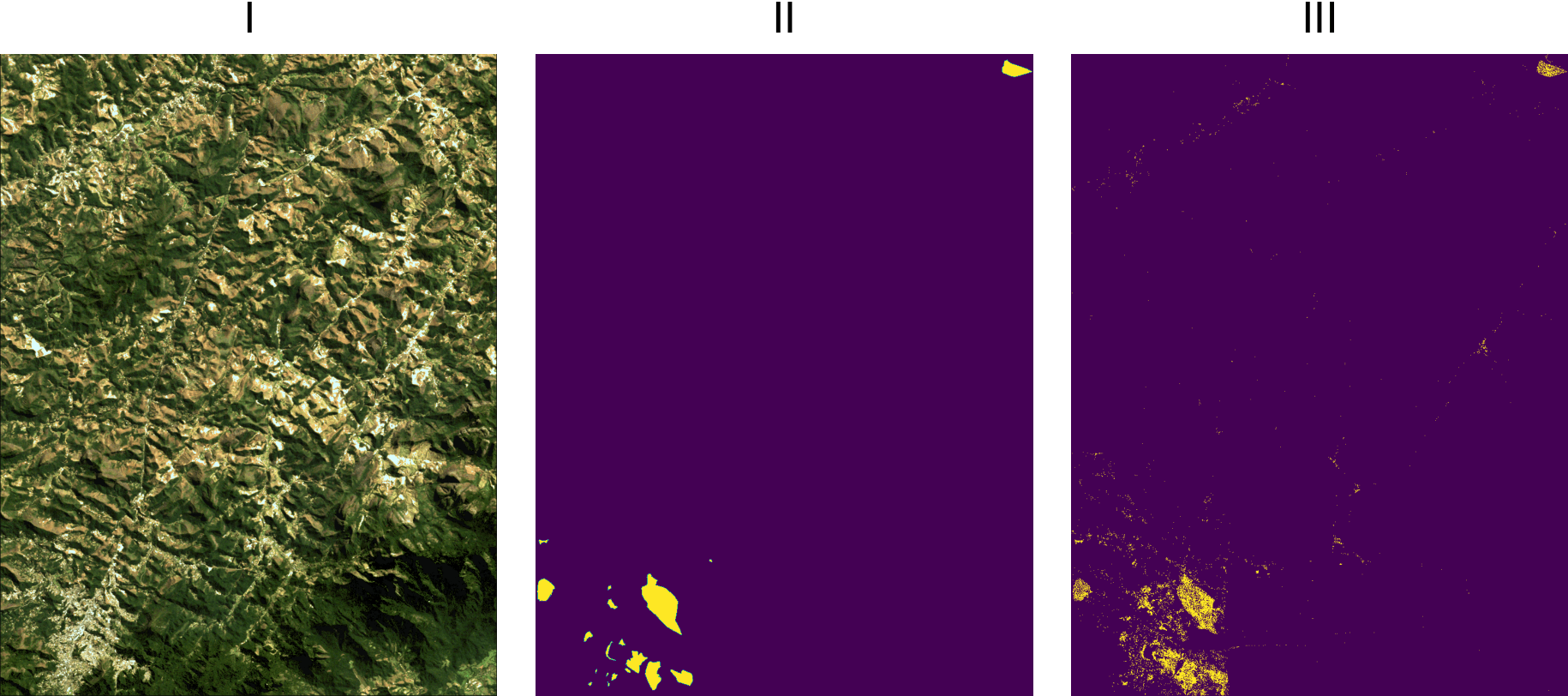}\caption{Results for Teresópolis, RJ (3305802)}\end{figure}

\begin{figure}\centering\includegraphics[width=1\linewidth]{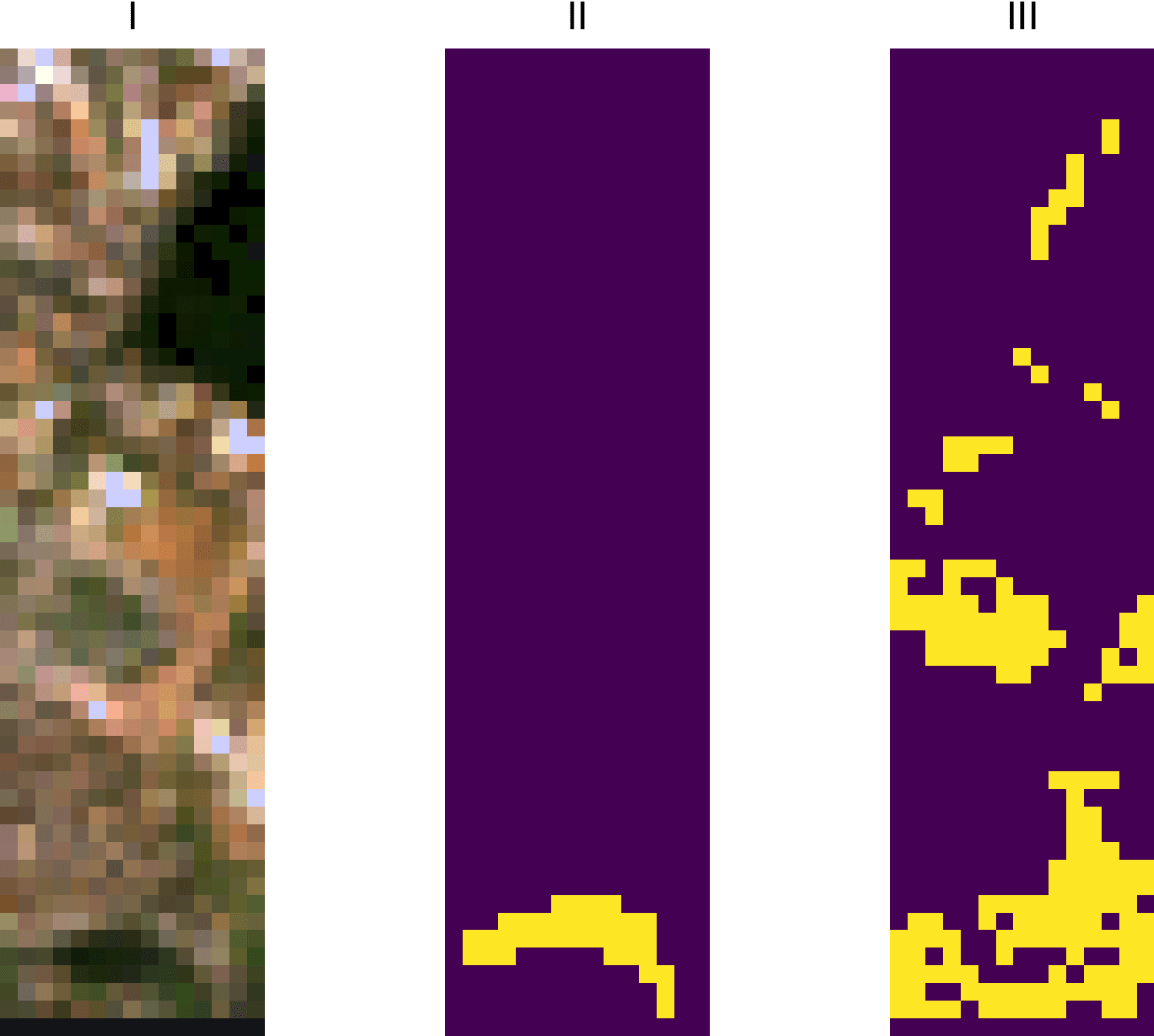}\caption{Results for Umuarama, PR (4128104)}\end{figure}

\begin{figure}\centering\includegraphics[width=1\linewidth]{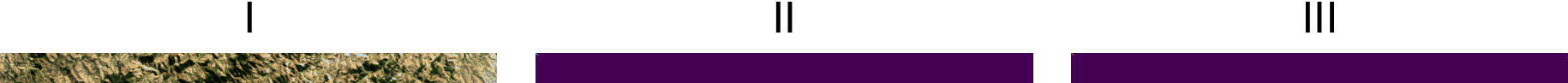}\caption{Results for Valença, RJ (3306107)}\end{figure}

\begin{figure}\centering\includegraphics[width=1\linewidth]{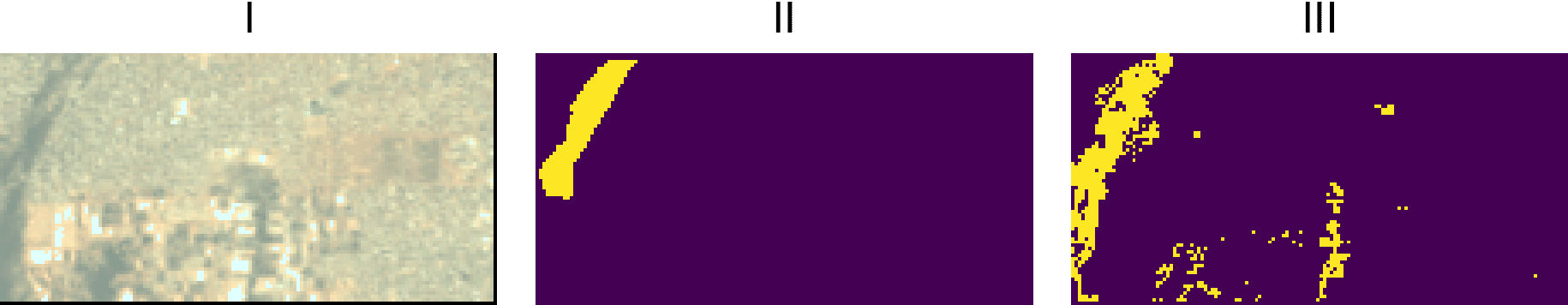}\caption{Results for Valparaíso De Goiás, GO (5221858)}\end{figure}

\begin{figure}\centering\includegraphics[width=1\linewidth]{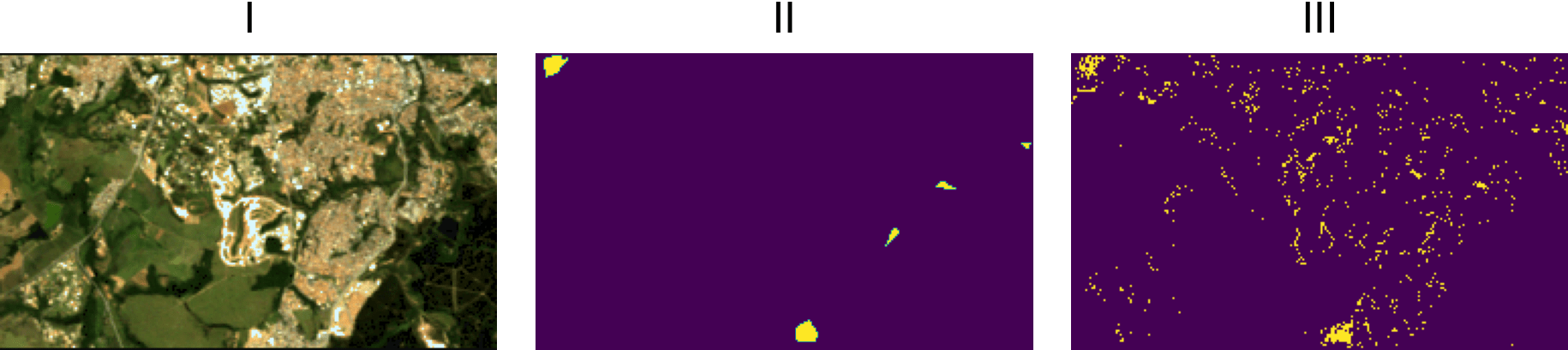}\caption{Results for Votorantim, SP (3557006)}\end{figure}

\begin{figure}\centering\includegraphics[width=1\linewidth]{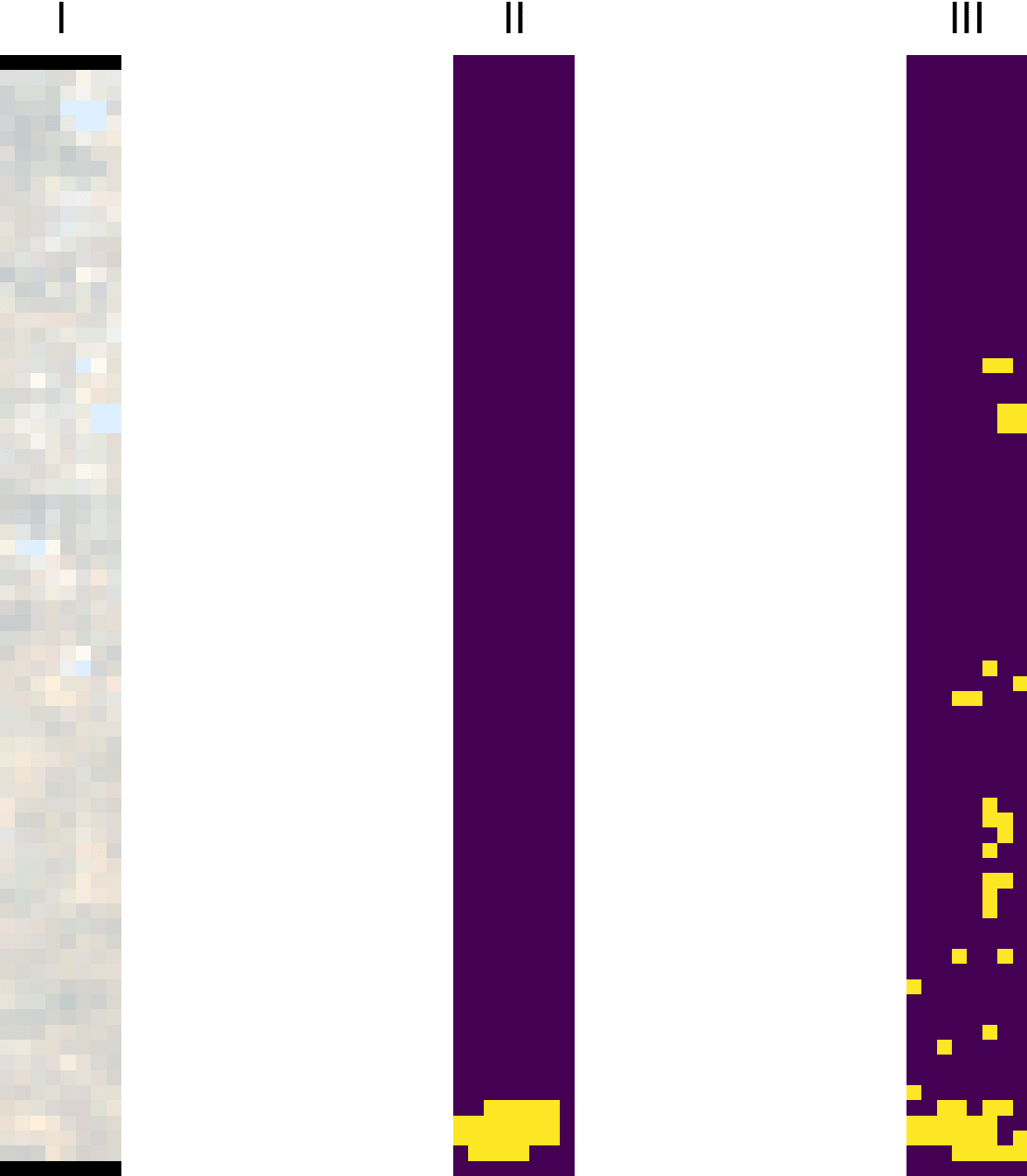}\caption{Results for Votuporanga, SP (3557105)}\end{figure}

\begin{figure}\centering\includegraphics[width=1\linewidth]{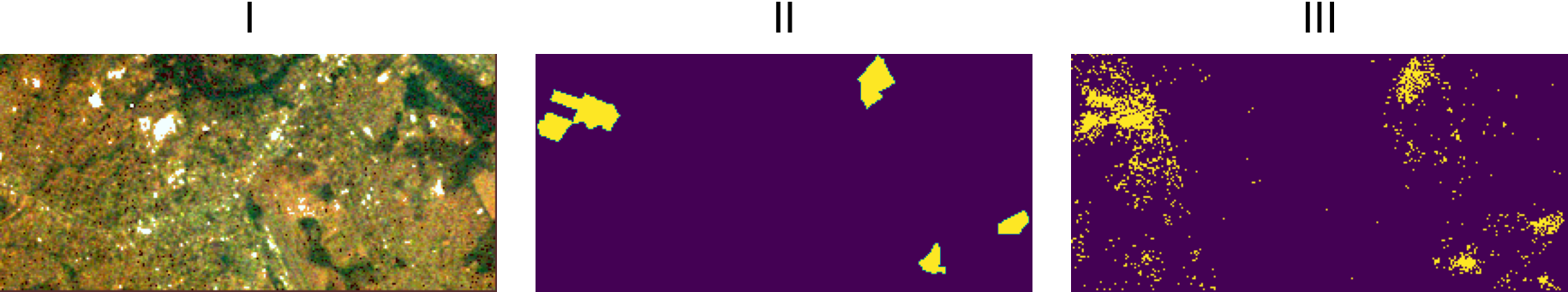}\caption{Results for Várzea Grande, MT (5108402)}\end{figure}

\begin{figure}\centering\includegraphics[width=1\linewidth]{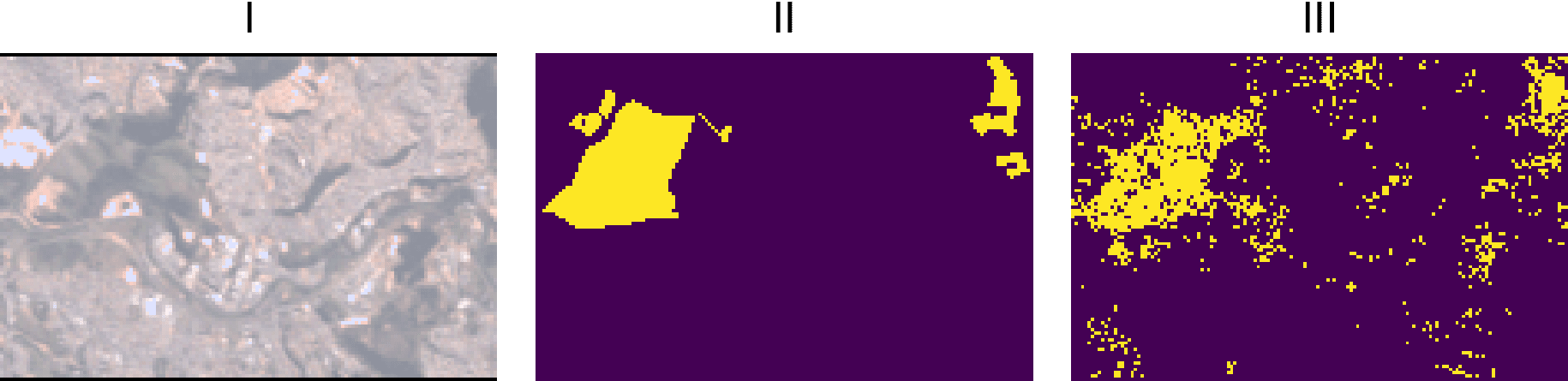}\caption{Results for Várzea Paulista, SP (3556503)}\end{figure}

\chapter{Appendix II}
\label{Appendix2}

This appendix contains the complete results obtained in Chapter \ref{chap:population} for each of the 1,703 polygons in the metropolitan region of São Paulo, Brazil.

\begin{longtable}[c]{ccccc}
\begin{tabular}[c]{@{}c@{}}Slum \\ Code \\ (CodAGSN)\end{tabular} &
  \begin{tabular}[c]{@{}c@{}}Municipality \\ Code\\ (CD\_GEOCODM)\end{tabular} &
  \begin{tabular}[c]{@{}c@{}}Population\\ (Pop\_EmAGSN)\end{tabular} &
  \begin{tabular}[c]{@{}c@{}}Estimated\\ Population\\ WorldPop\end{tabular} &
  \begin{tabular}[c]{@{}c@{}}Estimated\\ Population\\ LandScan\end{tabular} \\
\endhead
35164080001 & 3516408 & 257   & 302   & 3319  \\
35164080002 & 3516408 & 3031  & 3008  & -     \\
35164080004 & 3516408 & 316   & 316   & -     \\
35164080005 & 3516408 & 688   & 551   & -     \\
35164080006 & 3516408 & 1385  & 1385  & 1244  \\
35164080009 & 3516408 & 234   & 234   & -     \\
35164080010 & 3516408 & 238   & 83    & -     \\
35164080011 & 3516408 & 754   & 819   & -     \\
35164080012 & 3516408 & 750   & 802   & -     \\
35164080013 & 3516408 & 176   & 176   & -     \\
35164080014 & 3516408 & 380   & 380   & -     \\
35164080015 & 3516408 & 226   & 4     & -     \\
35164080017 & 3516408 & 399   & 399   & -     \\
35164080018 & 3516408 & 492   & 541   & -     \\
35503080944 & 3550308 & 1092  & 1118  & -     \\
35503081062 & 3550308 & 520   & 520   & -     \\
35503081063 & 3550308 & 454   & 454   & -     \\
35503080086 & 3550308 & 970   & 493   & -     \\
35503080805 & 3550308 & 359   & 359   & -     \\
35503080806 & 3550308 & 382   & -     & -     \\
35503080807 & 3550308 & 381   & 381   & -     \\
35503080138 & 3550308 & 445   & 231   & -     \\
35503080180 & 3550308 & 709   & 709   & -     \\
35503080234 & 3550308 & 1929  & 2476  & -     \\
35503080821 & 3550308 & 1751  & 182   & -     \\
35503080218 & 3550308 & 1946  & 2491  & -     \\
35503080808 & 3550308 & 822   & 822   & -     \\
35503080200 & 3550308 & 928   & 928   & -     \\
35503080885 & 3550308 & 1820  & 1820  & -     \\
35503081189 & 3550308 & 761   & 203   & -     \\
35503081190 & 3550308 & 356   & 356   & -     \\
35503081191 & 3550308 & 714   & 714   & -     \\
35503081192 & 3550308 & 388   & 388   & -     \\
35503081193 & 3550308 & 528   & -     & -     \\
35503080068 & 3550308 & 781   & 1104  & -     \\
35503080802 & 3550308 & 988   & 1007  & -     \\
35503080095 & 3550308 & 1790  & 1811  & -     \\
35503080803 & 3550308 & 422   & 319   & -     \\
35503081167 & 3550308 & 368   & 368   & -     \\
35503081168 & 3550308 & 351   & 351   & -     \\
35503080145 & 3550308 & 1519  & 1712  & -     \\
35503080122 & 3550308 & 1915  & 1639  & 6252  \\
35503081219 & 3550308 & 543   & 543   & -     \\
35503081220 & 3550308 & 321   & 321   & -     \\
35503081221 & 3550308 & 65    & 65    & -     \\
35503081223 & 3550308 & 138   & -     & -     \\
35503080658 & 3550308 & 681   & 681   & 1867  \\
35503080657 & 3550308 & 2328  & 2186  & -     \\
35503081257 & 3550308 & 6606  & 6360  & 6209  \\
35503080659 & 3550308 & 1892  & 1533  & -     \\
35503080654 & 3550308 & 2394  & 2320  & -     \\
35503080408 & 3550308 & 2979  & 2979  & -     \\
35503080746 & 3550308 & 6283  & 6289  & -     \\
35503080531 & 3550308 & 360   & 360   & -     \\
35503080241 & 3550308 & 1325  & 1325  & -     \\
35503080533 & 3550308 & 3516  & 3516  & -     \\
35503080171 & 3550308 & 2091  & 1305  & -     \\
35503080647 & 3550308 & 863   & 1403  & -     \\
35503080653 & 3550308 & 1132  & 1192  & -     \\
35503080268 & 3550308 & 478   & 478   & -     \\
35503080226 & 3550308 & 623   & 623   & -     \\
35503080255 & 3550308 & 690   & 690   & -     \\
35503081361 & 3550308 & 913   & 1618  & -     \\
35503080474 & 3550308 & 2010  & 2083  & -     \\
35503080388 & 3550308 & 2342  & 1872  & -     \\
35503080191 & 3550308 & 1245  & 1052  & 6210  \\
35503080363 & 3550308 & 795   & 533   & -     \\
35503080280 & 3550308 & 660   & 905   & -     \\
35503080410 & 3550308 & 869   & 869   & -     \\
35503080438 & 3550308 & 2229  & 2574  & -     \\
35503080359 & 3550308 & 337   & 337   & -     \\
35057080029 & 3505708 & 663   & 669   & -     \\
35057080005 & 3505708 & 661   & 406   & -     \\
35057080032 & 3505708 & 189   & 12    & -     \\
35057080033 & 3505708 & 311   & 311   & -     \\
35057080034 & 3505708 & 234   & -     & -     \\
35057080035 & 3505708 & 515   & 676   & -     \\
35090070002 & 3509007 & 677   & 699   & -     \\
35090070003 & 3509007 & 165   & 171   & -     \\
35090070004 & 3509007 & 189   & -     & -     \\
35090070005 & 3509007 & 563   & -     & -     \\
35090070006 & 3509007 & 479   & 479   & -     \\
35090070007 & 3509007 & 413   & 413   & -     \\
35092050006 & 3509205 & 1323  & 1323  & -     \\
35092050001 & 3509205 & 1102  & 1113  & -     \\
35092050004 & 3509205 & 447   & 500   & -     \\
35106090037 & 3510609 & 311   & 311   & -     \\
35106090012 & 3510609 & 188   & 663   & -     \\
35106090045 & 3510609 & 2222  & 2022  & -     \\
35106090049 & 3510609 & 460   & -     & -     \\
35106090065 & 3510609 & 1285  & 1285  & -     \\
35106090027 & 3510609 & 623   & 751   & -     \\
35106090051 & 3510609 & 686   & 686   & -     \\
35106090058 & 3510609 & 406   & 349   & -     \\
35106090044 & 3510609 & 1610  & 1505  & -     \\
35106090001 & 3510609 & 1590  & 1075  & -     \\
35106090033 & 3510609 & 1636  & 1510  & -     \\
35106090029 & 3510609 & 153   & 153   & -     \\
35106090035 & 3510609 & 212   & 330   & -     \\
35106090039 & 3510609 & 697   & 697   & -     \\
35106090030 & 3510609 & 1205  & 1822  & -     \\
35106090063 & 3510609 & 2163  & 1509  & -     \\
35106090067 & 3510609 & 2203  & 1488  & -     \\
35106090048 & 3510609 & 2321  & 2667  & -     \\
35106090038 & 3510609 & 425   & -     & -     \\
35106090006 & 3510609 & 404   & 340   & -     \\
35106090066 & 3510609 & 945   & 945   & -     \\
35106090042 & 3510609 & 882   & 882   & -     \\
35106090061 & 3510609 & 390   & 390   & -     \\
35106090009 & 3510609 & 2183  & 2076  & -     \\
35106090010 & 3510609 & 956   & 956   & -     \\
35106090002 & 3510609 & 510   & 649   & -     \\
35106090052 & 3510609 & 1326  & 1115  & -     \\
35106090047 & 3510609 & 1327  & 1002  & -     \\
35130090002 & 3513009 & 527   & 267   & -     \\
35130090001 & 3513009 & 667   & 792   & 2818  \\
35130090003 & 3513009 & 256   & 91    & -     \\
35138010011 & 3513801 & 345   & -     & -     \\
35138010082 & 3513801 & 355   & 429   & -     \\
35138010178 & 3513801 & 885   & -     & -     \\
35138010012 & 3513801 & 352   & 352   & -     \\
35138010013 & 3513801 & 649   & 649   & 9457  \\
35138010014 & 3513801 & 580   & 580   & -     \\
35138010008 & 3513801 & 302   & 302   & -     \\
35138010010 & 3513801 & 576   & 576   & -     \\
35138010006 & 3513801 & 456   & 456   & -     \\
35138010179 & 3513801 & 665   & 895   & -     \\
35138010005 & 3513801 & 352   & 352   & -     \\
35138010022 & 3513801 & 627   & 143   & -     \\
35138010180 & 3513801 & 360   & 479   & -     \\
35138010021 & 3513801 & 753   & 753   & -     \\
35138010181 & 3513801 & 1430  & 1430  & -     \\
35138010156 & 3513801 & 1192  & 1192  & -     \\
35138010152 & 3513801 & 1392  & 1455  & -     \\
35138010015 & 3513801 & 831   & 831   & -     \\
35138010029 & 3513801 & 400   & -     & -     \\
35138010027 & 3513801 & 402   & 820   & -     \\
35138010028 & 3513801 & 273   & 273   & -     \\
35138010026 & 3513801 & 276   & 152   & -     \\
35138010024 & 3513801 & 2075  & 2397  & -     \\
35138010025 & 3513801 & 438   & 438   & -     \\
35138010023 & 3513801 & 1365  & 1007  & -     \\
35138010032 & 3513801 & 1075  & 1291  & -     \\
35138010030 & 3513801 & 1448  & 1448  & -     \\
35138010034 & 3513801 & 283   & -     & -     \\
35138010151 & 3513801 & 683   & 683   & -     \\
35138010035 & 3513801 & 831   & 417   & -     \\
35138010039 & 3513801 & 1402  & 1402  & -     \\
35138010183 & 3513801 & 1193  & 1242  & -     \\
35138010037 & 3513801 & 765   & 986   & -     \\
35138010201 & 3513801 & 236   & 195   & -     \\
35138010166 & 3513801 & 10836 & 9048  & -     \\
35138010041 & 3513801 & 834   & 1022  & -     \\
35138010053 & 3513801 & 527   & 527   & -     \\
35138010185 & 3513801 & 1200  & 1054  & -     \\
35138010052 & 3513801 & 1505  & 1651  & -     \\
35138010186 & 3513801 & 761   & 991   & -     \\
35138010049 & 3513801 & 588   & 588   & -     \\
35138010002 & 3513801 & 538   & -     & -     \\
35138010055 & 3513801 & 275   & -     & -     \\
35138010054 & 3513801 & 4474  & 4474  & 7096  \\
35138010187 & 3513801 & 529   & 529   & -     \\
35138010046 & 3513801 & 246   & 99    & -     \\
35138010048 & 3513801 & 425   & 248   & -     \\
35138010056 & 3513801 & 208   & 442   & -     \\
35138010159 & 3513801 & 1889  & 1926  & -     \\
35138010188 & 3513801 & 1895  & 1586  & -     \\
35138010158 & 3513801 & 1683  & 2296  & -     \\
35138010077 & 3513801 & 705   & 705   & -     \\
35138010160 & 3513801 & 1828  & 1828  & -     \\
35138010072 & 3513801 & 1699  & 1868  & -     \\
35138010073 & 3513801 & 473   & 473   & -     \\
35138010078 & 3513801 & 827   & 827   & -     \\
35138010067 & 3513801 & 603   & 705   & -     \\
35138010061 & 3513801 & 232   & 242   & -     \\
35138010202 & 3513801 & 169   & -     & -     \\
35138010009 & 3513801 & 364   & 364   & -     \\
35138010147 & 3513801 & 1057  & 838   & -     \\
35138010143 & 3513801 & 379   & 379   & -     \\
35138010145 & 3513801 & 1170  & 1170  & -     \\
35138010140 & 3513801 & 250   & 273   & -     \\
35138010154 & 3513801 & 333   & 333   & -     \\
35138010190 & 3513801 & 640   & 469   & 565   \\
35138010136 & 3513801 & 600   & -     & -     \\
35138010007 & 3513801 & 474   & -     & -     \\
35138010129 & 3513801 & 198   & -     & -     \\
35138010128 & 3513801 & 401   & 478   & -     \\
35138010135 & 3513801 & 2329  & 2480  & -     \\
35138010126 & 3513801 & 1259  & 1259  & -     \\
35138010127 & 3513801 & 1926  & 1678  & -     \\
35138010191 & 3513801 & 1070  & 1070  & -     \\
35138010130 & 3513801 & 277   & 277   & -     \\
35138010114 & 3513801 & 281   & -     & -     \\
35138010117 & 3513801 & 571   & 571   & -     \\
35138010111 & 3513801 & 1328  & 1328  & -     \\
35138010157 & 3513801 & 1724  & 1724  & -     \\
35138010104 & 3513801 & 935   & 935   & -     \\
35138010122 & 3513801 & 445   & 445   & -     \\
35138010101 & 3513801 & 381   & 381   & -     \\
35138010088 & 3513801 & 256   & 283   & -     \\
35138010090 & 3513801 & 240   & 240   & -     \\
35138010093 & 3513801 & 187   & 187   & -     \\
35138010094 & 3513801 & 608   & -     & -     \\
35138010100 & 3513801 & 316   & 316   & -     \\
35138010164 & 3513801 & 433   & 177   & -     \\
35138010165 & 3513801 & 404   & 404   & -     \\
35138010192 & 3513801 & 613   & 411   & -     \\
35138010193 & 3513801 & 1292  & 1292  & -     \\
35138010194 & 3513801 & 748   & 748   & -     \\
35138010170 & 3513801 & 372   & 372   & -     \\
35138010173 & 3513801 & 684   & 1050  & -     \\
35138010195 & 3513801 & 425   & 425   & -     \\
35138010177 & 3513801 & 380   & 380   & -     \\
35138010197 & 3513801 & 262   & 128   & -     \\
35138010198 & 3513801 & 396   & -     & -     \\
35138010199 & 3513801 & 322   & 117   & -     \\
35138010184 & 3513801 & 1165  & 1165  & 368   \\
35138010189 & 3513801 & 253   & 187   & -     \\
35150040033 & 3515004 & 455   & 455   & -     \\
35150040013 & 3515004 & 2142  & 1182  & -     \\
35150040035 & 3515004 & 886   & 886   & -     \\
35150040036 & 3515004 & 735   & 752   & -     \\
35150040012 & 3515004 & 357   & 357   & -     \\
35150040011 & 3515004 & 1422  & 1510  & -     \\
35150040010 & 3515004 & 859   & 327   & -     \\
35150040065 & 3515004 & 905   & 478   & -     \\
35150040051 & 3515004 & 1581  & 2499  & -     \\
35150040017 & 3515004 & 2851  & 2101  & -     \\
35150040034 & 3515004 & 587   & 587   & -     \\
35150040002 & 3515004 & 1289  & 1530  & -     \\
35150040019 & 3515004 & 1962  & 2309  & -     \\
35150040061 & 3515004 & 1066  & 1066  & -     \\
35150040039 & 3515004 & 707   & 707   & -     \\
35150040040 & 3515004 & 1266  & 780   & -     \\
35150040031 & 3515004 & 329   & 329   & -     \\
35150040062 & 3515004 & 430   & 599   & -     \\
35150040026 & 3515004 & 1168  & 970   & -     \\
35150040063 & 3515004 & 464   & 464   & -     \\
35150040041 & 3515004 & 827   & 969   & -     \\
35150040027 & 3515004 & 402   & 842   & -     \\
35150040042 & 3515004 & 284   & 183   & -     \\
35150040023 & 3515004 & 697   & 858   & 3105  \\
35150040001 & 3515004 & 1072  & 1072  & 6215  \\
35150040060 & 3515004 & 693   & 693   & -     \\
35150040048 & 3515004 & 584   & 584   & -     \\
35150040053 & 3515004 & 191   & 191   & -     \\
35150040050 & 3515004 & 775   & 775   & -     \\
35150040066 & 3515004 & 283   & 389   & -     \\
35150040047 & 3515004 & 903   & 903   & -     \\
35150040052 & 3515004 & 954   & 954   & -     \\
35150040049 & 3515004 & 538   & 538   & -     \\
35150040057 & 3515004 & 392   & 484   & -     \\
35150040056 & 3515004 & 283   & 160   & -     \\
35150040046 & 3515004 & 649   & 141   & -     \\
35150040054 & 3515004 & 377   & 377   & -     \\
35150040055 & 3515004 & 249   & 249   & -     \\
35150040045 & 3515004 & 1204  & 1204  & -     \\
35150040059 & 3515004 & 687   & 172   & -     \\
35150040064 & 3515004 & 220   & 705   & -     \\
35150040020 & 3515004 & 214   & 282   & -     \\
35150040058 & 3515004 & 269   & 269   & -     \\
35157070001 & 3515707 & 2416  & 2587  & -     \\
35157070002 & 3515707 & 694   & 526   & -     \\
35157070003 & 3515707 & 639   & 755   & -     \\
35157070004 & 3515707 & 769   & 769   & -     \\
35157070005 & 3515707 & 246   & -     & -     \\
35157070006 & 3515707 & 747   & 788   & -     \\
35157070007 & 3515707 & 299   & 189   & -     \\
35157070008 & 3515707 & 898   & 898   & -     \\
35157070009 & 3515707 & 1229  & 1229  & -     \\
35157070010 & 3515707 & 217   & 274   & -     \\
35157070011 & 3515707 & 342   & 342   & -     \\
35157070012 & 3515707 & 1210  & 1140  & -     \\
35157070013 & 3515707 & 660   & 660   & -     \\
35157070014 & 3515707 & 275   & -     & -     \\
35157070015 & 3515707 & 307   & 307   & -     \\
35157070016 & 3515707 & 108   & -     & -     \\
35157070017 & 3515707 & 574   & 0     & -     \\
35163090001 & 3516309 & 214   & 291   & -     \\
35163090002 & 3516309 & 299   & -     & -     \\
35163090003 & 3516309 & 241   & 75    & -     \\
35163090005 & 3516309 & 155   & 269   & -     \\
35163090007 & 3516309 & 269   & 29    & -     \\
35163090008 & 3516309 & 1626  & 1718  & 1430  \\
35163090014 & 3516309 & 295   & 295   & -     \\
35163090015 & 3516309 & 380   & 496   & -     \\
35163090016 & 3516309 & 349   & 182   & -     \\
35163090017 & 3516309 & 543   & 543   & -     \\
35163090018 & 3516309 & 433   & 485   & -     \\
35163090019 & 3516309 & 191   & 164   & -     \\
35163090020 & 3516309 & 226   & -     & -     \\
35163090022 & 3516309 & 373   & 283   & -     \\
35163090023 & 3516309 & 328   & 328   & -     \\
35163090024 & 3516309 & 269   & 269   & -     \\
35163090025 & 3516309 & 490   & 544   & -     \\
35163090026 & 3516309 & 641   & 641   & -     \\
35163090027 & 3516309 & 265   & 333   & -     \\
35163090028 & 3516309 & 407   & 407   & -     \\
35163090029 & 3516309 & 170   & 277   & -     \\
35163090030 & 3516309 & 377   & 377   & -     \\
35188000013 & 3518800 & 1143  & 1326  & -     \\
35188000101 & 3518800 & 346   & 346   & -     \\
35188000032 & 3518800 & 1768  & 1515  & -     \\
35188000103 & 3518800 & 573   & 280   & -     \\
35188000065 & 3518800 & 979   & 785   & -     \\
35188000030 & 3518800 & 5158  & 5083  & -     \\
35188000122 & 3518800 & 604   & 658   & -     \\
35188000104 & 3518800 & 1188  & 1067  & -     \\
35188000004 & 3518800 & 2564  & 2688  & -     \\
35188000042 & 3518800 & 763   & 935   & -     \\
35188000003 & 3518800 & 216   & 325   & -     \\
35188000105 & 3518800 & 343   & 343   & -     \\
35188000106 & 3518800 & 2041  & 2041  & -     \\
35188000107 & 3518800 & 3819  & 3838  & -     \\
35188000108 & 3518800 & 806   & 988   & -     \\
35188000010 & 3518800 & 537   & 537   & -     \\
35188000045 & 3518800 & 325   & -     & -     \\
35188000014 & 3518800 & 878   & 878   & -     \\
35188000047 & 3518800 & 2427  & 2310  & -     \\
35188000067 & 3518800 & 1126  & 1253  & 14109 \\
35188000031 & 3518800 & 595   & 595   & -     \\
35188000046 & 3518800 & 506   & 379   & -     \\
35188000026 & 3518800 & 490   & 261   & -     \\
35188000027 & 3518800 & 506   & 506   & -     \\
35188000066 & 3518800 & 755   & 572   & -     \\
35188000028 & 3518800 & 2192  & 1960  & -     \\
35188000109 & 3518800 & 943   & 943   & -     \\
35188000084 & 3518800 & 1061  & 553   & -     \\
35188000110 & 3518800 & 964   & 1124  & -     \\
35188000011 & 3518800 & 942   & 1003  & 3039  \\
35188000087 & 3518800 & 2332  & 1908  & -     \\
35188000012 & 3518800 & 1045  & 780   & -     \\
35188000005 & 3518800 & 12732 & 12754 & -     \\
35188000006 & 3518800 & 390   & -     & -     \\
35188000048 & 3518800 & 731   & 484   & -     \\
35188000018 & 3518800 & 1844  & 1610  & -     \\
35188000111 & 3518800 & 1639  & 1385  & -     \\
35188000119 & 3518800 & 731   & 766   & -     \\
35188000017 & 3518800 & 564   & 564   & -     \\
35188000016 & 3518800 & 847   & 847   & -     \\
35188000072 & 3518800 & 327   & 218   & 1187  \\
35188000049 & 3518800 & 398   & 398   & -     \\
35188000113 & 3518800 & 4511  & 4410  & -     \\
35188000116 & 3518800 & 7768  & 7672  & 973   \\
35188000082 & 3518800 & 652   & 652   & -     \\
35188000114 & 3518800 & 854   & 854   & 1402  \\
35188000070 & 3518800 & 1987  & 1912  & -     \\
35188000115 & 3518800 & 5065  & 5065  & -     \\
35188000083 & 3518800 & 1358  & 1358  & -     \\
35188000117 & 3518800 & 1712  & 1646  & -     \\
35188000121 & 3518800 & 326   & 326   & -     \\
35188000007 & 3518800 & 533   & 533   & -     \\
35188000074 & 3518800 & 1970  & 1789  & -     \\
35188000118 & 3518800 & 7217  & 7075  & 2883  \\
35188000147 & 3518800 & 2107  & 2113  & -     \\
35188000148 & 3518800 & 807   & 807   & -     \\
35188000149 & 3518800 & 899   & 754   & -     \\
35188000150 & 3518800 & 359   & 408   & -     \\
35188000151 & 3518800 & 291   & 477   & -     \\
35188000152 & 3518800 & 455   & 474   & -     \\
35188000071 & 3518800 & 315   & 335   & 6     \\
35188000169 & 3518800 & 6916  & 6916  & 176   \\
35188000190 & 3518800 & 3039  & 3042  & -     \\
35188000177 & 3518800 & 680   & 711   & 17777 \\
35188000178 & 3518800 & 358   & 111   & -     \\
35188000180 & 3518800 & 205   & -     & -     \\
35188000181 & 3518800 & 337   & 350   & -     \\
35188000183 & 3518800 & 1027  & 1360  & -     \\
35188000184 & 3518800 & 246   & 246   & -     \\
35188000185 & 3518800 & 263   & 263   & -     \\
35188000186 & 3518800 & 124   & 124   & -     \\
35188000167 & 3518800 & 6887  & 6942  & -     \\
35188000188 & 3518800 & 304   & 304   & -     \\
35188000123 & 3518800 & 5422  & 5614  & -     \\
35188000096 & 3518800 & 2991  & 2830  & -     \\
35188000088 & 3518800 & 4377  & 4377  & -     \\
35188000124 & 3518800 & 474   & 514   & -     \\
35188000051 & 3518800 & 945   & 945   & 3038  \\
35188000053 & 3518800 & 1589  & 1519  & -     \\
35188000092 & 3518800 & 402   & 118   & -     \\
35188000093 & 3518800 & 720   & 720   & -     \\
35188000125 & 3518800 & 5765  & 5497  & -     \\
35188000054 & 3518800 & 1830  & 1665  & -     \\
35188000099 & 3518800 & 689   & 689   & -     \\
35188000052 & 3518800 & 523   & 409   & 3038  \\
35188000094 & 3518800 & 399   & 266   & -     \\
35188000019 & 3518800 & 734   & 487   & -     \\
35188000033 & 3518800 & 1290  & 1017  & -     \\
35188000126 & 3518800 & 1327  & 1327  & -     \\
35188000044 & 3518800 & 584   & 584   & -     \\
35188000076 & 3518800 & 1209  & 1360  & -     \\
35188000073 & 3518800 & 332   & 175   & -     \\
35188000127 & 3518800 & 344   & 344   & -     \\
35188000089 & 3518800 & 431   & 431   & -     \\
35188000128 & 3518800 & 543   & 543   & -     \\
35188000055 & 3518800 & 329   & -     & -     \\
35188000130 & 3518800 & 601   & 501   & -     \\
35188000131 & 3518800 & 331   & 166   & -     \\
35188000057 & 3518800 & 1024  & 711   & -     \\
35188000132 & 3518800 & 613   & 613   & -     \\
35188000056 & 3518800 & 1598  & 1476  & -     \\
35188000133 & 3518800 & 463   & 232   & -     \\
35188000134 & 3518800 & 364   & 364   & -     \\
35188000078 & 3518800 & 386   & 390   & -     \\
35188000164 & 3518800 & 9270  & 8823  & 10033 \\
35188000064 & 3518800 & 902   & 703   & -     \\
35188000020 & 3518800 & 1627  & 1634  & -     \\
35188000079 & 3518800 & 929   & 929   & -     \\
35188000025 & 3518800 & 2211  & 2211  & -     \\
35188000022 & 3518800 & 4880  & 4880  & -     \\
35188000001 & 3518800 & 2051  & 2051  & -     \\
35188000002 & 3518800 & 123   & 123   & -     \\
35188000136 & 3518800 & 164   & 173   & -     \\
35188000137 & 3518800 & 235   & 235   & -     \\
35188000062 & 3518800 & 600   & 769   & -     \\
35188000038 & 3518800 & 1883  & 1883  & -     \\
35188000024 & 3518800 & 769   & 769   & -     \\
35188000138 & 3518800 & 1235  & 1105  & -     \\
35188000090 & 3518800 & 628   & 628   & -     \\
35188000077 & 3518800 & 321   & -     & -     \\
35188000023 & 3518800 & 703   & 1440  & -     \\
35188000139 & 3518800 & 429   & 429   & -     \\
35188000058 & 3518800 & 845   & 845   & 1320  \\
35188000100 & 3518800 & 1762  & 1765  & -     \\
35188000009 & 3518800 & 287   & 287   & -     \\
35188000140 & 3518800 & 186   & -     & -     \\
35188000008 & 3518800 & 2228  & 1924  & -     \\
35188000097 & 3518800 & 46    & 49    & -     \\
35188000040 & 3518800 & 444   & 560   & -     \\
35188000095 & 3518800 & 997   & 828   & -     \\
35188000041 & 3518800 & 2615  & 2354  & -     \\
35188000141 & 3518800 & 302   & -     & -     \\
35188000043 & 3518800 & 995   & 1305  & -     \\
35188000081 & 3518800 & 263   & 263   & -     \\
35188000069 & 3518800 & 580   & 609   & -     \\
35188000142 & 3518800 & 160   & 218   & -     \\
35188000143 & 3518800 & 3245  & 3267  & -     \\
35188000059 & 3518800 & 3361  & 3457  & -     \\
35188000036 & 3518800 & 827   & 827   & -     \\
35188000061 & 3518800 & 1307  & 760   & -     \\
35188000060 & 3518800 & 594   & 594   & -     \\
35188000098 & 3518800 & 633   & 633   & -     \\
35188000154 & 3518800 & 259   & 308   & -     \\
35188000156 & 3518800 & 223   & 72    & -     \\
35188000158 & 3518800 & 748   & 748   & -     \\
35188000159 & 3518800 & 274   & 7     & -     \\
35188000160 & 3518800 & 357   & 385   & -     \\
35188000161 & 3518800 & 252   & 95    & -     \\
35188000162 & 3518800 & 279   & 279   & -     \\
35188000189 & 3518800 & 574   & 574   & -     \\
35188000163 & 3518800 & 338   & 338   & -     \\
35188000165 & 3518800 & 1208  & 1208  & -     \\
35188000172 & 3518800 & 476   & 634   & -     \\
35188000173 & 3518800 & 405   & 405   & 1486  \\
35188000174 & 3518800 & 221   & -     & -     \\
35188000175 & 3518800 & 295   & 3     & -     \\
35222080001 & 3522208 & 958   & 873   & -     \\
35222080003 & 3522208 & 247   & 423   & -     \\
35222080007 & 3522208 & 267   & -     & -     \\
35225050001 & 3522505 & 606   & 91    & -     \\
35225050002 & 3522505 & 1414  & 1414  & -     \\
35225050003 & 3522505 & 547   & 608   & -     \\
35225050004 & 3522505 & 606   & 606   & -     \\
35231070002 & 3523107 & 1440  & 1440  & -     \\
35231070003 & 3523107 & 1942  & 1721  & -     \\
35231070014 & 3523107 & 783   & 784   & -     \\
35231070005 & 3523107 & 1297  & 1293  & 2304  \\
35231070006 & 3523107 & 6130  & 5977  & -     \\
35231070007 & 3523107 & 3418  & 3414  & 4232  \\
35231070011 & 3523107 & 3277  & 3312  & -     \\
35231070013 & 3523107 & 4593  & 4745  & -     \\
35231070004 & 3523107 & 1238  & 1179  & -     \\
35231070008 & 3523107 & 827   & 710   & -     \\
35231070009 & 3523107 & 674   & 758   & -     \\
35231070010 & 3523107 & 1363  & 1728  & -     \\
35231070012 & 3523107 & 586   & 485   & -     \\
35250030001 & 3525003 & 1810  & 1889  & -     \\
35250030002 & 3525003 & 262   & 262   & -     \\
35294010001 & 3529401 & 1097  & 1097  & 6723  \\
35294010003 & 3529401 & 25771 & 25553 & 2552  \\
35294010045 & 3529401 & 2923  & 2923  & -     \\
35294010004 & 3529401 & 1163  & 1163  & -     \\
35294010009 & 3529401 & 1219  & 1219  & -     \\
35294010028 & 3529401 & 918   & 1109  & -     \\
35294010044 & 3529401 & 738   & 738   & -     \\
35294010038 & 3529401 & 984   & 1025  & -     \\
35294010032 & 3529401 & 374   & 374   & -     \\
35294010010 & 3529401 & 1129  & 1304  & -     \\
35294010034 & 3529401 & 352   & 193   & -     \\
35294010012 & 3529401 & 550   & 550   & -     \\
35294010014 & 3529401 & 567   & 693   & -     \\
35294010033 & 3529401 & 1775  & 1775  & -     \\
35294010017 & 3529401 & 370   & 526   & -     \\
35294010029 & 3529401 & 356   & -     & -     \\
35294010037 & 3529401 & 168   & -     & -     \\
35294010013 & 3529401 & 918   & 667   & -     \\
35294010043 & 3529401 & 1344  & 1344  & -     \\
35294010023 & 3529401 & 2719  & 2499  & -     \\
35294010030 & 3529401 & 799   & 747   & -     \\
35294010031 & 3529401 & 946   & 967   & -     \\
35294010007 & 3529401 & 25761 & 26226 & 8544  \\
35294010025 & 3529401 & 379   & 521   & -     \\
35294010024 & 3529401 & 439   & 216   & -     \\
35294010046 & 3529401 & 2008  & 2008  & -     \\
35294010039 & 3529401 & 3158  & 3032  & -     \\
35294010041 & 3529401 & 1250  & 1495  & -     \\
35294010027 & 3529401 & 888   & 466   & -     \\
35294010047 & 3529401 & 442   & 442   & -     \\
35294010048 & 3529401 & 649   & 505   & -     \\
35294010051 & 3529401 & 194   & 194   & -     \\
35294010049 & 3529401 & 639   & 639   & -     \\
35294010052 & 3529401 & 709   & 709   & -     \\
35294010050 & 3529401 & 345   & 166   & -     \\
35344010136 & 3534401 & 320   & 320   & -     \\
35344010024 & 3534401 & 379   & 379   & -     \\
35344010030 & 3534401 & 292   & 163   & -     \\
35344010137 & 3534401 & 369   & 369   & -     \\
35344010078 & 3534401 & 2497  & 2368  & -     \\
35344010046 & 3534401 & 519   & 519   & -     \\
35344010113 & 3534401 & 2889  & 2467  & -     \\
35344010011 & 3534401 & 1901  & 1901  & -     \\
35344010110 & 3534401 & 464   & 464   & -     \\
35344010076 & 3534401 & 1286  & 1300  & -     \\
35344010029 & 3534401 & 613   & 628   & -     \\
35344010048 & 3534401 & 977   & 1068  & -     \\
35344010139 & 3534401 & 256   & 256   & -     \\
35344010050 & 3534401 & 2914  & 3177  & -     \\
35344010103 & 3534401 & 3543  & 3370  & -     \\
35344010112 & 3534401 & 2433  & 2623  & 16009 \\
35344010008 & 3534401 & 3216  & 3622  & -     \\
35344010054 & 3534401 & 4056  & 2780  & -     \\
35344010074 & 3534401 & 576   & 1007  & -     \\
35344010115 & 3534401 & 359   & 359   & -     \\
35344010019 & 3534401 & 951   & 382   & -     \\
35344010002 & 3534401 & 314   & 314   & -     \\
35344010067 & 3534401 & 290   & -     & -     \\
35344010033 & 3534401 & 363   & 363   & -     \\
35344010053 & 3534401 & 693   & 499   & -     \\
35344010001 & 3534401 & 1793  & 816   & -     \\
35344010125 & 3534401 & 648   & 648   & -     \\
35344010007 & 3534401 & 379   & -     & -     \\
35344010088 & 3534401 & 411   & 411   & 6553  \\
35344010009 & 3534401 & 718   & 718   & -     \\
35344010045 & 3534401 & 544   & 544   & -     \\
35344010020 & 3534401 & 553   & 553   & -     \\
35344010149 & 3534401 & 602   & 669   & -     \\
35344010044 & 3534401 & 799   & 914   & -     \\
35344010131 & 3534401 & 306   & 139   & -     \\
35344010037 & 3534401 & 683   & 683   & -     \\
35344010063 & 3534401 & 1764  & 1514  & -     \\
35344010122 & 3534401 & 1642  & 1642  & -     \\
35344010128 & 3534401 & 2479  & 2479  & -     \\
35344010126 & 3534401 & 946   & 946   & -     \\
35344010064 & 3534401 & 220   & 220   & -     \\
35344010039 & 3534401 & 783   & 783   & -     \\
35344010055 & 3534401 & 1087  & 859   & -     \\
35344010051 & 3534401 & 297   & 297   & -     \\
35344010072 & 3534401 & 603   & 737   & -     \\
35344010005 & 3534401 & 445   & 445   & -     \\
35344010004 & 3534401 & 2086  & 1871  & -     \\
35344010065 & 3534401 & 525   & 525   & -     \\
35344010042 & 3534401 & 832   & 832   & -     \\
35344010085 & 3534401 & 707   & 805   & -     \\
35344010022 & 3534401 & 376   & -     & -     \\
35344010058 & 3534401 & 869   & 1108  & -     \\
35344010034 & 3534401 & 680   & 680   & -     \\
35344010035 & 3534401 & 915   & 915   & -     \\
35344010117 & 3534401 & 2896  & 1815  & -     \\
35344010099 & 3534401 & 973   & 973   & -     \\
35344010070 & 3534401 & 452   & 452   & -     \\
35344010091 & 3534401 & 1584  & 1490  & -     \\
35344010068 & 3534401 & 523   & 523   & -     \\
35344010014 & 3534401 & 696   & 696   & -     \\
35344010132 & 3534401 & 3049  & 3422  & 9362  \\
35344010135 & 3534401 & 826   & 826   & -     \\
35344010144 & 3534401 & 2348  & 2405  & 3113  \\
35344010084 & 3534401 & 741   & 547   & -     \\
35344010079 & 3534401 & 648   & 648   & -     \\
35344010010 & 3534401 & 127   & -     & -     \\
35344010142 & 3534401 & 1591  & 1492  & -     \\
35344010016 & 3534401 & 870   & 870   & -     \\
35344010141 & 3534401 & 2083  & 2083  & -     \\
35344010021 & 3534401 & 429   & 429   & -     \\
35344010148 & 3534401 & 3278  & 3243  & 1299  \\
35433030002 & 3543303 & 821   & 848   & -     \\
35433030001 & 3543303 & 678   & 678   & -     \\
35433030003 & 3543303 & 1005  & 983   & -     \\
35433030004 & 3543303 & 765   & 1211  & -     \\
35473040005 & 3547304 & 2548  & 2548  & -     \\
35473040006 & 3547304 & 1468  & 1468  & 146   \\
35478090044 & 3547809 & 1208  & 1208  & -     \\
35478090002 & 3547809 & 6185  & 6290  & -     \\
35478090073 & 3547809 & 2281  & 2033  & -     \\
35478090051 & 3547809 & 286   & 286   & -     \\
35478090001 & 3547809 & 2059  & 2160  & -     \\
35478090053 & 3547809 & 801   & 426   & -     \\
35478090082 & 3547809 & 850   & 850   & -     \\
35478090034 & 3547809 & 532   & 285   & -     \\
35478090083 & 3547809 & 1137  & 1137  & -     \\
35478090050 & 3547809 & 507   & 507   & -     \\
35478090015 & 3547809 & 515   & 342   & -     \\
35478090030 & 3547809 & 408   & 408   & -     \\
35478090037 & 3547809 & 504   & 330   & -     \\
35478090035 & 3547809 & 704   & 564   & -     \\
35478090067 & 3547809 & 2410  & 2403  & -     \\
35478090012 & 3547809 & 793   & 793   & -     \\
35478090013 & 3547809 & 1217  & 1124  & -     \\
35478090055 & 3547809 & 547   & 792   & -     \\
35478090025 & 3547809 & 572   & 572   & -     \\
35478090061 & 3547809 & 4900  & 6114  & -     \\
35478090024 & 3547809 & 800   & 800   & -     \\
35478090026 & 3547809 & 689   & 689   & -     \\
35478090085 & 3547809 & 979   & 979   & -     \\
35478090028 & 3547809 & 97    & -     & -     \\
35478090027 & 3547809 & 348   & 348   & -     \\
35478090054 & 3547809 & 5285  & 5497  & -     \\
35478090070 & 3547809 & 1197  & 771   & -     \\
35478090036 & 3547809 & 1199  & 1199  & -     \\
35478090020 & 3547809 & 199   & 199   & -     \\
35478090084 & 3547809 & 409   & 409   & -     \\
35478090021 & 3547809 & 2422  & 2422  & -     \\
35478090042 & 3547809 & 1205  & 1205  & -     \\
35478090032 & 3547809 & 1860  & 1860  & -     \\
35478090059 & 3547809 & 2790  & 2787  & 69    \\
35478090017 & 3547809 & 265   & 198   & -     \\
35478090010 & 3547809 & 1493  & 1493  & -     \\
35478090068 & 3547809 & 2849  & 2849  & 54    \\
35478090081 & 3547809 & 3508  & 3325  & -     \\
35478090043 & 3547809 & 1130  & 1130  & -     \\
35478090069 & 3547809 & 2333  & 2333  & -     \\
35478090029 & 3547809 & 446   & 446   & -     \\
35478090074 & 3547809 & 1137  & 1166  & -     \\
35478090075 & 3547809 & 3025  & 3162  & -     \\
35478090078 & 3547809 & 2941  & 3032  & -     \\
35478090087 & 3547809 & 1864  & 1569  & -     \\
35478090088 & 3547809 & 1379  & 1475  & -     \\
35478090086 & 3547809 & 1258  & 1167  & -     \\
35478090089 & 3547809 & 1030  & 1030  & 1769  \\
35478090006 & 3547809 & 822   & 113   & -     \\
35478090003 & 3547809 & 620   & 620   & -     \\
35478090005 & 3547809 & 2627  & 2776  & -     \\
35478090009 & 3547809 & 366   & 366   & -     \\
35478090007 & 3547809 & 824   & 824   & -     \\
35478090011 & 3547809 & 6427  & 6427  & -     \\
35478090079 & 3547809 & 824   & 824   & -     \\
35478090080 & 3547809 & 405   & 405   & -     \\
35487080001 & 3548708 & 4591  & 3107  & -     \\
35487080003 & 3548708 & 3418  & 2882  & -     \\
35487080012 & 3548708 & 4613  & 3762  & -     \\
35487080011 & 3548708 & 4205  & 2957  & -     \\
35487080014 & 3548708 & 1070  & 823   & -     \\
35487080013 & 3548708 & 453   & 490   & -     \\
35487080045 & 3548708 & 6670  & 6072  & 1309  \\
35487080081 & 3548708 & 382   & 493   & -     \\
35487080078 & 3548708 & 3366  & 2051  & -     \\
35487080025 & 3548708 & 569   & 892   & -     \\
35487080005 & 3548708 & 426   & -     & -     \\
35487080065 & 3548708 & 356   & 616   & -     \\
35487080002 & 3548708 & 9155  & 5620  & 26967 \\
35487080022 & 3548708 & 32    & 744   & -     \\
35487080069 & 3548708 & 2518  & 1420  & 5678  \\
35487080062 & 3548708 & 641   & 887   & -     \\
35487080036 & 3548708 & 107   & 973   & -     \\
35487080068 & 3548708 & 799   & 302   & -     \\
35487080037 & 3548708 & 11688 & 11541 & 2565  \\
35487080040 & 3548708 & 6298  & 4921  & 631   \\
35487080070 & 3548708 & 26321 & 20276 & 5170  \\
35487080038 & 3548708 & 1921  & 4930  & -     \\
35487080034 & 3548708 & 1981  & 1152  & -     \\
35487080077 & 3548708 & 1519  & 659   & -     \\
35487080071 & 3548708 & 1344  & 884   & -     \\
35487080033 & 3548708 & 1179  & 1078  & -     \\
35487080039 & 3548708 & 1620  & 2232  & -     \\
35487080064 & 3548708 & 1199  & 94    & -     \\
35487080041 & 3548708 & 5251  & 2889  & 640   \\
35487080043 & 3548708 & 5426  & 2726  & -     \\
35487080046 & 3548708 & 3304  & 3463  & 12    \\
35487080047 & 3548708 & 409   & 975   & 498   \\
35487080079 & 3548708 & 1953  & 784   & 67    \\
35487080053 & 3548708 & 4511  & 3642  & -     \\
35487080048 & 3548708 & 1708  & 1516  & 2760  \\
35487080050 & 3548708 & 1391  & 2022  & -     \\
35487080019 & 3548708 & 1345  & 1498  & -     \\
35487080017 & 3548708 & 1489  & 1120  & -     \\
35487080026 & 3548708 & 2098  & 2255  & -     \\
35487080049 & 3548708 & 3639  & 3249  & -     \\
35487080020 & 3548708 & 2314  & 2624  & -     \\
35487080083 & 3548708 & 853   & 855   & -     \\
35487080052 & 3548708 & 4203  & 5161  & -     \\
35487080076 & 3548708 & 581   & 1002  & -     \\
35487080059 & 3548708 & 566   & 453   & -     \\
35487080042 & 3548708 & 812   & 799   & -     \\
35487080027 & 3548708 & 935   & 1488  & 2841  \\
35487080028 & 3548708 & 1524  & 1071  & -     \\
35487080029 & 3548708 & 1914  & 1516  & -     \\
35487080061 & 3548708 & 475   & 412   & -     \\
35487080080 & 3548708 & 2252  & 1225  & -     \\
35487080075 & 3548708 & 974   & 748   & -     \\
35487080063 & 3548708 & 926   & 720   & -     \\
35487080073 & 3548708 & 469   & -     & -     \\
35487080082 & 3548708 & 553   & 398   & -     \\
35487080010 & 3548708 & 954   & 512   & -     \\
35487080084 & 3548708 & 907   & 435   & 16    \\
35487080057 & 3548708 & 603   & 1026  & 344   \\
35503081115 & 3550308 & 891   & 681   & -     \\
35503081121 & 3550308 & 248   & 374   & -     \\
35503081116 & 3550308 & 1193  & 1193  & -     \\
35503081117 & 3550308 & 1019  & 1019  & -     \\
35503081118 & 3550308 & 498   & -     & -     \\
35503081119 & 3550308 & 438   & 438   & -     \\
35503081122 & 3550308 & 202   & -     & -     \\
35503081120 & 3550308 & 699   & 699   & -     \\
35503080029 & 3550308 & 1064  & 1064  & -     \\
35503080567 & 3550308 & 1586  & 1586  & -     \\
35503080738 & 3550308 & 614   & 614   & -     \\
35503080067 & 3550308 & 2846  & 2846  & -     \\
35503080037 & 3550308 & 880   & 880   & -     \\
35503080080 & 3550308 & 987   & 987   & -     \\
35503080726 & 3550308 & 1898  & 57    & -     \\
35503080845 & 3550308 & 1656  & 1656  & -     \\
35503080125 & 3550308 & 1525  & 1267  & -     \\
35503080207 & 3550308 & 1784  & 1784  & -     \\
35503080005 & 3550308 & 992   & 992   & -     \\
35503080100 & 3550308 & 998   & 998   & -     \\
35503080688 & 3550308 & 1876  & 1876  & -     \\
35503080042 & 3550308 & 1050  & 1050  & -     \\
35503080073 & 3550308 & 404   & 404   & -     \\
35503080253 & 3550308 & 199   & 505   & -     \\
35503080169 & 3550308 & 661   & 661   & -     \\
35503080148 & 3550308 & 1977  & 1977  & -     \\
35503080266 & 3550308 & 3326  & 2951  & -     \\
35503081310 & 3550308 & 455   & 455   & -     \\
35503080689 & 3550308 & 1015  & 760   & -     \\
35503080707 & 3550308 & 1037  & 1037  & -     \\
35503080690 & 3550308 & 724   & 753   & -     \\
35503080973 & 3550308 & 3456  & 3299  & -     \\
35503080143 & 3550308 & 1438  & 1007  & -     \\
35503080302 & 3550308 & 1235  & 1235  & -     \\
35503080312 & 3550308 & 822   & 785   & -     \\
35503080691 & 3550308 & 186   & -     & -     \\
35503080278 & 3550308 & 667   & 667   & -     \\
35503080988 & 3550308 & 3902  & 4157  & -     \\
35503080693 & 3550308 & 707   & 821   & -     \\
35503080321 & 3550308 & 855   & 855   & -     \\
35503080339 & 3550308 & 475   & 475   & -     \\
35503080392 & 3550308 & 1962  & 1923  & -     \\
35503080347 & 3550308 & 1132  & 1278  & -     \\
35503080386 & 3550308 & 2801  & 2700  & -     \\
35503080692 & 3550308 & 1617  & 1058  & -     \\
35503080380 & 3550308 & 1486  & 1190  & -     \\
35503080015 & 3550308 & 1385  & 1385  & -     \\
35503081312 & 3550308 & 772   & 772   & -     \\
35503081315 & 3550308 & 302   & 524   & -     \\
35503081316 & 3550308 & 687   & 931   & -     \\
35503081317 & 3550308 & 2847  & 2911  & -     \\
35503080969 & 3550308 & 278   & -     & -     \\
35503080971 & 3550308 & 242   & 263   & -     \\
35503080972 & 3550308 & 1231  & 700   & 5681  \\
35503080975 & 3550308 & 151   & 28    & -     \\
35503080974 & 3550308 & 599   & 599   & -     \\
35503080989 & 3550308 & 760   & 340   & -     \\
35503080683 & 3550308 & 1024  & 969   & -     \\
35503080976 & 3550308 & 374   & 237   & -     \\
35503080977 & 3550308 & 791   & 632   & -     \\
35503080979 & 3550308 & 2377  & 2377  & -     \\
35503080980 & 3550308 & 562   & 562   & -     \\
35503080981 & 3550308 & 831   & 831   & -     \\
35503080982 & 3550308 & 381   & 381   & -     \\
35503080983 & 3550308 & 324   & -     & -     \\
35503080985 & 3550308 & 547   & 172   & -     \\
35503080986 & 3550308 & 153   & -     & -     \\
35503080987 & 3550308 & 143   & -     & -     \\
35503080020 & 3550308 & 1837  & 1695  & -     \\
35503080197 & 3550308 & 1277  & 1262  & -     \\
35503080135 & 3550308 & 1756  & 1644  & 6212  \\
35503080059 & 3550308 & 1005  & 451   & -     \\
35503080307 & 3550308 & 473   & 473   & -     \\
35503080215 & 3550308 & 1229  & 1380  & -     \\
35503080272 & 3550308 & 803   & 803   & -     \\
35503080770 & 3550308 & 1304  & 1023  & -     \\
35503080231 & 3550308 & 1716  & 1378  & -     \\
35503080245 & 3550308 & 436   & 626   & -     \\
35503080259 & 3550308 & 956   & 956   & -     \\
35503080284 & 3550308 & 877   & 1054  & -     \\
35503080326 & 3550308 & 955   & 741   & -     \\
35503080317 & 3550308 & 1046  & 1046  & -     \\
35503080296 & 3550308 & 2167  & 1781  & -     \\
35503080837 & 3550308 & 337   & -     & -     \\
35503080767 & 3550308 & 1432  & 1607  & -     \\
35503080766 & 3550308 & 836   & 652   & -     \\
35503080768 & 3550308 & 527   & 527   & -     \\
35503080881 & 3550308 & 566   & -     & -     \\
35503080882 & 3550308 & 2242  & 2242  & -     \\
35503080883 & 3550308 & 175   & -     & -     \\
35503080930 & 3550308 & 604   & 604   & -     \\
35503080931 & 3550308 & 222   & -     & -     \\
35503081169 & 3550308 & 263   & 263   & -     \\
35503081318 & 3550308 & 151   & -     & -     \\
35503081170 & 3550308 & 401   & 390   & -     \\
35503080201 & 3550308 & 578   & 585   & -     \\
35503080077 & 3550308 & 502   & 247   & -     \\
35503080010 & 3550308 & 507   & 507   & -     \\
35503080324 & 3550308 & 549   & 577   & -     \\
35503080129 & 3550308 & 448   & 500   & -     \\
35503080152 & 3550308 & 444   & -     & -     \\
35503080257 & 3550308 & 1108  & 1156  & -     \\
35503080833 & 3550308 & 359   & 359   & -     \\
35503081123 & 3550308 & 175   & 175   & -     \\
35503080158 & 3550308 & 1904  & 1952  & -     \\
35503080851 & 3550308 & 856   & 856   & -     \\
35503080850 & 3550308 & 310   & -     & -     \\
35503080852 & 3550308 & 417   & 446   & -     \\
35503081278 & 3550308 & 154   & 69    & -     \\
35503081176 & 3550308 & 441   & 1254  & -     \\
35503080742 & 3550308 & 1555  & 1149  & -     \\
35503080783 & 3550308 & 410   & 410   & -     \\
35503080584 & 3550308 & 1092  & 1163  & -     \\
35503080459 & 3550308 & 607   & 607   & -     \\
35503080318 & 3550308 & 1364  & 2146  & -     \\
35503080581 & 3550308 & 888   & 1034  & -     \\
35503080582 & 3550308 & 2863  & 2742  & -     \\
35503080587 & 3550308 & 1382  & 1009  & -     \\
35503080586 & 3550308 & 1532  & 1532  & -     \\
35503081022 & 3550308 & 1303  & 1099  & -     \\
35503080390 & 3550308 & 1221  & 1208  & -     \\
35503080456 & 3550308 & 2144  & 2015  & -     \\
35503080732 & 3550308 & 1371  & 961   & -     \\
35503080741 & 3550308 & 1001  & 1001  & -     \\
35503080585 & 3550308 & 437   & -     & -     \\
35503080382 & 3550308 & 237   & -     & -     \\
35503080580 & 3550308 & 349   & -     & -     \\
35503080583 & 3550308 & 1194  & 1286  & -     \\
35503080260 & 3550308 & 1893  & 2149  & -     \\
35503081319 & 3550308 & 1361  & 1064  & -     \\
35503080594 & 3550308 & 547   & 153   & -     \\
35503080592 & 3550308 & 303   & 303   & -     \\
35503080725 & 3550308 & 509   & 509   & -     \\
35503080446 & 3550308 & 879   & 879   & -     \\
35503080089 & 3550308 & 1222  & 1371  & -     \\
35503080593 & 3550308 & 865   & 279   & -     \\
35503081020 & 3550308 & 1393  & 1393  & -     \\
35503080524 & 3550308 & 1212  & 1563  & 6213  \\
35503080599 & 3550308 & 867   & 453   & -     \\
35503080722 & 3550308 & 335   & 335   & -     \\
35503080384 & 3550308 & 435   & -     & -     \\
35503080876 & 3550308 & 93    & 93    & -     \\
35503080932 & 3550308 & 298   & 298   & -     \\
35503081016 & 3550308 & 894   & 333   & -     \\
35503080877 & 3550308 & 436   & 436   & -     \\
35503081009 & 3550308 & 226   & 226   & -     \\
35503081010 & 3550308 & 157   & -     & -     \\
35503080596 & 3550308 & 2221  & 2617  & 16826 \\
35503081011 & 3550308 & 233   & 77    & -     \\
35503081014 & 3550308 & 268   & 268   & -     \\
35503081015 & 3550308 & 224   & -     & -     \\
35503081322 & 3550308 & 456   & 456   & -     \\
35503081017 & 3550308 & 234   & 352   & -     \\
35503081018 & 3550308 & 384   & 384   & -     \\
35503081019 & 3550308 & 293   & 192   & -     \\
35503080739 & 3550308 & 727   & 727   & -     \\
35503080043 & 3550308 & 4404  & 4205  & -     \\
35503080934 & 3550308 & 429   & -     & -     \\
35503080841 & 3550308 & 758   & 758   & -     \\
35503080842 & 3550308 & 555   & 586   & -     \\
35503080990 & 3550308 & 282   & -     & -     \\
35503080991 & 3550308 & 488   & 488   & -     \\
35503080992 & 3550308 & 266   & 371   & -     \\
35503080993 & 3550308 & 200   & -     & -     \\
35503080273 & 3550308 & 963   & 993   & -     \\
35503080590 & 3550308 & 630   & 630   & -     \\
35503080595 & 3550308 & 462   & 462   & -     \\
35503080465 & 3550308 & 416   & 551   & -     \\
35503080516 & 3550308 & 720   & 942   & -     \\
35503080724 & 3550308 & 847   & 847   & -     \\
35503080520 & 3550308 & 1628  & 1937  & -     \\
35503080366 & 3550308 & 763   & 673   & -     \\
35503080600 & 3550308 & 594   & 302   & -     \\
35503080418 & 3550308 & 1546  & 1703  & -     \\
35503080422 & 3550308 & 2584  & 3047  & -     \\
35503080601 & 3550308 & 1882  & 1524  & -     \\
35503080597 & 3550308 & 462   & 998   & -     \\
35503081324 & 3550308 & 1262  & 887   & -     \\
35503080285 & 3550308 & 655   & 655   & -     \\
35503080530 & 3550308 & 5358  & 5733  & -     \\
35503081325 & 3550308 & 3565  & 3850  & 6214  \\
35503081326 & 3550308 & 701   & 701   & -     \\
35503080589 & 3550308 & 1439  & 1116  & -     \\
35503080468 & 3550308 & 986   & 986   & -     \\
35503080471 & 3550308 & 923   & 923   & -     \\
35503080336 & 3550308 & 1415  & 1284  & -     \\
35503080532 & 3550308 & 3092  & 3078  & -     \\
35503080430 & 3550308 & 3517  & 3861  & -     \\
35503080352 & 3550308 & 1661  & 1661  & -     \\
35503080598 & 3550308 & 556   & 556   & -     \\
35503080591 & 3550308 & 970   & 725   & -     \\
35503080579 & 3550308 & 1748  & 1534  & -     \\
35503080544 & 3550308 & 1413  & 1144  & -     \\
35503080477 & 3550308 & 3620  & 3864  & -     \\
35503080603 & 3550308 & 1160  & 784   & -     \\
35503080426 & 3550308 & 913   & 1147  & -     \\
35503080372 & 3550308 & 807   & 692   & -     \\
35503080406 & 3550308 & 630   & 867   & -     \\
35503080786 & 3550308 & 426   & 426   & -     \\
35503080517 & 3550308 & 1266  & 1165  & -     \\
35503080442 & 3550308 & 1578  & 1300  & -     \\
35503080495 & 3550308 & 2615  & 1920  & -     \\
35503080605 & 3550308 & 363   & 99    & -     \\
35503081327 & 3550308 & 760   & 760   & -     \\
35503080904 & 3550308 & 1426  & 933   & -     \\
35503080308 & 3550308 & 1064  & 1024  & -     \\
35503081328 & 3550308 & 186   & -     & -     \\
35503081023 & 3550308 & 299   & -     & -     \\
35503081024 & 3550308 & 297   & 297   & -     \\
35503081025 & 3550308 & 475   & -     & -     \\
35503081027 & 3550308 & 194   & -     & -     \\
35503081028 & 3550308 & 383   & 152   & -     \\
35503081029 & 3550308 & 420   & -     & -     \\
35503081030 & 3550308 & 199   & 199   & -     \\
35503081031 & 3550308 & 287   & -     & -     \\
35503081329 & 3550308 & 333   & 333   & -     \\
35503081032 & 3550308 & 631   & 488   & -     \\
35503081035 & 3550308 & 634   & 306   & -     \\
35503081036 & 3550308 & 458   & 458   & -     \\
35503081038 & 3550308 & 193   & 193   & -     \\
35503081039 & 3550308 & 185   & 289   & -     \\
35503080216 & 3550308 & 64    & -     & -     \\
35503081041 & 3550308 & 521   & -     & -     \\
35503080526 & 3550308 & 1062  & 1062  & -     \\
35503080536 & 3550308 & 452   & 1350  & -     \\
35503080588 & 3550308 & 610   & 610   & 6792  \\
35503080178 & 3550308 & 1042  & 756   & -     \\
35503080743 & 3550308 & 309   & 351   & -     \\
35503080820 & 3550308 & 314   & 572   & -     \\
35503080860 & 3550308 & 992   & 751   & -     \\
35503080535 & 3550308 & 4602  & 4793  & -     \\
35503080527 & 3550308 & 767   & 1015  & -     \\
35503080232 & 3550308 & 2712  & 2535  & -     \\
35503080545 & 3550308 & 845   & 770   & -     \\
35503080355 & 3550308 & 2040  & 2422  & 7255  \\
35503080546 & 3550308 & 1319  & 1319  & -     \\
35503080538 & 3550308 & 752   & -     & -     \\
35503080745 & 3550308 & 2706  & 2077  & -     \\
35503080525 & 3550308 & 1170  & 1170  & 13584 \\
35503080503 & 3550308 & 2816  & 2653  & -     \\
35503080534 & 3550308 & 1560  & 1919  & -     \\
35503080537 & 3550308 & 1781  & 2322  & -     \\
35503080511 & 3550308 & 2337  & 2337  & -     \\
35503080528 & 3550308 & 2435  & 2385  & -     \\
35503080509 & 3550308 & 871   & 1144  & -     \\
35503081330 & 3550308 & 593   & 295   & -     \\
35503080529 & 3550308 & 1521  & 1375  & -     \\
35503080541 & 3550308 & 3867  & 4165  & -     \\
35503080327 & 3550308 & 2327  & 2327  & -     \\
35503080136 & 3550308 & 1028  & 690   & -     \\
35503080819 & 3550308 & 1083  & 817   & -     \\
35503080113 & 3550308 & 1326  & 1444  & -     \\
35503080371 & 3550308 & 514   & 514   & -     \\
35503080395 & 3550308 & 204   & 383   & -     \\
35503080754 & 3550308 & 950   & 303   & -     \\
35503080413 & 3550308 & 1010  & 1010  & -     \\
35503080758 & 3550308 & 675   & 675   & -     \\
35503080817 & 3550308 & 9168  & 9749  & -     \\
35503080445 & 3550308 & 647   & -     & -     \\
35503080863 & 3550308 & 840   & -     & -     \\
35503080902 & 3550308 & 683   & 683   & -     \\
35503081251 & 3550308 & 309   & 384   & -     \\
35503081283 & 3550308 & 309   & -     & -     \\
35503081284 & 3550308 & 207   & 207   & -     \\
35503081285 & 3550308 & 394   & 394   & -     \\
35503081286 & 3550308 & 564   & 564   & -     \\
35503081287 & 3550308 & 1105  & 1105  & -     \\
35503081288 & 3550308 & 362   & 362   & -     \\
35503081290 & 3550308 & 149   & 295   & -     \\
35503081291 & 3550308 & 943   & 337   & -     \\
35503080007 & 3550308 & 1244  & 1244  & -     \\
35503080455 & 3550308 & 1621  & 1621  & -     \\
35503080428 & 3550308 & 915   & 559   & -     \\
35503080715 & 3550308 & 581   & 528   & -     \\
35503080504 & 3550308 & 1659  & 1765  & -     \\
35503080349 & 3550308 & 2431  & 2437  & -     \\
35503080713 & 3550308 & 680   & 680   & -     \\
35503080376 & 3550308 & 5657  & 5225  & -     \\
35503080619 & 3550308 & 1011  & 1118  & -     \\
35503080506 & 3550308 & 1674  & 2082  & -     \\
35503080500 & 3550308 & 727   & 727   & -     \\
35503080764 & 3550308 & 525   & 525   & -     \\
35503080618 & 3550308 & 1328  & 1264  & -     \\
35503080763 & 3550308 & 2078  & 2139  & -     \\
35503080075 & 3550308 & 2067  & 1848  & -     \\
35503080436 & 3550308 & 1720  & 1767  & -     \\
35503080482 & 3550308 & 1037  & 1058  & -     \\
35503080616 & 3550308 & 1035  & 1059  & -     \\
35503080370 & 3550308 & 925   & 925   & -     \\
35503080622 & 3550308 & 283   & 283   & -     \\
35503080424 & 3550308 & 734   & 734   & -     \\
35503080620 & 3550308 & 253   & 328   & -     \\
35503080452 & 3550308 & 1339  & 1339  & -     \\
35503080479 & 3550308 & 2972  & 2784  & -     \\
35503080730 & 3550308 & 2579  & 2579  & -     \\
35503080432 & 3550308 & 977   & 989   & - \\    
\caption{Population Estimates obtained with WorldPop and LandScan gridded population data.}
\label{tab:appendix_gridded}
\end{longtable}

\phantom{a}
 

\end{document}